%% file: main.tex
\documentclass[10pt,twocolumn,letterpaper]{article}
\usepackage[T1]{fontenc}

\usepackage[pagenumbers]{cvpr}

\usepackage{booktabs}
\usepackage{amsmath}
\usepackage{dsfont}
\usepackage{amssymb}
\usepackage{array}
\usepackage{longtable}
\usepackage{multirow}
\usepackage{colortbl}
\usepackage{pifont}

\usepackage{xspace}
\usepackage[ruled,vlined,linesnumbered]{algorithm2e}
\definecolor{cvprblue}{rgb}{0.21,0.49,0.74}
\definecolor{updblue}{rgb}{0,0,0}
\newcommand{\upd}[1]{#1}
\definecolor{chgblue}{rgb}{0,0.2,0.8}
\newcommand{\chg}[1]{#1}
\newcommand{\rev}[1]{#1}
\definecolor{n0col}{HTML}{DCE3EC}
\definecolor{n1col}{HTML}{94A7C4}
\definecolor{n2col}{HTML}{4A5F8A}
\definecolor{n3col}{HTML}{111827}
\definecolor{gaincol}{HTML}{15803D}
\definecolor{losscol}{HTML}{B91C1C}

\newcommand{\gcmark}{\textcolor{gaincol}{\ding{51}}}
\newcommand{\mxmark}{\textcolor{black!35}{\ding{55}}}
\newcommand{\pcmark}{\textcolor{orange!85!black}{\mbox{\rlap{\ding{51}}\hspace{0.33em}\raisebox{0.34em}{\rotatebox[origin=c]{-38}{\rule{0.40em}{0.075em}}}\hspace{0.11em}}}}
\usepackage[pagebackref,breaklinks,colorlinks,allcolors=cvprblue]{hyperref}

\title{Reading CT Like a Radiologist: Agentic Discovery of Interpretable CT Findings}

\author{
Shaohui Zhang$^{1,2,3}$ \quad Pedro R. A. S. Bassi$^{1,4,5}$ \quad Wenxuan Li$^{1,4,5}$ \quad Xiaoxi Chen$^{6}$ \quad Xinze Zhou$^{1}$\\
Chuntung Zhuang$^{1}$ \quad Kang Wang$^{7}$ \quad Yang Yang$^{7}$ \quad Jiancheng Yang$^{8,9}$ \quad Yaoyao Liu$^{6}$\\
Yingying Li$^{6}$ \quad Jing Huang$^{2,3}$ \quad
Zongwei Zhou\textsuperscript{1,10,}\thanks{Correspondence to Zongwei Zhou (\href{mailto:zzhou82@jh.edu}{\textsc{zzhou82@jh.edu}})}\\[2.5mm]
$^{1}$Johns Hopkins University \quad $^{2}$University of Pennsylvania \quad $^{3}$Children's Hospital of Philadelphia \\
$^{4}$Harvard Medical School \quad $^{5}$Massachusetts General Hospital \\
$^{6}$University of Illinois Urbana-Champaign \quad $^{7}$University of California, San Francisco \\
$^{8}$ELLIS Institute Finland \quad $^{9}$Aalto University \quad $^{10}$Johns Hopkins Medicine
}

\usepackage{float}
 \usepackage{fancyvrb}
\begin{document}
\maketitle
\input{sections/abstract}
\input{sections/01-introduction}
\input{sections/02-related_work}

\input{sections/03-method}
\input{sections/04-experiments}
\input{sections/05-conclusion}
\input{sections/06-acknowledgments}
{
  \small
  \bibliographystyle{ieeenat_fullname}
  \bibliography{zzhou,refs}
}
\clearpage
\appendix
\setcounter{figure}{0}\setcounter{table}{0}\setcounter{equation}{0}
\renewcommand{\thefigure}{S\arabic{figure}}\renewcommand{\theHfigure}{S\arabic{figure}}
\renewcommand{\thetable}{S\arabic{table}}\renewcommand{\theHtable}{S\arabic{table}}
\renewcommand{\theequation}{S\arabic{equation}}\renewcommand{\theHequation}{S\arabic{equation}}
\input{sections/A-llm-statement}
\input{sections/A-paradigms}
\input{sections/B-implementation}
\clearpage
\onecolumn  %
\input{sections/B-network-algorithm}
\input{sections/C-results}
\clearpage
\input{sections/D-recurring-structures}

\clearpage
\input{sections/D-feature-discovery-results}

\input{sections/F-construction-formulas}
\input{sections/G-prompts}
\end{document}

%% file: sections/abstract.tex
\begin{abstract}
\chg{Abdominal CT diagnosis rests on visual signs that radiologists judge by eye and describe in words, such as a dilated duct or a nodular liver surface. These words are not measurements: an uncertain sign can only be called ``suspicious'', and a report states only what its writer chose to name.}
\chg{We ask whether guidelines, literature, and reports can inspire quantitative imaging features that clinicians can check.} \chg{Deep networks output only a label or a report, and radiomics uses one generic feature table fixed before the task.}
\chg{We propose \emph{SignQUEST}: LLM agents in separate roles write task-specific formulas over the 3D scan and its automatically generated masks. They quantify described signs, vary or combine them, or propose signs that no description states, and every formula is verified.}
On 13 pancreatic and liver tasks (UCSF, Merlin, CancerVerse), \emph{SignQUEST} keeps 171 distinct measurements: 49 rediscover known findings, 118 express known findings with new formulas, and 4 describe 3 new findings. Added to radiomics, they raise the mean AUC by 2.5 internally and 3.1 and 1.8 externally, and added to deep-network features, by 3.5, 4.6, and 5.7.
Compared with the findings in radiology reports, the formulas measure 88\% (liver) and 59\% (pancreas) of the findings reports state, averaged over three datasets, and 56 capture something no report states. Adding them to the findings written in reports improves disease classification by \chg{8.0} AUC points on average. \rev{Interactive demo can be found at \href{https://juniperzhang.github.io/reading-ct-like-a-radiologist-case-report-demo/}{juniperzhang.github.io/reading-ct-like-a-radiologist-case-report-demo}}
\end{abstract}

%% file: sections/01-introduction.tex
\section{Introduction}
\label{sec:intro}

Radiologists judge abdominal CT largely by eye: an upstream duct dilated by obstruction separates pancreatic ductal adenocarcinoma (PDAC) from a pancreatic neuroendocrine tumor (PNET)~\citep{johnston2020ductcutoff,Gonda2024PrediagnosticPDACCT}, and a nodular liver surface suggests cirrhosis~\citep{Singal2023AASLDHCC}.
\begin{table}[!t]
\centering
\scriptsize
\setlength{\tabcolsep}{2.6pt}
\renewcommand{\arraystretch}{1.08}
\begin{tabular}{@{}llcccc@{}}
\toprule
 & & 3D & & Multi- & Automatic \\
Paradigm & Method & scan & Readable & structure & per task \\
\midrule
Feature selection & \citep{aerts2014radiomics,guyon2003introduction} & \mxmark & \gcmark & \mxmark & \gcmark \\
\midrule
\multirow{3}{*}{Feature construction} & OpenFE~\citep{zhang2023openfe} & \mxmark & \pcmark & \mxmark & \gcmark \\
 & gplearn~\citep{stephens2016gplearn} & \mxmark & \mxmark & \mxmark & \gcmark \\
 & CAAFE~\citep{hollmann2023caafe} & \mxmark & \gcmark & \mxmark & \gcmark \\
\midrule
Manual signs & \citep{smith2016liversurfacenodularity,pickhardt2017hepatosplenic,kim2014pancreaticfat,lu1997vesselcontact,chernyak2018lirads} & \gcmark & \gcmark & \gcmark & \mxmark \\
\midrule
Deep networks & \citep{cao2023panda,li2024well,wu2026vocov2} & \gcmark & \mxmark & \gcmark & \gcmark \\
\midrule
\rowcolor{cvprblue!12}\multicolumn{2}{@{}l}{\textbf{\emph{SignQUEST} (ours)}} & \gcmark & \gcmark & \gcmark & \gcmark \\
\bottomrule
\end{tabular}
\caption{\textbf{Only \emph{SignQUEST} has all four properties.} \emph{3D scan}: measured on the scan, not taken from a precomputed table; \emph{Readable}: a reader can tell what a feature measures (\pcmark: partly); \emph{Automatic per task}: a new task needs no manual feature design.}
\label{tab:paradigms}
\end{table}
Guidelines, literature, and reports describe such judgments as \emph{imaging findings} (a named, recurring finding is often called a \emph{sign}), and treatment decisions follow from them~\citep{megibow2017acrpancreaticcysts,Gore2017ACRIncidentalLiverLesions,Conroy2023ESMOPancreaticCancer,Ohtsuka2024KyotoIPMN,Singal2023AASLDHCC}.
Yet these findings lack measurement: measuring them by hand is slow and needs experience, so they are described in words, and an uncertain one can only be called ``suspicious''~\citep{panicek2016howsure}.
The few that became \emph{quantitative imaging biomarkers}~\citep{sullivan2015qibmetrology}, such as liver surface nodularity~\citep{smith2016liversurfacenodularity}, each took a dedicated study.
\chg{A written finding also does not fix its measurement: reports state only what their writers chose to name, and one sign can be measured in many ways.
The task is to find numbers that separate one disease type from another and that clinicians can check.}

Two lines of work each capture part of this reading.
Radiomics made CT measurement quantitative and reproducible with a standardized \emph{feature table} from a lesion mask~\citep{aerts2014radiomics,vangriethuysen2017pyradiomics,zwanenburg2020ibsi}, and \emph{feature selection}~\citep{kohavi1997wrappers,guyon2003introduction} and \emph{feature construction}, recently with LLMs~\citep{zhang2023openfe,stephens2016gplearn,hollmann2023caafe}, pick and combine its columns for each task.
Yet the table is generic, fixed before the task, and computed from a single mask, so it cannot compute spatial relations, such as those between a lesion and the duct, vessels, or organ around it.
Deep networks~\citep{cao2023panda,chen2023deeplearningpdac,yasaka2018livermasses} and vision--language models~\rev{\citep{blankemeier2026merlin,chen2025vision}} see the whole scan and imitate the radiologist's output, a label or a written report, but give no measurement that clinicians can check~\rev{\citep{korfiatis2023prediagnosticdl,chen2026deeptumorvqa}}.
\chg{We ask: \emph{can guidelines, literature, and reports inspire, for any task, quantitative imaging features written as formulas that clinicians can read and check?}}

We propose \emph{SignQUEST} (\emph{Quantifying Unwritten and Established Signs on Tomography}), an agentic workflow that automates the design of handcrafted features. \chg{It discovers \emph{quantitative imaging features} inspired by guidelines, literature, and reports}: task-specific formulas over the 3D CT scan and automatically generated masks~\citep{li2026early,bassi2025radgpt} (Fig.~\ref{fig:overview}).
\chg{We grade each feature by how far it is from what is described (N0--N3): N0--N1 quantify known findings, N2 restates them with new formulas, and N3 proposes new findings.}
Its roles follow a reading: Agent~A decides \emph{what} finding to measure and \emph{where}; Agent~B decides \emph{how} to write it as a formula.
\emph{SignQUEST} keeps what radiomics does well and adds what it lacks (Tab.~\ref{tab:paradigms}):
(1) \chg{\emph{Quantitative like radiomics, but inspired by what radiologists judge}}: each feature is an explicit formula, written per task over voxels and masks of several structures, not picked from a fixed table~\citep{guyon2003introduction,zhang2023openfe}; and
(2) \emph{Proposed by LLMs, but clinically interpretable}: each formula names the finding it measures, the structures it uses, and how its value is computed from voxels and masks.

\chg{We study two stages of reading: \emph{early suspicion} of diffuse disease (atrophy, fatty pancreas, chronic pancreatitis; cirrhosis, steatosis, chronic liver disease)~\citep{Gardner2020ACGChronicPancreatitis,Mansour2023BSGCompensatedCirrhosis} and \emph{lesion diagnosis} (PDAC, PNET, IPMN, benign solid, cysts, HCC, metastasis)~\citep{Pavel2020ESMOGEPNEN,Conroy2023ESMOPancreaticCancer,Ohtsuka2024KyotoIPMN,Singal2023AASLDHCC}.}
\chg{We evaluate on 13 tasks on internal UCSF scans \rev{(17{,}400} patients) and two external cohorts, Merlin~\citep{blankemeier2026merlin} (15{,}174 scans) and CancerVerse~\citep{li2026cancerverse} (7{,}307 scans; Tab.~\ref{tab:tasks}).}
\chg{The results are in Secs.~\ref{sec:exp-tables}--\ref{sec:exp-reports-gain}.}
Our contributions are:
\begin{itemize}
  \setlength{\itemsep}{1pt}\setlength{\parskip}{0pt}\setlength{\topsep}{2pt}
  \item \chg{\textbf{Features inspired by guidelines, literature, and reports.} We define discovery by four requirements (R1--R4) and carry it out with LLM agents in separate roles: each formula is a verified, readable measurement over the 3D scan and its masks (Fig.~\ref{fig:overview}).}
  \item \chg{\textbf{Measured findings.} Over 13 tasks, \emph{SignQUEST} keeps 171 distinct measurements: 49 rediscover known findings (N0--N1), 118 express known findings with new formulas (N2), and 4 describe 3 new findings (N3). Against radiology reports, they measure 88\% (liver) and 59\% (pancreas) of the findings that reports state (mean of three datasets) and add 56 measurements of what reports do not state (Tab.~\ref{tab:novelty}, Figs.~\ref{fig:examples}, \ref{fig:signs}, Sec.~\ref{sec:exp-reports}).}
  \item \chg{\textbf{Gains.} Added to radiomics, the formulas raise the mean AUC by +2.5 (internal), +3.1 (Merlin), and +1.8 (CancerVerse), and added to the features of a deep CT network, by +3.5/+4.6/+5.7; added to the findings written in reports, they raise it by \rev{\chg{+8.0}} on lesion tasks (Tab.~\ref{tab:discovery}, Fig.~\ref{fig:rep-combined}).}
\end{itemize}

%% file: sections/02-related_work.tex
\section{Related Work}
\label{sec:related-work}

\begin{figure*}[t]
\centering
\includegraphics[width=0.80\textwidth]{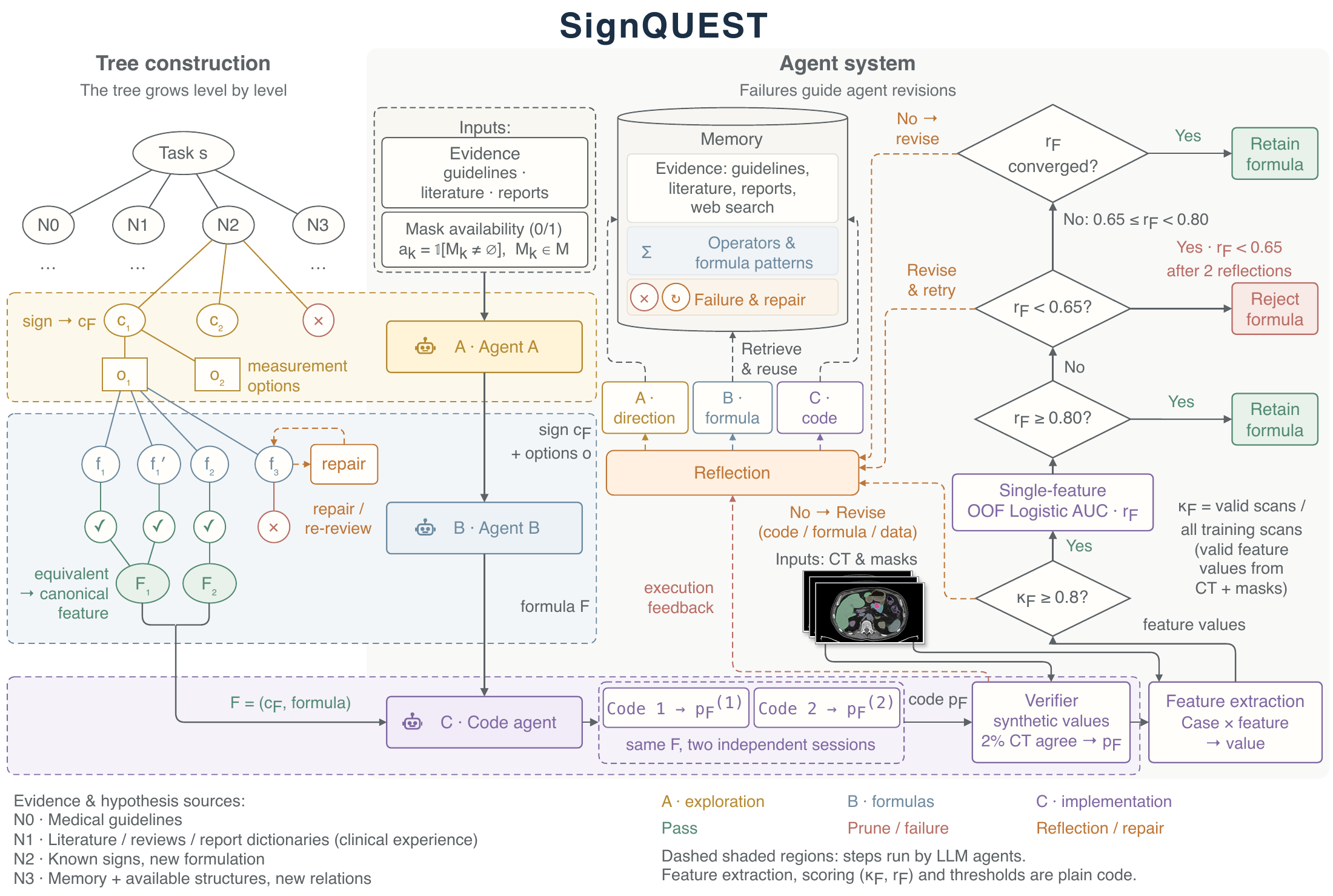}
\caption{\textbf{\emph{SignQUEST} for one binary task $s$.}
Agent~A converts evidence (guidelines, literature retrieved by web search, report dictionary) and mask availability into signs $c$ and options $o$ across levels N0--N3.
Agent~B formalizes options into formulas $f$ reviewed for R1 and merged into canonical features $F$.
Two Code Agent sessions implement $F$ independently; the Verifier keeps $p_F$ only when both agree on synthetic inputs and 2\% of training scans (R3).
Labels enter only at scoring: features with $\kappa_F\geq0.8$ (R2) are scored by out-of-fold AUC $r_F$ (Eq.~\ref{eq:discovery}; R4) and kept ($\geq0.80$), revised and then kept ($0.65\leq r_F<0.80$, up to 4 times until gain $<0.01$), or rejected ($<0.65$ after 2 reflections).
Reflection routes failures back via shared memory, which also keeps the evidence; test scans never enter the search.}
\label{fig:overview}
\end{figure*}

\chg{Discovering formulas inspired by the findings radiologists describe relates to \rev{five} areas:} hand-crafted quantitative findings, radiomic tables, formula construction and LLM program search, LLMs that measure images, \rev{and generative AI on 3D CT.}

\smallskip\noindent\textbf{Quantifying imaging findings.}
Guidelines state pancreatic and liver CT findings mainly in words~\citep{Ohtsuka2024KyotoIPMN,chernyak2018lirads}, and dedicated studies hand-engineer single biomarkers, such as liver surface nodularity~\citep{smith2016liversurfacenodularity} or attenuation~\citep{kodama2007liverfat}, under metrology standards~\citep{sullivan2015qibmetrology}.
We also tie every feature to a named radiological finding, but one formula per study does not scale across tasks and cannot propose findings that are not yet written down.
\rev{RadThinking builds step-by-step CT reasoning chains from guidelines~\citep{li2026radthinking}, but only for findings that guidelines already name.}
\chg{\emph{SignQUEST}, inspired by guidelines, literature, and reports, discovers features on 13 tasks: it rediscovers guideline and literature findings (N0--N1), writes new formulas for known findings (N2), and proposes new findings (N3).}

\smallskip\noindent\textbf{Feature selection and radiomics.}
Radiomics maps a segmented region to a predefined intensity, shape, and texture table~\citep{aerts2014radiomics,vangriethuysen2017pyradiomics,zwanenburg2020ibsi}, supporting prediagnostic pancreatic cancer detection~\citep{mukherjee2022prediagnosticradiomics} and lymph node classification~\citep{wang2017comparison}, followed by column selection~\citep{kohavi1997wrappers,guyon2003introduction} or LLM-automated radiomics pipelines~\citep{foltyndumitru2025gpt4radiomics,tzanis2025maistro}.
Like these methods, \emph{SignQUEST} produces compact features for a linear classifier, but fixed tables are sensitive to acquisition settings and masks~\citep{meyer2019ctradiomicsreproducibility,haarburger2020radiomicsreproducibility,bassi2025label} and cannot relate the masked region to other structures (Sec.~\ref{sec:method-motivation}).
\emph{SignQUEST} writes task-specific formulas over CT voxels and masks of several structures instead of selecting from a table.

\smallskip\noindent\textbf{Feature construction and LLM program search.}
Feature construction builds new columns via arithmetic and aggregation~\citep{kanter2015dfs,horn2019autofeat,zhang2023openfe}, genetic programming~\citep{koza1992gp,neshatian2012gpfeature,stephens2016gplearn}, or LLM code~\citep{hollmann2023caafe,han2024featllm}; separately, symbolic regression and LLM search pair generators with evaluators to rediscover physical laws~\citep{schmidt2009distilling,udrescu2020aifeynman,shojaee2025llmsr} or solve math problems~\citep{romeraparedes2024funsearch,novikov2025alphaevolve}.
\emph{SignQUEST} also pairs LLMs with an evaluator to search formulas, but tabular constructors are bound to fixed columns, and program search optimizes a formula for a score alone.
\chg{Our agents first name the clinical finding to measure, then write formulas over 3D CT and masks.}

\smallskip\noindent\textbf{LLMs for visual concepts and code.}
Concept bottleneck models predict from human-named concepts~\citep{koh2020cbm}, LaBo scores LLM concepts via CLIP~\citep{yang2023labo}, visual programming calls vision modules per image~\citep{gupta2023visprog,suris2023vipergpt}, and ScaFE writes LLM feature programs on 2D scar photos~\citep{wang2026scafe}.
\emph{SignQUEST} also measures images with concepts named in language, but CLIP scores do not give exact 3D geometry, and the 2D methods neither use multi-organ 3D masks nor check that two implementations agree.

\smallskip\noindent\rev{\textbf{Generative AI on 3D CT.}}
\rev{Current generative models cannot yet detect lesions or measure findings on CT reliably.}
\rev{Without fine-tuning, Gemini-3-Flash answers only 35.7\% of four-option measurement questions on 3D abdominal CT correctly (chance 25\%)~\citep{chen2026deeptumorvqa}.}
\rev{A fine-tuned 3D vision--language model detects 40\% of pancreatic and 53\% of liver lesions~\citep{chen2025vision}.}
\rev{Giving open models tools that measure expert masks about doubles their measurement accuracy~\citep{chen2026deeptumorvqa}.}
\rev{\emph{SignQUEST} therefore has an LLM (GPT-5.6 Sol) write formulas over voxels and masks; the LLM itself never reads the scan.}

%% file: sections/03-method.tex
\section{\emph{SignQUEST}: Agentic Discovery of CT Findings}
\label{sec:method}

\rev{\emph{SignQUEST} is an agentic workflow for the automated discovery of handcrafted features.}
It \chg{discovers readable, verified, and discriminative formulas on 3D CT scans and automatic masks, inspired by guidelines, literature, and reports} (Fig.~\ref{fig:overview}).
We first show why fixed tables miss what radiologists judge (Sec.~\ref{sec:method-motivation}), then define requirements R1--R4 and levels N0--N3 (Sec.~\ref{sec:method-discovery}), and describe the agents (Sec.~\ref{sec:method-agents}).

\subsection{Motivation: Limits of Feature Tables}
\label{sec:method-motivation}

A \emph{feature table} $\mathcal{G}$ lists a finite pool of scalar features computed from a CT scan and its masks before the task is known (\eg, radiomics).
\emph{Feature selection} chooses a subset of $\mathcal{G}$ and \emph{feature construction} composes functions of $\mathcal{G}$~\citep{kohavi1997wrappers,zhang2023openfe,hollmann2023caafe}, so both see the scan only through that table; a cue outside $\mathcal{G}$ cannot be reached.
\emph{Feature discovery} instead searches task-specific formulas over the 3D voxels and multiple masks, a space that is not fixed in advance.

\begin{figure}[t]
\centering
\includegraphics[width=\columnwidth]{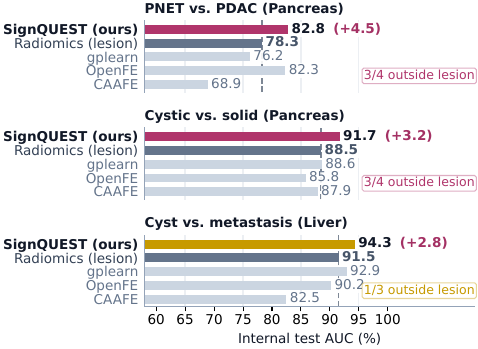}
\caption{\textbf{\rev{\emph{SignQUEST} is above lesion radiomics and the tabular constructors on three lesion tasks.}}
Internal test AUC (\%) on three tasks (pancreas: venous phase; all tasks in Appendix~\ref{sec:appendix-results}).
OpenFE (10 features), gplearn (10), and CAAFE (2 or 4) transform 32 lesion radiomic features.
Colored deltas compare discovered features (Appendix~\ref{sec:appendix-feature-results}) to radiomics; badges count outside-lesion formulas.}
\label{fig:motivation}
\end{figure}

\smallskip\noindent\textbf{Proof of concept.}
Three diagnosis tasks show this gap (Fig.~\ref{fig:motivation}; all 13 discovery tasks in Appendix~\ref{sec:appendix-results}).
In \emph{PNET vs.\ PDAC}, PDAC often obstructs and dilates the upstream pancreatic duct, whereas PNET rarely does.
Lesion radiomics reaches 78.3\% AUC; OpenFE, gplearn, and CAAFE, which recombine the same columns, reach 82.3\%, 76.2\%, and 68.9\%; measured on the CT scan and the masks, the discovered features reach 82.8\% (+4.5), with 3 of 4 representative formulas outside the lesion.
In \emph{cystic vs.\ solid lesion}, 3 of 4 formulas likewise read outside the lesion, lifting AUC from 88.5\% to 91.7\% (+3.2).
In \emph{liver cyst vs.\ metastasis}, the findings lie mostly inside the lesion (1 of 3 outside), and the gain is smallest (91.5\% vs.\ 94.3\%, +2.8).
In these lesion tasks, reading outside the lesion means relating the lesion to the duct, vessels, or surrounding organ, a spatial relation that a single-mask table cannot compute~\rev{\citep{gupta2026beyond}}.
Since where the finding lies changes with the task, \emph{SignQUEST} writes formulas for each task; those outside $\mathcal{G}$ are graded N0--N3 (Tab.~\ref{tab:novelty}).

\subsection{Formulation and Discovery Requirements}
\label{sec:method-discovery}

Let $x$ be a 3D CT scan and $M=\{M_k\}$ its anatomical masks (lesion, organ, ducts, vessels, neighboring organs) from pretrained segmenters~\citep{li2026early,bassi2025radgpt}.
Each task $s$ is binary ($y_s\in\{0,1\}$), contrasting two classes or groups of classes (\eg, IPMN vs.\ PDAC, or benign vs.\ malignant liver lesions).
The formulation makes no assumption specific to the pancreas or the liver.

Each discovered feature $F$ pairs a \emph{sign} $c_F$, the named finding to measure (target structures and property), a mathematical \emph{formula} over $(x,M)$, and code $p_F(x,M)\in\mathbb{R}\cup\{\varnothing\}$ ($\varnothing$ if a required mask is absent).
On training set $\mathcal{T}_s$, \emph{SignQUEST} keeps features $\mathcal{F}_s$ meeting four requirements:
\textbf{(R1) readable}: $c_F$ names structures and property, and the formula measures exactly that from available masks;
\textbf{(R2) computable}: coverage $\kappa_F=|\{(x,M)\in\mathcal{T}_s:p_F(x,M)\neq\varnothing\}|/|\mathcal{T}_s|\geq 0.8$;
\textbf{(R3) implementation-invariant}: two independent implementations from the formula text agree within tolerance on synthetic inputs and 2\% of training scans; and
\textbf{(R4) discriminative}: out-of-fold single-feature AUC meets $r_F\geq\tau=0.65$ (Fig.~\ref{fig:overview}),
\begin{equation}
  r_F=\mathrm{AUC}\big(\{(p_F(x,M),\,y_s)\}_{\mathcal{T}_s}\big),
  \label{eq:discovery}
\end{equation}
via single-feature logistic regression so either sign direction separates classes.

\begin{table}[t]
\centering
\scriptsize
\setlength{\tabcolsep}{0pt}
\renewcommand{\arraystretch}{1.08}
\begin{tabular*}{\columnwidth}{@{\extracolsep{\fill}}llllr@{}}
\toprule
Level & Finding & Formula & Category & Kept \\
\midrule
N0 & In guideline & In guideline & Guideline finding & 4 \\
N1 & In literature & Known & Literature finding & 45 \\
N2 & Known & New & New formula & 118 \\
N3 & New & New & New finding & 4 \\
\midrule
\multicolumn{4}{@{}l}{\emph{Total kept across 13 pancreatic and liver tasks}} & \textbf{171} \\
\bottomrule
\end{tabular*}
\caption{\textbf{Four discovery levels (N0--N3) and kept formula counts.}
N0--N1 rediscover known findings; N2 formulate known findings in new ways; N3 propose new findings (Appendix~\ref{sec:appendix-novelty}).}
\label{tab:novelty}
\end{table}

\subsection{Multi-Agent Discovery and Verification}
\label{sec:method-agents}

\smallskip\noindent\textbf{Separate agents.}
A fixed grammar has no clinical prior, and a single LLM prompt does not run, score, or repair its formula.
Tool-using agents can propose, run code, and revise in a loop, but one agent that does everything mixes the choice of sign with the math and the code, and code checked only by its author can hide silent bugs.
\emph{SignQUEST} therefore separates three roles, \textbf{Agent~A} (signs), \textbf{Agent~B} (formulas), and \textbf{Code Agent + Verifier} (code), each checked against R1--R4, so reflection can send a failure back to the stage that caused it (Fig.~\ref{fig:overview}; Algorithm~\ref{alg:pipeline}, Appendix~\ref{sec:appendix-pipeline}).

\smallskip\noindent\textbf{Agent~A: proposing signs and options.}
Given task $s$ and aggregate mask availability $\bar a_k=\frac{1}{|\mathcal{T}_s|}\sum\mathds{1}[M_k\neq\varnothing]$ (never scans or labels), Agent~A proposes a sign $c_F$, rationale, and verbal options $o$ (\eg, max duct diameter).
Round~1 consults guidelines, literature retrieved by web search, and a report dictionary (Appendix~\ref{sec:appendix-evidence}) for \textbf{N0--N2}; Round~2 targets \textbf{N3} via multi-structure or cross-organ relations absent from curated sources, reusing only operators (\eg, ratios, contrasts) from shared memory.
A critic checks reasoning and levels per round, and a post-hoc literature search confirms final levels (Appendix~\ref{sec:appendix-novelty}); N3 features remain candidates.

\smallskip\noindent\textbf{Agent~B: formalizing formulas.}
Agent~B writes each option $o$ as explicit 3D formulas $f$ over CT attenuation and masks (intralesional zones, perilesional shells, morphology, inter-structure geometry).
Generations pass R1 review against $c_F$ and mask legality; invalid formulas are repaired or pruned, and equivalents merge into one canonical feature $F$.

\smallskip\noindent\textbf{Code Agent and Verifier: implementation invariance.}
Two independent Code Agent sessions implement $F$ from formula text alone.
A formula-only Verifier checks both against analytical values on synthetic 3D inputs; both then run label-free on 2\% of training scans and must agree within tolerance (R3), invoking a third session on mismatch and rejecting $F$ if no pair agrees (Appendix~\ref{sec:appendix-discovery}).

\smallskip\noindent\textbf{Scoring, reflection, and shared memory.}
Labels enter only after R1 and R3 pass.
Features with $\kappa_F\geq0.8$ (R2) are scored by $r_F$ (Eq.~\ref{eq:discovery}; R4) and kept, revised, or rejected (Fig.~\ref{fig:overview}).
Reflection routes failures to Agent~A (new sign), Agent~B (revised formula), or Code Agent (bug fix) via a shared memory of evidence, operators, patterns, and repairs; tasks reaching a combined out-of-fold AUC $\geq0.80$ stop after the initial search, and the others run $\leq2$ feedback rounds (Sec.~\rev{\ref{sec:exp-tables}}).
Agents observe only $r_F$ and $\kappa_F$, never labels or test scans, and only a linear classifier is trained on $\mathcal{F}_s$.

%% file: sections/04-experiments.tex
\section{Experiments and Results}
\label{sec:experiments}

\subsection{Experimental Setup and Baselines}
\label{sec:exp-data}
\label{sec:exp-setup}

\smallskip\noindent\textbf{Datasets and masks.}
We evaluate on internal \emph{UCSF} and two external cohorts, \emph{Merlin}~\citep{blankemeier2026merlin} and \emph{CancerVerse}~\citep{li2026cancerverse}.
\emph{UCSF} holds \rev{17{,}400} patients \rev{(7{,}458} pancreas, \rev{12{,}889} liver; venous CT, one scan/patient/task), split by patient into train ($\approx$75\%) and internal test ($\approx$25\%).
\emph{Merlin} (Stanford) has 15{,}174 scans (98.8\% venous; one patient/scan).
\emph{CancerVerse} (Switzerland, Turkey) has 4{,}907 patients / 7{,}307 scans (74.1\% venous, 21.1\% arterial, 4.8\% non-contrast).
No external scan enters discovery, training, or tuning; UCSF parameters apply frozen externally.
Pretrained segmenters supply all masks, ePAI~\citep{li2026early} for the pancreas and AtlasNet~\citep{bassi2025radgpt} for the liver\upd{; for how they were refined and checked, see Appendix~\ref{sec:appendix-maskqc}}.

\begin{table}[b]
\centering
\scriptsize
\setlength{\tabcolsep}{2.5pt}
\renewcommand{\arraystretch}{0.96}
\begin{tabular*}{\columnwidth}{@{\extracolsep{\fill}}llrrrr@{}}
\toprule
 & & \multicolumn{2}{c}{Internal (UCSF)} & Merlin & CancerVerse \\
\cmidrule(lr){3-4}\cmidrule(lr){5-5}\cmidrule(l){6-6}
Organ & Task & Train & Test & Test & Test \\
\midrule
\multicolumn{6}{@{}l}{\emph{Early suspicion: healthy vs.\ diffuse disease (6 tasks)}} \\
\multirow{3}{*}{Pancreas} & Atrophy & \rev{1{,}424} & 458 & \rev{6{,}114} & --  \\
 & Fatty pancreas & \rev{1{,}220} & 387 & \rev{6{,}027} & --  \\
 & Chronic pancreatic disease & \rev{1{,}603} & 508 & \rev{6{,}511} & --  \\
\cmidrule(l){1-6}
\multirow{3}{*}{Liver} & Cirrhosis & \rev{2{,}047} & 638 & \rev{6{,}772} & 673 \\
 & Steatosis & \rev{2{,}423} & 753 & \rev{8{,}076} & 802 \\
 & Chronic liver disease & \rev{2{,}674} & 822 & \rev{8{,}240} & 908 \\
\midrule
\multicolumn{6}{@{}l}{\emph{Lesion diagnosis (7 tasks)}} \\
\multirow{3}{*}{Pancreas} & PNET vs.\ PDAC & \rev{1{,}566} & 415 & -- & --  \\
 & IPMN vs.\ PDAC & \rev{1{,}657} & 447 & 376 & 480 \\
 & Cystic vs.\ solid lesion & \rev{3{,}886} & \rev{1{,}103} & 819 & 641 \\
\cmidrule(l){1-6}
\multirow{4}{*}{Liver} & Benign solid vs.\ metastasis & \rev{4{,}198} & \rev{1{,}149} & \rev{1{,}095} & \rev{1{,}882$^\ddagger$} \\
 & Benign solid vs.\ HCC & 936 & 243 & 456 & 529$^\ddagger$ \\
 & Cyst vs.\ metastasis & \rev{6{,}082} & \rev{1{,}685} & \rev{2{,}887} & \rev{1{,}847} \\
 & Benign vs.\ malignant & \rev{7{,}086} & \rev{1{,}948} & \rev{3{,}351$^\dagger$} & \rev{2{,}389$^\dagger$} \\
\bottomrule
\end{tabular*}
\caption{\textbf{Multi-center benchmark of the 13 tasks.}
Patients per cohort (``--'': too few). The lesion-detection tasks of the network application are in Appendix~\ref{sec:method-network}. $^\dagger$Merlin/CV: benign = cysts + hemangiomas. $^\ddagger$CV: benign solid = hemangiomas.}
\label{tab:tasks}
\end{table}

\begin{table*}[t]
\centering
\scriptsize
\setlength{\tabcolsep}{5.45pt}
\renewcommand{\arraystretch}{1.04}
\begin{tabular}{@{}l ccccc cccccc >{\columncolor{gray!8}}c>{\columncolor{gray!8}}c>{\columncolor{gray!8}}c@{}}
\toprule
 & \multicolumn{5}{c}{Early suspicion} & \multicolumn{6}{c}{Lesion diagnosis} & \multicolumn{3}{c}{\multirow{2}{*}{\textbf{All tasks}}} \\
\cmidrule(lr){2-6}\cmidrule(lr){7-12}
 & \multicolumn{2}{c}{Pancreas} & \multicolumn{3}{c}{Liver} & \multicolumn{3}{c}{Pancreas} & \multicolumn{3}{c}{Liver} & \multicolumn{3}{c}{} \\
\cmidrule(lr){2-3}\cmidrule(lr){4-6}\cmidrule(lr){7-9}\cmidrule(lr){10-12}\cmidrule(l){13-15}
Method & Int. & Mer. & Int. & Mer. & CV & Int. & Mer. & CV & Int. & Mer. & CV & \multicolumn{1}{c}{Int.} & \multicolumn{1}{c}{Mer.} & \multicolumn{1}{c}{CV} \\
\midrule
\multicolumn{15}{@{}l}{\textit{Predefined feature table}} \\
\quad Radiomics & 95.98 & 90.37 & 84.36 & 84.68 & 87.45 & 85.18 & 89.37 & 91.06 & 85.58 & 88.42 & 82.58 & 87.61 & 88.13 & 86.08 \\
\midrule
\multicolumn{15}{@{}l}{\textit{Feature construction from radiomics}} \\
\quad OpenFE~\citep{zhang2023openfe} & 94.85 & 91.81 & 81.92 & 83.26 & 82.50 & 85.21 & 88.05 & 89.30 & 84.91 & 87.68 & 82.41 & 86.59 & 87.67 & 83.97 \\
\quad gplearn~\citep{koza1992gp,stephens2016gplearn} & 95.76 & 92.04 & 86.43 & 77.90 & 86.38 & 81.44 & 85.17 & 87.28 & 84.93 & 87.06 & 80.83 & 86.97 & 85.70 & 84.11 \\
\quad CAAFE~\citep{hollmann2023caafe} & 85.98 & 88.70 & 73.22 & 76.39 & 75.17 & 76.94 & 86.58 & 87.72 & 72.85 & 76.61 & 70.87 & 76.91 & 81.24 & 76.05 \\
\midrule
\multicolumn{15}{@{}l}{\textit{\emph{SignQUEST} (ours)}} \\
\rowcolor{cvprblue!7}\quad Discovered features & 96.53 & 92.60 & 84.02 & 87.66 & 87.83 & 88.67 & 93.91 & \rev{\textbf{96.09}} & 85.11 & 87.38 & 81.57 & \rev{\cellcolor{cvprblue!11}88.32} & \rev{\cellcolor{cvprblue!11}89.84} & \rev{\cellcolor{cvprblue!11}86.88} \\
\rowcolor{cvprblue!14}\quad Radiomics + Discovered & \textbf{97.63} & \rev{\textbf{92.88}} & \rev{\textbf{86.68}} & \rev{\textbf{88.71}} & \rev{\textbf{88.92}} & \rev{\textbf{89.87}} & \rev{\textbf{94.12}} & 95.47 & \rev{\textbf{87.10}} & \rev{\textbf{90.49}} & \rev{\textbf{83.25}} & \rev{\cellcolor{cvprblue!20}\textbf{90.07}} & \rev{\cellcolor{cvprblue!20}\textbf{91.24}} & \rev{\cellcolor{cvprblue!20}\textbf{87.86}} \\
\quad \textit{$\Delta$ vs.\ Radiomics} & \rev{\textcolor{gaincol}{+1.65}}& \rev{\textcolor{gaincol}{+2.50}}& \rev{\textcolor{gaincol}{+2.33}}& \rev{\textcolor{gaincol}{+4.03}}& \rev{\textcolor{gaincol}{+1.48}}& \rev{\textcolor{gaincol}{\textbf{{+4.69}}}}& \rev{\textcolor{gaincol}{\textbf{{+4.75}}}}& \rev{\textcolor{gaincol}{\textbf{{+4.41}}}}& \rev{\textcolor{gaincol}{+1.52}}& \rev{\textcolor{gaincol}{+2.07}}& \rev{\textcolor{gaincol}{+0.67}}& \rev{\textcolor{gaincol}{\textbf{{+2.47}}}}& \rev{\textcolor{gaincol}{\textbf{{+3.11}}}}& \rev{\textcolor{gaincol}{\textbf{{+1.77}}}} \\
\midrule
\multicolumn{15}{@{}l}{\textit{Combined with deep features}} \\
\quad Deep features & 94.40 & 87.96 & 92.14 & 92.51 & 90.60 & 86.07 & 85.69 & 80.02 & 83.99 & 85.76 & 78.50 & 88.75 & 87.99 & 82.87 \\
\quad Deep + Radiomics & 95.81 & 89.93 & 92.22 & \rev{\textbf{92.65}} & \rev{\textbf{90.77}} & 89.55 & 90.59 & 85.97 & 90.05 & 91.48 & 85.89 & 91.76 & 91.24 & 87.54 \\
\rowcolor{cvprblue!7}\quad Deep + Discovered & 96.39 & 90.55 & 92.22 & 92.48 & 90.03 & 89.73 & 93.26 & 91.04 & 91.08 & 93.76 & 86.33 & \rev{\cellcolor{cvprblue!11}92.26} & \rev{\cellcolor{cvprblue!11}92.55} & \rev{\cellcolor{cvprblue!11}88.61} \\
\rowcolor{cvprblue!14}\quad Deep + Radiomics + Discovered & \rev{\textbf{96.85}} & \rev{\textbf{90.69}} & \rev{\textbf{92.30}} & 92.57 & 90.06 & \rev{\textbf{91.27}} & \rev{\textbf{94.20}} & \rev{\textbf{91.39}} & \rev{\textbf{91.87}} & \rev{\textbf{94.36}} & \rev{\textbf{87.65}} & \rev{\cellcolor{cvprblue!20}\textbf{92.98}} & \rev{\cellcolor{cvprblue!20}\textbf{92.97}} & \rev{\cellcolor{cvprblue!20}\textbf{89.29}} \\
\quad \textit{$\Delta$ vs.\ Deep features} & \rev{\textcolor{gaincol}{+2.45}}& \rev{\textcolor{gaincol}{+2.73}}& \rev{\textcolor{gaincol}{+0.17}}& \rev{\textcolor{gaincol}{+0.05}}& \rev{\textcolor{losscol}{$-$0.53}}& \rev{\textcolor{gaincol}{\textbf{{+5.20}}}}& \rev{\textcolor{gaincol}{\textbf{{+8.51}}}}& \rev{\textcolor{gaincol}{\textbf{{+11.37}}}}& \rev{\textcolor{gaincol}{\textbf{{+7.88}}}}& \rev{\textcolor{gaincol}{\textbf{{+8.60}}}}& \rev{\textcolor{gaincol}{\textbf{{+9.15}}}}& \rev{\textcolor{gaincol}{\textbf{{+4.23}}}}& \rev{\textcolor{gaincol}{\textbf{{+4.98}}}}& \rev{\textcolor{gaincol}{\textbf{{+6.41}}}} \\
\midrule
{\textit{\# tasks}} & 3 & 3 & 3 & 3 & 3 & 3 & 2 & 2 & 4 & 4 & 4 & \multicolumn{1}{c}{13} & \multicolumn{1}{c}{12} & \multicolumn{1}{c}{9} \\
\bottomrule
\end{tabular}
\caption{\textbf{Discovered features outperform radiomics and tabular constructors, generalize externally, and complement deep features.}
Mean AUC (\%) via L2 logistic regression fitted on UCSF and frozen for Merlin (Mer.) and CancerVerse (CV).
Deep features: pooled features of ResNet-18. Discovered rows use all formulas before near-duplicate removal ($\le$0.4 change after removal; Appendix~\ref{sec:appendix-redundancy}). $\Delta$: unrounded change over Radiomics or Deep features alone. Bold: best per column, without and with deep features. Per-task results: Appendix~\ref{sec:appendix-results}.}
\label{tab:discovery}
\end{table*}

\smallskip\noindent\textbf{Tasks, protocol, and baselines.}
\chg{We evaluate two stages of reading CT, early suspicion and lesion diagnosis, as 13 binary pancreatic and liver tasks (Tab.~\ref{tab:tasks}).}
Diffuse-disease scans carry no lesion, patients with multiple lesion types in an organ are excluded from its lesion tasks, and classes are disjoint.
\emph{SignQUEST} runs on the 13 tasks over a UCSF \emph{discovery subset} (50\% per class, 90--300 patients/class, one scan each) using GPT-5.6 Sol with fixed budgets and nested 5-fold AUC (Eq.~\ref{eq:discovery}; Appendix~\ref{sec:appendix-discovery}), keeping 171 distinct formulas after removing near-duplicates (Appendix~\ref{sec:appendix-redundancy}).
Baselines (Appendix~\ref{sec:appendix-baselines}):
(1) \emph{Radiomics}: 32 PyRadiomics features~\citep{vangriethuysen2017pyradiomics} (18 first-order, 14 3D shape) of the lesion (lesion tasks) or whole organ (early suspicion);
(2) \emph{Feature construction} from those 32 columns: OpenFE~\citep{zhang2023openfe} (10 features), gplearn~\citep{koza1992gp,stephens2016gplearn} (10), and GPT-5.6 Sol CAAFE~\citep{hollmann2023caafe} (1--7), alone (with radiomics: Tab.~\ref{tab:construction-radiomics});
and (3) \emph{Deep features}: pooled features of a ResNet-18, all combined via L2 logistic regression fitted on UCSF training patients.

\smallskip\noindent\textbf{Report findings and links to our features (results in Sec.~\ref{sec:exp-reports}).}
A \emph{report finding} is a descriptive imaging observation stated in a radiology report, such as ``hypoattenuating lesion'', ``main duct dilated'', or lesion location; diagnosis names, findings whose value names a diagnosis (such as cystic, fatty, or cirrhotic), and ``normal'' are not report findings.
The extraction (Fig.~\ref{fig:rep-extract}) agrees with an independent blind reading of 152 held-out reports (0.90 precision, 0.93 recall; Appendix~\ref{sec:appendix-report-extraction}); the links are to the formulas among our 171, and a second LLM acting as a radiologist reviews them (Appendix~\ref{sec:appendix-report-linking}).
A report finding counts as \emph{read} when at least one formula is linked to it; a formula with no link is named by its sign in Figs.~\ref{fig:pancreas-sign-tree} and~\ref{fig:liver-sign-tree}.

\begin{figure*}[t]
\centering
\includegraphics[width=0.8\textwidth]{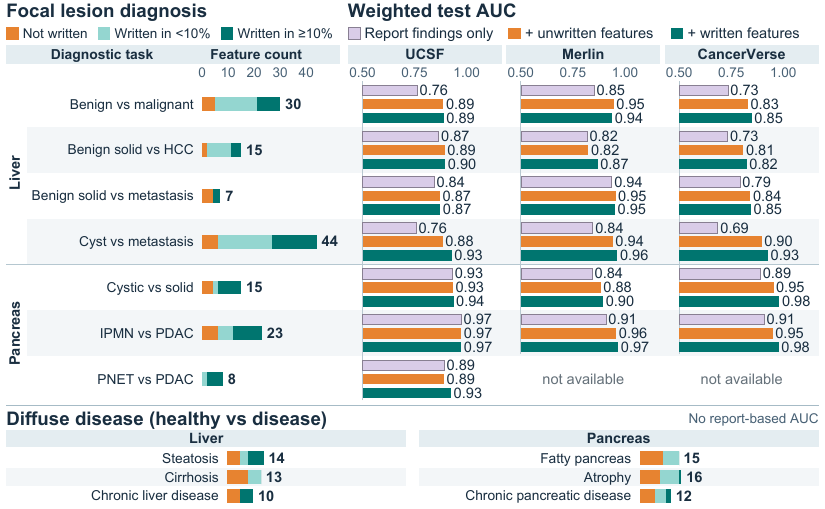}
\caption{\textbf{\chg{How often reports mention the findings our features measure, and what the features add.}} \chg{Left: each task's features by how often reports state its finding (never, in fewer than 10\% of reports, in at least 10\%). Right: weighted test AUC of the question-answer classifier on the report findings alone (outlined baseline) and with our features added, either those whose findings reports do not state or those they do; bars start at chance (0.50). Adding all features gains at most 1.8 points over the better of the two. The 0/1 baseline and all gains with 95\% CIs are in Tab.~\ref{tab:rep-gain}. Findings that define the label were removed and each cohort was trained and tested within itself; PNET vs PDAC lacks cases in Merlin and CancerVerse, and diffuse tasks have no report-based AUC.}}
\label{fig:rep-combined}
\end{figure*}

\smallskip\noindent\textbf{Report-only baseline (Fig.~\ref{fig:rep-combined}).}
\chg{To test whether our features add to the report findings, we train an L2 logistic regression ($C{=}1$) on the report findings alone: each type of finding with the value the report gives (a number, a category, or ``not stated''; the lesion location counts as one finding per organ; findings that define the label are removed).
We then add our features of the task, either those that reports do not write or those that reports write.
Each cohort is trained and tested within itself (UCSF: its original split; Merlin and CancerVerse: a 60/40 split by patient), and we report the test AUC, weighting each test case by the number of findings its report states so that this number is not a shortcut (Appendix~\ref{sec:appendix-report-balance}).
The 0/1 baseline, the 95\% bootstrap intervals, and the inputs are in Appendix~\ref{sec:appendix-report-baselines}.}

\begin{figure*}[t]
\centering
\includegraphics[width=\textwidth]{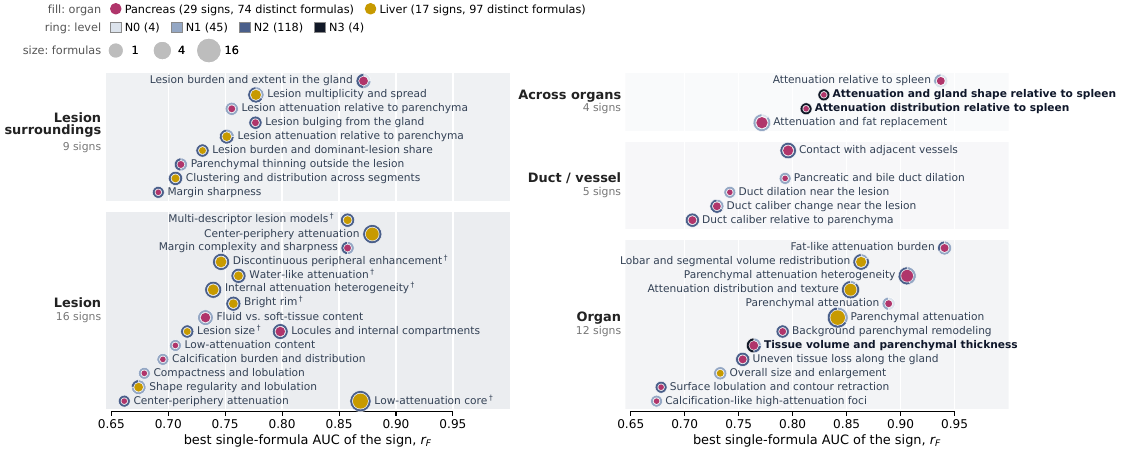}
\caption{\textbf{Kept findings by structure and level; new findings (N3) in bold.}
Each circle is a sign placed by its best single-formula AUC $r_F$ and grouped by the structure it is read from.
Fill: organ (Figs.~\ref{fig:motivation}, \ref{fig:examples}, \ref{fig:convergence}, \ref{fig:ablation}); ring: level shares (N0--N3, Tab.~\ref{tab:novelty}); area: kept count. $^\dagger$From a descriptor family.}
\label{fig:signs}
\end{figure*}

\begin{figure*}[t]
\centering
\includegraphics[width=0.94\textwidth]{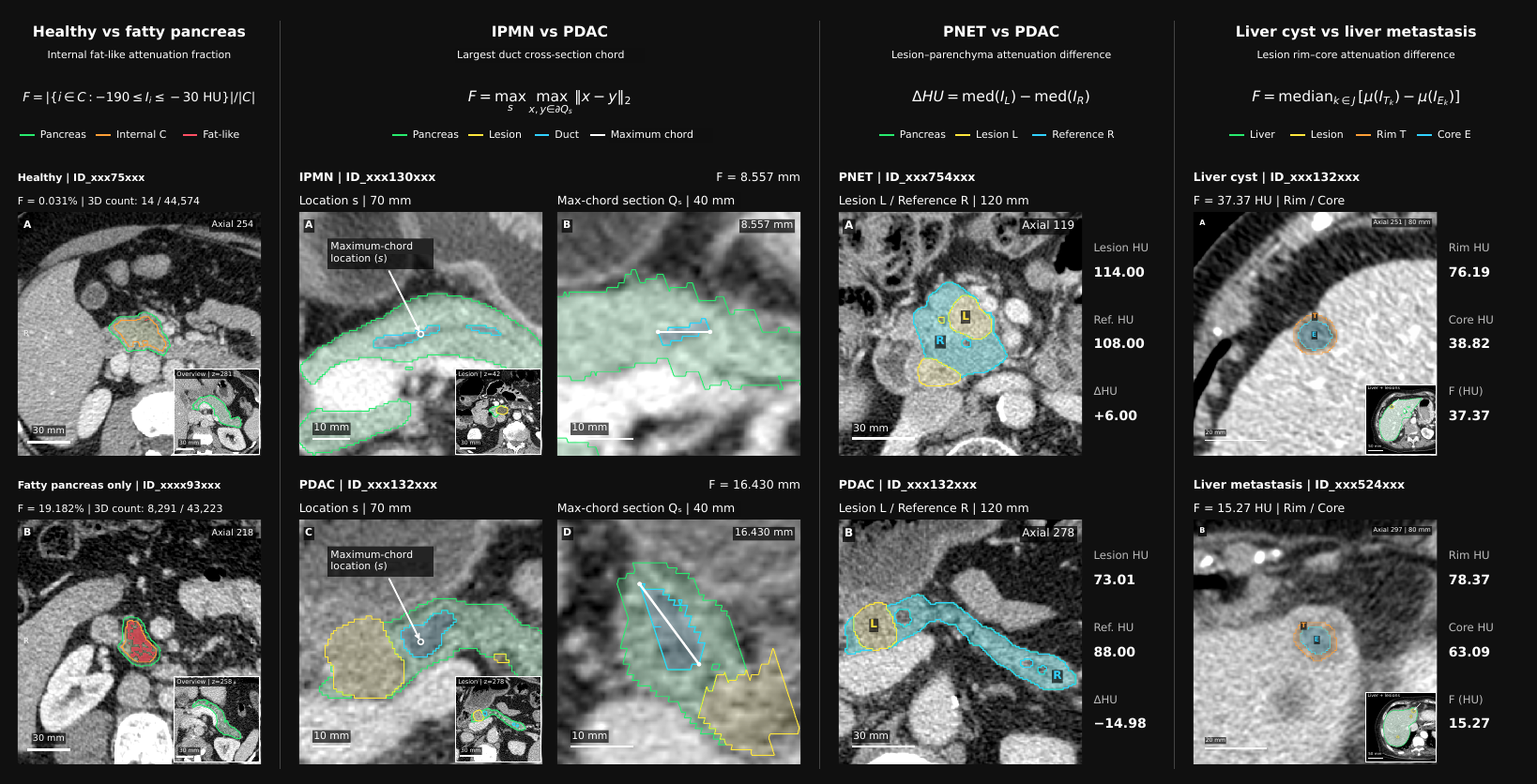}
\caption{\textbf{Four discovered features, each a finding that can be checked on the scan.}
Each column pairs the formula with two contrasting patients (top vs.\ bottom) and color-matched masks. Healthy vs.\ fatty pancreas ($r_F=0.94$): the pancreas eroded by $>3$\,mm measures fat without the fat at its boundary. IPMN vs.\ PDAC (0.79): the largest chord across the duct, taken over 3D cross-sections along its centerline, is larger in PDAC. PNET vs.\ PDAC (0.70): lesion minus surrounding pancreas. Liver cyst vs.\ metastasis (0.75): per-lesion mean HU of the outer 2\,mm shell minus that of the interior, median over lesions.}
\label{fig:examples}
\end{figure*}

\subsection{Measurements Outperform Feature Tables}
\label{sec:exp-tables}

In the mean over the 13 tasks, the measurements outperform radiomics and every tabular constructor, internally and on both external cohorts (Tab.~\ref{tab:discovery}, top and middle).
Alone, discovered features raise mean AUC over radiomics from 87.61\% to 88.32\% (internal), 88.13\% to 89.84\% (Merlin), and 86.08\% to 86.88\% (CancerVerse).
A \emph{SignQUEST} row is best in 11 of 14 columns \rev{of Tabs.~\ref{tab:discovery} and~\ref{tab:construction-radiomics}}; added to radiomics in one linear classifier, the formulas increase the mean AUC by \rev{\emph{+2.47}} (internal), \rev{\emph{+3.11}} (Merlin), and \rev{\emph{+1.77}} (CancerVerse).
Tabular constructors (OpenFE, gplearn, CAAFE) recombine the same fixed columns: alone they fall below radiomics internally ($-1.02$, $-0.64$, $-10.70$ for CAAFE), and added to radiomics they gain at most $+1.96$ internally.

\begin{figure}[t]
\centering
\includegraphics[width=\columnwidth]{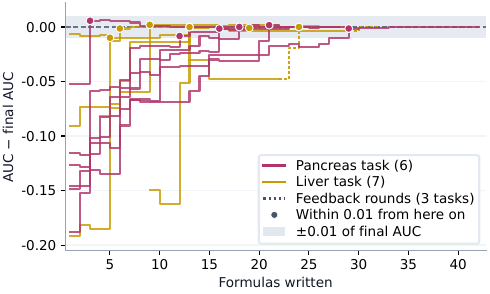}
\caption{\textbf{Search converges initially on 11 of 13 tasks.}
Out-of-fold minus final AUC; 8 tasks reach 0.80 initially; 3 run feedback rounds (dotted).}
\label{fig:convergence}
\end{figure}

\smallskip\noindent\textbf{Gains differ by organ.}
Gains are largest on \emph{pancreatic lesions}: adding discovered features raises the AUC by \rev{\emph{+4.69}} (internal), \rev{\emph{+4.75}} (Merlin), and \rev{\emph{+4.41}} (CancerVerse), and the formulas alone reach 93.91\% and 96.09\% externally.
Early suspicion gains +1.48 to +4.03.
On \emph{liver lesions}, the formulas alone are about 1 point below radiomics externally (87.38\% vs.\ 88.42\% Merlin; 81.57\% vs.\ 82.58\% CV), but added to it they still gain +1.52/+2.07/+0.67 (Appendix~\ref{sec:appendix-results}).
The formulas of the two organs use different regions: pancreatic-lesion formulas relate the lesion to the duct, vessels, and surrounding gland (23 of 38 outside the lesion), whereas liver-lesion formulas read the lesion mask (71 of 72), mostly its layers.
Radiomics and tabular constructors compress one un-eroded lesion or organ mask into flat columns, so they cannot erode margins, query duct or spleen masks, split rim from core, or pool per-lesion medians (Appendix~\ref{sec:appendix-structures}).

\smallskip\noindent\textbf{Measurements add to deep features.}
Deep features pool over the whole scan, whereas the formulas measure attenuation and geometry of named structures, and the two are complementary (Tab.~\ref{tab:discovery}, bottom block).
Adding discovered features to the ResNet-18 features raises the mean AUC from 88.75\% to 92.26\% (internal), 87.99\% to 92.55\% (Merlin), and 82.87\% to 88.61\% (CancerVerse), beating \emph{Deep + Radiomics} externally.
Combining all three is best on every cohort: \rev{\emph{92.98\%} (+4.23)} internal, \rev{\emph{92.97\%} (+4.98)} Merlin, and \rev{\emph{89.29\%} (+6.41)} CancerVerse.
The gains are largest on lesions \rev{(\emph{+5.20 / +8.51 / +11.37}} pancreas; \rev{\rev{\emph{+7.88 / +8.60 / +9.15}} liver), whereas on diffuse liver disease the change is at most 0.53.}

\smallskip\noindent\textbf{Convergence and cost.}
Search converges early (Fig.~\ref{fig:convergence}): on 11 of 13 tasks the AUC is within 0.01 of its final value before any feedback round. Eight tasks reach 0.80 in the initial search, and 3 liver-lesion tasks run feedback rounds.
Discovery used 758M LLM tokens and $\approx$5{,}000 CPU hours on discovery subsets, plus $\approx$21{,}000 CPU hours across \rev{44{,}539} scans \rev{(16{,}278} train; \rev{5{,}780} internal, 15{,}174 Merlin, 7{,}307 CV test; Appendix~\ref{sec:appendix-discovery}).

\subsection{What \emph{SignQUEST} Measures: Known and New Findings}
\label{sec:exp-anatomy}

\smallskip\noindent\textbf{What is measured.}
Over the 13 tasks, \emph{SignQUEST} keeps 171 distinct formulas (Tab.~\ref{tab:novelty}, Fig.~\ref{fig:signs}): 49 rediscover guideline (N0: 4) or literature (N1: 45) findings, 118 (69\%) express known findings with new formulas (N2), and 4 describe 3 new findings (N3) ($r_F\le 0.83$).
Figure~\ref{fig:examples} shows four discoveries on CT voxels (Appendix~\ref{sec:appendix-feature-results}), each with a clinical reading: eroding the pancreas $>3$\,mm excludes boundary fat and keeps fatty change (0.03\% vs.\ 19.18\%); the largest duct cross-section chord is larger in PDAC (16.4 vs.\ 8.6\,mm); subtracting surrounding pancreas separates hypervascular PNET ($+6.0$\,HU) from hypovascular PDAC ($-15.0$\,HU); and per-lesion rim--core contrast separates fluid cysts ($+37.4$\,HU in the example) from solid metastases ($+15.3$\,HU in the example).
Of the three N3 findings (bold in Fig.~\ref{fig:signs}), two contrast the pancreas with the spleen ($r_F=0.81$, $0.83$), and one measures the distance between the duct and the gland surface or contour (fatty pancreas, CPD); like all formulas, they need multi-reader review (Sec.~\ref{sec:conclusion}).
\rev{Three formulas of a task, added one at a time by training-set AUC, reach a mean internal AUC of 87.0\%, against 88.0\% with all of its formulas (Appendix~\ref{sec:appendix-formula-contrib}).}

\subsection{\texorpdfstring{\chg{What Reports State and What They Do Not}}{What Reports State and What They Do Not}}
\label{sec:exp-reports}

We ask whether our 171 features read what radiologists write in reports, and what they read beyond it (setup: Sec.~\ref{sec:exp-setup}).

\smallskip\noindent\textbf{Our features cover most report findings.}
For liver cysts, benign solid lesions, and metastases, \emph{90--92\%} of the report findings stated in a UCSF report are read by at least one of our features; for pancreatic lesions \emph{52--68\%} (Fig.~\ref{fig:rep-coverage}\chg{, Appendix~\ref{sec:appendix-reports}}), and \emph{86\%} (liver) and \emph{64\%} (pancreas) over all UCSF diseased cases. Averaged over UCSF, Merlin, and CancerVerse, coverage is \emph{88\%} (liver) and \emph{59\%} (pancreas).
Coverage is lowest for HCC (60\%), cholangiocarcinoma (53\%), chronic liver disease (49\%), and cirrhosis (19\%), whose reports state findings that none of our features measures, such as intrahepatic duct dilatation and liver contour; in the pancreas, none of our features reads where the lesion lies (head, body, tail), which 91--94\% of the reports of IPMN, PDAC, and PNET state (Fig.~\ref{fig:rep-heatmap}, Appendix~\ref{sec:appendix-reports}).

\smallskip\noindent\textbf{They also measure what reports do not state.}
Of the 171 features, \emph{56} (33\%) match no report finding, 62 match a report finding that fewer than 10\% of the reports of the diseased group write, and 53 match one written in 10\% or more (Fig.~\ref{fig:rep-combined}).
The 56 capture, in the liver, lobe redistribution, the spatial spread of lesions, and the attenuation of the liver parenchyma (segment HU percentiles and energy), which reports do not describe; in the pancreas, parenchymal heterogeneity, the number of separate low-attenuation regions, fatty replacement, and high-attenuation foci (Figs.~\ref{fig:rep-heatmap},~\ref{fig:rep-sankey}, Appendix~\ref{sec:appendix-reports}).

\subsection{\texorpdfstring{\chg{Adding Our Features to Report Findings}}{Adding Our Features to Report Findings}}
\label{sec:exp-reports-gain}

\smallskip\noindent\textbf{These features improve prediction.}
\chg{Adding our features to the classifier that uses only the report findings (Fig.~\ref{fig:rep-combined}, Tab.~\ref{tab:rep-gain}) raises the AUC by \rev{\emph{8.0}} points on average: by 9.8 on liver and 4.9 on pancreas.
The gain is smallest where the report baseline is already high (pancreatic lesions, 84--97\%: +0.4 to +9.1) and largest on liver cyst vs.\ metastasis (+11.5 to +24.0), where the baseline is among the lowest (69--85\%).}

%% file: sections/05-conclusion.tex
\section{Conclusion}
\label{sec:conclusion}

\emph{SignQUEST} \chg{quantifies what radiologists judge by eye: inspired by guidelines, literature, and reports, LLM agents write each feature as a formula over the 3D scan and its masks and verify the code.}
On 13 tasks in three cohorts, it keeps 171 distinct formulas: 49 rediscover known findings, 118 express known findings with new formulas, and 4 describe 3 new findings. On average they outperform radiomics and add to deep features. Against radiology reports, they cover most of the findings that reports state for liver lesions, measure many that reports do not state, and add to classifiers that use only the report findings.

\smallskip\noindent\textbf{Limitations.}
Segmentation errors in the automatic masks carry into the formula values.
Each formula is an association on retrospective venous scans of one center; its repeatability and agreement with radiologists are untested, so the formulas are candidate imaging findings.
The levels N0--N3 rest on one literature search, and all formulas, not only N3, need multi-reader review.
One search memory served both organs.
The report comparison uses labels derived from the same reports, so the report baselines are high, and each cohort is trained within itself because report wording differs between hospitals.

\smallskip\noindent\textbf{Future work.}
Test--retest and multi-reader studies can validate the strongest formulas on more readers and sites.
Other organs, MRI and multi-phase CT, and growth or survival endpoints need their own tasks and memory.
Linking them to EHR, protein, and genetic data may reveal the disease process behind each, and formula values may help explain the reasoning of LLMs and vision--language models~\rev{\citep{li2026radthinking,chen2025vision,chen2026deeptumorvqa}}.
\chg{Formulas can also guide deep models: the regions they share already guide a deep network that reads only the CT scan and outperforms pretrained backbones (Appendix~\ref{sec:method-network}), and formula values could guide other networks in the same way.}

%% file: sections/06-acknowledgments.tex

\section*{Acknowledgments}

This work was supported by the Lustgarten Foundation for Pancreatic Cancer Research and the National Institutes of Health (NIH) under Award Numbers R01EB039836 and R01EB037669. We would like to thank the Johns Hopkins Research IT team in \href{https://researchit.jhu.edu/}{IT@JH} for their support and infrastructure resources where some of these analyses were conducted; especially \href{https://researchit.jhu.edu/research-hpc/}{DISCOVERY HPC}. We would also like to thank UCSF RAP Pancreatic Cancer Research for supporting the curation of the UCSF data used in the pancreatic ductal adenocarcinoma (PDAC) analyses. We acknowledge CSC – IT Center for Science, Finland, for providing access to Roihu and LUMI, owned by the EuroHPC Joint Undertaking and hosted by CSC Finland in collaboration with the LUMI consortium.
Yingying Li and Yaoyao Liu were supported by the National Artificial Intelligence Research Resource (NAIRR) Pilot under awards NAIRR250199, NAIRR260019, and NAIRR260077; an Amazon Research Award (Spring 2026, Build on Trainium); the AMD University Program's AI \& HPC Cluster; the NVIDIA Academic Grant Program; a Lambda Research Grant; and the Google Cloud Research Credits Program. 

%% file: sections/A-llm-statement.tex
\section*{LLM Usage Statement}

\paragraph{LLMs as part of the method.}
\emph{SignQUEST} uses LLM agents, all running on GPT-5.6 Sol (OpenAI):
Agent~A proposes signs and measurement options, a critic checks its
reasoning and levels, Agent~B writes each option as a formula, two Code
Agent sessions implement each formula, and a Verifier writes tests from
the formula text (Appendix~\ref{sec:appendix-discovery}). The CAAFE baseline
also calls GPT-5.6 Sol (Appendix~\ref{sec:appendix-baselines}). No agent
output is accepted on its own: each formula must pass the checks of
R1--R4, the two implementations must agree with each other and with the
Verifier tests, and the agents never see labels or test scans. All AUCs
in this paper are computed by our evaluation code on real scans; no LLM
reports or estimates a result. 

\paragraph{Other use.}
We also used ChatGPT (OpenAI) and Claude (Anthropic) as assistive tools,
and accepted no output without checking it.
\emph{Writing}: LLMs polished the language (grammar and phrasing) and suggested clearer ways to present the method and results; the authors
reviewed and revised all wording.
\emph{Literature}: LLMs helped search for related work, including recent
preprints; every cited paper was checked by the authors against its source,
so no citation rests on an LLM suggestion alone.
\emph{Code}: LLMs wrote and edited analysis, evaluation, and plotting code,
including the scripts that draw the figures and tables from our results; the
authors reviewed this code. All figures and tables were created by the
authors and contain only results from our experiments.
LLMs did not design the method and did not produce any experimental result.
The authors take full responsibility for all submitted content, regardless
of any LLM or AI-tool use.

%% file: sections/A-paradigms.tex
\section{Search scope and discovered formulas}
\label{sec:appendix-paradigms}
\subsection{Search scope of feature paradigms}
\label{sec:appendix-scope}

The paradigms in Tab.~\ref{tab:paradigms} of the main text differ in where they
search for features. \emph{SignQUEST} searches the 3D scan and its masks: it
writes formulas on them instead of choosing or combining the columns of a
fixed table. Each formula is written for a named sign, which gives it a
clinical interpretation. \emph{Multi-structure} means that one feature can
relate several structures, such as a lesion and its organ.

\paragraph{Feature selection}
\citep{aerts2014radiomics,guyon2003introduction} keeps the most useful
columns of a radiomic table, which describes one region per task in our
comparison. The columns are readable, but a sign that the table does not
measure cannot be selected.

\paragraph{Feature construction}
combines the columns of the same table. OpenFE~\citep{zhang2023openfe}
searches over operators, so each formula is explicit
but need not measure a named property: in IPMN vs.\ PDAC, for example, OpenFE
adds the surface area of the lesion to its attenuation range (\pcmark\ under
Readable). gplearn~\citep{stephens2016gplearn} evolves
nested expressions; 48 of its 49
formulas that we list have no interpretation, so it is marked \mxmark.
CAAFE~\citep{hollmann2023caafe} asks an LLM for each feature and its name,
such as how much of a sphere of its largest diameter a lesion fills, so it is
marked \gcmark, although some of its features merge several properties or
use hand-set constants. All three remain limited to the region that the
table describes. Appendix~\ref{sec:appendix-construction-formulas} lists formulas of the three methods.

\paragraph{Manual signs}
such as liver surface nodularity~\citep{smith2016liversurfacenodularity},
the volumes of the liver segments and the
spleen~\citep{pickhardt2017hepatosplenic}, the attenuation of the pancreas
relative to the spleen~\citep{kim2014pancreaticfat}, the contact of a tumor
with a vessel~\citep{lu1997vesselcontact}, and the features of
LI-RADS~\citep{chernyak2018lirads} are read from the scan and can relate
structures, but experts define them for one disease, and a new task needs a
new definition.

\paragraph{Deep networks}
\citep{cao2023panda,li2024well,wu2026vocov2} learn from the scan for any
labeled task, but what their features measure cannot be read.

\subsection{Overview of the discovered formulas}
\label{sec:appendix-feature-overview}
\begin{figure}[p]
\centering
\includegraphics[height=0.365\textwidth]{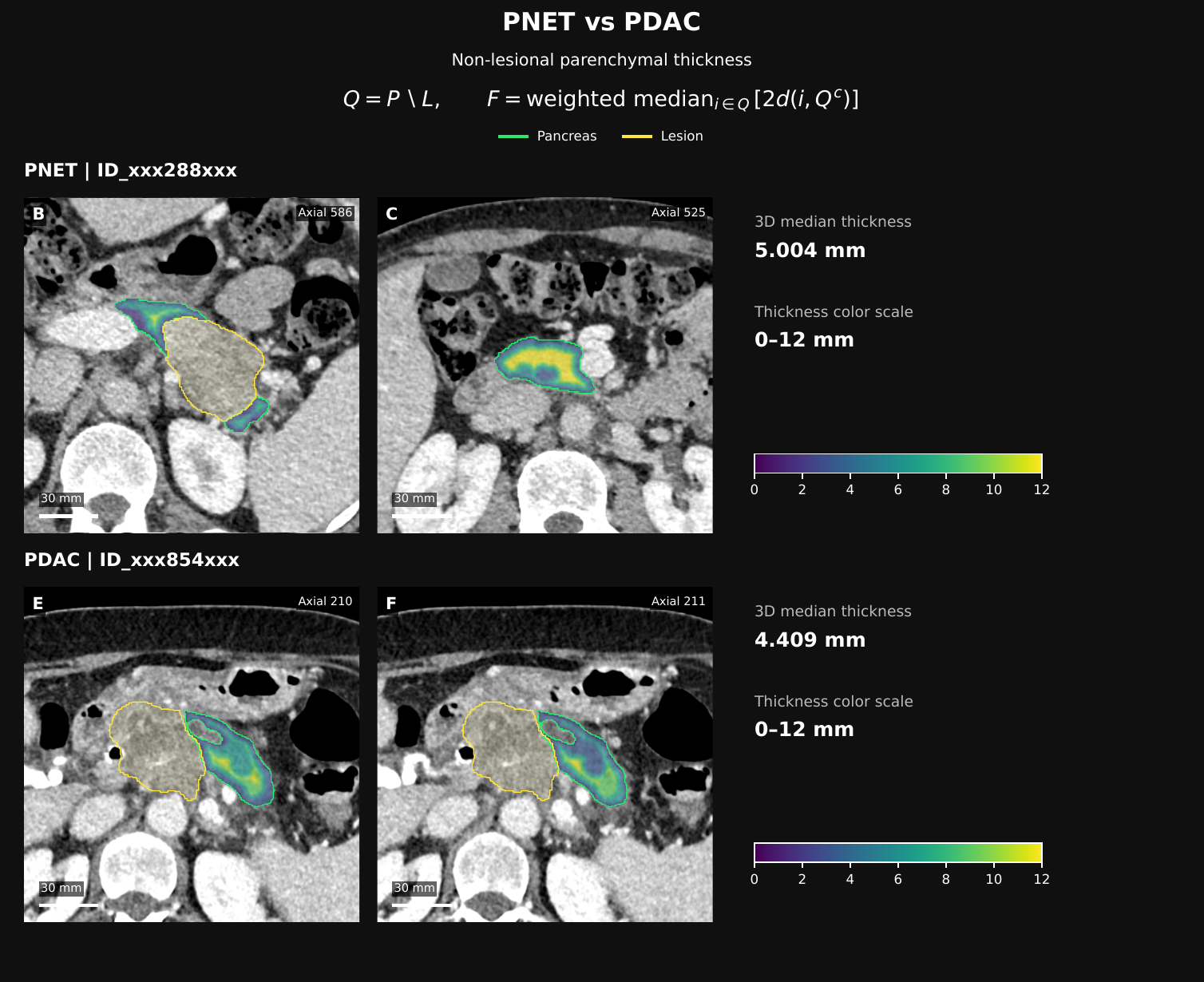}\hspace{0.02\textwidth}
\includegraphics[height=0.365\textwidth]{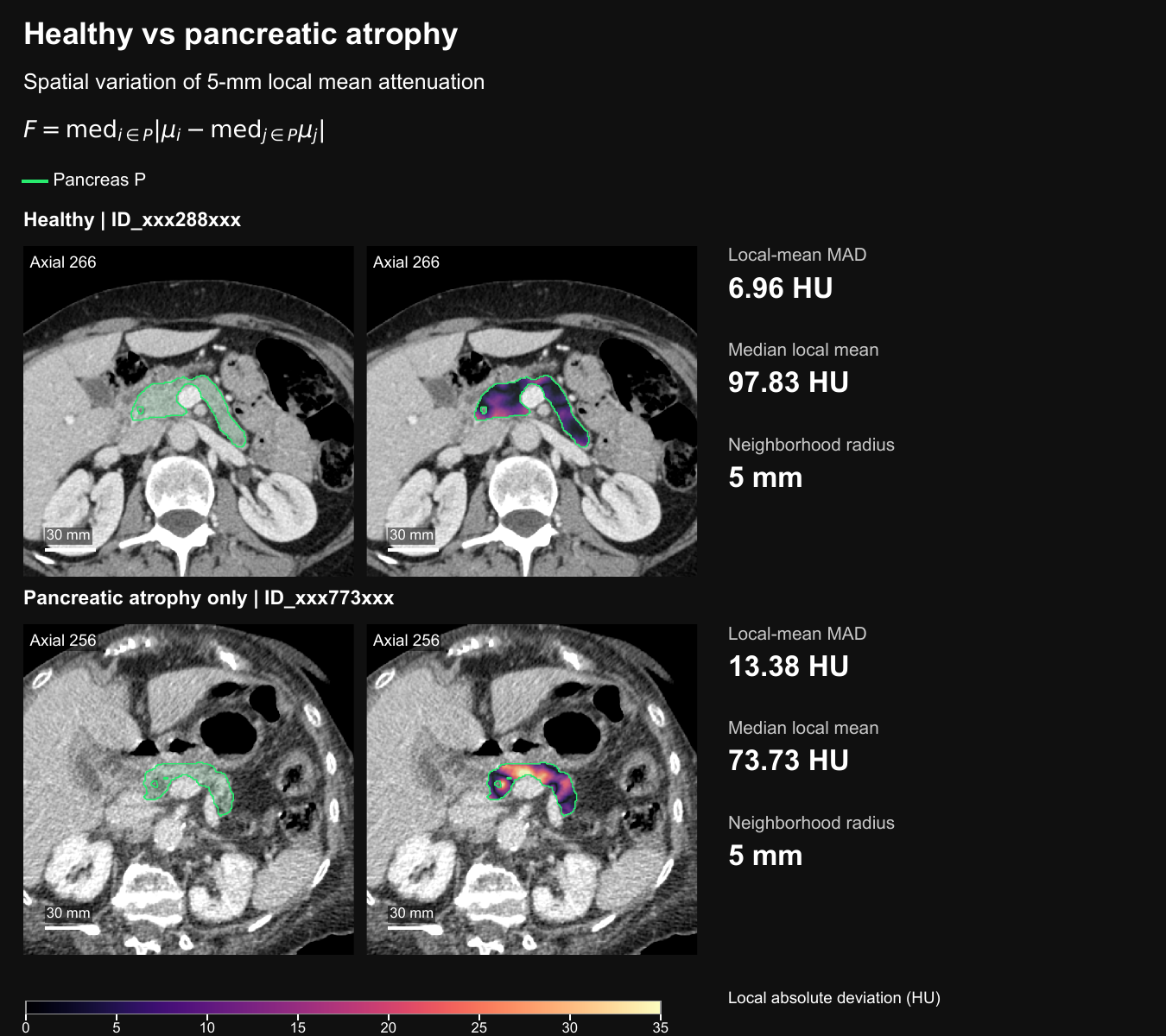}\\[5pt]
\includegraphics[height=0.365\textwidth]{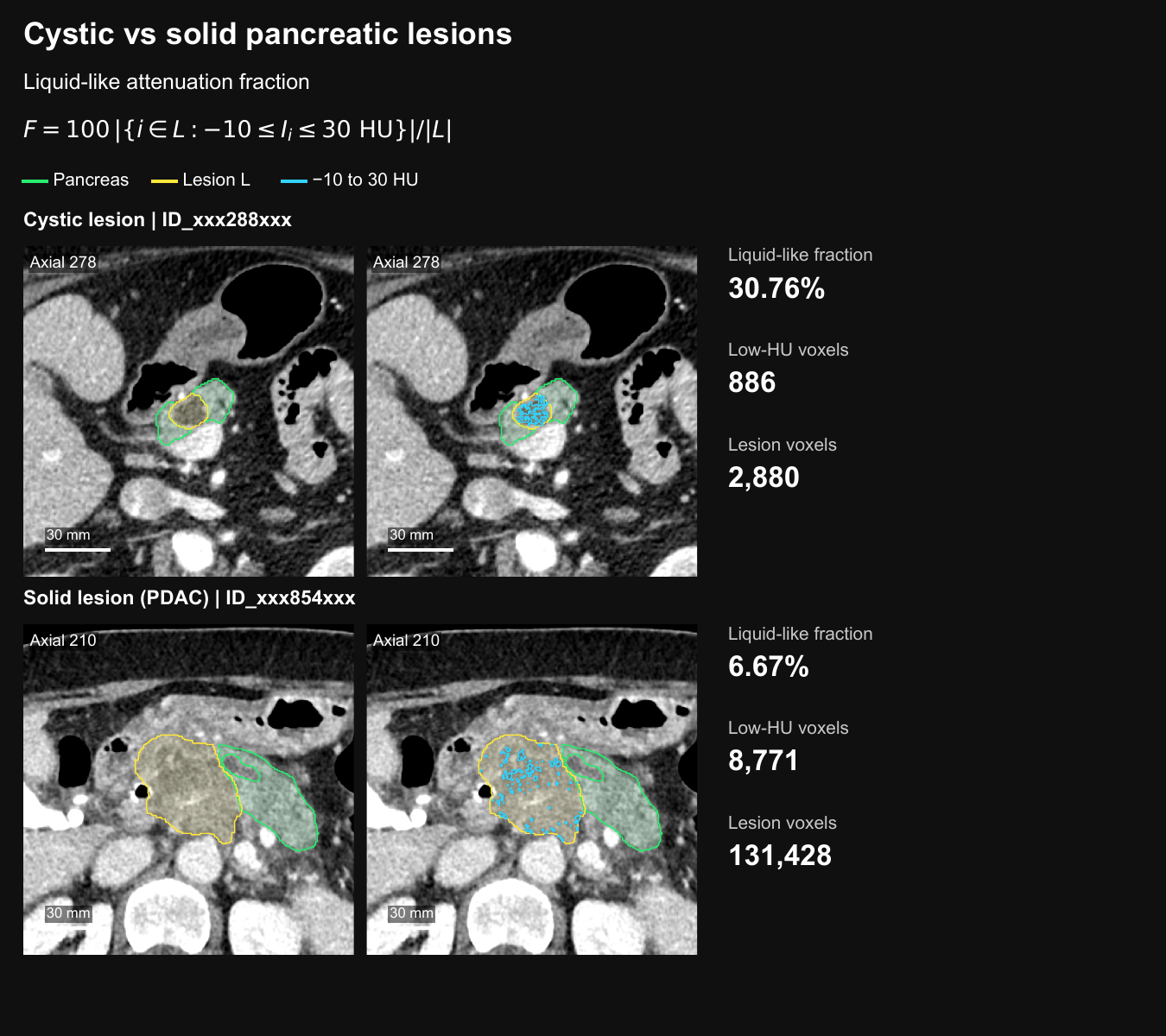}\hspace{0.02\textwidth}
\includegraphics[height=0.365\textwidth]{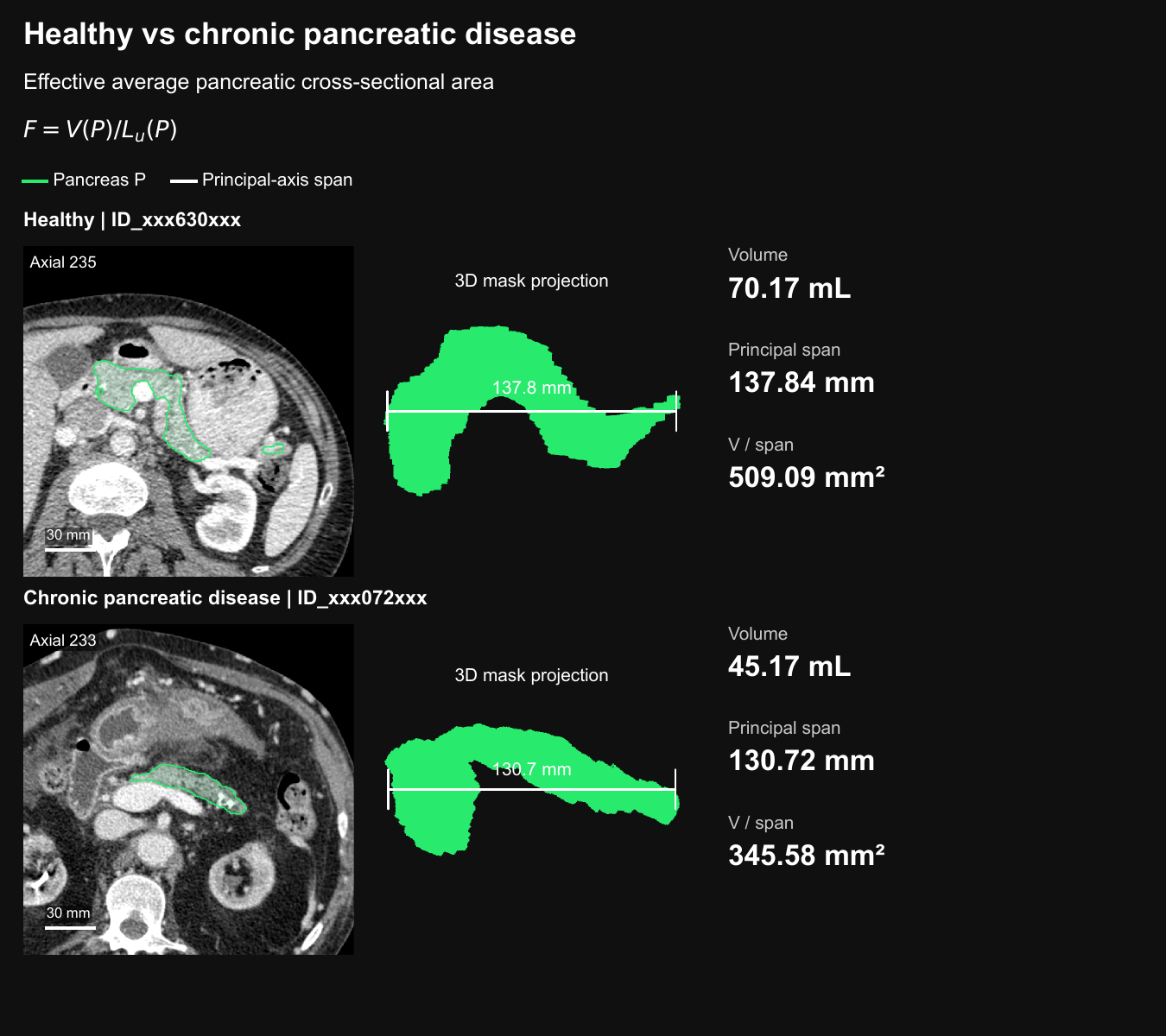}\\[5pt]
\includegraphics[height=0.30\textwidth]{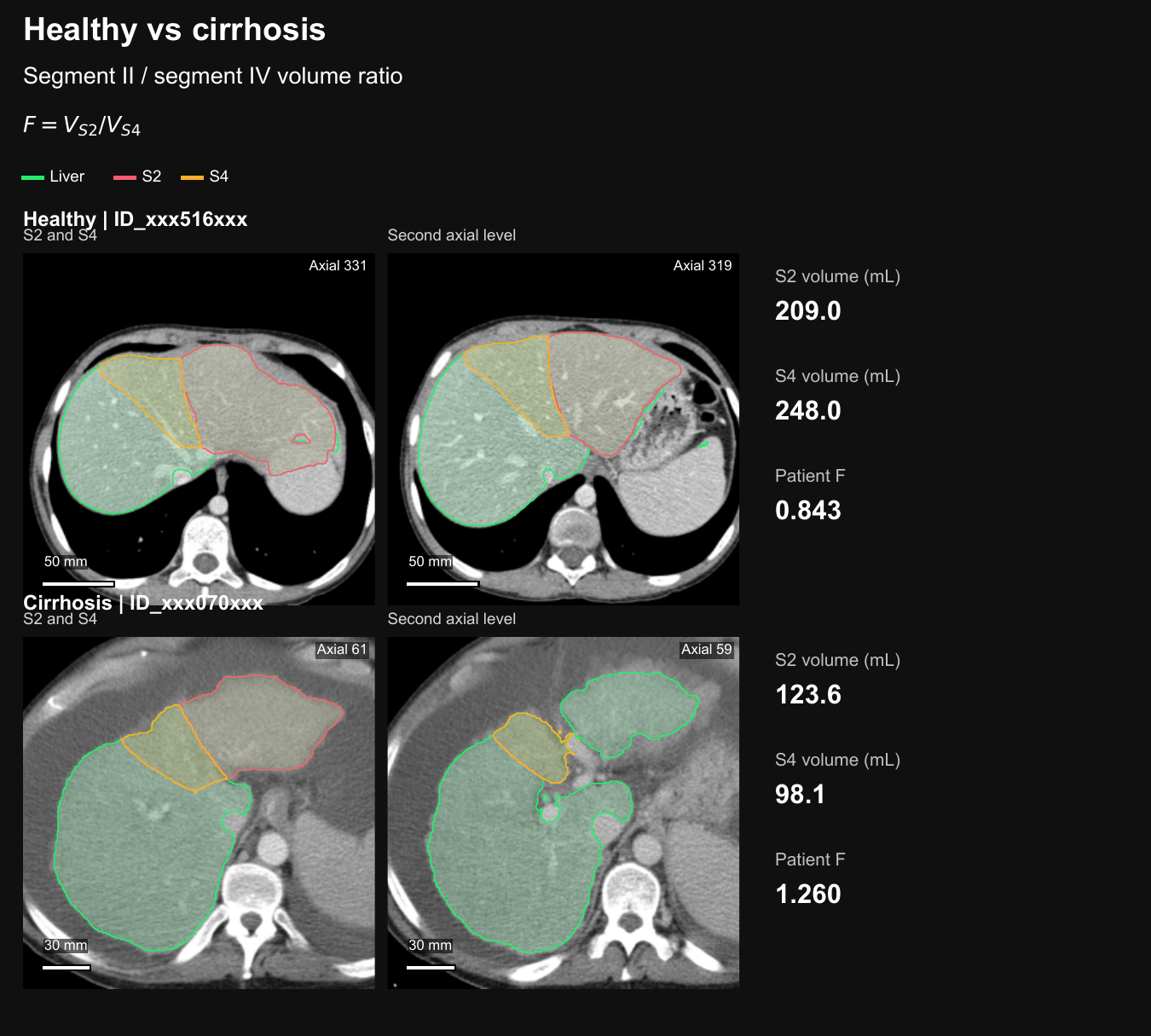}\hfill
\includegraphics[height=0.30\textwidth]{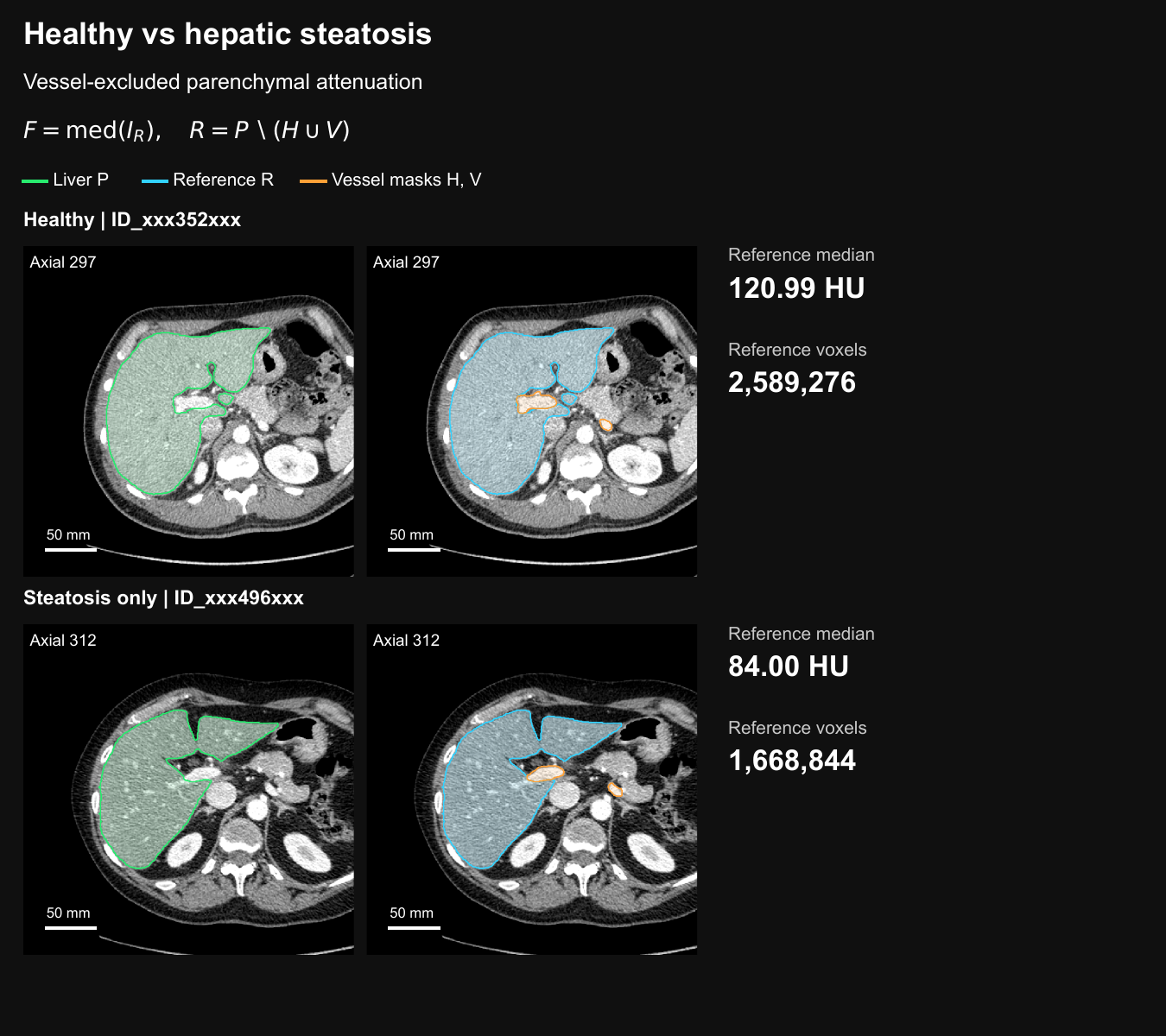}\hfill
\includegraphics[height=0.30\textwidth]{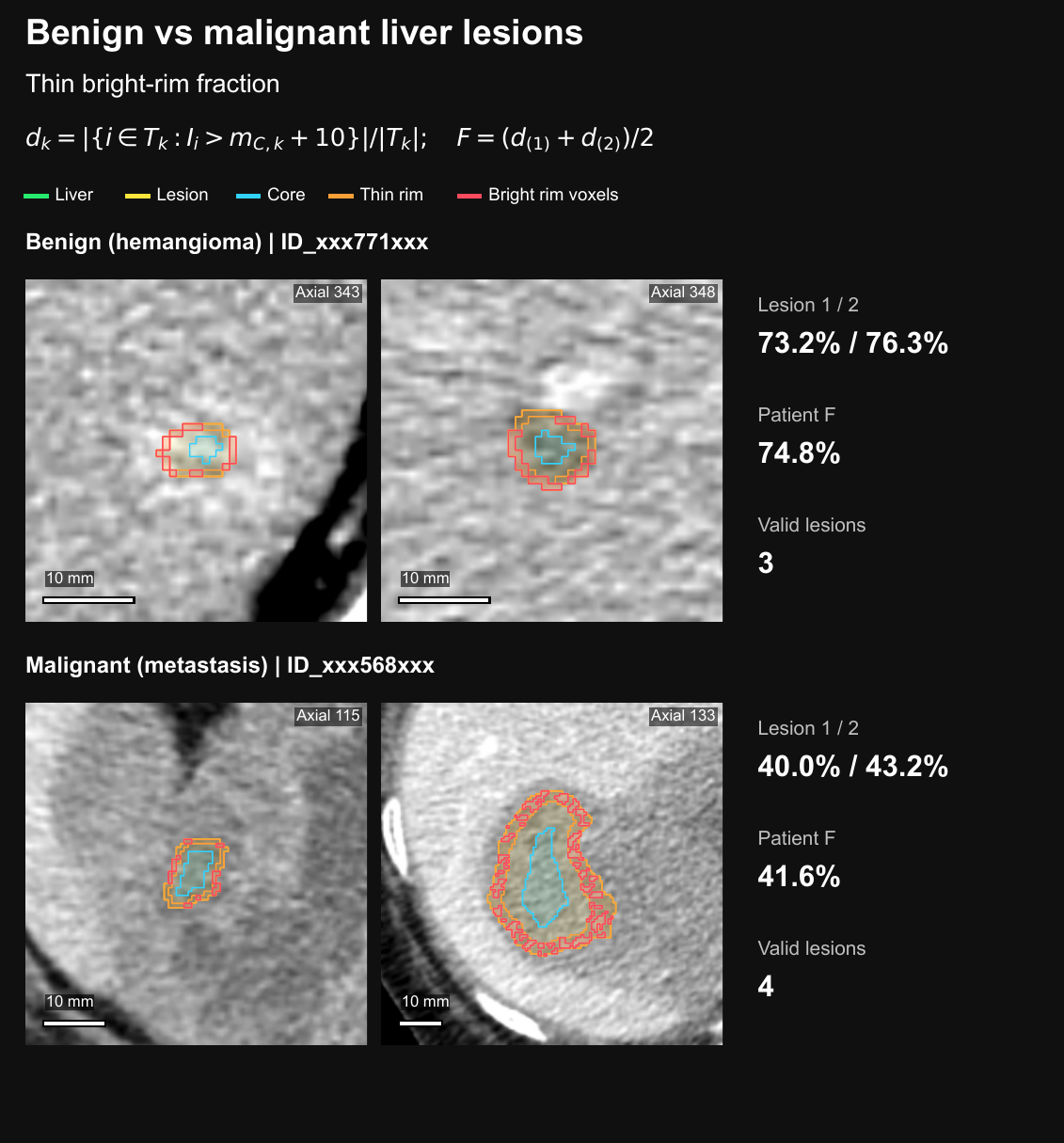}
\caption{\textbf{Kept formulas on CT,} one patient per class with its value $F$. Row 1: PNET vs.\ PDAC, thickness of the pancreas outside the lesion (color), 5.0 vs.\ 4.4\,mm; healthy vs.\ atrophy, spread of the 5-mm local mean attenuation (color), 7.0 vs.\ 13.4\,HU. Row 2: cystic vs.\ solid lesion, share of lesion voxels at $-10$ to 30\,HU (cyan), 30.8\% vs.\ 6.7\%; healthy vs.\ chronic pancreatic disease, volume over principal-axis span, 509 vs.\ 346\,mm$^2$. Row 3: healthy vs.\ cirrhosis, volume of segment II over segment IV, 0.84 vs.\ 1.26; healthy vs.\ steatosis, median attenuation of the liver without vessels, 121.0 vs.\ 84.0\,HU; benign vs.\ malignant lesion, share of thin-rim voxels brighter than the lesion core (red), mean of the two lowest lesions, 74.8\% vs.\ 41.6\%. $F$ is measured in 3D.}
\label{fig:appendix-examples}
\end{figure}

\enlargethispage{2\baselineskip}%
Figs.~\ref{fig:pancreas-sign-tree} and~\ref{fig:liver-sign-tree} show the kept pancreas and liver formulas. Each tree has three levels, from the center outward. \emph{Object}: the structure a formula measures, such as the parenchyma, the duct, or the lesion. \emph{Sign}: the finding a radiologist would name for that structure. \emph{Descriptor} (a leaf): one measurement on one region. Outside the leaves, each ring is a task; a filled cell means that the task uses a formula of that descriptor (darker: more than one).
Fig.~\ref{fig:appendix-examples} shows seven more kept formulas on CT, as in \rev{Fig.~\ref{fig:examples}} of the main text.

\clearpage
\onecolumn
\input{sections/E-pancreas-overview}
\input{sections/E-liver-overview}
\begin{figure}[p]
\centering
\includegraphics[width=0.8\textwidth]{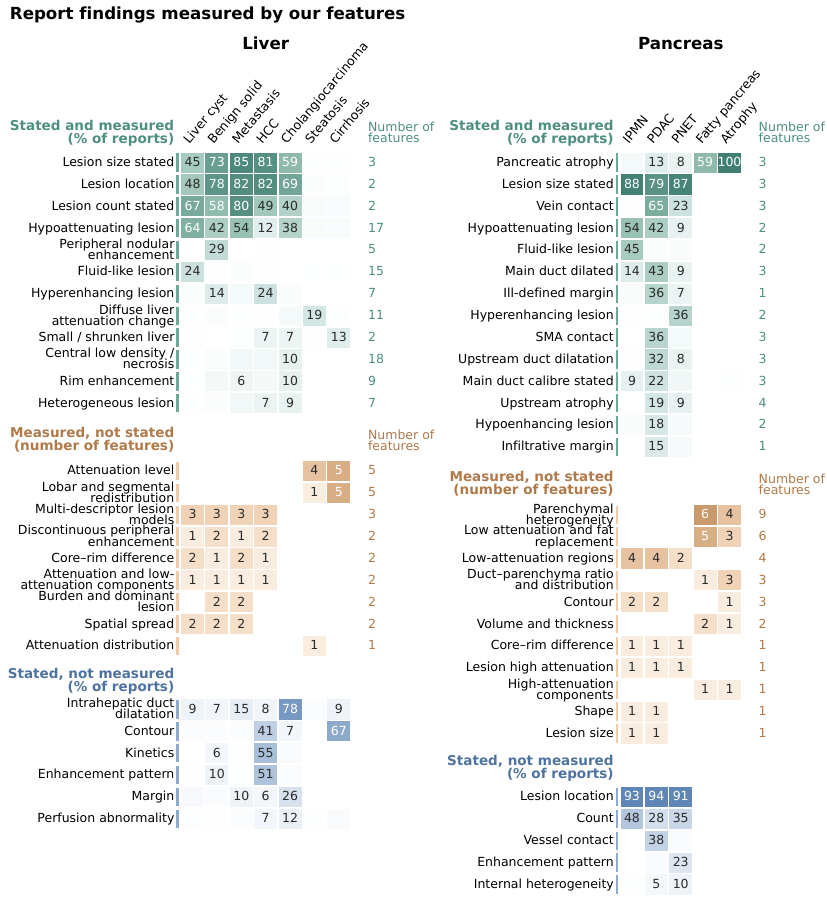}
\caption{\textbf{Which report findings our features measure, and which they do not.} Columns: disease groups of UCSF (train and test, non-overlapping labels such as steatosis only). The rows of the three blocks are of two kinds. \emph{Stated and measured} (green) and \emph{Stated, not measured} (blue): rows are report findings (diagnosis names and ``normal'' excluded); cell = \% of all reports of that disease group that state the report finding, which at least one of our features reads (\emph{Stated and measured}) or which none reads (\emph{Stated, not measured}); report findings are shown if at least 8\% of the reports of some group state them, and the number at the right of the first block is the number of our features that read the finding (one feature can read several report findings). \emph{Measured, not stated} (peach): features that no report finding corresponds to, one row per sign of the formula hierarchy of Figs.~\ref{fig:pancreas-sign-tree} and~\ref{fig:liver-sign-tree} (all such signs are shown); cell = number of distinct such features of that sign in the tasks that include that disease group, and the number at the right is the total of the sign in the organ. Darker cells are larger. Cells in the green and blue blocks are percentages of the cases of the disease group.}
\label{fig:rep-heatmap}
\end{figure}
\begin{figure}[p]
\centering
\includegraphics[width=0.75\textwidth]{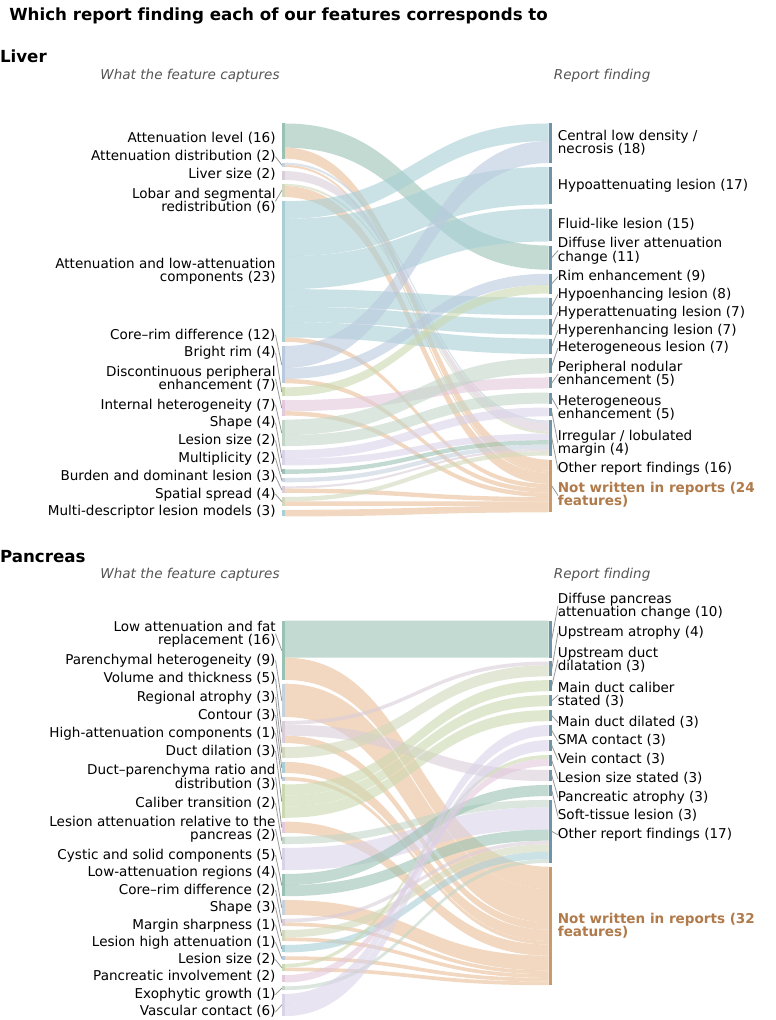}
\caption{\textbf{Which report finding each of our features corresponds to.} Left: our features, grouped by the signs of the formula hierarchy of Figs.~\ref{fig:pancreas-sign-tree} and~\ref{fig:liver-sign-tree}; the number in brackets is how many features belong to the sign (liver 97, pancreas 74 in total). Right: report findings; the number in brackets is how many features correspond to the report finding. The link is made between a report finding and individual features, which are then counted by their sign. A feature can correspond to several report findings and is counted once in each of them, so the numbers on the right add up to more than the number of features; the width of a band is the number of features of that sign that correspond to that report finding. \emph{Not written in reports}: features that no report finding corresponds to (24 in the liver, 32 in the pancreas). Report findings that few features correspond to (liver: three or fewer; pancreas: two or fewer) are pooled as \emph{Other report findings}.}
\label{fig:rep-sankey}
\end{figure}
\clearpage
\twocolumn

%% file: sections/E-pancreas-overview.tex
\begin{figure}[p]
\centering
\includegraphics[width=0.96\textwidth,height=0.88\textheight,keepaspectratio]{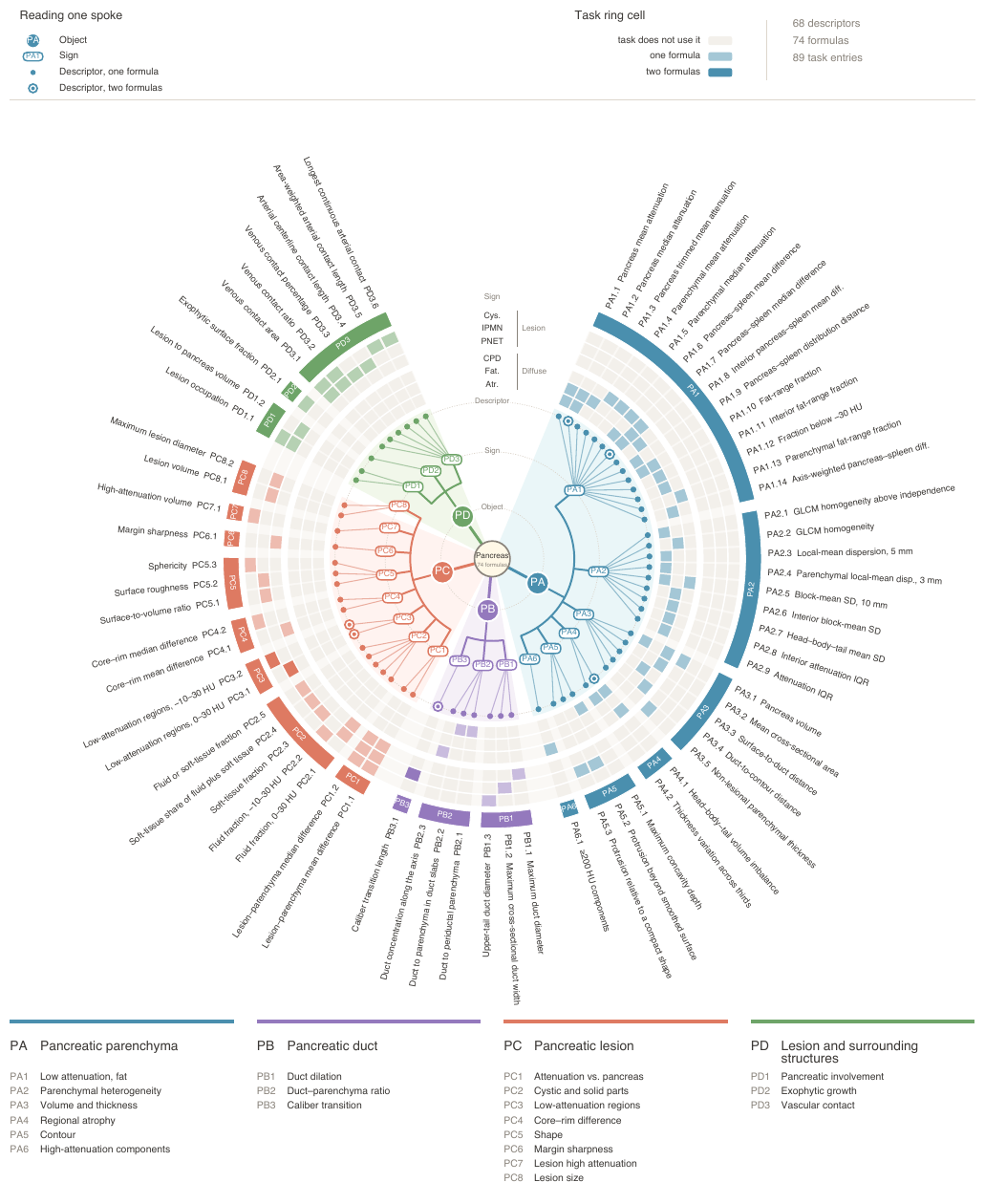}
\caption{\textbf{Overview of the pancreas formulas.} The tree runs from the center outward through the levels of Tab.~\ref{tab:formula-levels}: object (\rev{PA--PD}), sign, and descriptor; a ringed leaf marks a descriptor with two formulas. Each ring outside the leaves is a task; a filled cell: the task uses a formula of that descriptor (darker: two formulas). The colored band names the sign, and the descriptor names follow it. Inner three rings: diffuse diseases; outer three: lesion tasks. Some names are shortened; Tab.~\ref{tab:pancreas-descriptors} gives the full names. Atr.: pancreatic atrophy; Fat.: fatty pancreas; CPD: chronic pancreatic disease; PNET: PNET vs.\ PDAC; IPMN: IPMN vs.\ PDAC; Cys.: cystic vs.\ solid lesion.}
\label{fig:pancreas-sign-tree}
\end{figure}

%% file: sections/E-liver-overview.tex
\begin{figure}[p]
\centering
\includegraphics[width=0.96\textwidth,height=0.88\textheight,keepaspectratio]{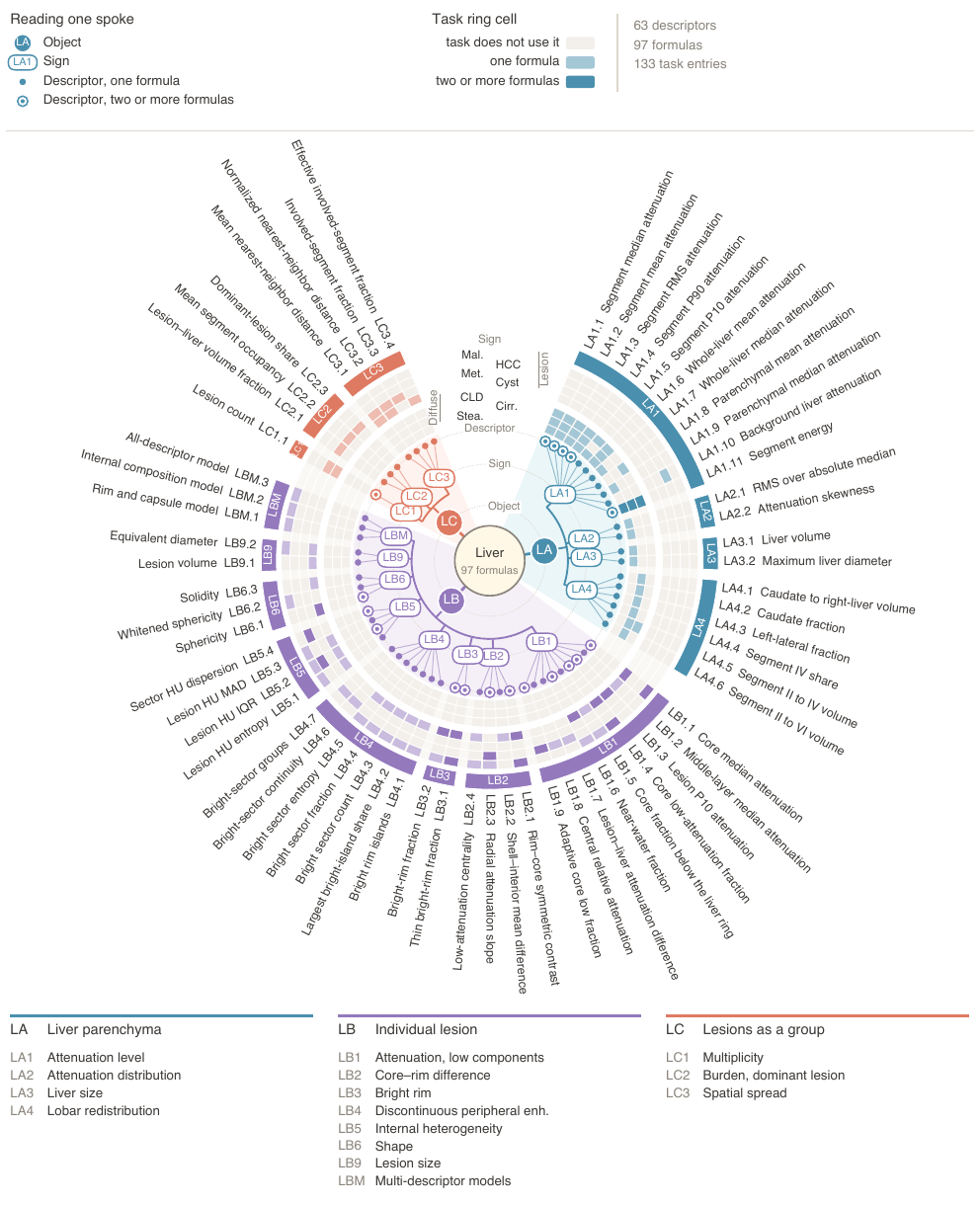}
\caption{\textbf{Overview of the liver formulas.} The tree runs from the center outward through the levels of Tab.~\ref{tab:formula-levels}: object (\rev{LA--LC}), sign, and descriptor; \rev{LBM} holds the three models fitted to several descriptors. Each ring outside the leaves is a task; a filled cell: the task uses a formula of that descriptor (darker: two or more formulas). The colored band names the sign, and the descriptor names follow it. Inner three rings: diffuse diseases; outer four: lesion tasks. Some names are shortened; Tab.~\ref{tab:liver-descriptors} gives the full names. Stea.: steatosis; Cirr.: cirrhosis; CLD: chronic liver disease; Cyst: liver cyst vs.\ metastasis; Met.: benign solid lesion vs.\ metastasis; HCC: benign solid lesion vs.\ HCC; Mal.: benign vs.\ malignant lesion.}
\label{fig:liver-sign-tree}
\end{figure}

%% file: sections/B-implementation.tex
\section{Implementation details}
\label{sec:appendix-implementation}

\subsection{Baselines}
\label{sec:appendix-baselines}
We compare with four types of baselines, which differ in their input:
\begin{itemize}
\item \emph{Radiomics} (Tab.~\ref{tab:discovery}): 32 features computed from
the CT scan inside one mask per task.
\item \emph{Feature construction} (OpenFE, gplearn, and CAAFE;
Tab.~\ref{tab:discovery}): the table of these 32 features and the labels of
the training scans. CAAFE also reads a description of the task.
\item \emph{Deep features} (Tab.~\ref{tab:discovery}): the pooled features
of a ResNet-18 that reads the CT scan without masks.
\item \emph{Networks} (ResNet-18, ResEnc, SuPreM, and VoCo;
Tab.~\ref{tab:network}): the CT scan, trained end to end for all tasks.
They use no masks, neither as input nor as training targets.
\end{itemize}
The first three end in the same classifier, alone and combined with other
features; the networks predict with their own task heads.

\paragraph{Radiomics and deep features.}
The radiomic features are 18 first-order and 14 3D shape features, computed
with PyRadiomics 3.0.1 at the native voxel spacing of the CT scan and a bin
width of 25 Hounsfield units (HU), on the original image without filters. The region is the lesion
mask for lesion tasks and the whole-organ mask for early suspicion. The deep
features are the 768 channels of the last two encoder stages (256 and 512),
averaged over the crop and over three seeds, of the ResNet-18 network baseline below, trained
with the diagnosis loss only; its encoder is shared by both organs.

\paragraph{Classifier.}
Every set of features in Tab.~\ref{tab:discovery} is classified in the same
way: one logistic regression with L2 regularization per task, on
median-imputed, standardized features. To combine sets, such as radiomics
and discovered features, we put their columns in one table and fit one
classifier. The regularization parameter
$C\in\{10^{-3},10^{-2},10^{-1},1\}$ is the one with the highest AUC in 5-fold
cross-validation on the training scans, grouped by patient. All models are
fitted on UCSF training patients and applied unchanged to the internal and
external test sets: features, imputation, standardization, and $C$ are
never refitted. \rev{Every method in Tab.~\ref{tab:discovery} is scored on the same test
scans; a missing value, such as the radiomic features of a mask with fewer
than 20 voxels, is filled with the training median.}

\paragraph{Feature construction.}
The three methods build new columns from the 32 radiomic features. Each runs
once per task, on UCSF training patients only, and its columns are then
computed unchanged on the test sets. The seeds of OpenFE and gplearn are
fixed.
\begin{itemize}
\item \emph{OpenFE}~\citep{zhang2023openfe} (version 0.0.12): default
operators and search; its 10 top-ranked features are kept.
\item \emph{gplearn}~\citep{koza1992gp,stephens2016gplearn} (version 0.4.2): its
symbolic transformer on the median-imputed, standardized features,
with 20 generations, population 2{,}000, hall of fame 100, Spearman fitness,
parsimony coefficient $5\times10^{-4}$, and 90\% of the scans per program;
operators $+$, $-$, $\times$, $\div$, $\sqrt{\cdot}$, $\log$, {$|\cdot|$}, $-x$, $1/x$, $\max$, $\min$; 10
features are kept.
\item \emph{CAAFE}~\citep{hollmann2023caafe} (version 0.1.6): its prompt and
its loop of 10 iterations. The LLM is GPT-5.6 Sol, called without tools or
web access, and reads a short description of the features and the two
classes, the column names and types, and sample rows. A proposed code is
accepted if the mean AUC plus the mean accuracy rises in $10\times2$
repeated cross-validation, with logistic regression in place of TabPFN. It
adds 1--7 features per task.
\end{itemize}
The constructed features are classified alone and with the 32 radiomic
features. Appendix~\ref{sec:appendix-construction-formulas} lists their
formulas.

\paragraph{Network baselines.}
All networks train the same task heads on the same patient split, for up to
36 epochs of 400 steps at batch size 16, with the optimizer, augmentation,
and sampling of our network, and stop when the validation AUC has not
improved for 8 epochs. They differ in the backbone.
\begin{itemize}
\item \emph{ResNet-18}~\citep{he2016resnet} is our encoder without the
decoder, the masks, and the regions, on the CT crop of Appendix~\ref{sec:appendix-network}; each head pools the last encoder stages with its
own attention and applies a linear layer.
\item \emph{ResEnc}~\citep{isensee2024nnunetrevisited} is the ResEnc-M
encoder of nnU-Net, trained from scratch on the same crop with the CT normalization of
nnU-Net.
\item \emph{SuPreM}~\rev{\citep{li2024well,li2024abdomenatlas}} and \emph{VoCo}~\citep{wu2026vocov2}
are Swin encoders with the pretrained weights of their papers, fed with the
HU range $[-175,250]$ at 1.5\,mm isotropic spacing ($128^3$ center crop).
They train end to end with a learning rate of $10^{-4}$, and the heads with
$10^{-3}$. They do not fit in memory at batch size 16, so they use batch size
8 and 800 steps, which keeps the same number of scans per epoch.
\end{itemize}
ResEnc, SuPreM, and VoCo pool their last stage by global average pooling
before one linear layer per head.

\begin{table*}[t]
\centering
\footnotesize
\setlength{\tabcolsep}{4pt}
\begin{tabular}{@{}>{\raggedright\arraybackslash}p{0.125\textwidth}>{\raggedright\arraybackslash}p{0.155\textwidth}>{\raggedright\arraybackslash}p{0.13\textwidth}>{\raggedright\arraybackslash}p{0.155\textwidth}>{\raggedright\arraybackslash}p{0.345\textwidth}@{}}
\toprule
\textbf{Agent} & \textbf{Reads} & \textbf{Returns} & \textbf{Check} & \textbf{Example}: healthy vs.\ fatty pancreas \\
\midrule
\textbf{Agent~A}\newline \emph{Proposes signs} &
Task, guidelines, literature, report dictionary, which masks exist &
Signs and options, in words &
Critic: reasoning and level of each sign &
Sign: fat-like attenuation within the pancreas.\newline
Option: measure how much of the pancreas is fat-like. \\
\midrule[0.2pt]
\textbf{Agent~B}\newline \emph{Writes formulas} &
One option, available masks, formula patterns from memory &
Formula $f$ over CT and masks &
Reviewer (R1): $f$ measures the sign &
$f=|\{i\in P:-190\leq I_i\leq-30\}|\,/\,|P|$, the share of pancreas
voxels $P$ with fat-like HU.\newline
Review: voxels at the edge of $P$ may contain neighboring tissue
$\rightarrow$ use only $C=\{i\in P: d(i,\partial P)>3\,\text{mm}\}$, the inner voxels. \\
\midrule[0.2pt]
\textbf{Code Agent}\newline \emph{Writes code} &
Formula text &
Python code $p_F$ &
Verifier (R3) &
A function of the CT scan, the pancreas mask, and the voxel spacing; it
raises an error when $C$ is empty. \\
\midrule[0.2pt]
\textbf{Verifier}\newline \emph{Tests the code} &
Formula text, without the code &
Small 3D inputs with values computed from the formula &
The code must give the same values &
A $3\times3\times3$ pancreas with $2\times4\times4$\,mm voxels: nine voxels are in $C$, four
of them fat-like, so $f=4/9$. The code returns 0.444. \\
\midrule[0.2pt]
\textbf{Score} (no agent)\newline \emph{Scores the feature} &
Values on training scans; labels &
Coverage $\kappa_F$, AUC $r_F$ &
R2: enough scans have a value. R4: $r_F$ is high enough &
$\kappa_F=0.979$; $r_F=0.927$ with $P$ and $0.941$ with $C$. Kept. \\
\bottomrule
\end{tabular}
\caption{\textbf{Agents of \emph{SignQUEST}, with one kept feature as an example}
(Appendix~\ref{sec:appendix-feature-results}).}
\label{tab:agents}
\label{tab:requirements}
\end{table*}

\subsection{\texorpdfstring{\upd{Mask quality control}}{Mask quality control}}
\label{sec:appendix-maskqc}
\upd{All masks were screened automatically; flagged masks were then reviewed.}
\begin{itemize}\setlength\itemsep{0pt}
  \item \upd{\textbf{Sources.} Lesion masks were refined via reports and a promptable segmenter~\citep{isensee2025nninteractive}; organ masks were checked by shape rules~\citep{liu2025shapekit}.}
  \item \upd{\textbf{Screen.} Extreme HU (mean or median $\geq$300 or $\leq$$-$200), implausible organ volume, lesion outside its organ, and AtlasNet--ePAI disagreement (Merlin, CancerVerse).}
  \item \upd{\textbf{Review.} Flagged masks were reviewed by an LLM on scan overlays and checked against the reports. UCSF: 176 wrong masks removed. Merlin and CancerVerse: 14{,}610 masks reviewed, 3{,}437 grossly wrong and dropped, 15 mildly wrong and repaired, 5{,}734 unsure and kept.}
  \item \upd{\textbf{Evaluation.} Merlin and CancerVerse cases whose mask was dropped are removed from the test sets. 22 UCSF test scans that duplicate a training scan are moved into training.}
\end{itemize}

\subsection{\emph{SignQUEST}}
\label{sec:appendix-discovery}
\input{sections/B2-signquest-process}

\smallskip\noindent\textbf{Assigning discovery levels.}\phantomsection\pcsubsec\label{sec:appendix-novelty}
Each kept formula gets the level of its sign. Agent~A proposes signs one level
at a time (N0, N1, N2, then N3) and cites the evidence that the level
requires; the critic checks that the level is earned
(Appendix~\ref{sec:appendix-prompts}). Afterwards, one reviewer checks the levels
of the kept formulas with PubMed searches on the sign. A search that finds
nothing does not prove that nothing exists, so an N3 formula stays a candidate.

\makeatletter\if@firstcolumn\newpage\mbox{}\fi\makeatother\newpage

\begin{figure*}[t]
\centering
\includegraphics[width=\textwidth]{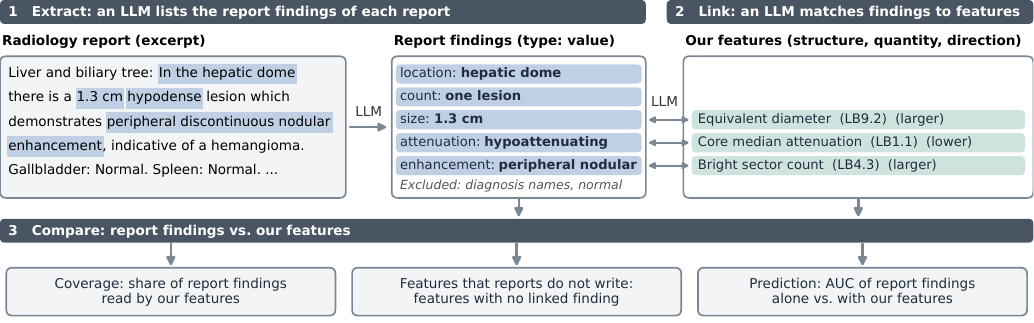}
\caption{\textbf{How we compare our features with radiology reports (results in Sec.~\ref{sec:exp-reports}).} (1)~\emph{Extract:} an LLM reads each report and lists the descriptive imaging observations it states, each as a type with its value (blue; shaded words are where each pair comes from). Diagnosis names (here ``hemangioma'') and ``normal'' are excluded; location (here ``hepatic dome'') is a report finding. (2)~\emph{Link:} an LLM links each report finding to the features that measure it (green; descriptor names and numbers as in Figs.~\ref{fig:pancreas-sign-tree} and~\ref{fig:liver-sign-tree}; in brackets the expected change for the finding); a finding without such a feature stays unlinked. (3)~\emph{Compare} the two sets in three ways: by coverage (the share of report findings read by our features), by the features that reports do not write (the features with no linked report finding), and by prediction (the AUC of report findings alone against report findings plus our features). Excerpt from a Merlin report; links shown for illustration.}
\label{fig:rep-extract}
\end{figure*}

\subsection{Report findings: extraction and validation}
\label{sec:appendix-report-extraction}
This subsection describes how the report findings of Sec.~\ref{sec:exp-reports} were extracted and why we consider the extraction reliable.

A case whose report states no finding contributes no pair and is counted as stating the diagnosis only.

\smallskip\noindent\textbf{Extraction.}
The reports of UCSF, Merlin, and CancerVerse were cut into packets and each packet was read by an LLM session (Codex) that was given only the report text, a case identifier, and the written instructions; it saw no labels, no formulas, and no extracted table.
It writes one row per report finding: organ, object (the organ, or one lesion or lesion group), the type of finding (for example attenuation, size, margin, duct dilatation, lesion location), its value, and its polarity (present, absent for an explicit negation, or uncertain for a hedged statement).
Only descriptions of how the liver, the pancreas, its ducts, its lesions, or the peripancreatic fat look on CT are recorded.
Not recorded: diagnosis names and judgements (``consistent with'', ``suspicious for''), a bare noun such as ``cyst'', history, indication, technique, treatment, comparison words (the descriptive finding is kept when only a word such as ``new'' or ``stable'' is dropped), recommendations, and any other organ.
A report without such a finding gets one empty row, so every report is accounted for.
Each session had to check that every report of its packet appears in its output.
After extraction, a finding whose value contains a diagnosis word (cyst, IPMN, mucinous, serous, PDAC, carcinoma, neuroendocrine, tumour, malignant, metastasis, mass, neoplasm, adenoma, hemangioma, HCC, hepatocellular, steatosis, cirrhosis, cirrhotic, fatty, FNH, focal nodular, abscess, lymphoma, cholangiocarcinoma, hamartoma, regenerative, dysplastic) is removed in all analyses of Sec.~\ref{sec:exp-reports}, in both organs and all cohorts (about 2.6\% of the stated findings).
The rule matches these words only: a description that implies a diagnosis in other words, such as ``fluid-like lesion'', is kept.

\smallskip\noindent\textbf{Validation.}
We compared the extraction with an independent reading of the same reports.
The reference reader is a second LLM session given the same definition of a report finding but never shown the extraction (nor its code or output); it read every report in full.
Two sets of reports were read this way: a development set of 300 reports and a held-out set of 152 reports (23 CancerVerse, 49 Merlin, 32 UCSF test, 48 UCSF train).
Agreement is scored per report, organ, and type of finding, separately for present and for absent findings; two readings match when they name the same type of finding for the same organ and polarity (the values are not compared).
On the held-out set, for findings stated as present, 742 extracted findings were compared with 723 reference findings, of which 671 agree: precision 0.90 (671/742) and recall 0.93 (671/723).
The development set gives similar values (0.89 and 0.92), and the agreement is similar in all four cohorts (precision 0.86--0.93, recall 0.91--0.95 on the held-out set).
For findings stated as absent (explicit negations, 71 extracted against 67 in the reference) agreement is lower (precision 0.79, recall 0.84); the analyses in Sec.~\ref{sec:exp-reports} use only findings stated as present.

\smallskip\noindent\textbf{Why we consider this reliable.}
(i)~The reference is produced blind to the extraction, so agreement is not a self-check.
(ii)~The agreement on the held-out set is not lower than on the development set.
(iii)~The agreement holds in all cohorts, so it does not depend on one hospital's report style.
(iv)~The reading never sees a label or a formula, so the extraction cannot be shaped by the classification tasks it is later used for.
Two limits remain: both readings are LLM readings, and the match is by type of finding, not by value, so a wrong value is not counted as an error here.

\subsection{Linking report findings to our features}
\label{sec:appendix-report-linking}
\smallskip\noindent\textbf{Procedure.}
Each type of report finding (for example \emph{hypoattenuating lesion}, with a rule on its value where needed; Appendix~\ref{sec:appendix-report-extraction}) was linked to our formulas in two passes.
\emph{Draft:} an LLM wrote the links from the list of the final formulas, each given with its written definition (the structure, measurement, reference, and statistic it was generated with), its place in the formula hierarchy of Figs.~\ref{fig:pancreas-sign-tree} and~\ref{fig:liver-sign-tree} (sign and descriptor), its aggregation, phase, and direction; the liver formulas are portal-venous only.
\emph{Review:} a second LLM acting as an abdominal radiologist was asked to be critical, read the draft links and the same list, and for each link either agreed, modified it, dropped it, or split it, giving the corrected group, formulas, direction, confidence, and a short reason.
For each type of report finding the link names the formulas that measure it, the change in the formula that the finding implies (a lower lesion attenuation than the liver, for example, a lower value of the lesion-to-liver attenuation ratio), and a confidence (high, medium, or low); a type with no matching formula is recorded as unlinked.
The formula identifiers of all links were then checked against the numbered formula documents.

\smallskip\noindent\textbf{Use.}
A report finding counts as \emph{read} when at least one formula is linked to it, whatever the confidence (high, medium, or low), and the coverage of a report is the share of its findings that are read (Sec.~\ref{sec:exp-reports}).
A formula with no link has no counterpart in the reports and is named by the group it captures; a report finding with no link is not measured by any of our formulas.

\subsection{Report-only baselines}
\label{sec:appendix-report-baselines}
\smallskip\noindent\textbf{Inputs.}
For a task, case $i$ has a vector of report inputs $r_i$ and, when our features are added, the values $f_i=(f_{i1},\dots,f_{im})$ of the $m$ formulas selected for the task, computed from the CT of the same case.
The input is $x_i=r_i$ or $x_i=[r_i;f_i]$.
Findings that define the label of the task are not part of $r_i$.
\emph{0/1:} one entry per type $k=1,\dots,K$ of report finding of the organ (the same types in all tasks of an organ),
$$r_{ik}=\mathbf 1[\text{the report of case } i \text{ states finding } k]\in\{0,1\}.$$
\emph{Question-answer:} the same types, each with the value the report gives. A numeric value (for example lesion size) is one entry $r_{ik}=v_{ik}$; a categorical value is one entry $r_{ik,a}=\mathbf 1[\text{value}=a]$ for each value $a$ when at most 10 values occur in at least 20 training cases (otherwise one entry for stated or not); and every type has one more entry $\mathbf 1[\text{not stated}]=1-r_{ik}$.
For example, ``a 32\,mm hypoattenuating lesion in segment VII'' gives $r_{\text{size}}=32$, $r_{\text{attenuation}=\text{hypo}}=1$, $r_{\text{location}}=1$, and $1$ in the ``not stated'' entry of every type it does not mention.

\smallskip\noindent\textbf{Model.}
Missing entries are replaced by the median of the training cases, and each column $j$ is standardized with the mean $\mu_j$ and standard deviation $\sigma_j$ of the training cases, $z_{ij}=(x_{ij}-\mu_j)/\sigma_j$.
The classifier is an L2-regularized logistic regression,
$$p_i=P(y_i{=}1\mid x_i)=\sigma\!\left(b+\beta^{\top}z_i\right),\qquad \sigma(t)=\frac{1}{1+e^{-t}},$$
$$\begin{aligned}(\hat b,\hat\beta)&=\arg\min_{b,\beta}\ \tfrac12\|\beta\|_2^2+C\sum_{i\in\text{train}}\ell_i,\quad C=1,\\ \ell_i&=-\big[y_i\log p_i+(1-y_i)\log(1-p_i)\big],\end{aligned}$$
fitted on the training cases of the cohort (UCSF: its original split; Merlin and CancerVerse: 60\% of the patients) and applied to the test cases; $y_i=1$ is the positive class of the task.
Adding our features appends $f_i$ to $x_i$; the model, $C$, and the preprocessing stay the same, and the model is fitted again.
For question-answer, $f_i$ contains all formulas of the task, only those with no linked report finding, or only those with one (Appendix~\ref{sec:appendix-report-linking}).

\smallskip\noindent\textbf{Evaluation.}
The test AUC is
$$\mathrm{AUC}=\frac{1}{n_1n_0}\sum_{i:\,y_i=1}\ \sum_{j:\,y_j=0}\Big[\mathbf 1(p_i>p_j)+\tfrac12\mathbf 1(p_i=p_j)\Big],$$
where $n_1$ and $n_0$ are the numbers of test cases of the two classes; the reported AUCs are the weighted AUCs of Appendix~\ref{sec:appendix-report-balance} (plain AUCs in Tab.~\ref{tab:rep-gain-raw}); the 95\% intervals are paired bootstrap intervals over the test cases (500 resamples, weights recomputed in each resample), so that the difference between two models is computed on the same resamples.

\subsection{Control for how much a report states}
\label{sec:appendix-report-balance}
\smallskip\noindent\textbf{Problem.}
A report baseline can profit from how much a report states instead of what it states.
We measure how much a report states by the number of finding types it states, $g$ (a report that states a lesion size, an attenuation, and a location has $g=3$), which is similar to the length of the report.
A model that sees only $g$ (a logistic regression with this one input) already reaches \upd{0.72--0.86} AUC for pancreatic lesions in UCSF and Merlin, because the classes differ in how detailed their reports are: in Merlin IPMN vs PDAC, reports with one to three findings are all IPMN and reports with seven or eight findings are all PDAC (Tab.~\ref{tab:balance-example}).

\smallskip\noindent\textbf{Weighting in the AUC.}
To prevent a model from using $g$ as a shortcut, we weight the test cases when computing the AUC, and we leave the models and their training unchanged.
Let $g_i$ be the number of findings stated in the report of test case $i$, and $n_{g,c}=\#\{i: g_i=g,\ y_i=c\}$ the number of cases of class $c$ among those with $g$ findings (a group).
In each group, the class with more cases is down-weighted until both classes weigh the same:
$$w_i=\begin{cases}\dfrac{\min(n_{g_i,0},\,n_{g_i,1})}{n_{g_i,\,y_i}}, & \min(n_{g_i,0},n_{g_i,1})>0,\\[6pt] 0, & \text{otherwise.}\end{cases}$$
All weights are at most 1, and a group with one class only gets weight 0 (\rev{352} of \rev{12\,981} test cases).
With the predictions $p_i$ of the unchanged models, the weighted AUC is
$$\mathrm{AUC}_w=\frac{\sum_{i:\,y_i=1}\sum_{j:\,y_j=0} w_iw_j\Big[\mathbf 1(p_i>p_j)+\tfrac12\mathbf 1(p_i=p_j)\Big]}{\sum_{i:\,y_i=1}\sum_{j:\,y_j=0} w_iw_j},$$
which is the AUC of Appendix~\ref{sec:appendix-report-baselines} with $w_i=1$.
After weighting, both classes have the same number of findings in every group, so a model that sees only $g$ gets 0.50 AUC.
All AUCs and gains of Fig.~\ref{fig:rep-combined} and Tab.~\ref{tab:rep-gain} are weighted in this way; Tab.~\ref{tab:rep-gain-raw} gives the unweighted values.

\begin{table}[t]
\centering\small
\caption{\textbf{Example of the weighting} (Merlin, IPMN vs PDAC; class 1 is PDAC). Findings: number of findings stated; $w$: weight per case.}
\label{tab:balance-example}
\setlength{\tabcolsep}{4pt}
\begin{tabular}{@{}rrrrrr@{}}
\toprule
Findings & Cases & PDAC & IPMN & $w_{\text{PDAC}}$ & $w_{\text{IPMN}}$\\
\midrule
0 & 2 & 1 & 1 & 1 & 1\\
1--3 & \upd{48} & 0 & \upd{48} & \multicolumn{2}{c}{dropped}\\
4 & 52 & 3 & 49 & 1 & 0.06\\
5 & 12 & 2 & 10 & 1 & 0.2\\
6 & \upd{5} & \upd{2} & 3 & 1 & \upd{0.67}\\
7--8 & 6 & 6 & 0 & \multicolumn{2}{c}{dropped}\\
\bottomrule
\end{tabular}
\end{table}

\subsection{Network}
\label{sec:appendix-network}

\begin{figure*}[t]
\centering
\includegraphics[width=\textwidth,trim=0.0 30.0 0.0 100.0,clip]{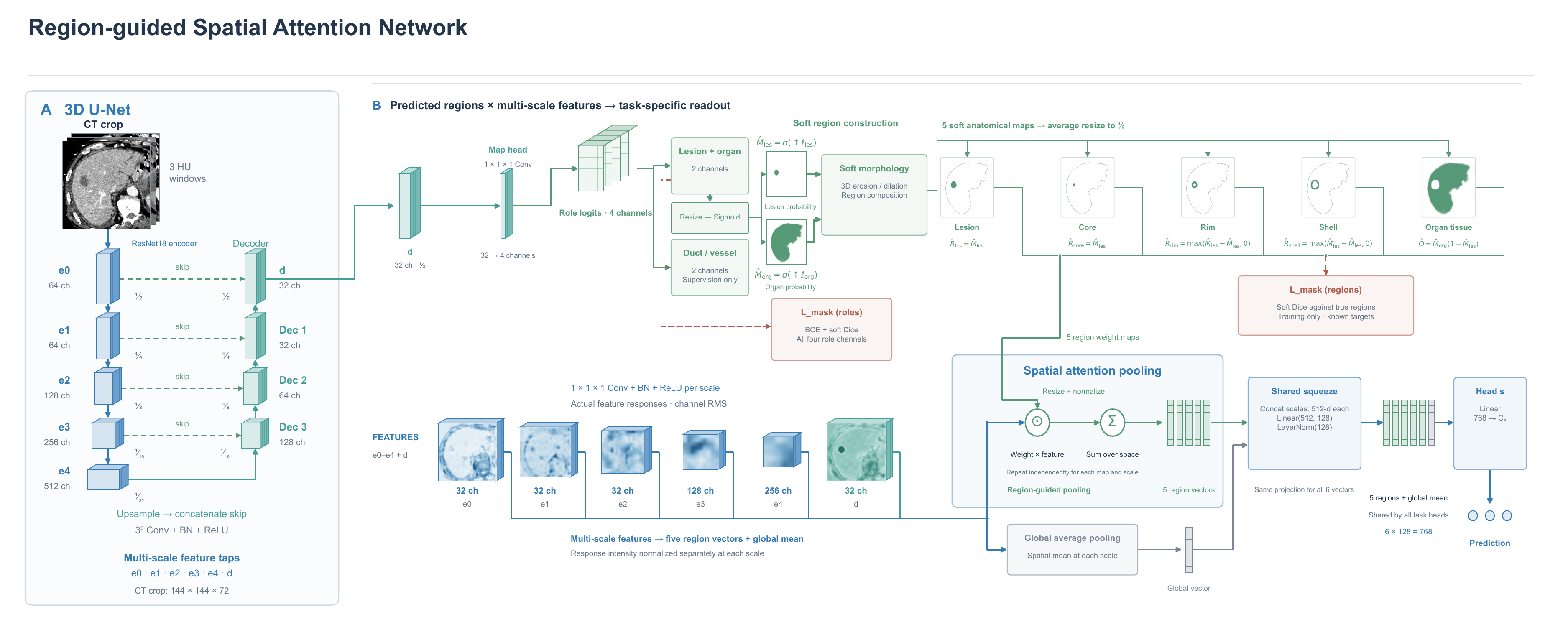}\\[2pt]
\makebox[\textwidth][l]{\footnotesize\sffamily\bfseries\textcolor[HTML]{2E6DA4}{C}\ \ \textcolor{black!80}{Pancreas scan with PDAC}}\\[1pt]
\begin{tabular*}{\textwidth}{@{\extracolsep{\fill}}ccccccccccccc@{}}
\includegraphics[trim=70.0 458.0 1622.0 153.0,clip,height=1.0cm]{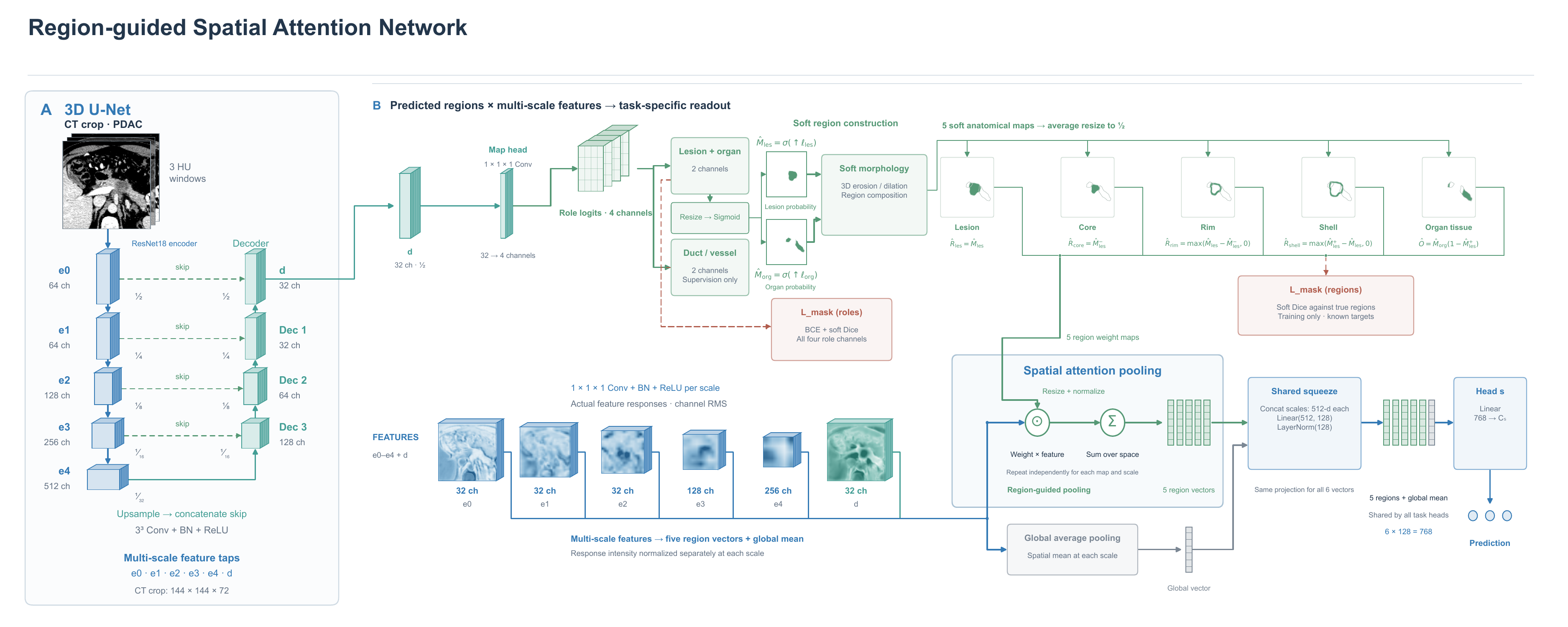} &
\begin{tabular}[b]{@{}c@{}}\includegraphics[trim=879.0 493.0 873.5 173.0,clip,height=0.5cm]{figures/network_pancreas_pdac.pdf}\\[1pt]\includegraphics[trim=879.0 415.0 873.5 251.0,clip,height=0.5cm]{figures/network_pancreas_pdac.pdf}\end{tabular} &
\includegraphics[trim=1077.9 469.7 658.1 179.7,clip,height=1.0cm]{figures/network_pancreas_pdac.pdf} &
\includegraphics[trim=1215.6 469.7 520.4 179.7,clip,height=1.0cm]{figures/network_pancreas_pdac.pdf} &
\includegraphics[trim=1354.8 469.7 381.1 179.7,clip,height=1.0cm]{figures/network_pancreas_pdac.pdf} &
\includegraphics[trim=1491.5 469.7 244.4 179.7,clip,height=1.0cm]{figures/network_pancreas_pdac.pdf} &
\includegraphics[trim=1629.3 469.7 106.6 179.7,clip,height=1.0cm]{figures/network_pancreas_pdac.pdf} &
\includegraphics[trim=500.0 167.0 1223.4 481.0,clip,height=1.0cm]{figures/network_pancreas_pdac.pdf} &
\includegraphics[trim=593.4 167.0 1139.1 481.0,clip,height=1.0cm]{figures/network_pancreas_pdac.pdf} &
\includegraphics[trim=686.8 167.0 1054.3 481.0,clip,height=1.0cm]{figures/network_pancreas_pdac.pdf} &
\includegraphics[trim=780.8 167.0 969.5 481.0,clip,height=1.0cm]{figures/network_pancreas_pdac.pdf} &
\includegraphics[trim=872.5 167.0 883.1 481.0,clip,height=1.0cm]{figures/network_pancreas_pdac.pdf} &
\includegraphics[trim=945.5 167.0 773.5 481.0,clip,height=1.0cm]{figures/network_pancreas_pdac.pdf} \\
\scriptsize CT crop & \scriptsize $\hat M_{\mathrm{les}}$, $\hat M_{\mathrm{org}}$ & \scriptsize Lesion & \scriptsize Core & \scriptsize Rim & \scriptsize Shell & \scriptsize Organ tissue & \scriptsize $e_0$ & \scriptsize $e_1$ & \scriptsize $e_2$ & \scriptsize $e_3$ & \scriptsize $e_4$ & \scriptsize $d$
\end{tabular*}
\caption{\textbf{The region-guided network.} (A) A 3D U-Net with
a ResNet-18 encoder reads the CT crop (here a liver scan). (B) A map head on the last decoder
layer predicts the lesion, organ, and duct or vessel maps. Soft erosion and
dilation turn the lesion and organ maps into the five regions of
Tab.~\ref{tab:regions}. Each normalized region map is a spatial attention
that pools the multi-scale features $H$ ($z_k$, Sec.~\ref{sec:method-network}). A shared linear layer reduces each pooled vector
to 128 dimensions. The head $h_s$ reads the five region vectors and the
global mean of $H$, concatenated. Red
boxes: losses used in training only, where the masks enter. At inference,
the network reads only the CT scan. (C) The same network on a pancreas scan with
pancreatic ductal adenocarcinoma (PDAC): the CT crop, the predicted lesion and organ
probabilities, the five soft regions, and the responses of the multi-scale
features (root mean square over channels).}
\label{fig:network}
\end{figure*}

\noindent\textbf{Input and structure.}
The input is a $144\times144\times72$ crop around the organ at
$1.5\times1.5\times3$\,mm, in three HU windows: $[-200,300]$,
$[-50,150]$, and $[0,100]$. The soft erosion and dilation of
Sec.~\ref{sec:method-regions} use a $7\times7\times3$ min- or max-pooling
($\approx5$\,mm). The hypercolumn~\citep{hariharan2015hypercolumns} $H$ takes 32, 32, 32, 128, and 256 channels
from the five encoder stages and 32 from the last decoder layer (512 in
total). The last decoder layer predicts four maps: the lesion, the organ,
and two duct or vessel maps. A shared linear layer reduces each $z_k$ and
the global mean of $H$ to 128 dimensions, and the head reads them
concatenated ($6\times128=768$).

\noindent\textbf{Task heads.}
One network serves all tasks of an organ. A one-versus-one task has a binary
head; the one-versus-rest tasks of an organ share one multi-class head, and
lesion detection uses one three-class head (healthy, diffuse disease,
lesion). The loss is
$\mathcal{L}=\sum_s w_s\,\mathcal{L}^s_{\mathrm{cls}}+\mathcal{L}_{\mathrm{mask}}$,
where $\mathcal{L}^s_{\mathrm{cls}}$ is the cross-entropy of head $h_s$. The
task weights $w_s$ are 1 for lesion diagnosis and 0.5 for early suspicion and
lesion detection.

\noindent\textbf{Mask loss.}
$\mathcal{L}_{\mathrm{mask}}$ compares the four predicted maps with their
masks (binary cross-entropy and soft Dice) and the five soft regions with
their true regions (soft Dice). A scan with a lesion counts all five
regions; a lesion-free scan counts the organ tissue only, and its lesion map
is trained to be empty; a scan without masks, or with a failed segmentation,
has no mask terms and is trained by the diagnosis loss only. Masks enter
only this loss.

\noindent\textbf{Training and inference.}
The network is trained from scratch for 36 epochs of 400 steps, with batch
size 16, half of each batch containing a lesion. It uses AdamW with a weight
decay of 0.05, a one-cycle schedule with peak learning rate $10^{-3}$, and an
exponential moving average of the weights with a decay of 0.999. The first 10
epochs train $\mathcal{L}_{\mathrm{mask}}$ only, so the regions are learned
before the heads read them. Each head uses the epoch with the best AUC on
15\% of the training patients held out for validation. Augmentation:
random affine transforms, attenuation scaling, shifting, and noise. Training uses bfloat16 and takes 4--4.5 hours per organ and seed on
one AMD MI250X GCD. At inference, the network reads only the CT
crop, with the moving-average weights; the predictions of the three seeds
are averaged (Algorithm~\ref{alg:network}).

\noindent\looseness=-1 \textbf{Region supervision.}
We tested the network without region supervision on the UCSF test set,
Merlin, and CancerVerse: its heads read only the global mean of $H$, and
$\mathcal{L}_{\mathrm{mask}}$ keeps the four predicted maps but drops the soft
Dice on the five regions. On the same patients (mean AUC as in
Tab.~\ref{tab:network}, 3 seeds), it is lower on every test set:
88.76 vs.\ 89.88 (UCSF pancreas), 87.68 vs.\ 92.90 (UCSF liver),
89.56 vs.\ 91.32 (Merlin pancreas), 86.71 vs.\ 92.28 (Merlin liver),
84.37 vs.\ 88.19 (CancerVerse pancreas), and 86.09 vs.\ 91.80 (CancerVerse
liver\chg{; see also Appendix~\ref{sec:appendix-ablation}}). The largest external drops are on focal liver lesions: cyst in the lesion head ($-21.4$ Merlin, $-14.7$ CancerVerse) and the focal class of lesion detection ($-16.7$, $-14.4$).\par

%% file: sections/B2-signquest-process.tex
\newcommand{\pcst}[1]{\textcolor{BurntOrange}{\texttt{#1}}}
\newcommand{\pcsec}[1]{\textcolor{cvprblue}{\textbf{#1}}}
\newcommand{\pcFx}{\mathcal{F}_s}
\makeatletter\providecommand{\pcsubsec}{\protected@edef\@currentlabel{\thesubsection}}\makeatother
\SetKwFor{Parallel}{parallel}{do}{end parallel}
\SetKwInOut{Input}{Inputs}
\SetKwInOut{Output}{Outputs}
\DontPrintSemicolon

Sec.~\rev{\ref{sec:method-agents}} and Fig.~\ref{fig:overview} describe the agents.
Tab.~\ref{tab:agents} gives an example, and Algorithm~\ref{alg:pipeline} the
full procedure.\phantomsection\pcsubsec\label{sec:appendix-pipeline}\label{sec:appendix-overview}\label{sec:appendix-agents}

\smallskip\noindent\textbf{Checks.}
A formula is scored only after three checks.
\begin{itemize}
\item \emph{Formula and sign.} A reviewer checks that the formula measures the
sign. If it does not, Agent~B repairs the formula once; if it still does
not, the formula is dropped.
\item \emph{Formula text.} The Code Agent checks that the text has only one
reading. A formula with two possible readings returns to Agent~B; the Code
Agent may not change it.
\item \emph{Code.} The Verifier checks that the code returns the correct values
on at least two small 3D inputs, one regular case and one boundary case,
and two independent implementations must agree on 2\% of $\mathcal{T}_s$ (R3);
if they do not, a third is written, and the formula is rejected if no pair agrees.
Code that fails is not used.
\end{itemize}

\smallskip\noindent\textbf{Reflection.}
Code errors return to the Code Agent and wrong tests to the Verifier, which
recomputes them without the code. Formulas that are ambiguous, lack a value
on many scans, or have a low $r_F$ return to Agent~B; if $r_F$ stays low,
Agent~A proposes another sign. Every new version passes through the checks again.

\smallskip\noindent\textbf{Scoring.}\phantomsection\pcsubsec\label{sec:appendix-scoring}\label{sec:appendix-search-rules}
$r_F$ (Eq.~\ref{eq:discovery}) is the out-of-fold AUC of a single-feature
logistic regression in nested 5-fold cross-validation, with threshold
$\tau=0.65$. The search runs on the discovery subset $\mathcal{T}_s$
(Sec.~\rev{\ref{sec:exp-setup}}); the kept formulas are then computed on all UCSF
training scans. The kept formulas of a task are combined by L2-regularized
logistic regression ($C=1$), whose out-of-fold AUC is $r_{\mathcal{F}_s}$.
The budgets are fixed before the search (Algorithm~\ref{alg:pipeline}):
a formula with $r_F\geq0.80$ is kept; one with $0.65\leq r_F<0.80$ is revised
at most four times, until $r_F$ gains less than 0.01; one with $r_F<0.65$ gets
at most two reflections and is then rejected. A task with
$r_{\mathcal{F}_s}\geq0.80$ stops after the initial search.

\smallskip\noindent\textbf{Missingness.}
Missingness comes from coverage: a formula has no value for a scan when a mask
is missing or the code fails.
$r_F$ uses the scans that have a value. In the combined classifier, a missing value
takes the median of the formula over the training patients of the fold, and at
test time the median of the training set. No test scan is dropped \rev{for a missing value}, and no
missingness indicator is used\rev{; scans on which the formulas were not run are
left out for every method}.

\begin{table}[h]
\centering
\scriptsize
\setlength{\tabcolsep}{4pt}
\renewcommand{\arraystretch}{1.06}
\begin{tabular}{@{}lp{0.70\columnwidth}@{}}
\toprule
Symbol & Meaning \\
\midrule
$s$ & Task: one class versus another, or versus the other lesions of the same organ \\
$\mathcal{T}_s$ & Discovery subset of the training set of $s$: CT scans $x_i$, masks $M_i$, labels $y_{s,i}$ \\
$\bar a$ & Mask availability $\bar a_k$ on $\mathcal{T}_s$ (aggregate fractions; no scans, no labels) \\
$G$, $L$, $D$ & Guidelines, clinical literature, and entries for $s$ in the dictionary built from radiology reports (Appendix~\ref{sec:appendix-evidence}) \\
$c$, $o$ & Sign proposed by Agent~A; one option to measure it, in words \\
$f$, $F$ & Formula written by Agent~B; canonical feature after equivalent formulas are merged \\
$\mathcal{M}$ & Shared memory: evidence, operators $\Omega$, formula patterns, and repairs \\
$p_F^{(1)},p_F^{(2)}$ & Two independent implementations of $F$ by separate Code Agent sessions \\
$q_F$ & Verifier tests with analytical values, derived from the formula text only \\
$z_{iF}$ & Value $p_F(x_i,M_i)$; $\varnothing$ when a required mask is absent \\
$\kappa_F$ & Coverage: fraction of $\mathcal{T}_s$ on which $F$ has a value (R2) \\
$r_F$ & Out-of-fold single-feature AUC of $F$ (Eq.~\ref{eq:discovery}; R4) \\
$\mathcal{F}_s$, $r_{\mathcal{F}_s}$ & Kept features of $s$; out-of-fold AUC of all of them in one linear classifier \\
\bottomrule
\end{tabular}
\caption{\textbf{Symbols of Algorithm~\ref{alg:pipeline}.}}
\label{tab:pipeline-notation}
\end{table}

\begin{algorithm*}[!t]
\footnotesize
\caption{\emph{SignQUEST} for one task $s$ (Fig.~\ref{fig:overview}).}\label{alg:pipeline}
\Input{Task $s$; discovery subset $\mathcal{T}_s$; mask availability $\bar a$; evidence $G$, $L$, $D$; shared memory $\mathcal{M}$}
\Output{Kept features $\mathcal{F}_s$ with sign, formula, code, level, values, $\kappa_F$ and $r_F$; combined AUC $r_{\mathcal{F}_s}$}
\pcsec{1. Agent A: signs and options}\tcp*{no scans, no labels}
\textbf{Round 1:} $\{(c,\{o\})\}\leftarrow\mathrm{A}(s,\ G,\ L,\ D,\ \bar a)$ \tcp*{known signs, levels N0--N2}
\textbf{Round 2:} add $\{(c,\{o\})\}\leftarrow\mathrm{A}(s,\ \bar a,\ \text{known signs},\ \Omega\subset\mathcal{M})$ \tcp*{relations absent from $G,L,D$: N3 candidates}
keep a sign only if a critic accepts its reasoning and its level \tcp*{once per round}
\pcsec{2. Agent B: formulas (R1)}\;
\ForEach{option $o$}{
  $\{f\}\leftarrow\mathrm{B}(o,\ \Omega,\ \mathrm{retrieve}(\mathcal{M}))$ \tcp*{several independent generations, over CT and masks}
  review each $f$: does it measure $c$ from available masks? counterexample check \tcp*{fresh context}
  \lIf{invalid}{repair $f$ once, else prune it}
}
merge equivalent formulas into canonical features $F$\;
\pcsec{3. Code Agents and Verifier (R3)}\tcp*{no labels}
\ForEach{$F$}{
  \Parallel{}{
    $p_F^{(1)}\leftarrow\mathrm{CodeAgent}_1(F)$;\quad $p_F^{(2)}\leftarrow\mathrm{CodeAgent}_2(F)$ \tcp*{formula text only; neither sees the other}
    $q_F\leftarrow\mathrm{Verifier}(F)$ \tcp*{analytical values on synthetic 3D inputs; never sees the code}
  }
  \uIf{an implementation fails $q_F$}{
    Verifier rechecks the failing tests from the formula alone\;
    tests wrong $\rightarrow$ fix tests; code wrong $\rightarrow$ Code Agent fixes it; formula ambiguous $\rightarrow$ B revises $F$\;
  }
  run $p_F^{(1)}$, $p_F^{(2)}$ on 2\% of $\mathcal{T}_s$ \tcp*{label-free}
  \lIf{they disagree beyond tolerance}{$p_F^{(3)}\leftarrow\mathrm{CodeAgent}_3(F)$; reject $F$ if no pair agrees}
}
\pcsec{4. Coverage (R2)}\;
\lForEach{verified $F$, scan $i\in\mathcal{T}_s$}{$z_{iF}\leftarrow p_F(x_i,M_i)$}
$\kappa_F\leftarrow|\{i:z_{iF}\neq\varnothing\}|/|\mathcal{T}_s|$; score $F$ only if $\kappa_F\geq0.8$\;
\pcsec{5. Scoring (R4)}\tcp*{labels enter here}
$r_F\leftarrow$ out-of-fold AUC of a single-feature logistic regression on $\{(z_{iF},y_{s,i})\}$ \tcp*{Eq.~\ref{eq:discovery}; either direction}
\uIf{$r_F\geq0.80$}{keep $F$\;}
\uElseIf{$0.65\leq r_F<0.80$}{revise $F$ through reflection, up to 4 times, until $r_F$ gains $<0.01$; keep its best version\;}
\Else{reflect up to 2 times; reject $F$ if still $r_F<0.65$\;}
\pcsec{6. Reflection}\tcp*{agents see only $\kappa_F$ and $r_F$}
\ForEach{$F$ sent back}{
  code failure $\rightarrow$ Code Agent fixes the bug; formula problem or low $r_F$ $\rightarrow$ B revises $F$; sign without support $\rightarrow$ A proposes a new sign\;
  rerun steps 3--5 for the new version\;
}
add the operators, formula patterns, and repairs of this task to $\mathcal{M}$\;
\pcsec{7. Task stop}\;
$r_{\mathcal{F}_s}\leftarrow$ out-of-fold AUC of all kept features in one linear classifier\;
\lIf{$r_{\mathcal{F}_s}\geq0.80$}{stop after the initial search}
\lElse{run feedback rounds (steps 1--6 for new signs and revised formulas) until $r_{\mathcal{F}_s}$ converges}
\Return{$\mathcal{F}_s$, $r_{\mathcal{F}_s}$}
\end{algorithm*}

%% file: sections/B-network-algorithm.tex
\begin{algorithm}[H]
\footnotesize
\caption{The region-guided network (Sec.~\ref{sec:method-network}, Fig.~\ref{fig:network}). HU: Hounsfield units.}\label{alg:network}
\Input{CT crop $x$ ($144\times144\times72$, three HU windows); in training also masks $M$, labels $\{y_s\}$, task weights $\{w_s\}$}
\Output{Predictions $\{\hat y_s\}$ for all tasks $s$ of the organ}
\SetKwProg{Fn}{Procedure}{}{end}
\Fn{\textsc{Forward}$(x)$}{
\pcsec{A. U-Net}\;
$e_0,\dots,e_4\leftarrow$ 3D ResNet-18 encoder$(x)$; $d\leftarrow$ decoder$(e_4;\,e_3,\dots,e_0)$ \tcp*{$d$ at $1/2$ resolution, 32 channels}
$\chi\leftarrow\mathrm{Conv}_{1\times1}(d)$ \tcp*{4 role logits: lesion, organ, 2 duct/vessel}
\pcsec{B. Soft regions (where to look)}\;
$\hat M_{\mathrm{les}},\hat M_{\mathrm{org}}\leftarrow\sigma(\mathrm{up}(\chi_{\mathrm{les}})),\ \sigma(\mathrm{up}(\chi_{\mathrm{org}}))$ \tcp*{upsampled to the crop}
$\hat M^{-}_{\mathrm{les}},\hat M^{+}_{\mathrm{les}}\leftarrow\min$-, $\max$-pool$_{7\times7\times3}(\hat M_{\mathrm{les}})$ \tcp*{soft erosion, dilation ($\approx5$\,mm)}
$\{\hat R_k\}_{k=1}^{5}\leftarrow$ Tab.~\ref{tab:regions} (soft maps), averaged to $1/2$ \tcp*{lesion, core, rim, shell, organ tissue}
\pcsec{C. Hypercolumn (what is there)}\;
$H\leftarrow[\phi_{e_0}(e_0),\dots,\phi_{e_4}(e_4),\phi_d(d)]$ \tcp*{$\phi$: $1\times1$ conv + BN + ReLU; $32{+}32{+}32{+}128{+}256{+}32=512$}
\pcsec{D. Region attention pooling}\;
\For{$k=1,\dots,5$}{
$a_k(v)\leftarrow\hat R_k(v)/\sum_{v'}\hat R_k(v')$;\quad $z_k\leftarrow\sum_v a_k(v)\,H(v)$ \tcp*{Sec.~\ref{sec:method-network}; each level of $H$ at its own scale}
}
$z_{\mathbf 1}\leftarrow\mathrm{mean}_v\,H(v)$ \tcp*{global mean of $H$}
\pcsec{E. Heads}\;
$u\leftarrow[\,g(z_1),\dots,g(z_5),g(z_{\mathbf 1})\,]$ \tcp*{$g$: shared Linear$(512,128)$ + LayerNorm; $u\in\mathbb{R}^{768}$}
\lForEach{task $s$}{$\hat y_s\leftarrow h_s(u)$ \tcp*[f]{linear; binary, one-vs-rest, or 3-class detection}}
\Return{$\{\hat y_s\}$, $\chi$, $\{\hat R_k\}$}
}
\Fn{\textsc{Train}}{
\For{epoch $=0,\dots,35$}{
\For{400 steps}{
sample a batch of 16 scans, half with a lesion; augment\;
$\{\hat y_s\},\chi,\{\hat R_k\}\leftarrow$ \textsc{Forward}$(x)$; $\{R_k\}\leftarrow$ Tab.~\ref{tab:regions} on $M$ \tcp*{true regions}
$\mathcal{L}_{\mathrm{mask}}\leftarrow$ binary cross-entropy + soft Dice$(\sigma(\chi),M)$ + soft Dice$(\{\hat R_k\},\{R_k\})$ \tcp*{known masks only}
$\mathcal{L}\leftarrow\mathcal{L}_{\mathrm{mask}}$; \lIf{epoch $\ge 10$}{$\mathcal{L}\leftarrow\mathcal{L}+\sum_s w_s\,\mathcal{L}^s_{\mathrm{cls}}(\hat y_s,y_s)$}
AdamW step on $\mathcal{L}$; update the exponential moving average (EMA) of the weights\;
}
\lIf{epoch $\ge 10$}{keep, per head $h_s$, the epoch with the best validation AUC}
}
}
\pcsec{Inference}: $\{\hat y_s\}\leftarrow$ \textsc{Forward}$(x)$ with the EMA weights, averaged over 3 seeds; no mask is used\;
\end{algorithm}

\input{sections/B0-application}

\subsection{Ablation of region pooling and supervision}
\label{sec:appendix-ablation}
\begin{figure}[t]
\raggedright
\includegraphics[width=0.5\textwidth]{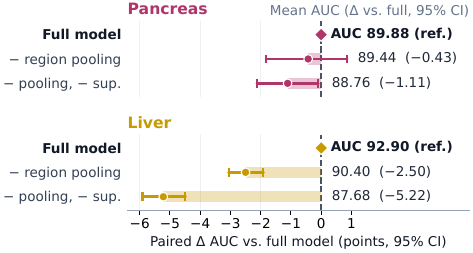}
\caption{\textbf{Both region pooling and supervision matter, most on liver.}
Paired bootstrap $\Delta$ AUC and 95\% CIs on UCSF (3 seeds).}
\label{fig:ablation}
\end{figure}

Both parts matter, about five times more on liver (Fig.~\ref{fig:ablation}; paired patient bootstrap): removing pooling ($z_k$) drops liver AUC by $-2.50$ (95\% CI $[-3.06, -1.91]$; pancreas $-0.43$), and removing both pooling and supervision drops it by \emph{$-5.22$} ($[-5.91, -4.49]$; pancreas $-1.11$, $[-2.12, -0.10]$).

%% file: sections/B0-application.tex
\subsection{Application: Formula-guided CT network}
\label{sec:method-network}

The formulas also show where to look: many compare the same few regions, parts of the lesion against the surrounding organ tissue (Appendix~\ref{sec:appendix-structures}).
We build these regions into a \emph{Region-Guided Spatial Attention Network}, which learns them from masks during training and reads only the CT scan at inference (Fig.~\ref{fig:network} and Algorithm~\ref{alg:network}, Appendix~\ref{sec:appendix-network}).

\begin{table}[t]
\centering
\scriptsize
\setlength{\tabcolsep}{0pt}
\renewcommand{\arraystretch}{1.08}
\begin{tabular*}{\columnwidth}{@{\extracolsep{\fill}}lll@{}}
\toprule
Region & True region (masks) & Soft map (network) \\
\midrule
Lesion & $R_{\mathrm{les}}=M_{\mathrm{les}}$ & $\hat R_{\mathrm{les}}=\hat M_{\mathrm{les}}$ \\
Core & $R_{\mathrm{core}}=M_{\mathrm{les}}^-$ & $\hat R_{\mathrm{core}}=\hat M_{\mathrm{les}}^{-}$ \\
Rim & $R_{\mathrm{rim}}=M_{\mathrm{les}}\setminus M_{\mathrm{les}}^-$ & $\hat R_{\mathrm{rim}}=[\hat M_{\mathrm{les}}-\hat M_{\mathrm{les}}^{-}]_{+}$ \\
Shell & $R_{\mathrm{shell}}=M_{\mathrm{les}}^+\setminus M_{\mathrm{les}}$ & $\hat R_{\mathrm{shell}}=[\hat M_{\mathrm{les}}^{+}-\hat M_{\mathrm{les}}]_{+}$ \\
Organ tissue & $O=M_{\mathrm{org}}\setminus M_{\mathrm{les}}^+$ & $\hat O=\hat M_{\mathrm{org}}\odot(1-\hat M_{\mathrm{les}}^{+})$ \\
\bottomrule
\end{tabular*}
\caption{\textbf{Five regions that recur in the discovered formulas.}
Erosion ($^-$) and dilation ($^+$) use $\approx$5\,mm margins ($O=M_{\mathrm{org}}$ when lesion-free; $[x]_+=\max(x,0)$, $\odot$: element-wise product).}
\label{tab:regions}
\end{table}

\smallskip\noindent\textbf{Five shared regions and spatial attention.}\phantomsection\label{sec:method-regions}
Eroding ($M_{\mathrm{les}}^-$) and dilating ($M_{\mathrm{les}}^+$) the lesion mask by $\approx$5\,mm defines five regions shared by all tasks of an organ: lesion, core, rim, perilesional shell, and remaining organ tissue (Tab.~\ref{tab:regions}).
A 3D U-Net~\citep{ronneberger2015unet,cicek2016unet3d} with a 3D ResNet-18 encoder trained from scratch predicts soft lesion and organ maps ($\hat M_{\mathrm{les}},\hat M_{\mathrm{org}}$); differentiable 3D min-/max-pooling derives the five soft regions $\hat R_k$.
Normalizing each map forms spatial attention $a_k(v)=\hat R_k(v)/\sum_{v'}\hat R_k(v')$ pooling multi-scale hypercolumn features $H$ into region vectors $z_k=\sum_v a_k(v)H(v)$.
Unlike unconstrained attention~\citep{ilse2018attention}, each $z_k$ is supervised to describe a named region of the formulas.
Each task head $h_s$ reads the five projected $z_k$ plus global mean $H$ to learn cross-region contrasts; total loss sums classification cross-entropy with mask binary cross-entropy and soft Dice on masks and regions (ablated in Sec.~\rev{\ref{sec:appendix-ablation}}).

\smallskip\noindent\textbf{Lesion detection tasks.}
Besides the 13 discovery tasks of Tab.~\ref{tab:tasks}, the network is trained on four lesion-detection tasks (lesion vs.\ healthy and lesion vs.\ diffuse disease, in each organ); the discovery agents do not run on them.
\begin{table}[t]
\centering
\scriptsize
\setlength{\tabcolsep}{2.5pt}
\renewcommand{\arraystretch}{0.96}
\begin{tabular*}{\columnwidth}{@{\extracolsep{\fill}}llrrrr@{}}
\toprule
 & & \multicolumn{2}{c}{Internal (UCSF)} & Merlin & CancerVerse \\
\cmidrule(lr){3-4}\cmidrule(lr){5-5}\cmidrule(l){6-6}
Organ & Task & Train & Test & Test & Test \\
\midrule
\multicolumn{6}{@{}l}{\emph{Lesion detection (4 network tasks)}} \\
\multirow{2}{*}{Pancreas} & Lesion vs.\ healthy & 5{,}254 & 1{,}662 & 6{,}716 & 225 \\
 & Lesion vs.\ diffuse disease & 4{,}526 & 1{,}436 & 1{,}673 & 221 \\
\cmidrule(l){1-6}
\multirow{2}{*}{Liver} & Lesion vs.\ healthy & 8{,}886 & 2{,}893 & 10{,}285 & 952 \\
 & Lesion vs.\ diffuse disease & 7{,}921 & 2{,}580 & 5{,}311 & 920 \\
\bottomrule
\end{tabular*}
\caption{\textbf{Lesion-detection tasks of the network application.} Patients per cohort.}
\label{tab:tasks-detection}
\end{table}

\smallskip\noindent\textbf{Results.}\phantomsection\label{sec:exp-network}
The five regions shared by the formulas (Tab.~\ref{tab:regions}) tell a CT-only ResNet-18 where to look: they supervise its features and pool them region by region. Trained from scratch, this network outperforms both scratch and pretrained backbones on all three cohorts (Tab.~\ref{tab:network}): \emph{89.88\%} internal mean AUC on pancreas (+1.82 over VoCo) and \emph{92.90\%} on liver (+4.40 over SuPreM)\chg{; the external gains (pancreas / liver) are +1.98 / +3.77 on Merlin and +3.05 / +3.86 on CancerVerse.}
The gains are on lesions (liver detection \emph{+7.51}, liver diagnosis \emph{+7.11}, pancreatic diagnosis \emph{+3.44}), while pretrained backbones are slightly better on early suspicion ($-0.63$ pancreas, $-0.32$ liver).

\begin{table}[t]
\centering
\scriptsize
\setlength{\tabcolsep}{5.8pt}
\renewcommand{\arraystretch}{1.04}
\newcolumntype{Y}{>{\centering\arraybackslash}p{3.0em}}
\newcolumntype{M}{>{\columncolor{gray!8}\centering\arraybackslash}p{3.0em}}
\begin{tabular}{@{}l MYYY MYYY YY YY@{}}
\toprule
 & \multicolumn{8}{c}{Internal test set (UCSF)} & \multicolumn{2}{c}{Merlin (external)} & \multicolumn{2}{c}{CancerVerse (external)} \\
\cmidrule(lr){2-9}\cmidrule(lr){10-11}\cmidrule(l){12-13}
 & \multicolumn{4}{c}{Pancreas} & \multicolumn{4}{c}{Liver} & \multicolumn{1}{c}{\multirow{2}{*}{Panc.}} & \multicolumn{1}{c}{\multirow{2}{*}{Liver}} & \multicolumn{1}{c}{\multirow{2}{*}{Panc.}} & \multicolumn{1}{c}{\multirow{2}{*}{Liver}} \\
\cmidrule(lr){2-5}\cmidrule(lr){6-9}
Method & \multicolumn{1}{c}{Mean} & Early & Detect. & Diagn. & \multicolumn{1}{c}{Mean} & Early & Detect. & Diagn. & & & & \\
\midrule
\multicolumn{13}{@{}l}{\textit{Trained from scratch (CT only at inference)}} \\
\quad ResNet-18~\citep{he2016resnet} & 85.40 & 89.44 & 80.33 & 85.24 & 86.19 & 94.72 & 81.19 & 81.02 & 84.92 & 85.97 & 77.49 & 83.85 \\
\quad ResEnc~\citep{isensee2024nnunetrevisited} & 79.83 & 86.39 & 73.60 & 78.57 & 84.02 & 93.21 & 76.76 & 79.26 & 80.55 & 84.80 & 71.87 & 82.94 \\
\addlinespace[1pt]
\multicolumn{13}{@{}l}{\textit{Pretrained on large CT collections, fine-tuned}} \\
\quad SuPreM~\rev{\citep{li2024well,li2024abdomenatlas}} & 87.71 & 91.60 & 83.70 & 87.11 & 88.50 & \textbf{95.39} & 85.11 & 84.04 & 86.86 & 88.51 & 84.56 & 87.77 \\
\quad VoCo~\citep{wu2026vocov2} & 88.06 & \textbf{91.96} & 82.12 & 88.43 & 87.51 & 95.27 & 83.59 & 82.53 & 89.34 & 87.58 & 85.14 & 87.94 \\
\midrule
\rowcolor{cvprblue!14}\textbf{Ours}: region-guided network & \cellcolor{cvprblue!20}\textbf{89.88} & 91.33 & \textbf{83.94} & \textbf{91.87} & \cellcolor{cvprblue!20}\textbf{92.90} & 95.07 & \textbf{92.62} & \textbf{91.15} & \textbf{91.32} & \textbf{92.28} & \textbf{88.19} & \textbf{91.80} \\
\quad \textit{$\Delta$ vs.\ best baseline} & \textcolor{gaincol}{\textbf{+1.82}} & \textcolor{losscol}{$-$0.63} & \textcolor{gaincol}{+0.24} & \textcolor{gaincol}{\textbf{+3.44}} & \textcolor{gaincol}{\textbf{+4.40}} & \textcolor{losscol}{$-$0.32} & \textcolor{gaincol}{\textbf{+7.51}} & \textcolor{gaincol}{\textbf{+7.11}} & \textcolor{gaincol}{\textbf{+1.98}} & \textcolor{gaincol}{\textbf{+3.77}} & \textcolor{gaincol}{\textbf{+3.05}} & \textcolor{gaincol}{\textbf{+3.86}} \\
\bottomrule
\end{tabular}
\caption{\textbf{Our region-guided network, trained from scratch, outperforms CT-only networks in mean AUC, including pretrained ones.}
Mean AUC (\%) of 3 seeds across available tasks (Tab.~\ref{tab:tasks}; external pancreas: 7 Merlin, 4 CV). Shaded: internal mean; bold: best.}
\label{tab:network}
\end{table}

%% file: sections/C-results.tex
\section{Per-task results}
\label{sec:appendix-results}
Sec.~\ref{sec:appendix-results-all} gives the AUC of every task with all discovered formulas. Sec.~\ref{sec:appendix-redundancy} repeats the pancreas and liver evaluation after removing redundant formulas, and Sec.~\ref{sec:appendix-levels-dedup} gives the discovery levels and signs of the remaining formulas. Sec.~\ref{sec:appendix-pancreatitis} compares chronic pancreatitis with healthy, Sec.~\ref{sec:appendix-reports} our features with the radiology reports, \rev{Sec.~\ref{sec:appendix-formula-contrib} shows what the first formulas of each task give,} and Sec.~\ref{sec:appendix-ovr} gives the results of the multiclass tasks.

\noindent\textbf{What the AUC of a formula means.} The AUC of a discovered formula measures how well its values separate the classes of a task on the scans. It is a statistical association between the formula and the disease, not a causal relation in the medical sense. These associations need to be checked with physicians before they become knowledge that radiologists use when they read images.

\subsection{All discovered formulas}
\label{sec:appendix-results-all}
\begin{figure*}[!b]
\centering
\includegraphics[width=0.9\textwidth]{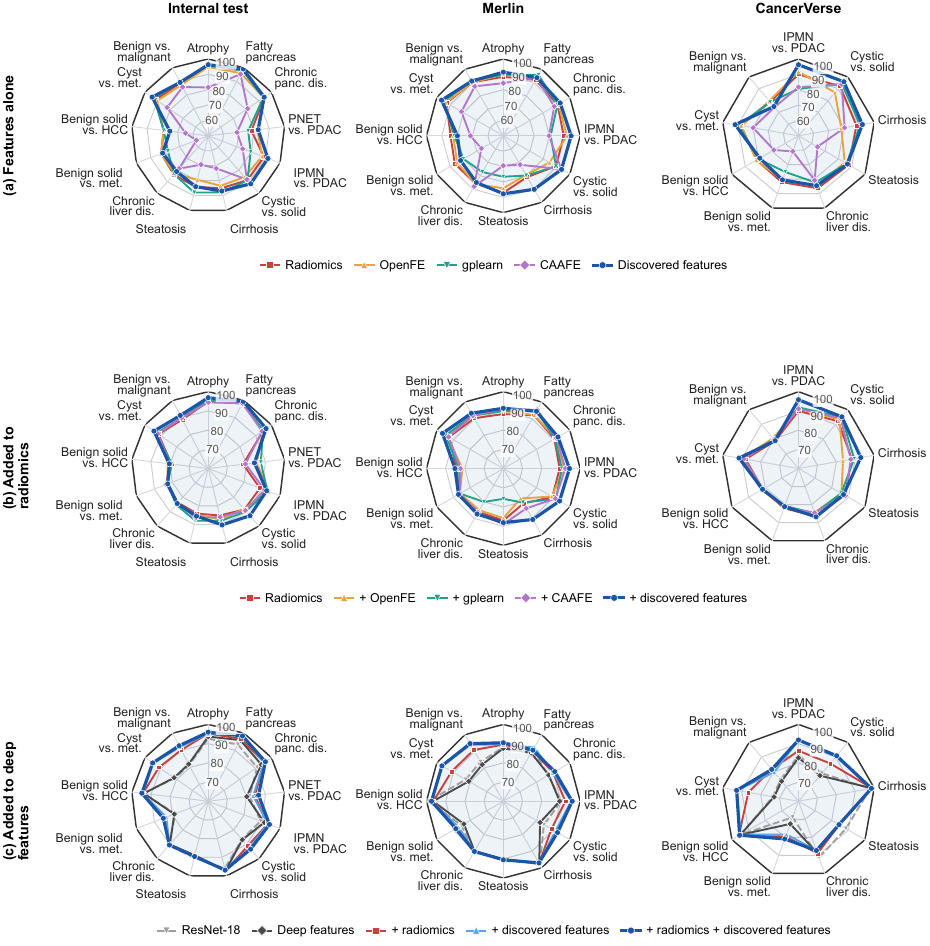}
\caption{\textbf{Per-task results: all methods.} The per-task results for the methods and cohorts whose means are in Tab.~\ref{tab:discovery}; values from the completed runs. AUC (\%) on the internal test set, Merlin, and CancerVerse. (a) Features alone: radiomics of the lesion (of the organ for diffuse diseases), the features OpenFE, gplearn, and CAAFE construct from them, and the discovered features. (b) Each added to radiomics. (c) The CT-only ResNet-18, and its deep features alone and with radiomics, discovered features, or both. All features are combined by logistic regression (Appendix~\ref{sec:appendix-baselines}). Chronic liver disease (Int., Mer.): three-class models with discovered features, scored by $1-p(\text{healthy})$. Early suspicion: venous-phase scans, except for ResNet-18. Axis center: 50 in (a), 60 in (b, c); missing results are not drawn. HCC: hepatocellular carcinoma; met.: metastasis; PDAC: pancreatic ductal adenocarcinoma; PNET: pancreatic neuroendocrine tumor; IPMN: intraductal papillary mucinous neoplasm.}
\label{fig:pertask-radar}
\end{figure*}

Fig.~\ref{fig:pertask-radar} plots the AUC of every method on every task.

\begin{table*}[!t]
\centering
\scriptsize
\setlength{\tabcolsep}{5.45pt}
\renewcommand{\arraystretch}{1.04}
\begin{tabular}{@{}l ccccc cccccc >{\columncolor{gray!8}}c>{\columncolor{gray!8}}c>{\columncolor{gray!8}}c@{}}
\toprule
 & \multicolumn{5}{c}{Early suspicion} & \multicolumn{6}{c}{Lesion diagnosis} & \multicolumn{3}{c}{\multirow{2}{*}{\textbf{All tasks}}} \\
\cmidrule(lr){2-6}\cmidrule(lr){7-12}
 & \multicolumn{2}{c}{Pancreas} & \multicolumn{3}{c}{Liver} & \multicolumn{3}{c}{Pancreas} & \multicolumn{3}{c}{Liver} & \multicolumn{3}{c}{} \\
\cmidrule(lr){2-3}\cmidrule(lr){4-6}\cmidrule(lr){7-9}\cmidrule(lr){10-12}\cmidrule(l){13-15}
Method & Int. & Mer. & Int. & Mer. & CV & Int. & Mer. & CV & Int. & Mer. & CV & \multicolumn{1}{c}{Int.} & \multicolumn{1}{c}{Mer.} & \multicolumn{1}{c}{CV} \\
\midrule
\quad Radiomics & 95.98 & 90.37 & 84.36 & 84.68 & \rev{\textbf{87.45}} & 85.18 & 89.37 & 91.06 & 85.58 & 88.42 & 82.58 & 87.61 & 88.13 & 86.08 \\
\quad Radiomics + OpenFE & \rev{\textbf{96.37}} & 91.24 & 85.56 & 82.95 & 84.59 & 89.11 & 90.35 & 92.14 & \rev{\textbf{86.48}} & 88.19 & \rev{\textbf{83.57}} & 89.15 & 88.00 & 85.81 \\
\quad Radiomics + gplearn & 96.30 & 91.86 & \rev{\textbf{87.05}} & 78.76 & 86.68 & \rev{\textbf{90.07}} & 91.04 & \rev{\textbf{93.42}} & 86.03 & \rev{\textbf{88.95}} & 83.21 & \rev{\textbf{89.57}} & 87.48 & \rev{\textbf{86.64}} \\
\quad Radiomics + CAAFE & 95.63 & \rev{\textbf{92.70}} & 85.52 & \rev{\textbf{86.47}} & 86.80 & 86.70 & \rev{\textbf{91.78}} & 92.61 & 86.27 & 88.28 & 82.83 & 88.36 & \rev{\textbf{89.51}} & 86.33 \\
\bottomrule
\end{tabular}
\caption{\textbf{Feature construction combined with radiomics.} The rows omitted from Tab.~\ref{tab:discovery}: the columns built by OpenFE, gplearn, and CAAFE added to the 32 radiomic features. Mean AUC (\%) as in Tab.~\ref{tab:discovery}.}
\label{tab:construction-radiomics}
\end{table*}

\subsection{Redundancy among the discovered formulas}
\label{sec:appendix-redundancy}
Some formulas of a task are near-duplicates: they share a descriptor and differ only in details. Removing them hardly changes the results.
Within each task and descriptor, we keep the formula with the highest training AUC and remove any other whose absolute Spearman correlation with it on the training scans is at least 0.95 (0.9 and 0.8 as checks), then repeat the evaluation of Fig.~\ref{fig:pertask-radar} unchanged.
We fixed the thresholds and the criterion, a change of the mean AUC of at most 1 point, before the evaluation.
This leaves 89 of 103 pancreas and 133 of 158 liver task entries (an entry is one formula in one task; 74 and 97 distinct formulas); the mean AUC changes by at most 0.4 points (0.6 at any threshold; Tabs.~\ref{tab:redundancy-pancreas} and~\ref{tab:redundancy-liver}), and no single task by more than 1.5 points at 0.95.

\begin{table*}[h]
\centering
\scriptsize
\setlength{\tabcolsep}{0pt}
\begin{tabular*}{\textwidth}{@{\extracolsep{\fill}}lccccccccc@{}}
\toprule
 & & & \multicolumn{3}{c}{Mean AUC} & \multicolumn{3}{c}{$\Delta$ [95\% CI]} \\
\cmidrule{4-6}\cmidrule{7-9}
Method & $t$ & Entries & Int. & Mer. & CV & Int. & Mer. & CV \\
\midrule
Discovered features & all & 103 & 92.6 & 93.1 & 96.1 & -- & -- & -- \\
  & 0.95 & 89 & 92.4 & 93.2 & 96.1 & $-$0.18 [$-$0.37, $-$0.04] & +0.09 [+0.06, +0.12] & 0.00 [$-$0.03, +0.04] \\
  & 0.9 & 88 & 92.4 & 93.2 & 96.1 & $-$0.18 [$-$0.38, $-$0.02] & +0.04 [$-$0.10, +0.18] & $-$0.01 [$-$0.06, +0.03] \\
  & 0.8 & 87 & 92.4 & 93.3 & 96.0 & $-$0.17 [$-$0.39, 0.00] & +0.17 [$-$0.10, +0.42] & $-$0.12 [$-$0.23, $-$0.01] \\
\midrule
Radiomics + discovered & all & 103 & 93.8 & 93.4 & 95.5 & -- & -- & -- \\
  & 0.95 & 89 & 93.7 & 93.4 & 95.4 & $-$0.02 [$-$0.07, +0.02] & +0.07 [+0.02, +0.11] & $-$0.03 [$-$0.07, +0.02] \\
  & 0.9 & 88 & 93.8 & 93.3 & 94.9 & +0.03 [$-$0.06, +0.12] & $-$0.06 [$-$0.23, +0.12] & $-$0.52 [$-$0.73, $-$0.30] \\
  & 0.8 & 87 & 93.8 & 93.3 & 94.9 & +0.03 [$-$0.06, +0.13] & $-$0.07 [$-$0.24, +0.12] & $-$0.57 [$-$0.79, $-$0.35] \\
\midrule
Deep + discovered & all & 103 & 93.1 & 91.6 & 91.0 & -- & -- & -- \\
  & 0.95 & 89 & 93.1 & 91.5 & 91.1 & +0.07 [$-$0.09, +0.31] & $-$0.13 [$-$0.29, +0.03] & +0.03 [$-$0.37, +0.41] \\
  & 0.9 & 88 & 92.9 & 91.4 & 91.0 & $-$0.12 [$-$0.18, $-$0.03] & $-$0.20 [$-$0.26, $-$0.13] & $-$0.02 [$-$0.06, +0.02] \\
  & 0.8 & 87 & 92.9 & 91.5 & 91.0 & $-$0.13 [$-$0.19, $-$0.04] & $-$0.15 [$-$0.27, $-$0.05] & $-$0.08 [$-$0.13, $-$0.03] \\
\midrule
Deep + radiomics + discovered & all & 103 & 94.1 & 92.1 & 91.4 & -- & -- & -- \\
  & 0.95 & 89 & 94.0 & 92.1 & 91.4 & $-$0.05 [$-$0.09, $-$0.01] & +0.02 [$-$0.02, +0.06] & +0.02 [$-$0.02, +0.06] \\
  & 0.9 & 88 & 94.0 & 92.1 & 91.4 & $-$0.05 [$-$0.10, $-$0.01] & +0.02 [$-$0.02, +0.06] & +0.04 [$-$0.01, +0.08] \\
  & 0.8 & 87 & 94.0 & 92.1 & 91.4 & $-$0.05 [$-$0.10, $-$0.02] & +0.03 [$-$0.02, +0.08] & +0.03 [$-$0.01, +0.08] \\
\bottomrule
\end{tabular*}
\caption{\textbf{Redundancy among the discovered formulas: pancreas.} Mean AUC (\%) over the pancreas tasks of Fig.~\ref{fig:pertask-radar} (six on Int., five on Mer., two on CV), with all discovered formulas (all) and after removing redundant formulas at threshold $t$ (Sec.~\ref{sec:appendix-redundancy}). Entries: number of task entries. $\Delta$: after minus before removal, in AUC points; 95\% CI from a paired patient bootstrap (1000 resamples per task).}
\label{tab:redundancy-pancreas}
\end{table*}

\begin{table*}[h]
\centering
\scriptsize
\setlength{\tabcolsep}{0pt}
\begin{tabular*}{\textwidth}{@{\extracolsep{\fill}}lccccccccc@{}}
\toprule
 & & & \multicolumn{3}{c}{Mean AUC} & \multicolumn{3}{c}{$\Delta$ [95\% CI]} \\
\cmidrule{4-6}\cmidrule{7-9}
Method & $t$ & Entries & Int. & Mer. & CV & Int. & Mer. & CV \\
\midrule
Discovered features & all & 158 & 84.6 & 87.5 & 84.3 & -- & -- & -- \\
  & 0.95 & 133 & 84.3 & 87.3 & 83.8 & $-$0.38 [$-$0.57, $-$0.15] & $-$0.19 [$-$0.34, $-$0.04] & $-$0.41 [$-$0.54, $-$0.27] \\
  & 0.9 & 124 & 84.5 & 87.3 & 84.0 & $-$0.17 [$-$0.34, 0.00] & $-$0.19 [$-$0.33, $-$0.03] & $-$0.29 [$-$0.41, $-$0.14] \\
  & 0.8 & 114 & 84.1 & 87.2 & 83.8 & $-$0.55 [$-$0.81, $-$0.26] & $-$0.29 [$-$0.44, $-$0.10] & $-$0.45 [$-$0.61, $-$0.28] \\
\midrule
Radiomics + discovered & all & 158 & 86.9 & 89.7 & 85.7 & -- & -- & -- \\
  & 0.95 & 133 & 86.9 & 89.7 & 85.3 & $-$0.01 [$-$0.16, +0.13] & $-$0.05 [$-$0.21, +0.10] & $-$0.34 [$-$0.45, $-$0.22] \\
  & 0.9 & 124 & 87.1 & 89.7 & 85.4 & +0.14 [$-$0.01, +0.28] & $-$0.04 [$-$0.19, +0.11] & $-$0.25 [$-$0.37, $-$0.13] \\
  & 0.8 & 114 & 86.9 & 89.8 & 85.5 & +0.02 [$-$0.16, +0.20] & +0.04 [$-$0.12, +0.20] & $-$0.21 [$-$0.35, $-$0.07] \\
\midrule
Deep + discovered & all & 158 & 91.6 & 93.2 & 87.9 & -- & -- & -- \\
  & 0.95 & 133 & 91.6 & 93.2 & 87.9 & +0.01 [$-$0.02, +0.04] & $-$0.03 [$-$0.05, $-$0.01] & $-$0.05 [$-$0.07, $-$0.03] \\
  & 0.9 & 124 & 91.6 & 93.2 & 87.9 & +0.01 [$-$0.02, +0.04] & $-$0.03 [$-$0.05, $-$0.01] & $-$0.04 [$-$0.06, $-$0.01] \\
  & 0.8 & 114 & 91.6 & 93.2 & 87.9 & $-$0.01 [$-$0.04, +0.03] & $-$0.05 [$-$0.08, $-$0.03] & $-$0.05 [$-$0.09, $-$0.02] \\
\midrule
Deep + radiomics + discovered & all & 158 & 92.1 & 93.6 & 88.7 & -- & -- & -- \\
  & 0.95 & 133 & 92.1 & 93.6 & 88.7 & +0.02 [0.00, +0.04] & $-$0.01 [$-$0.03, 0.00] & $-$0.02 [$-$0.04, $-$0.01] \\
  & 0.9 & 124 & 92.1 & 93.6 & 88.7 & +0.03 [+0.01, +0.04] & $-$0.01 [$-$0.03, 0.00] & $-$0.02 [$-$0.04, 0.00] \\
  & 0.8 & 114 & 92.1 & 93.5 & 88.6 & $-$0.01 [$-$0.03, +0.02] & $-$0.04 [$-$0.06, $-$0.03] & $-$0.04 [$-$0.07, $-$0.01] \\
\bottomrule
\end{tabular*}
\caption{\textbf{Redundancy among the discovered formulas: liver.} Mean AUC (\%) over the liver tasks of Fig.~\ref{fig:pertask-radar} (seven on Int., Mer., and CV), with all 158 liver task entries (all) and after removing redundant formulas at threshold $t$ (Sec.~\ref{sec:appendix-redundancy}). Entries: number of task entries. $\Delta$: after minus before removal, in AUC points; 95\% CI from a paired patient bootstrap (1000 resamples per task).}
\label{tab:redundancy-liver}
\end{table*}

\subsection{Discovery levels of the remaining formulas}
\label{sec:appendix-levels-dedup}
\begin{figure*}[h]
\centering
\includegraphics[width=\textwidth]{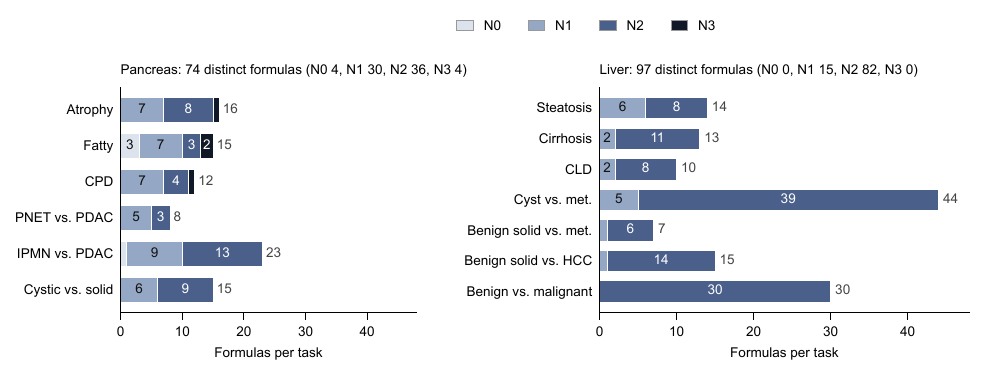}
\caption{\textbf{Discovery levels after removing redundant formulas.} Task entries per level (N0--N3, colors as in Tab.~2 of the main text) for each task, after removing redundant formulas at $t=0.95$ (Sec.~\ref{sec:appendix-redundancy}); the number after each bar is the total of the task.}
\label{fig:n-levels-dedup}
\end{figure*}

\begin{figure*}[h]
\centering
\includegraphics[width=\textwidth]{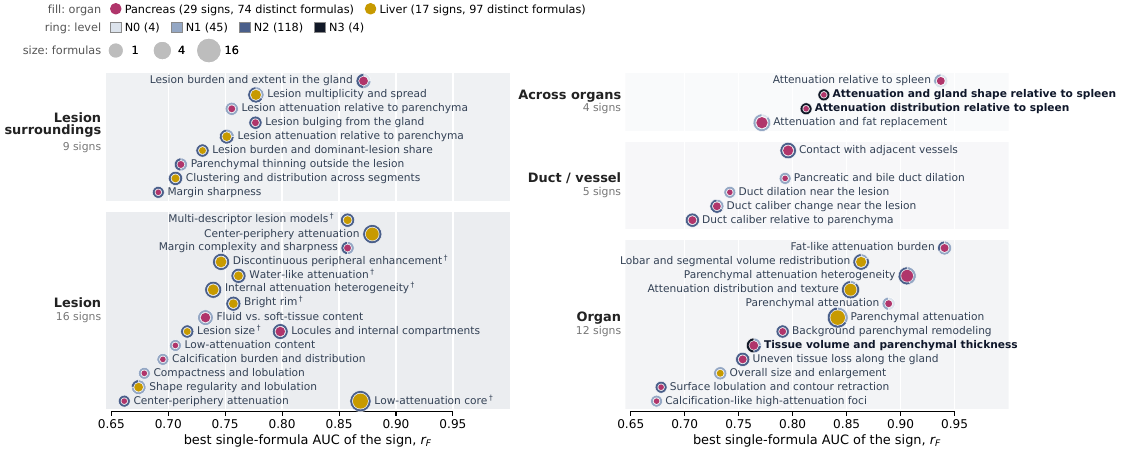}
\caption{\textbf{Signs of the formulas left after removing redundant formulas.} As Fig.~3 of the main text, for the 171 distinct formulas left at $t=0.95$ (Sec.~\ref{sec:appendix-redundancy}). Each circle is a sign placed by its best single-formula training AUC $r_F$ (as in Secs.~\ref{sec:appendix-feature-pancreas} and~\ref{sec:appendix-feature-liver}) and grouped by the structure it is read from. Fill: organ; ring: level shares (N0--N3); area: number of distinct formulas. N3 signs in bold. $^\dagger$From a descriptor family.}
\label{fig:signs-dedup}
\end{figure*}

Fig.~\ref{fig:n-levels-dedup} gives the levels N0--N3 (main text, Tab.~2) of the 171 distinct formulas left at $t=0.95$ (Sec.~\ref{sec:appendix-redundancy}): 4 N0, 45 N1, 118 N2, and 4 N3.
All N0 and N3 formulas are pancreatic; the liver formulas are N1 (15) or N2 (82).
Fig.~\ref{fig:signs-dedup} repeats Fig.~3 of the main text for these entries: 46 signs (29 pancreatic, 17 liver), and the four N3 entries are three signs, all beyond the lesion.

\clearpage
\raggedbottom
\subsection{Chronic pancreatitis against healthy}
\label{sec:appendix-pancreatitis}
\begin{table}[H]
\centering\scriptsize
\setlength{\tabcolsep}{4pt}
\begin{tabular}{@{}lcccc@{}}
\toprule
Cohort & Scans (chronic pancreatitis / healthy) & AUC & Sensitivity & Specificity \\
\midrule
Internal test & 30 / 509 & 93.9 (90.5--96.5) & 76.7 (57.7--90.1) & 91.6 (88.8--93.8) \\
Merlin & \rev{99 / 5{,}787} & 96.2 (94.4--97.7) & 87.9 (79.8--93.6) & 94.1 (93.5--94.7) \\
\bottomrule
\end{tabular}
\caption{\textbf{Chronic pancreatitis against healthy.} AUC, sensitivity, and specificity (\%, 95\% confidence interval in brackets) of a logistic regression on 6 formulas, fitted on the UCSF training scans (83 chronic pancreatitis, \rev{1{,}492} healthy) and frozen for the internal test set and Merlin. Five formulas are new and use the pancreas mask only: skewness, kurtosis, and smoothed maximum of the attenuation, volume of the largest component above 130\,HU, and surface-to-volume ratio; one is labeled as in Tab.~\ref{tab:pancreas-formulas}: PA4.1b. Chronic pancreatitis scans are those of the multiclass tasks (Sec.~\ref{sec:appendix-ovr}) whose report states chronic pancreatitis, calcifications, or stones. The threshold maximizes sensitivity plus specificity on the out-of-fold training scores. CancerVerse has no result, because its labels do not separate chronic pancreatitis.}
\label{tab:pancreatitis}
\end{table}
\begin{table}[H]
\centering\scriptsize
\setlength{\tabcolsep}{2.5pt}
\begin{tabular}{@{}lcccccccc@{}}
\toprule
 & Scans & Radiomics & Features & R+F & DFV & DFV+Rad. & DFV+Feat. & DFV+R+F \\
\midrule
Internal test & 30 / 509 & 94.4 (90.1--97.5) & 92.7 (88.7--96.2) & \rev{\textbf{95.3} (91.6--97.9)} & 87.0 (82.1--91.9) & 92.3 (87.1--96.8) & 90.2 (84.7--95.4) & 90.5 (82.1--96.9) \\
Merlin & \rev{99 / 5{,}787} & \rev{\textbf{96.1} (94.8--97.3)} & \rev{\textbf{96.1} (93.9--97.8)} & 96.0 (94.2--97.7) & 85.0 (81.4--88.1) & 93.1 (91.4--94.6) & 91.7 (89.4--93.5) & 95.0 (93.2--96.4) \\
\bottomrule
\end{tabular}
\caption{\textbf{Chronic pancreatitis against healthy: comparison with radiomics and deep features.} AUC (\%, 95\% confidence interval in brackets) of the seven feature sets of the main text, each with a logistic regression fitted on the UCSF training scans (64 chronic pancreatitis, \rev{1{,}193} healthy) and frozen for the internal test set and Merlin; best per cohort in bold (tie in Merlin). Radiomics: shape and first-order features of the pancreas mask; Features: the 6 formulas of Tab.~\ref{tab:pancreatitis}; R+F: both; DFV: the 768-d deep feature vector of the CT network (ResNet-18 base); DFV+Rad., DFV+Feat., DFV+R+F: DFV joined with the respective set. Both tables use the same internal and Merlin scans; a missing value is filled with the training median; the AUC is over all phases.}
\label{tab:pancreatitis-arms}
\end{table}

\subsection{Our features against radiology reports}
\label{sec:appendix-reports}

Fig.~\ref{fig:rep-heatmap} shows which report findings our features measure and which they do not, and Fig.~\ref{fig:rep-sankey} which report finding each feature corresponds to. Tab.~\ref{tab:rep-gain} lists the weighted AUC of the report findings alone and the gain from adding our features (the same without weights in Tab.~\ref{tab:rep-gain-raw}) for every task and cohort of Fig.~\ref{fig:rep-combined}, with 95\% paired-bootstrap confidence intervals. Adding the features that no report finding corresponds to raises the AUC on 11 of the 12 liver-lesion task--cohort pairs for both classifiers (interval above 0; the exception is benign solid vs HCC in Merlin).

\begin{figure}[H]
\centering
\includegraphics[width=\textwidth]{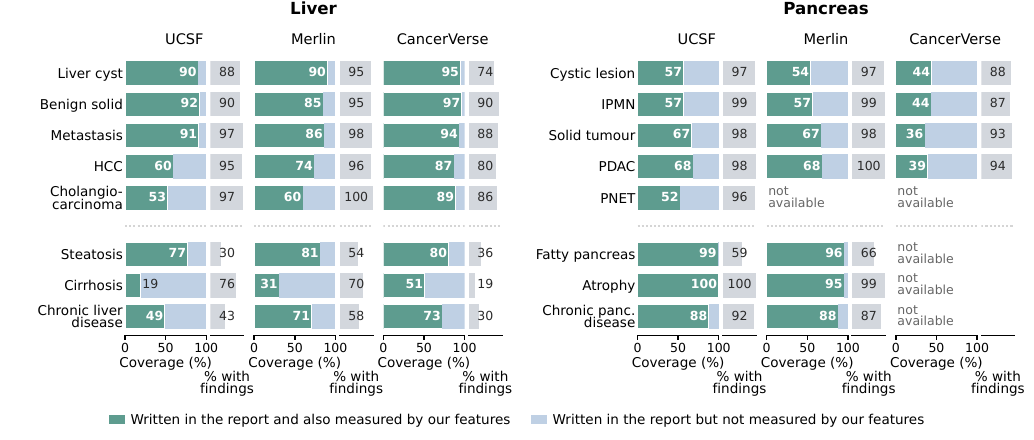}
\caption{\textbf{Coverage of the report findings in radiology reports by our features.} A \emph{report finding} is a descriptive imaging observation stated in a report (for example hypoattenuating lesion, main duct dilated, small / shrunken liver, lesion location); diagnosis names, findings whose value names a diagnosis (for example cystic, fatty, cirrhotic), and ``normal'' are not report findings. For a report $\omega$, let $\Theta_\omega$ be the set of report findings it states and $\Gamma$ the set of report findings read by at least one of our features; $\mathrm{Coverage}(\omega)=|\Theta_\omega\cap\Gamma|\,/\,|\Theta_\omega|$. Each bar is the mean of $\mathrm{Coverage}(\omega)$ over the reports of that disease with $\Theta_\omega\neq\emptyset$. \emph{\% with findings} (narrow column right of each panel): share of the reports of that disease with $\Theta_\omega\neq\emptyset$; the other reports state the diagnosis only. \emph{Written in the report and also measured by our features:} Coverage. \emph{Written in the report but not measured by our features:} $1-$Coverage. \emph{not available:} the cohort has no such group (PNET in Merlin and CancerVerse) or the group is not evaluated (diffuse pancreatic disease in CancerVerse). Healthy groups have no report findings by construction and are not shown.}
\label{fig:rep-coverage}
\end{figure}

\begin{table*}[h]
\centering\small
\caption{\textbf{Weighted AUC of the report findings alone (0/1 and question-answer) and gain from adding our features} (percentage points, 95\% paired-bootstrap CI in brackets). Each test case is weighted by the number of findings its report states (Appendix~\ref{sec:appendix-report-balance}); the weights enter only the AUC, not the models. Each cohort is trained and tested within itself. PNET vs PDAC in Merlin and CancerVerse has too few cases and is omitted.}
\label{tab:rep-gain}
\resizebox{\textwidth}{!}{\begin{tabular}{llrcccrccc}
\toprule
Cohort & Task & 0/1 alone (AUC \%) & $+$ features reports do not write & $+$ features reports write & $+$ all our features & Question-answer alone (AUC \%) & $+$ features reports do not write & $+$ features reports write & $+$ all our features \\
\midrule
UCSF & Benign vs malignant & 66.9 & +20.9 [+19.0, +22.8] & +21.2 [+19.2, +23.2] & +22.2 [+20.2, +24.3] & 76.2 & +12.7 [+11.0, +14.5] & +12.8 [+11.2, +14.4] & +13.6 [+12.0, +15.4] \\
UCSF & Benign solid vs HCC & 85.1 & +4.2 [+1.2, +7.9] & +5.0 [+1.2, +8.7] & +5.1 [+1.4, +8.9] & 86.5 & +2.9 [+0.1, +6.1] & +3.2 [-0.7, +6.8] & +3.4 [-0.3, +7.0] \\
UCSF & Benign solid vs metastasis & 80.6 & +6.6 [+4.1, +9.7] & +6.7 [+4.3, +9.5] & +7.1 [+4.6, +10.2] & 84.3 & +2.9 [+0.9, +4.9] & +3.1 [+1.2, +5.0] & +3.4 [+1.6, +5.5] \\
UCSF & Cyst vs metastasis & 66.3 & +21.2 [+19.3, +23.4] & +26.2 [+23.9, +28.7] & +26.4 [+24.1, +28.7] & 75.6 & +12.8 [+11.2, +14.7] & +17.2 [+15.0, +19.3] & +17.3 [+15.0, +19.4] \\
UCSF & Cystic vs solid & 91.1 & +1.0 [+0.5, +1.6] & +2.4 [+0.6, +4.2] & +2.6 [+0.8, +4.4] & 93.0 & +0.4 [-0.1, +0.9] & +0.7 [-0.6, +1.8] & +0.9 [-0.3, +2.1] \\
UCSF & IPMN vs PDAC & 90.1 & +4.9 [+2.0, +8.2] & +5.6 [+1.5, +9.9] & +5.9 [+2.0, +10.0] & 97.3 & +0.1 [-0.7, +1.0] & +0.1 [-1.6, +1.6] & +0.4 [-1.2, +1.8] \\
UCSF & PNET vs PDAC & 90.2 & +0.0 [+0.0, +0.0] & +2.5 [-0.4, +5.9] & +2.5 [-0.4, +5.9] & 89.1 & +0.0 [+0.0, +0.0] & +3.4 [-0.9, +8.2] & +3.4 [-0.9, +8.2] \\
Merlin & Benign vs malignant & 70.7 & +23.3 [+20.6, +26.4] & +22.8 [+20.1, +26.0] & +23.9 [+21.3, +27.0] & 85.1 & +9.5 [+7.5, +11.6] & +8.7 [+7.0, +10.9] & +9.7 [+7.9, +11.9] \\
Merlin & Benign solid vs HCC & 87.9 & +0.3 [-5.7, +5.8] & -0.5 [-7.2, +5.8] & -0.6 [-7.8, +6.5] & 81.7 & +0.7 [-4.8, +5.4] & +5.1 [-3.7, +14.7] & +5.1 [-3.9, +14.8] \\
Merlin & Benign solid vs metastasis & 89.6 & +5.9 [+3.2, +8.7] & +5.7 [+3.2, +8.1] & +6.0 [+3.4, +8.5] & 93.6 & +1.9 [+0.7, +3.0] & +1.6 [+0.5, +2.7] & +1.9 [+0.7, +3.0] \\
Merlin & Cyst vs metastasis & 65.4 & +27.7 [+24.3, +31.4] & +31.0 [+27.8, +34.7] & +30.6 [+27.1, +34.4] & 84.5 & +9.7 [+7.1, +12.4] & +11.9 [+9.3, +14.4] & +11.5 [+8.8, +14.1] \\
Merlin & Cystic vs solid & 86.7 & +1.8 [+0.0, +6.1] & +2.0 [-1.8, +9.6] & +3.2 [-1.1, +11.9] & 84.2 & +4.2 [-0.2, +10.1] & +5.3 [-0.0, +13.6] & +7.1 [-1.0, +17.4] \\
Merlin & IPMN vs PDAC & 93.4 & +2.4 [-2.8, +9.2] & +1.8 [-0.6, +7.0] & +4.5 [-2.6, +14.1] & 90.8 & +5.0 [-0.0, +22.4] & +6.0 [-0.2, +20.9] & +6.1 [-0.0, +21.0] \\
CancerVerse & Benign vs malignant & 68.7 & +13.2 [+10.2, +16.4] & +16.0 [+12.7, +19.1] & +16.3 [+13.1, +19.7] & 73.4 & +9.6 [+6.9, +12.8] & +11.5 [+8.5, +15.0] & +12.0 [+9.0, +15.5] \\
CancerVerse & Benign solid vs HCC & 63.9 & +17.0 [+9.5, +25.5] & +18.8 [+11.2, +26.6] & +18.9 [+11.1, +27.3] & 73.2 & +7.6 [+2.3, +13.6] & +9.2 [+2.4, +16.6] & +9.2 [+2.6, +17.1] \\
CancerVerse & Benign solid vs metastasis & 70.6 & +13.0 [+9.2, +16.7] & +13.6 [+9.9, +17.4] & +14.2 [+10.4, +18.1] & 79.1 & +5.1 [+3.0, +7.6] & +5.4 [+3.5, +8.0] & +6.0 [+3.9, +8.6] \\
CancerVerse & Cyst vs metastasis & 66.2 & +24.2 [+19.6, +29.2] & +26.7 [+21.4, +32.0] & +27.0 [+21.8, +32.4] & 68.5 & +21.1 [+16.1, +26.0] & +24.2 [+19.6, +29.2] & +24.0 [+18.8, +29.3] \\
CancerVerse & Cystic vs solid & 84.2 & +9.6 [+6.0, +13.8] & +13.7 [+8.7, +19.3] & +13.4 [+8.3, +18.8] & 88.9 & +6.4 [+3.4, +9.8] & +9.3 [+6.1, +13.4] & +9.1 [+5.8, +13.1] \\
CancerVerse & IPMN vs PDAC & 86.1 & +8.8 [+4.2, +13.3] & +11.0 [+6.2, +16.0] & +11.1 [+6.2, +16.0] & 90.7 & +4.2 [+1.0, +7.9] & +7.1 [+3.7, +11.0] & +7.2 [+3.7, +11.1] \\
\bottomrule
\end{tabular}}
\end{table*}

\begin{table*}[h]
\centering\small
\caption{\textbf{The same as Tab.~\ref{tab:rep-gain} without weights} (plain AUC of the report findings alone, and gain from adding our features, in percentage points; 95\% paired-bootstrap CI in brackets).}
\label{tab:rep-gain-raw}
\resizebox{\textwidth}{!}{\begin{tabular}{llrcccrccc}
\toprule
Cohort & Task & 0/1 alone (AUC \%) & $+$ features reports do not write & $+$ features reports write & $+$ all our features & Question-answer alone (AUC \%) & $+$ features reports do not write & $+$ features reports write & $+$ all our features \\
\midrule
UCSF & Benign vs malignant & 78.0 & +13.5 [+12.0, +15.0] & +13.7 [+12.1, +15.3] & +14.2 [+12.6, +15.8] & 84.1 & +8.2 [+7.0, +9.4] & +8.2 [+6.9, +9.4] & +8.6 [+7.4, +10.0] \\
UCSF & Benign solid vs HCC & 86.8 & +3.5 [+0.8, +6.2] & +4.2 [+0.7, +8.0] & +4.3 [+0.8, +8.1] & 87.5 & +2.2 [-0.4, +4.7] & +2.6 [-0.2, +5.8] & +2.9 [+0.1, +6.1] \\
UCSF & Benign solid vs metastasis & 85.4 & +5.3 [+2.6, +8.1] & +5.7 [+3.3, +8.2] & +6.0 [+3.5, +8.6] & 88.7 & +2.0 [+0.5, +3.6] & +2.3 [+0.9, +4.0] & +2.5 [+1.0, +4.1] \\
UCSF & Cyst vs metastasis & 78.5 & +13.1 [+11.3, +15.0] & +16.6 [+14.8, +18.6] & +16.7 [+14.8, +18.7] & 84.6 & +7.6 [+6.3, +8.9] & +10.8 [+9.2, +12.4] & +10.8 [+9.2, +12.4] \\
UCSF & Cystic vs solid & 95.2 & +0.6 [+0.2, +1.2] & +1.6 [+0.5, +2.7] & +1.7 [+0.6, +2.8] & 97.0 & +0.2 [-0.1, +0.4] & +0.2 [-0.4, +0.9] & +0.3 [-0.3, +1.0] \\
UCSF & IPMN vs PDAC & 95.8 & +1.7 [+0.7, +2.9] & +1.7 [+0.0, +3.5] & +1.9 [+0.4, +3.7] & 98.6 & +0.1 [-0.3, +0.7] & -0.0 [-1.0, +0.9] & +0.1 [-0.6, +1.0] \\
UCSF & PNET vs PDAC & 93.6 & +0.0 [+0.0, +0.0] & +1.3 [-0.7, +3.8] & +1.3 [-0.7, +3.8] & 92.9 & +0.0 [+0.0, +0.0] & +2.5 [-0.5, +6.3] & +2.5 [-0.5, +6.3] \\
Merlin & Benign vs malignant & 74.0 & +20.6 [+17.8, +23.7] & +20.1 [+17.2, +23.2] & +21.1 [+18.2, +24.2] & 85.5 & +9.4 [+7.3, +11.5] & +8.6 [+6.4, +10.6] & +9.6 [+7.4, +11.8] \\
Merlin & Benign solid vs HCC & 87.4 & -0.1 [-5.9, +5.4] & +0.7 [-5.7, +7.1] & +0.2 [-6.4, +6.6] & 82.2 & +0.5 [-3.8, +5.4] & +5.4 [-1.5, +12.8] & +5.2 [-1.7, +12.6] \\
Merlin & Benign solid vs metastasis & 89.1 & +6.2 [+3.9, +9.1] & +6.1 [+3.8, +9.0] & +6.3 [+4.0, +9.4] & 93.8 & +1.7 [+0.7, +2.7] & +1.5 [+0.5, +2.4] & +1.7 [+0.6, +2.8] \\
Merlin & Cyst vs metastasis & 73.1 & +20.8 [+16.9, +24.8] & +23.7 [+19.8, +27.6] & +23.4 [+19.4, +27.4] & 86.5 & +8.3 [+5.9, +11.1] & +10.2 [+7.9, +13.2] & +9.8 [+7.5, +12.9] \\
Merlin & Cystic vs solid & 91.8 & +1.0 [+0.0, +2.6] & +1.7 [+0.1, +4.1] & +2.0 [+0.2, +4.9] & 95.1 & +1.8 [-0.3, +5.3] & +2.2 [-0.4, +6.1] & +2.5 [-0.8, +7.2] \\
Merlin & IPMN vs PDAC & 99.1 & +0.5 [-0.2, +1.6] & -0.2 [-2.0, +1.3] & +0.2 [-1.5, +1.8] & 99.2 & +0.4 [+0.0, +1.4] & +0.1 [-1.4, +1.7] & +0.2 [-1.2, +1.8] \\
CancerVerse & Benign vs malignant & 73.5 & +10.9 [+7.8, +13.9] & +12.6 [+9.1, +16.1] & +13.0 [+9.6, +16.4] & 76.8 & +8.4 [+5.7, +11.1] & +9.5 [+6.3, +12.6] & +10.0 [+6.5, +13.2] \\
CancerVerse & Benign solid vs HCC & 62.6 & +17.3 [+9.4, +25.4] & +19.9 [+11.9, +28.4] & +20.2 [+11.8, +29.1] & 72.1 & +8.0 [+1.6, +13.9] & +10.2 [+3.6, +17.0] & +10.3 [+3.8, +17.1] \\
CancerVerse & Benign solid vs metastasis & 78.2 & +8.9 [+6.0, +12.0] & +9.3 [+6.5, +12.2] & +9.7 [+6.8, +12.7] & 83.1 & +4.1 [+2.1, +6.4] & +4.3 [+2.2, +6.4] & +4.9 [+2.7, +7.1] \\
CancerVerse & Cyst vs metastasis & 72.8 & +19.0 [+13.7, +24.4] & +20.9 [+15.5, +26.2] & +21.2 [+15.4, +26.4] & 74.5 & +16.6 [+12.2, +21.0] & +19.0 [+14.1, +23.8] & +18.8 [+14.1, +23.7] \\
CancerVerse & Cystic vs solid & 81.0 & +12.0 [+7.2, +16.7] & +16.6 [+10.9, +22.9] & +16.4 [+10.6, +22.6] & 86.5 & +8.3 [+5.4, +11.8] & +11.4 [+7.4, +15.7] & +11.4 [+7.4, +15.8] \\
CancerVerse & IPMN vs PDAC & 83.6 & +10.9 [+6.0, +16.0] & +13.4 [+7.6, +19.1] & +13.5 [+7.8, +19.2] & 89.3 & +5.4 [+2.1, +9.2] & +8.3 [+4.9, +12.4] & +8.5 [+5.2, +12.7] \\
\bottomrule
\end{tabular}}
\end{table*}

\subsection{Contribution of single formulas}
\label{sec:appendix-formula-contrib}
\begin{figure*}[t]
\centering
\includegraphics[width=\textwidth]{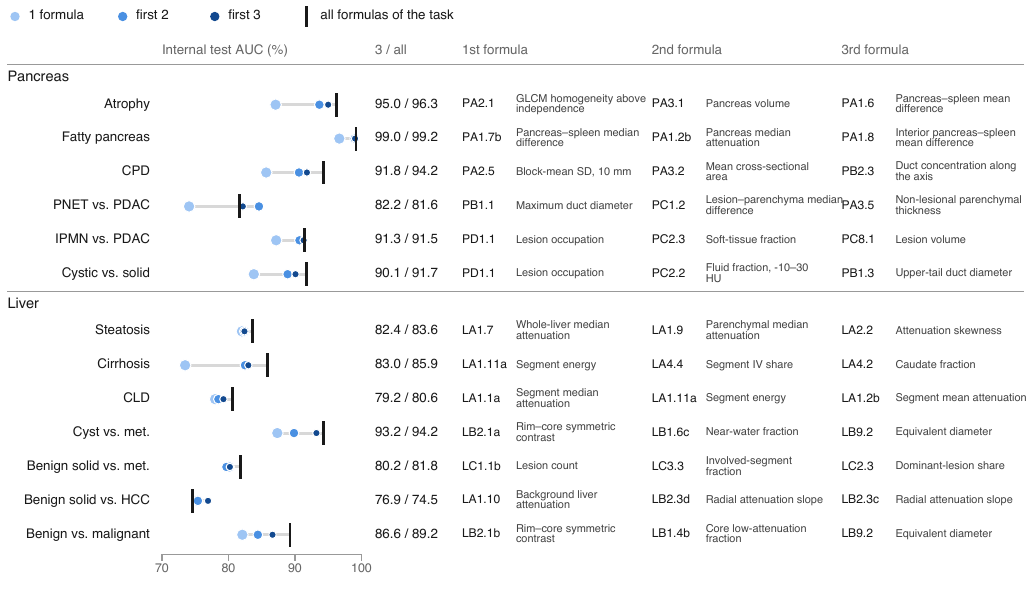}
\caption{\rev{\textbf{The first three formulas of each task.}
Internal test AUC with one, two, and three formulas (dots) and with all formulas of the task (bar), in the same L2 logistic regression.
Formulas are chosen one at a time by 5-fold cross-validated AUC on the training set; the test sets play no part in the choice.
Labels are those of Tabs.~\ref{tab:pancreas-formulas} and~\ref{tab:liver-formulas}. With few formulas the test AUC can exceed that with all of them.}}
\label{fig:formula-contrib}
\end{figure*}

\rev{To see what individual formulas contribute, we add the formulas of a task one at a time, each time taking the one that most raises the cross-validated AUC on the training set, and score the refitted classifier on the test cohorts (Fig.~\ref{fig:formula-contrib}).
Three formulas reach a mean AUC of 87.0\% internally, against 88.0\% with all formulas of the task (one formula: 82.5\%), and on no task do they fall more than 2.9 points below all formulas internally, 2.5 on Merlin, or 1.9 on CancerVerse.}

\subsection{Multiclass tasks}
\label{sec:appendix-ovr}
\begin{figure*}[h]
\centering
\includegraphics[width=0.9\textwidth]{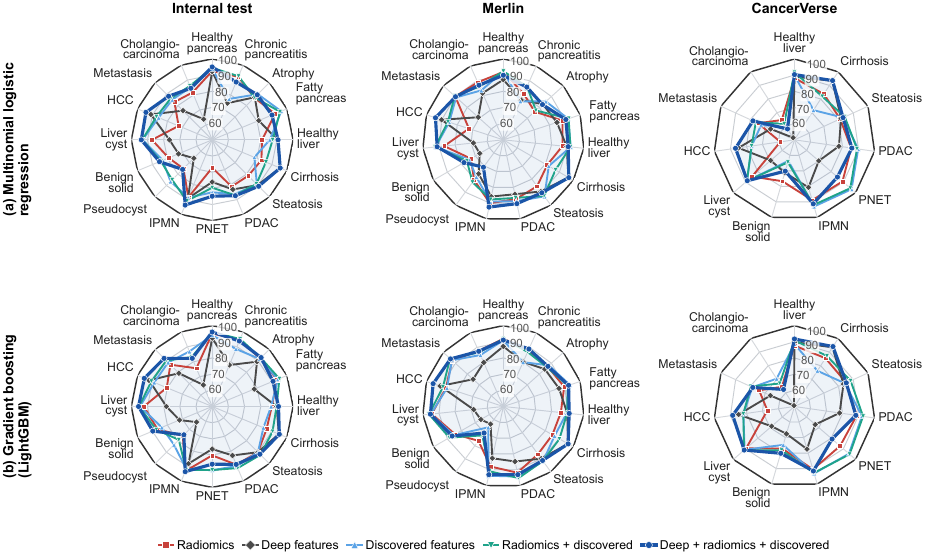}
\caption{\textbf{Multiclass tasks: class AUCs.} AUC (\%) of each class against the other classes of its task, from the softmax model of the task, on the scans that have deep features (a missing value is filled with the training median). (a) Multinomial logistic regression. (b) Gradient boosting (LightGBM). Classes with fewer than five scans in a cohort, and Merlin PNET, have no spoke; CancerVerse labels do not separate the pancreas early-suspicion classes. HCC: hepatocellular carcinoma; PDAC: pancreatic ductal adenocarcinoma; PNET: pancreatic neuroendocrine tumor; IPMN: intraductal papillary mucinous neoplasm.}
\label{fig:multiclass-radar}
\end{figure*}

This analysis is not in the main text. Each task below joins the classes of one organ and one stage into a single task with several classes, instead of the binary tasks of the search. We consider four such tasks: liver early suspicion (healthy, cirrhosis only, steatosis only), liver lesion diagnosis (benign solid lesion, liver cyst, HCC, metastasis, cholangiocarcinoma), pancreas early suspicion (healthy, chronic pancreatitis only, pancreatic atrophy only, fatty pancreas only), and pancreas lesion diagnosis (PDAC, PNET, IPMN, pseudocyst).
For each task, one model gives a probability for each class (softmax), either a multinomial logistic regression or gradient-boosted trees (LightGBM); both are tuned by 5-fold cross-validation on the UCSF training scans and applied unchanged to the internal test set, Merlin, and CancerVerse. The models use the 106 formulas of Tab.~\ref{tab:multiclass-formulas}.
The AUC of a class compares its probability between the scans of that class and the other scans of the task (Fig.~\ref{fig:multiclass-radar}).

%% file: sections/D-recurring-structures.tex
\section{Recurring patterns of the discovered formulas}
\label{sec:appendix-structures}

Kept formulas repeatedly combine a region with a measurement
operator. Let $R_1,\ldots,R_m$ denote masks or mask-derived regions, $I$ the
CT attenuation in Hounsfield units (HU), and $D_g$ a geometric field such as a distance transform
or connected-component labeling. A scalar formula can be written as
\begin{equation}
 f=\mathcal{A}\!\left(\Phi(I,D_g;R_1,\ldots,R_m)\right),
 \label{eq:structure-factorization}
\end{equation}
where the regions specify \emph{where} to measure, $\Phi$ specifies
\emph{what} to measure or compare, and $\mathcal{A}$ reduces the result to
one number per scan. Table~\ref{tab:recurring-structures} lists the four
recurring patterns.

\begin{table}[htbp]
\centering
\caption{\textbf{Patterns that recur in the kept formulas.} One row per
generic form; each formula sets its own regions and parameters. $V$: volume;
$M^{-}$, $M^{+}$: erosion and dilation of a mask $M$ by a fixed physical
margin.}
\label{tab:recurring-structures}
\scriptsize
\setlength{\tabcolsep}{4pt}
\renewcommand{\arraystretch}{1.06}
\begin{tabular}{@{}p{0.18\textwidth} p{0.34\textwidth} p{0.42\textwidth}@{}}
\toprule
Pattern & Generic form & Typical occurrence \\
\midrule
\multirow{5}{=}{\textbf{Spatial scaffold}}
 & $R_{\mathrm{les}}=M_{\mathrm{les}}$ & Lesion extent in liver and pancreas lesion tasks \\
 & $R_{\mathrm{core}}=M_{\mathrm{les}}^{-}$ & Lesion interior \\
 & $R_{\mathrm{rim}}=M_{\mathrm{les}}\setminus M_{\mathrm{les}}^{-}$ & Lesion boundary zone \\
 & $R_{\mathrm{shell}}=M_{\mathrm{les}}^{+}\setminus M_{\mathrm{les}}$ & Perilesional tissue \\
 & $R_{\mathrm{tissue}}=M_{\mathrm{org}}\setminus M_{\mathrm{les}}^{+}$ & Organ tissue \\
\addlinespace
\multirow{2}{=}{\textbf{Regional attenuation}}
 & $\mu(I\mid R)$ & Diffuse liver and pancreas tasks; lesion and organ tissue \\
 & $\operatorname{median}(I\mid R)$ & Diffuse liver and pancreas tasks; lesion and organ tissue \\
\addlinespace
\multirow{2}{=}{\textbf{Internal-reference contrast}}
 & $\mu(I\mid R_1)-\mu(I\mid R_2)$ & Lesion--tissue, pancreas--spleen, and core--rim contrast \\
 & $\operatorname{median}(I\mid R_1)-\operatorname{median}(I\mid R_2)$ & Robust regional contrasts across the same paired regions \\
\addlinespace
\multirow{2}{=}{\textbf{Volume and burden}}
 & $V(R)$ & Organ size and lesion volume \\
 & $V(R_{\mathrm{les}})/V(M_{\mathrm{org}}\cup M_{\mathrm{les}})$ & Relative lesion burden \\
\bottomrule
\end{tabular}
\end{table}

%% file: sections/D-feature-discovery-results.tex
\section{Evidence and representative discovered features}
\label{sec:appendix-feature-results}
\label{sec:appendix-evidence}

Sec.~\ref{sec:appendix-evidence-sources} describes the evidence that Agent~A reads, and
Secs.~\ref{sec:appendix-feature-pancreas} and~\ref{sec:appendix-feature-liver} list all
pancreas and liver formulas; Sec.~\ref{sec:appendix-feature-overview} gives an overview of them.
We release the code of the five formulas with the highest $r_F$ (defined below) in each binary task.

We grouped the formulas after the search by the levels of Tab.~\ref{tab:formula-levels}; the grouping is not produced by \emph{SignQUEST}. Figs.~\ref{fig:pancreas-sign-tree} and~\ref{fig:liver-sign-tree} show the formulas by these levels.

A \emph{task entry} is one formula in one task; a formula used in $k$ tasks gives $k$ entries. In all formula tables, $r_F=\max(\mathrm{AUC}_f,1-\mathrm{AUC}_f)$ is the single-feature
out-of-fold AUC, and the number in parentheses is the number of the five outer folds in
which the formula was kept at the 0.65 threshold.  AUC is the area under the receiver
operating characteristic curve.  The observed direction follows whether the
standardized single-feature logistic coefficient is positive or negative on
average; it describes the training scans used by the search, not an independent test
result.  $I_i$ is CT attenuation at voxel $i$, in Hounsfield units (HU).
Disease names are abbreviated: hepatocellular carcinoma (HCC), focal nodular hyperplasia (FNH), pancreatic
neuroendocrine tumor (PNET), pancreatic ductal adenocarcinoma (PDAC), and
intraductal papillary mucinous neoplasm (IPMN).

\newcolumntype{F}[1]{>{\raggedright\arraybackslash}p{#1}}
\newcommand{\taskrow}[1]{%
  \multicolumn{5}{@{}l}{\textbf{#1}}\\*[-1pt]
  \midrule
}
\newcommand{\featurehead}{%
  \toprule
  Feature & Agent A option & Formula & Observed direction and interpretation & $r_F$\\
  \midrule
}
\newcommand{\featureconthead}{%
  \toprule
  Feature & Agent A option & Formula & Observed direction and interpretation & $r_F$\\
  \midrule
}

\input{sections/E-formula-levels}

\subsection{Evidence read by Agent~A}
\label{sec:appendix-evidence-sources}

In Round~1, Agent~A reads three sources of evidence for $s$: guidelines $G$,
clinical literature $L$ (retrieved by web search), and the report dictionary $D$. They tell Agent~A
what radiologists examine and how they describe it. None of them holds
values, scans, or labels of our data. $G$ serves N0, $L$ and $D$ serve N1, and
every sign they describe serves N2; N3 reads these known signs and the
accepted N0--N2 signs.

\paragraph{Guidelines $G$ and literature $L$.}
Tab.~\ref{tab:guidelines} lists guidelines for our tasks and the findings
Agent~A takes from each. $L$ holds textbooks and reviews on $s$, collected with $G$ and through Agent~A's web search.

\begin{table}[!h]
\centering
\scriptsize
\setlength{\tabcolsep}{4pt}
\renewcommand{\arraystretch}{0.96}
\begin{tabular}{@{}>{\raggedright\arraybackslash}p{0.30\columnwidth}>{\raggedright\arraybackslash}p{0.62\columnwidth}@{}}
\toprule
Guideline & Findings taken \\
\midrule
Fukuoka 2017~\cite{tanaka2017fukuoka}, Kyoto 2024~\cite{Ohtsuka2024KyotoIPMN} (IPMN) & Main duct diameter; abrupt change in duct caliber; enhancing mural nodule; thickened or enhancing cyst wall; cyst size and growth; multifocality; lymphadenopathy \\
ACR white paper 2017~\cite{megibow2017acrpancreaticcysts} (pancreatic cysts) & Cyst size; main duct caliber; communication with the main duct; mural nodule or solid component; calcification; cystic morphology; growth \\
SAR--APA 2014~\cite{alhawary2014sarapa} (PDAC) & Degree of tumor--vessel contact; vessel narrowing or contour irregularity; venous thrombus; collaterals; extension to the first branch \\
NCCN 2017~\cite{tempero2017nccn} (PDAC) & Contact with the SMV or portal vein; venous occlusion; thrombus \\
AGA 2015~\cite{vege2015aga} (pancreatic cysts) & Cyst size; solid component; dilated main duct \\
European 2018~\cite{european2018cysts} (pancreatic cysts) & Main duct dilatation; mural nodule \\
ENETS 2023~\cite{koskudla2023enets} (PNET) & Arterial hyperenhancement; tumor size \\
Cambridge 1984~\cite{sarner1984cambridge} (chronic pancreatitis) & Main duct dilatation; irregular duct caliber; duct stenosis; intraductal calculi; calcification; cavities \\
HaPanEU 2017~\cite{lohr2017hapaneu} (chronic pancreatitis) & Calcification; main duct dilatation \\
CPDPC 2019~\cite{tirkes2019cpdpc} (chronic pancreatitis) & Parenchymal calcification; atrophy; irregular contour \\
LI-RADS v2018~\cite{chernyak2018lirads} (HCC) & Arterial phase hyperenhancement; washout; enhancing capsule; fat; blood products; nodule-in-nodule; infiltrative appearance; tumor in vein; size \\
AASLD 2023~\cite{Singal2023AASLDHCC} (HCC) & Nonrim arterial phase hyperenhancement; nonperipheral washout; capsule; size; threshold growth; tumor in vein \\
ACR white paper 2017~\cite{Gore2017ACRIncidentalLiverLesions} (incidental liver lesions) & Attenuation and homogeneity; margin; peripheral discontinuous nodular enhancement, flash filling, and centripetal fill-in (hemangioma); fluid attenuation, thin wall, and a single locule (cyst); central scar (FNH); ill-defined or heterogeneous lesions and lesion count (metastasis); focal fatty infiltration or sparing \\
EASL 2016~\cite{easl2016benignliver} (benign liver tumors) & Peripheral discontinuous nodular enhancement, centripetal fill-in, flash filling, persistent enhancement, and capsular retraction (hemangioma); central scar, fading enhancement, and lobulated contour (FNH) \\
\bottomrule
\end{tabular}
\caption{\textbf{Guidelines in $G$ for our tasks and the findings taken from each.}}
\label{tab:guidelines}
\end{table}

\clearpage
\begin{figure*}[!t]
\centering
\includegraphics[width=1\textwidth,height=0.74\textheight,keepaspectratio]{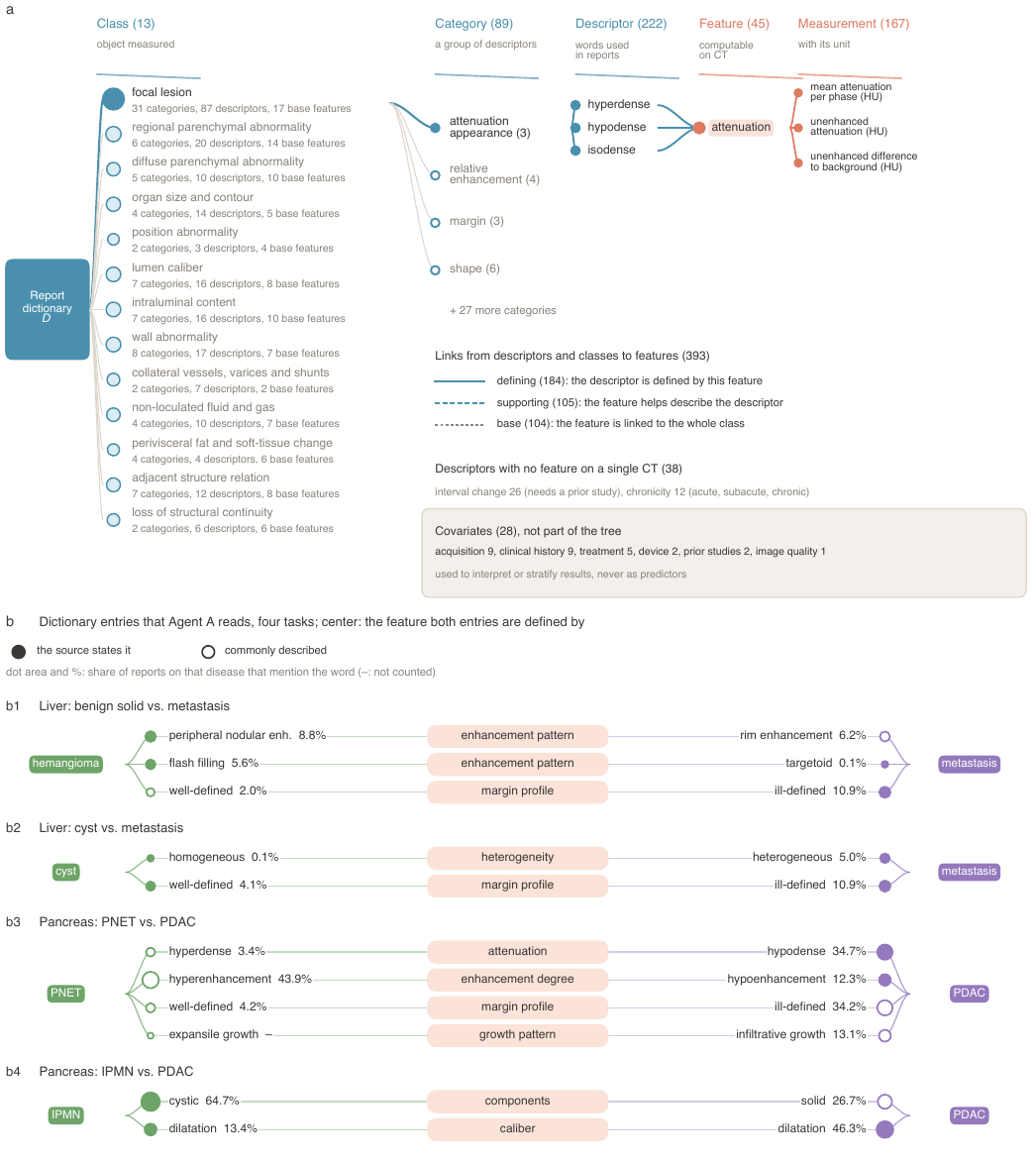}
\caption{\textbf{Report dictionary $D$.}
(a)~Structure, with the count of each level: a class names the object measured, a category groups
descriptors (words used in reports), and descriptors and classes link to the features that define or
support them, or to base features of the whole class. One path is opened: focal lesion, attenuation, its
three descriptors, and the feature that defines them with its measurements. The 38 descriptors of
interval change and chronicity have no feature on a single CT. Covariates are kept apart and are not used
as predictors.
(b)~Entries that Agent~A reads for four tasks, two per organ. Each row is a pair of descriptors, one per
disease, that meet at one feature (center). For benign solid vs.\ metastasis the benign side is read from the
hemangioma entries. Filled: the source cited in the entry states the finding; open: commonly described.
Dot area and the number: the fraction of reports on that disease that mention the descriptor, not its
prevalence; --: not counted.}
\label{fig:dictionary}
\end{figure*}

\paragraph{Report dictionary $D$.}
$D$ maps the words radiologists write in reports to features computable on
CT; Agent~A reads the entries for $s$. Fig.~\ref{fig:dictionary} shows its
structure.

\clearpage
\subsection{Pancreatic diseases}
\label{sec:appendix-feature-pancreas}

We list 89 task entries (74 distinct formulas); near-duplicates ($|\rho|\ge0.95$) are not listed.  The 12 entries computed on
venous-phase scans only have no fold count.

Tab.~\ref{tab:pancreas-notation} gives the notation.  ``In these training scans'' marks a
direction against the usual clinical expectation.

\begin{table}[h]
\centering\scriptsize
\setlength{\tabcolsep}{4pt}
\renewcommand{\arraystretch}{1.15}
\begin{tabular}{@{}>{\raggedright\arraybackslash}p{0.13\textwidth}>{\raggedright\arraybackslash}p{0.34\textwidth}>{\raggedright\arraybackslash}p{0.13\textwidth}>{\raggedright\arraybackslash}p{0.34\textwidth}@{}}
\toprule
Symbol & Meaning & Symbol & Meaning\\
\midrule
$L$, $P$, $D$ & lesion, pancreas, and duct masks & $M^{(r)}$ & voxels deeper than $r$, $\{i\in M:r_M(i)>r\}$\\
$S$, $W$ & spleen and vein masks & $E(M)$; $c_g$, $a_g$ & exposed voxel faces of $M$; center and area of face $g$\\
$v_i$, $x_i$ & volume and center of voxel $i$ & $\operatorname{med}_a$, $\operatorname{med}_v$ & medians weighted by face area and by voxel volume\\
$V(M)$ & volume of $M$, $\sum_{i\in M}v_i$ & $d(x,M)$ & distance from $x$ to $M$\\
$\mu(M)$, $q(M)$ & volume-weighted mean and median of $I_i$ over $M$ & $u$; $P_1,P_2,P_3$ & first principal axis of $P$; thirds of $P$ along $u$\\
$\bar I(M)$ & unweighted mean of $I_i$ over $M$ & $\mathrm{CC}_k$ & $k$-connected components\\
$Q_p$, $Q^v_p$ & $p$-quantile and its volume-weighted form & Units & distances in mm, volumes in mm$^3$\\
$r_M(i)$ & depth of voxel $i$ in $M$, $\min_{j\notin M}\lVert x_i-x_j\rVert_2$ & $\partial M$ & boundary of $M$\\
$A(M)$ & surface area of $M$ & $\operatorname{fill}(M)$ & $M$ with its enclosed holes filled\\
$\operatorname{SD}$, $\operatorname{IQR}$ & standard deviation and interquartile range & & \\
\bottomrule
\end{tabular}
\caption{\textbf{Notation of the pancreas formulas.}}
\label{tab:pancreas-notation}
\end{table}

\input{sections/E-pancreas-features}

\subsection{Liver diseases}
\label{sec:appendix-feature-liver}
\label{sec:appendix-feature-liver-lesion}
\label{sec:appendix-feature-liver-diffuse}

We list 133 task entries (97 distinct formulas); near-duplicates ($|\rho|\ge0.95$) are not listed.  The 103 entries computed on venous-phase scans only have
no fold count.  Five lesion entries were added after a re-screen on all training scans and
report that training AUC.  \rev{LBM} lists three lesion models fitted to several descriptors.  Eleven formulas have
parameters fitted on the training patients (noisy-OR and \rev{LBM}); their direction refers to the score.
Benign solid vs.\ HCC was trained on hemangiomas (\rev{LB2.3b}: on all benign solid lesions).

Tab.~\ref{tab:liver-notation} gives the notation.  ``In these training scans'' marks a
direction against the usual clinical expectation; for a bright rim and a wide HU spread, partial volume with the liver at the rim of near-water lesions is a possible cause (not tested).
The depth $\rho_k$ is the distance to the boundary divided by the lesion's maximum depth, so for a sphere the core ($\rho_k>2/3$) holds about 4\% of the volume, the rim ($\rho_k\le1/3$) about 70\%, and the outer 30\% of the depth ($T_k$) about 66\%.
Lesions with a maximum depth below three voxels have no core or middle layer, and their core features are undefined.
\rev{LB4.6}--\rev{LB4.7} use the rim $\rho_k\le0.25$.

\begin{table}[h]
\centering\scriptsize
\setlength{\tabcolsep}{4pt}
\renewcommand{\arraystretch}{1.15}
\begin{tabular}{@{}>{\raggedright\arraybackslash}p{0.13\textwidth}>{\raggedright\arraybackslash}p{0.34\textwidth}>{\raggedright\arraybackslash}p{0.13\textwidth}>{\raggedright\arraybackslash}p{0.34\textwidth}@{}}
\toprule
Symbol & Meaning & Symbol & Meaning\\
\midrule
$H$, $L$, $W$ & liver, lesion, and vessel masks (hepatic, portal, and splenic veins) & $T_k$ & outer 30\% of the depth\\
$S_1,\ldots,S_8$ & Couinaud segments & $\Lambda$ & median HU of $H\setminus(L\cup W)$, eroded by one voxel if at least 1,000 voxels remain\\
$L_k$, $K$ & 26-connected lesions and their number & $\mu$, $q$, $Q_p$ & mean, median, $p$-quantile of $I_i$ over a region\\
$V_k$, $c_k$ & volume and centroid of $L_k$ & IQR, MAD & interquartile range, median absolute deviation\\
$k^*$ & largest lesion & $\operatorname{top}_2$, $\operatorname{bot}_2$ & mean of the two largest, two smallest lesion values $d_k$\\
$\rho_k(i)$ & depth of voxel $i$ in $L_k$: distance to the boundary over the maximum depth, 0 to 1 & $\operatorname{smax}$, $\operatorname{smin}$ & $\pm s\log(K^{-1}\sum_ke^{\pm d_k/s})$, $s=\max\{\mathrm{SD}(d),1\}$\\
$r_k(i)$ & distance of voxel $i$ to the boundary of $L_k$ (mm) & $\sigma$ & logistic function\\
$R_k$, $M_k$, $C_k$ & rim ($\rho_k\le1/3$), middle layer, core ($\rho_k>2/3$) & $\operatorname{med}$ & median over lesions or segments\\
$\mathrm{CC}_{26}$ & 26-connected components & SD & standard deviation\\
$\operatorname{softmax}_k$ & $e^{x_k}/\sum_je^{x_j}$ &  & \\
\bottomrule
\end{tabular}
\caption{\textbf{Notation of the liver formulas.}}
\label{tab:liver-notation}
\end{table}

\input{sections/E-liver-features}

\subsection{Multiclass tasks}
\label{sec:appendix-feature-multiclass}

Tab.~\ref{tab:multiclass-formulas} lists the formulas used by the four multiclass models of
Sec.~\ref{sec:appendix-ovr}.

\input{sections/E-multiclass-features}

%% file: sections/E-formula-levels.tex
\begin{table}[!hb]
\centering\scriptsize
\setlength{\tabcolsep}{4pt}
\renewcommand{\arraystretch}{1.15}
\begin{tabular}{@{}F{0.12\textwidth}F{0.15\textwidth}F{0.33\textwidth}F{0.31\textwidth}@{}}
\toprule
Level & Groups formulas by & Two formulas share it when they \ldots & Example\\
\midrule
Object & the structure measured & measure the same structure: the parenchyma, the duct, the lesion itself, or the lesion and its relation to the pancreas or vessels & \rev{PA}\enspace Pancreatic parenchyma\\
Sign & the finding a radiologist names & would be described by a radiologist with the same term & \rev{PA1}\enspace Low attenuation and fat replacement\\
Descriptor & the measurement & have the same region, measurement, reference, statistic, and thresholds & \rev{PA1.7}\enspace Pancreas--spleen median difference\\
Formula & the computation & also have the same aggregation and implementation & \rev{PA1.7a} volume-weighted medians; \rev{PA1.7b} equal voxel weights\\
Evidence & the task that uses it & are the same formula used in the same task & \rev{PA1.7a} in Atr.\ ($r_F=0.759$) and CPD (0.762)\\
\bottomrule
\end{tabular}
\caption{\textbf{Levels of the grouping of the formulas.} Each level refines the one above; examples from the pancreas.}
\label{tab:formula-levels}
\end{table}

%% file: sections/E-pancreas-features.tex
{\scriptsize
\setlength{\tabcolsep}{4pt}
\renewcommand{\arraystretch}{1.1}
\begin{longtable}{@{}F{0.05\textwidth}F{0.27\textwidth}F{0.24\textwidth}F{0.19\textwidth}F{0.18\textwidth}@{}}
\caption{\textbf{Descriptor catalog of the pancreas formulas.} Each descriptor is defined once by the region it measures, the measurement, and the reference it is compared with; Tab.~\ref{tab:pancreas-formulas} gives its formulas under the same label.}
\label{tab:pancreas-descriptors}\\
\toprule
Label & Descriptor & Region & Measurement & Reference\\
\midrule
\endfirsthead
\toprule
Label & Descriptor & Region & Measurement & Reference\\
\midrule
\endhead
\bottomrule
\endfoot
\rowcolor{cvprblue!10}\multicolumn{5}{@{}l}{\textbf{\rev{PA}\quad Pancreatic parenchyma}}\\*
\multicolumn{5}{@{}l}{\textit{\rev{PA1}\quad Low attenuation and fat replacement}}\\*[1pt]
\rev{PA1.1} & Pancreas mean attenuation & Pancreas & Mean & Absolute HU\\
\rev{PA1.2} & Pancreas median attenuation & Pancreas & Median & Absolute HU\\
\rev{PA1.3} & Pancreas trimmed mean attenuation & Pancreas & Mean of P10--P90 & Absolute HU\\
\rev{PA1.4} & Parenchymal mean attenuation & Pancreas $-$ duct $-$ veins & Mean & Absolute HU\\
\rev{PA1.5} & Parenchymal median attenuation & Pancreas $-$ duct $-$ veins & Median & Absolute HU\\
\rev{PA1.6} & Pancreas--spleen mean difference & Pancreas; spleen & Difference of means & Spleen\\
\rev{PA1.7} & Pancreas--spleen median difference & Pancreas; spleen & Difference of medians & Spleen\\
\rev{PA1.8} & Interior pancreas--spleen mean difference & Pancreas and spleen beyond 3\,mm from the surface & Difference of means & Spleen\\
\rev{PA1.9} & Pancreas--spleen distribution distance & Pancreas; spleen & Wasserstein-1 distance & Spleen, scaled by its IQR\\
\rev{PA1.10} & Fat-range fraction & Pancreas & Fraction in $[-190,-30]$\,HU & Fixed HU range\\
\rev{PA1.11} & Interior fat-range fraction & Pancreas beyond 3\,mm from the surface & Fraction in $[-190,-30]$\,HU & Fixed HU range\\
\rev{PA1.12} & Fraction below $-30$\,HU & Pancreas & Fraction below a threshold & Fixed HU threshold\\
\rev{PA1.13} & Parenchymal fat-range fraction & Pancreas $-$ duct $-$ veins & Fraction in $[-190,-30]$\,HU & Fixed HU range\\
\rev{PA1.14} & Axis-weighted pancreas--spleen difference & Pancreas; spleen & Absolute difference of medians $\times$ axis alignment & Spleen\\
\multicolumn{5}{@{}l}{\textit{\rev{PA2}\quad Parenchymal heterogeneity}}\\*[1pt]
\rev{PA2.1} & GLCM homogeneity above independence & Pancreas & Texture (25\,HU bins, 2\,mm grid) & Product of the marginals\\
\rev{PA2.2} & GLCM homogeneity & Pancreas & Texture (12.5\,HU bins, 2\,mm grid) & ---\\
\rev{PA2.3} & Local-mean dispersion, 5\,mm & Pancreas & MAD of 5\,mm local means & Own median\\
\rev{PA2.4} & Parenchymal local-mean dispersion, 3\,mm & Pancreas $-$ duct $-$ veins & MAD of 3\,mm local means & Own median\\
\rev{PA2.5} & Block-mean SD, 10\,mm & Pancreas & SD of 10\,mm block means, voxel-weighted & Weighted overall mean\\
\rev{PA2.6} & Interior block-mean SD & Pancreas beyond 2\,mm from the surface & SD of 10\,mm block means, equal weights & Mean of block means\\
\rev{PA2.7} & Head--body--tail mean SD & Pancreas, thirds along the axis & SD of the three means & Mean of the three\\
\rev{PA2.8} & Interior attenuation IQR & Pancreas beyond 3\,mm from the surface & IQR & ---\\
\rev{PA2.9} & Attenuation IQR & Pancreas & IQR & ---\\
\multicolumn{5}{@{}l}{\textit{\rev{PA3}\quad Volume and thickness}}\\*[1pt]
\rev{PA3.1} & Pancreas volume & Pancreas & Volume & ---\\
\rev{PA3.2} & Mean cross-sectional area & Pancreas & Volume / length & Length along the axis\\
\rev{PA3.3} & Surface-to-duct distance & Exposed faces of the pancreas & Area-weighted median distance & Duct\\
\rev{PA3.4} & Duct-to-contour distance & Exposed faces of the duct & Area-weighted median distance & Filled contour of pancreas $\cup$ duct\\
\rev{PA3.5} & Non-lesional parenchymal thickness & Pancreas $-$ lesion & Volume-weighted median of $2\times$ depth & ---\\
\multicolumn{5}{@{}l}{\textit{\rev{PA4}\quad Regional atrophy}}\\*[1pt]
\rev{PA4.1} & Head--body--tail volume imbalance & Pancreas, thirds along the axis & RMS deviation of volume shares & Equal shares (1/3)\\
\rev{PA4.2} & Thickness variation across thirds & Pancreas, thirds along the axis & CV of median thickness & Mean of the three\\
\multicolumn{5}{@{}l}{\textit{\rev{PA5}\quad Contour}}\\*[1pt]
\rev{PA5.1} & Maximum concavity depth & Pancreas boundary & Maximum depth increase & 3\,mm closing\\
\rev{PA5.2} & Maximum protrusion beyond the smoothed surface & Exposed faces of the pancreas & Maximum distance & Gaussian-smoothed surface ($\sigma=3$\,mm)\\
\rev{PA5.3} & Protrusion relative to a compact shape & Exposed faces of the pancreas & Difference of maximum distances & Ball-like set of equal size\\
\multicolumn{5}{@{}l}{\textit{\rev{PA6}\quad High-attenuation components}}\\*[1pt]
\rev{PA6.1} & $\ge200$\,HU components & Pancreas $-$ veins & Count of components & Fixed HU threshold\\
\addlinespace[3pt]
\rowcolor{cvprblue!10}\multicolumn{5}{@{}l}{\textbf{\rev{PB}\quad Pancreatic duct}}\\*
\multicolumn{5}{@{}l}{\textit{\rev{PB1}\quad Duct dilation}}\\*[1pt]
\rev{PB1.1} & Maximum duct diameter & Duct & $2\times$ maximum depth & ---\\
\rev{PB1.2} & Maximum cross-sectional duct width & Duct cross-sections along the centerline & Maximum chord & ---\\
\rev{PB1.3} & Upper-tail duct diameter & Duct & $2\times$ 95th percentile of depth & ---\\
\multicolumn{5}{@{}l}{\textit{\rev{PB2}\quad Duct--parenchyma ratio and distribution}}\\*[1pt]
\rev{PB2.1} & Duct to periductal parenchyma & Duct and parenchyma within 5\,mm & Volume ratio & Nearby parenchyma\\
\rev{PB2.2} & Duct to parenchyma in duct slabs & 5\,mm slabs across the gland axis that contain duct & Volume ratio & Parenchyma of the same slabs\\
\rev{PB2.3} & Duct concentration along the axis & 10\,mm slabs across the gland axis & Squared-volume-weighted ratio & Slab volume\\
\multicolumn{5}{@{}l}{\textit{\rev{PB3}\quad Caliber transition}}\\*[1pt]
\rev{PB3.1} & Caliber transition length & Duct centerline & Arc length from 80\% to 20\% of the drop & Largest caliber drop\\
\addlinespace[3pt]
\rowcolor{cvprblue!10}\multicolumn{5}{@{}l}{\textbf{\rev{PC}\quad Pancreatic lesion}}\\*
\multicolumn{5}{@{}l}{\textit{\rev{PC1}\quad Lesion attenuation relative to the pancreas}}\\*[1pt]
\rev{PC1.1} & Lesion--parenchyma mean difference & Lesion; pancreas $-$ lesion $-$ duct $-$ veins & Difference of means & Background parenchyma\\
\rev{PC1.2} & Lesion--parenchyma median difference & Lesion; pancreas $-$ lesion $-$ duct $-$ veins & Difference of medians & Background parenchyma\\
\multicolumn{5}{@{}l}{\textit{\rev{PC2}\quad Cystic and solid components}}\\*[1pt]
\rev{PC2.1} & Fluid fraction, 0--30\,HU & Lesion & Fraction in $[0,30]$\,HU & Fixed HU range\\
\rev{PC2.2} & Fluid fraction, $-10$--30\,HU & Lesion & Fraction in $[-10,30]$\,HU & Fixed HU range\\
\rev{PC2.3} & Soft-tissue fraction & Lesion & Fraction in $(30,150]$\,HU & Fixed HU range\\
\rev{PC2.4} & Soft-tissue share of fluid plus soft tissue & Lesion & Ratio of two range fractions & Fluid + soft tissue\\
\rev{PC2.5} & Fluid or soft-tissue fraction & Lesion & Fraction in $[0,150]$\,HU & Fixed HU range\\
\multicolumn{5}{@{}l}{\textit{\rev{PC3}\quad Low-attenuation regions}}\\*[1pt]
\rev{PC3.1} & Low-attenuation regions, 0--30\,HU & Lesion & Count of connected regions $\ge10$\,mm$^3$ & Fixed HU range\\
\rev{PC3.2} & Low-attenuation regions, $-10$--30\,HU & Lesion & Count of connected regions $\ge10$\,mm$^3$ & Fixed HU range\\
\multicolumn{5}{@{}l}{\textit{\rev{PC4}\quad Core--rim difference}}\\*[1pt]
\rev{PC4.1} & Core--rim mean difference & Lesion core; 2\,mm rim & Difference of means & Rim\\
\rev{PC4.2} & Core--rim median difference & Lesion core; 2\,mm rim & Difference of medians & Rim\\
\multicolumn{5}{@{}l}{\textit{\rev{PC5}\quad Shape}}\\*[1pt]
\rev{PC5.1} & Surface-to-volume ratio & Lesion & Area / volume & ---\\
\rev{PC5.2} & Surface roughness & Exposed faces of the lesion & Face deviation from local mean / $\sigma$ & Local smoothing ($\sigma=2$\,mm)\\
\rev{PC5.3} & Sphericity & Largest lesion component & Sphericity & Ball of equal volume\\
\multicolumn{5}{@{}l}{\textit{\rev{PC6}\quad Margin sharpness}}\\*[1pt]
\rev{PC6.1} & Margin sharpness & Voxel pairs across the lesion boundary & Median gradient / contrast & Contrast across the boundary\\
\multicolumn{5}{@{}l}{\textit{\rev{PC7}\quad Lesion high attenuation}}\\*[1pt]
\rev{PC7.1} & High-attenuation volume & Lesion & Volume above a threshold & $\max(200, \text{lesion median}+150)$\,HU\\
\multicolumn{5}{@{}l}{\textit{\rev{PC8}\quad Lesion size}}\\*[1pt]
\rev{PC8.1} & Lesion volume & Lesion & Volume & ---\\
\rev{PC8.2} & Maximum lesion diameter & Largest lesion component & Convex-hull diameter & ---\\
\addlinespace[3pt]
\rowcolor{cvprblue!10}\multicolumn{5}{@{}l}{\textbf{\rev{PD}\quad Lesion and surrounding structures}}\\*
\multicolumn{5}{@{}l}{\textit{\rev{PD1}\quad Pancreatic involvement}}\\*[1pt]
\rev{PD1.1} & Lesion occupation & Lesion; pancreas & Volume ratio & Pancreas $\cup$ lesion\\
\rev{PD1.2} & Lesion to pancreas volume & Lesion; pancreas & Volume ratio & Pancreas\\
\multicolumn{5}{@{}l}{\textit{\rev{PD2}\quad Exophytic growth}}\\*[1pt]
\rev{PD2.1} & Exophytic surface fraction & Exposed faces of the lesion & Area ratio & Outer surface of pancreas $\cup$ lesion\\
\multicolumn{5}{@{}l}{\textit{\rev{PD3}\quad Vascular contact}}\\*[1pt]
\rev{PD3.1} & Venous contact area & Exposed faces of the veins & Area within 2\,mm & ---\\
\rev{PD3.2} & Venous contact ratio & Exposed faces of the veins & Area ratio & Venous surface within 10\,mm\\
\rev{PD3.3} & Venous contact percentage & Exposed faces of the veins & Area percentage & Whole venous surface\\
\rev{PD3.4} & Arterial centerline contact length & SMA centerline & Length & Vessel radius\\
\rev{PD3.5} & Area-weighted arterial contact length & SMA skeleton and surface & Weighted length & Surface mapped to each edge\\
\rev{PD3.6} & Longest continuous arterial contact & SMA skeleton & Longest connected run & ---\\
\end{longtable}
}

{\scriptsize
\setlength{\tabcolsep}{4pt}
\renewcommand{\arraystretch}{1.12}
\begin{longtable}{@{}F{0.055\textwidth}F{0.33\textwidth}F{0.385\textwidth}F{0.135\textwidth}@{}}
\caption{\textbf{All pancreas formulas.} Grouped by object and sign; the label extends the descriptor label of Tab.~\ref{tab:pancreas-descriptors} (\rev{PA1.7a} and \rev{PA1.7b}: two formulas of descriptor \rev{PA1.7}), and a bold row names the descriptor. $r_F$: single-feature training out-of-fold AUC, with the number of outer folds that kept the formula; one line per task when a formula is used in several. $^\dagger$\,$r_F<0.70$. $^\ddagger$\,coverage below 0.8 in at least one task; all such formulas need the duct mask.}
\label{tab:pancreas-formulas}\\
\toprule
Label & Definition & Observed direction and interpretation & $r_F$\\
\midrule
\endfirsthead
\toprule
Label & Definition & Observed direction and interpretation & $r_F$\\
\midrule
\endhead
\bottomrule
\endfoot
\rowcolor{cvprblue!10}\multicolumn{4}{@{}l}{\textbf{\rev{PA}\quad Pancreatic parenchyma}}\\*
\multicolumn{4}{@{}l}{\textit{\rev{PA1}\quad Low attenuation and fat replacement}}\\*[1pt]
\addlinespace[1pt]
\multicolumn{4}{@{}l}{\textbf{\rev{PA1.1}\enspace Pancreas mean attenuation}}\\*
\rev{PA1.1} &
$f=\mu(P)$ &
Higher in healthy (Atr., Fat.).  Fat replacement lowers the mean attenuation of the gland. &
Atr.~0.720 (5/5) \par Fat.~0.914 (5/5)\\
\addlinespace[1pt]
\multicolumn{4}{@{}l}{\textbf{\rev{PA1.2}\enspace Pancreas median attenuation}}\\*
\rev{PA1.2a} &
$f=q(P)$ &
Higher in healthy (Atr.).  A robust form of the mean attenuation. &
0.715 (5/5)\\
\rev{PA1.2b} &
$f=\operatorname{median}_{i\in P}I_i$ &
Higher in healthy (Fat.).  The same quantity with each voxel counted once. &
0.884\\
\addlinespace[1pt]
\multicolumn{4}{@{}l}{\textbf{\rev{PA1.3}\enspace Pancreas trimmed mean attenuation}}\\*
\rev{PA1.3} &
$f=\operatorname{mean}\{I_i:i\in P,\ Q_{0.1}\le I_i\le Q_{0.9}\}$ &
Higher in healthy (Fat.).  Trimming both tails reduces the effect of vessel and boundary voxels. &
0.889\\
\addlinespace[1pt]
\multicolumn{4}{@{}l}{\textbf{\rev{PA1.4}\enspace Parenchymal mean attenuation}}\\*
\rev{PA1.4}$^\ddagger$ &
$R=P\setminus(D\cup W)$,\par$f=\mu(R)$ &
Higher in healthy (CPD).  Duct and vein voxels are excluded, so the value reflects the parenchyma. &
0.708 (5/5)\\
\addlinespace[1pt]
\multicolumn{4}{@{}l}{\textbf{\rev{PA1.5}\enspace Parenchymal median attenuation}}\\*
\rev{PA1.5}$^\ddagger$ &
$R=P\setminus(D\cup W)$,\par$f=q(R)$ &
Higher in healthy (CPD).  A robust form of the parenchymal attenuation. &
0.709 (5/5)\\
\addlinespace[1pt]
\multicolumn{4}{@{}l}{\textbf{\rev{PA1.6}\enspace Pancreas--spleen mean difference}}\\*
\rev{PA1.6} &
$f=\mu(P)-\mu(S)$ &
Higher in healthy (Atr., CPD).  The spleen is an internal reference for enhancement; fat replacement lowers the pancreas relative to it. &
Atr.~0.771 (5/5) \par CPD~0.757 (5/5)\\
\addlinespace[1pt]
\multicolumn{4}{@{}l}{\textbf{\rev{PA1.7}\enspace Pancreas--spleen median difference}}\\*
\rev{PA1.7a} &
$f=q(P)-q(S)$ &
Higher in healthy (Atr., CPD).  A robust form of the pancreas--spleen difference, a common CT index of fatty pancreas. &
Atr.~0.759 (5/5) \par CPD~0.762 (5/5)\\
\rev{PA1.7b} &
$f=\operatorname{median}_{i\in P}I_i-\operatorname{median}_{i\in S}I_i$ &
Higher in healthy (Fat.).  The same difference with each voxel counted once. &
0.933\\
\addlinespace[1pt]
\multicolumn{4}{@{}l}{\textbf{\rev{PA1.8}\enspace Interior pancreas--spleen mean difference}}\\*
\rev{PA1.8} &
$f=\bar I\big(P^{(3)}\big)-\bar I\big(S^{(3)}\big)$ &
Higher in healthy (Fat.).  Removing a 3\,mm rim of both organs reduces partial-volume effects. &
0.937 (5/5)\\
\addlinespace[1pt]
\multicolumn{4}{@{}l}{\textbf{\rev{PA1.9}\enspace Pancreas--spleen distribution distance}}\\*
\rev{PA1.9} &
$f=\dfrac{W_1\big(\{I_i\}_{i\in P},\{I_i\}_{i\in S}\big)}{\operatorname{IQR}\big(\{I_i\}_{i\in S}\big)}$ &
Higher in atrophy (Atr.).  The whole attenuation distribution of the pancreas departs from that of the spleen, scaled by the spread of the spleen. &
\rev{\rev{0.812}}\\
\addlinespace[1pt]
\multicolumn{4}{@{}l}{\textbf{\rev{PA1.10}\enspace Fat-range fraction}}\\*
\rev{PA1.10} &
$f=V(\{i\in P:-190\le I_i\le-30\})\,/\,V(P)$ &
Higher in atrophy (Atr.); higher in fatty pancreas (Fat.).  The share of fat-like voxels measures the burden of fat replacement. &
Atr.~0.669$^\dagger$ (4/5) \par Fat.~0.927 (5/5)\\
\addlinespace[1pt]
\multicolumn{4}{@{}l}{\textbf{\rev{PA1.11}\enspace Interior fat-range fraction}}\\*
\rev{PA1.11} &
$f=\big|\{i\in P^{(3)}:-190\le I_i\le-30\}\big|\,/\,\big|P^{(3)}\big|$ &
Higher in fatty pancreas (Fat.).  The same share inside a 3\,mm rim, which excludes peripancreatic fat at the boundary. &
0.941 (5/5)\\
\addlinespace[1pt]
\multicolumn{4}{@{}l}{\textbf{\rev{PA1.12}\enspace Fraction below $-30$\,HU}}\\*
\rev{PA1.12} &
$f=|\{i\in P:I_i<-30\}|\,/\,|P|$ &
Higher in fatty pancreas (Fat.).  A one-sided form of the fat-range fraction. &
0.917\\
\addlinespace[1pt]
\multicolumn{4}{@{}l}{\textbf{\rev{PA1.13}\enspace Parenchymal fat-range fraction}}\\*
\rev{PA1.13}$^\ddagger$ &
$R=P\setminus(D\cup W)$,\par$f=V(\{i\in R:-190\le I_i\le-30\})\,/\,V(R)$ &
Higher in chronic disease (CPD).  The fat-range fraction with duct and vein voxels excluded. &
0.668$^\dagger$ (4/5)\\
\addlinespace[1pt]
\multicolumn{4}{@{}l}{\textbf{\rev{PA1.14}\enspace Axis-weighted pancreas--spleen difference}}\\*
\rev{PA1.14} &
$f=\lvert\cos\angle(u_P,u_S)\rvert$\par$\phantom{f}\times\big\lvert\operatorname{median}_{i\in P}I_i-\operatorname{median}_{i\in S}I_i\big\rvert$ &
Higher in fatty pancreas (Fat.).  $u_P$, $u_S$: principal axes. The pancreas--spleen difference carries the signal; the axis term has no clear clinical meaning. &
\rev{\rev{0.829}}\\
\multicolumn{4}{@{}l}{\textit{\rev{PA2}\quad Parenchymal heterogeneity}}\\*[1pt]
\addlinespace[1pt]
\multicolumn{4}{@{}l}{\textbf{\rev{PA2.1}\enspace GLCM homogeneity above independence}}\\*
\rev{PA2.1} &
$H=\sum_{a,b}\dfrac{p_{ab}}{1+(a-b)^2}$, $H_0=\sum_{a,b}\dfrac{\pi_a\pi_b}{1+(a-b)^2}$,\par$f=H-H_0$ &
Higher in atrophy (Atr.) in these training scans.  $p_{ab}$: co-occurrence of 25\,HU bins between 26-neighbors on a 2\,mm grid; $\pi$: its marginal. Positive values mean that neighbors are more alike than the attenuation distribution alone predicts. &
0.845 (5/5)\\
\addlinespace[1pt]
\multicolumn{4}{@{}l}{\textbf{\rev{PA2.2}\enspace GLCM homogeneity}}\\*
\rev{PA2.2} &
$f=\sum_{a,b}\dfrac{p_{ab}}{1+(a-b)^2}$ &
Higher in healthy (Fat.).  12.5\,HU bins on $[-200,200]$\,HU, 2\,mm grid. Fat infiltration makes neighboring tissue less alike. &
0.653$^\dagger$ (1/5)\\
\addlinespace[1pt]
\multicolumn{4}{@{}l}{\textbf{\rev{PA2.3}\enspace Local-mean dispersion, 5\,mm}}\\*
\rev{PA2.3} &
$J_i=\operatorname{mean}\{I_j:j\in P,\lVert x_j-x_i\rVert_2\le5\}$,\par$f=\operatorname{median}_{i\in P}\big|J_i-\operatorname{median}_{k\in P}J_k\big|$ &
Higher in atrophy (Atr.).  Thin parenchyma interleaved with fat gives uneven local attenuation. &
0.819\\
\addlinespace[1pt]
\multicolumn{4}{@{}l}{\textbf{\rev{PA2.4}\enspace Parenchymal local-mean dispersion, 3\,mm}}\\*
\rev{PA2.4}$^\ddagger$ &
$R=P\setminus(D\cup W)$,\par$J_i=\operatorname{mean}\{I_j:j\in R,\lVert x_j-x_i\rVert_2\le3\}$,\par$f=\operatorname{median}_{i\in R}\big|J_i-\operatorname{median}_{k\in R}J_k\big|$ &
Higher in atrophy (Atr.).  The same dispersion at a finer scale, without duct and vein voxels. &
0.814 (5/5)\\
\addlinespace[1pt]
\multicolumn{4}{@{}l}{\textbf{\rev{PA2.5}\enspace Block-mean SD, 10\,mm}}\\*
\rev{PA2.5} &
$\mu_k=\bar I(P\cap B_k)$, $n_k=|P\cap B_k|$,\par$f=\Big(\sum_kn_k(\mu_k-\bar\mu)^2\big/\sum_kn_k\Big)^{1/2}$ &
Higher in atrophy (Atr.); higher in chronic disease (CPD).  $B_k$: 10\,mm cubes; $\bar\mu$: the $n_k$-weighted mean of $\mu_k$. Patchy fat or fibrosis makes block means differ. &
Atr.~0.778 (5/5) \par CPD~0.778 (5/5)\\
\addlinespace[1pt]
\multicolumn{4}{@{}l}{\textbf{\rev{PA2.6}\enspace Interior block-mean SD}}\\*
\rev{PA2.6} &
$\mu_k=\bar I(P^{(2)}\cap B_k)$, $f=\operatorname{SD}_k(\mu_k)$ &
Higher in fatty pancreas (Fat.).  Block means inside a 2\,mm rim, each block counted once; focal fatty infiltration raises the spread. &
0.906\\
\addlinespace[1pt]
\multicolumn{4}{@{}l}{\textbf{\rev{PA2.7}\enspace Head--body--tail mean SD}}\\*
\rev{PA2.7} &
$\mu_k=\bar I(P_k)$, $n_k=|P_k|$, $k=1,2,3$,\par$f=\Big(\sum_kn_k(\mu_k-\bar\mu)^2\big/\sum_kn_k\Big)^{1/2}$ &
Higher in fatty pancreas (Fat.).  Uneven fat distribution along the gland separates the means of the three parts. &
0.812 (5/5)\\
\addlinespace[1pt]
\multicolumn{4}{@{}l}{\textbf{\rev{PA2.8}\enspace Interior attenuation IQR}}\\*
\rev{PA2.8} &
$f=Q_{0.75}\big(\{I_i\}_{i\in P^{(3)}}\big)-Q_{0.25}\big(\{I_i\}_{i\in P^{(3)}}\big)$ &
Higher in fatty pancreas (Fat.).  Mixed fat and parenchyma widen the attenuation distribution. &
0.850 (5/5)\\
\addlinespace[1pt]
\multicolumn{4}{@{}l}{\textbf{\rev{PA2.9}\enspace Attenuation IQR}}\\*
\rev{PA2.9} &
$f=Q_{0.75}\big(\{I_i\}_{i\in P}\big)-Q_{0.25}\big(\{I_i\}_{i\in P}\big)$ &
Higher in fatty pancreas (Fat.).  The same spread over the whole gland. &
\rev{\rev{0.811}}\\
\multicolumn{4}{@{}l}{\textit{\rev{PA3}\quad Volume and thickness}}\\*[1pt]
\addlinespace[1pt]
\multicolumn{4}{@{}l}{\textbf{\rev{PA3.1}\enspace Pancreas volume}}\\*
\rev{PA3.1} &
$f=V(P)$ &
Higher in healthy (Atr., CPD); higher in PNET (PNET).  Smaller in atrophy (median 46 vs 76\,mL) and in PDAC than in PNET (41 vs \rev{61\,mL);} upstream atrophy was not measured, and volume is not adjusted for body size. &
Atr.~0.764 (5/5) \par CPD~0.739 (5/5) \par \rev{PNET~0.681$^\dagger$} (5/5)\\
\addlinespace[1pt]
\multicolumn{4}{@{}l}{\textbf{\rev{PA3.2}\enspace Mean cross-sectional area}}\\*
\rev{PA3.2} &
$f=V(P)/\ell$ &
Higher in healthy (CPD).  $\ell$: the extent of $P$ along $u$. A thinner gland has a smaller mean cross-section. &
0.756 (5/5)\\
\addlinespace[1pt]
\multicolumn{4}{@{}l}{\textbf{\rev{PA3.3}\enspace Surface-to-duct distance}}\\*
\rev{PA3.3}$^\ddagger$ &
$f=\operatorname{med}_a\{d(c_g,D):g\in E(P)\}$ &
Higher in fatty pancreas (Fat.).  The area-weighted median distance from the gland surface to the duct, not a gland thickness; it also depends on how much of the duct is segmented. &
0.739 (5/5)\\
\addlinespace[1pt]
\multicolumn{4}{@{}l}{\textbf{\rev{PA3.4}\enspace Duct-to-contour distance}}\\*
\rev{PA3.4}$^\ddagger$ &
$G=\operatorname{fill}(P\cup D)$,\par$f=\operatorname{med}_a\{d(c_g,\partial G):g\in E(D)\}$ &
Higher in healthy (CPD).  The distance from the duct to the filled gland contour is smaller in chronic pancreatic disease in these data. &
0.740 (5/5)\\
\addlinespace[1pt]
\multicolumn{4}{@{}l}{\textbf{\rev{PA3.5}\enspace Non-lesional parenchymal thickness}}\\*
\rev{PA3.5} &
$Q=P\setminus L$,\par$f=\operatorname{med}_v\{2r_Q(i):i\in Q\}$ &
Higher in PNET (PNET).  The median thickness of the pancreas left after removing the lesion; it also depends on lesion size. &
\rev{0.711} (5/5)\\
\multicolumn{4}{@{}l}{\textit{\rev{PA4}\quad Regional atrophy}}\\*[1pt]
\addlinespace[1pt]
\multicolumn{4}{@{}l}{\textbf{\rev{PA4.1}\enspace Head--body--tail volume imbalance}}\\*
\rev{PA4.1a} &
$p_k=|P_k|/|P|$,\par$f=\Big(\tfrac13\sum_{k=1}^{3}(p_k-\tfrac13)^2\Big)^{1/2}$ &
Higher in atrophy (Atr.).  Tissue loss that is uneven along the gland shifts volume between the three parts. &
0.754 (5/5)\\
\rev{PA4.1b} &
$f=\Big(\tfrac13\sum_{k=1}^{3}(p_k-\tfrac13)^2\Big)^{1/2}$ &
Higher in chronic disease (CPD).  The same imbalance; the covariance that defines $u$ includes the extent of each voxel. &
0.737 (5/5)\\
\addlinespace[1pt]
\multicolumn{4}{@{}l}{\textbf{\rev{PA4.2}\enspace Thickness variation across thirds}}\\*
\rev{PA4.2} &
$m_k=\operatorname{median}\{2r_P(i):i\in P_k\}$,\par$f=\operatorname{SD}_k(m_k)/\operatorname{mean}_k(m_k)$ &
Higher in atrophy (Atr.).  Regional thinning makes the median thickness of the three parts differ. &
0.653$^\dagger$ (3/5)\\
\multicolumn{4}{@{}l}{\textit{\rev{PA5}\quad Contour}}\\*[1pt]
\addlinespace[1pt]
\multicolumn{4}{@{}l}{\textbf{\rev{PA5.1}\enspace Maximum concavity depth}}\\*
\rev{PA5.1} &
$C=(P\oplus K)\ominus K$,\par$f=\max_{i\in\partial P}\big(r_C(i)-r_P(i)\big)$ &
Higher in healthy (Atr.) in these training scans.  $K$: a ball of radius 3\,mm. The deepest indentation that a 3\,mm closing fills (mm); its morphologic meaning is not established. &
0.678$^\dagger$ (5/5)\\
\addlinespace[1pt]
\multicolumn{4}{@{}l}{\textbf{\rev{PA5.2}\enspace Maximum protrusion beyond the smoothed surface}}\\*
\rev{PA5.2} &
$T=\{x:(G_\sigma*\mathds{1}_P)(x)=0.5\}$,\par$f=\max_{g\in E(P)\text{ outside }T}d(c_g,T)$ &
Higher in PDAC (IPMN).  $G_\sigma$: Gaussian with $\sigma=3$\,mm. Larger focal protrusions in PDAC; tumor and remodeling of the background gland are not separated, and the value may follow lesion size. &
0.791 (5/5)\\
\addlinespace[1pt]
\multicolumn{4}{@{}l}{\textbf{\rev{PA5.3}\enspace Protrusion relative to a compact shape}}\\*
\rev{PA5.3} &
$f=h(P)-h(B_P)$ &
Higher in PDAC (IPMN).  $h$: the protrusion depth above; $B_P$: the $|P|$ grid voxels closest to a fixed voxel of $P$, a ball with the same voxel count. Subtracting $h(B_P)$ removes the protrusion that a compact shape of that size already has. &
\rev{0.783} (5/5)\\
\multicolumn{4}{@{}l}{\textit{\rev{PA6}\quad High-attenuation components}}\\*[1pt]
\addlinespace[1pt]
\multicolumn{4}{@{}l}{\textbf{\rev{PA6.1}\enspace $\ge200$\,HU components}}\\*
\rev{PA6.1} &
$f=\big|\mathrm{CC}_{26}(\{i\in P\setminus W:I_i\ge200\})\big|$ &
Higher in healthy (CPD) in these training scans.  Counts components of at least 1\,mm$^3$ above 200\,HU. Only veins are excluded, so in contrast phases the count mainly reflects enhanced vessels; calcification is not separated. &
0.674$^\dagger$ (5/5)\\
\addlinespace[3pt]
\rowcolor{cvprblue!10}\multicolumn{4}{@{}l}{\textbf{\rev{PB}\quad Pancreatic duct}}\\*
\multicolumn{4}{@{}l}{\textit{\rev{PB1}\quad Duct dilation}}\\*[1pt]
\addlinespace[1pt]
\multicolumn{4}{@{}l}{\textbf{\rev{PB1.1}\enspace Maximum duct diameter}}\\*
\rev{PB1.1} &
$f=2\max_{i\in D}r_D(i)$ &
Higher in PDAC (PNET).  A larger diameter is consistent with ductal obstruction or involvement. &
\rev{0.742} (5/5)\\
\addlinespace[1pt]
\multicolumn{4}{@{}l}{\textbf{\rev{PB1.2}\enspace Maximum cross-sectional duct width}}\\*
\rev{PB1.2}$^\ddagger$ &
$f=\max_{s\in\mathcal S}\max_{x,y\in\partial D_s}\lVert x-y\rVert_2$ &
Higher in PDAC (IPMN).  $D_s$: the cross-section of $D$ perpendicular to its centerline at $s$. It represents the strongest focal dilation. &
\rev{0.793} (5/5)\\
\addlinespace[1pt]
\multicolumn{4}{@{}l}{\textbf{\rev{PB1.3}\enspace Upper-tail duct diameter}}\\*
\rev{PB1.3} &
$f=2\,Q^{v}_{0.95}\big(\{r_D(i)\}_{i\in D}\big)$ &
Higher in solid tumors (Cys.).  The 95th-percentile diameter summarizes substantial ductal dilation. &
\upd{0.730} (5/5)\\
\multicolumn{4}{@{}l}{\textit{\rev{PB2}\quad Duct--parenchyma ratio and distribution}}\\*[1pt]
\addlinespace[1pt]
\multicolumn{4}{@{}l}{\textbf{\rev{PB2.1}\enspace Duct to periductal parenchyma}}\\*
\rev{PB2.1}$^\ddagger$ &
$T=\{i\in P\setminus D:d(x_i,D)\le5\}$,\par$f=V(D)/V(T)$ &
Higher in atrophy (Atr.).  The ratio rises when the duct dilates or the surrounding parenchyma thins, as in chronic obstruction. &
0.707 (5/5)\\
\addlinespace[1pt]
\multicolumn{4}{@{}l}{\textbf{\rev{PB2.2}\enspace Duct to parenchyma in duct slabs}}\\*
\rev{PB2.2}$^\ddagger$ &
$U=\bigcup\{U_k:U_k\cap D\ne\emptyset\}$,\par$f=V(D\cap U)/V((P\setminus D)\cap U)$ &
Higher in atrophy (Atr.).  $U_k$: 5\,mm slabs perpendicular to $u$. The same ratio restricted to the part of the gland that contains the duct. &
0.692$^\dagger$ (5/5)\\
\addlinespace[1pt]
\multicolumn{4}{@{}l}{\textbf{\rev{PB2.3}\enspace Duct concentration along the axis}}\\*
\rev{PB2.3}$^\ddagger$ &
$f=\dfrac{\sum_kV(D\cap U_k)^2/V(U_k)}{V(D)}$ &
Higher in chronic disease (CPD).  $U_k$: 10\,mm slabs of $P\cup D$ perpendicular to $u$. The duct-volume-weighted mean of the duct share of each slab; it is high when the duct fills a large part of the slabs that contain it. &
0.660$^\dagger$ (4/5)\\
\multicolumn{4}{@{}l}{\textit{\rev{PB3}\quad Caliber transition}}\\*[1pt]
\addlinespace[1pt]
\multicolumn{4}{@{}l}{\textbf{\rev{PB3.1}\enspace Caliber transition length}}\\*
\rev{PB3.1a}$^\ddagger$ &
$f=s_{0.2}-s_{0.8}$ &
Higher in PDAC (IPMN) in these training scans: a longer, more gradual transition.  Along the duct centerline, for the largest caliber drop $\Delta$ from $d_{\max}$ to $d_{\min}$, $s_{0.2}$ is the first point where the caliber falls to $d_{\min}+0.2\Delta$ and $s_{0.8}$ the last point before it at or above $d_{\min}+0.8\Delta$; drops are found by a scan with hysteresis. &
\rev{0.692$^\dagger$} (5/5)\\
\rev{PB3.1b}$^\ddagger$ &
$f=s_{0.2}-s_{0.8}$ &
Higher in PDAC (IPMN) in these training scans.  The same length, with the largest drop found over all pairs of centerline samples and $s_{0.8}$ the first point where the caliber falls to $d_{\min}+0.8\Delta$. &
\rev{0.664$^\dagger$} (5/5)\\
\addlinespace[3pt]
\rowcolor{cvprblue!10}\multicolumn{4}{@{}l}{\textbf{\rev{PC}\quad Pancreatic lesion}}\\*
\multicolumn{4}{@{}l}{\textit{\rev{PC1}\quad Lesion attenuation relative to the pancreas}}\\*[1pt]
\addlinespace[1pt]
\multicolumn{4}{@{}l}{\textbf{\rev{PC1.1}\enspace Lesion--parenchyma mean difference}}\\*
\rev{PC1.1} &
$R=P\setminus(L\cup D\cup W)$,\par$f=\mu(L)-\mu(R)$ &
Higher in PNET (PNET); higher in PDAC (IPMN); higher in solid tumors (Cys.).  PNET is typically hyperenhancing and PDAC hypoenhancing relative to the pancreas; cystic lesions, including IPMN, are fluid-like and lower than solid tumors. &
\rev{PNET~0.699$^\dagger$} (5/5) \par \rev{IPMN~0.756} (5/5) \par \rev{Cys.~0.737} (5/5)\\
\addlinespace[1pt]
\multicolumn{4}{@{}l}{\textbf{\rev{PC1.2}\enspace Lesion--parenchyma median difference}}\\*
\rev{PC1.2} &
$R=P\setminus(L\cup D\cup W)$,\par$f=q(L)-q(R)$ &
Higher in PNET (PNET); higher in PDAC (IPMN); higher in solid tumors (Cys.).  A robust form of the same contrast. &
\rev{PNET~0.710} (5/5) \par \rev{IPMN~0.747} (5/5) \par \rev{Cys.~0.726} (5/5)\\
\multicolumn{4}{@{}l}{\textit{\rev{PC2}\quad Cystic and solid components}}\\*[1pt]
\addlinespace[1pt]
\multicolumn{4}{@{}l}{\textbf{\rev{PC2.1}\enspace Fluid fraction, 0--30\,HU}}\\*
\rev{PC2.1} &
$f=100\,V(\{i\in L:0\le I_i\le30\})\,/\,V(L)$ &
Higher in PDAC (PNET); higher in IPMN (IPMN).  IPMN has a larger share of voxels in the 0--30\,HU window (median 27\% vs 11\%), which reflects density only; between the solid tumors, a larger fraction may reflect hypovascular or necrotic tissue. &
\rev{PNET~0.706} (5/5) \par \rev{IPMN~0.676$^\dagger$} (5/5)\\
\addlinespace[1pt]
\multicolumn{4}{@{}l}{\textbf{\rev{PC2.2}\enspace Fluid fraction, $-10$--30\,HU}}\\*
\rev{PC2.2} &
$f=100\,V(\{i\in L:-10\le I_i\le30\})\,/\,V(L)$ &
Higher in cystic lesions (Cys.).  The same fraction with a lower bound that admits slightly negative fluid. &
\rev{0.718} (5/5)\\
\addlinespace[1pt]
\multicolumn{4}{@{}l}{\textbf{\rev{PC2.3}\enspace Soft-tissue fraction}}\\*
\rev{PC2.3} &
$f=100\,V(\{i\in L:30<I_i\le150\})\,/\,V(L)$ &
Higher in PDAC (IPMN).  Solid tumor tissue enhances above the fluid range. &
\rev{0.733} (5/5)\\
\addlinespace[1pt]
\multicolumn{4}{@{}l}{\textbf{\rev{PC2.4}\enspace Soft-tissue share of fluid plus soft tissue}}\\*
\rev{PC2.4} &
$f=100\,\dfrac{V(\{i\in L:30<I_i\le150\})}{V(\{i\in L:0\le I_i\le150\})}$ &
Higher in PDAC (IPMN).  The solid share of the fluid and soft-tissue voxels. &
\rev{0.698$^\dagger$} (5/5)\\
\addlinespace[1pt]
\multicolumn{4}{@{}l}{\textbf{\rev{PC2.5}\enspace Fluid or soft-tissue fraction}}\\*
\rev{PC2.5} &
$f=100\,V(\{i\in L:0\le I_i\le150\})\,/\,V(L)$ &
Higher in PDAC (IPMN).  The share of lesion voxels within the fluid and soft-tissue range. &
\rev{0.670$^\dagger$} (5/5)\\
\multicolumn{4}{@{}l}{\textit{\rev{PC3}\quad Low-attenuation regions}}\\*[1pt]
\addlinespace[1pt]
\multicolumn{4}{@{}l}{\textbf{\rev{PC3.1}\enspace Low-attenuation regions, 0--30\,HU}}\\*
\rev{PC3.1a} &
$\{L_j\}_{j=1}^{J}=\mathrm{CC}_{26}(L)$, $Q_j=\{i\in L_j:0\le I_i\le30\}$,\par$n_j=\sum_{C\in\mathrm{CC}_6(Q_j)}\mathds{1}[V(C)\ge10]$, $f=J^{-1}\sum_jn_j$ &
Higher in PDAC (IPMN) in these training scans.  Counts separate connected regions of 0--30\,HU voxels per lesion; they are not cyst locules, and solid tumors break into more regions than a cyst, which falls in the window as one block. &
\upd{0.798} (5/5)\\
\rev{PC3.1b} &
$Q=\{i\in L:0\le I_i\le30\}$,\par$f=\sum_{C\in\mathrm{CC}_6(Q)}\mathds{1}[V(C)\ge10]$ &
Higher in PDAC (IPMN) in these training scans.  The same count over all lesion voxels. &
\rev{0.773} (5/5)\\
\addlinespace[1pt]
\multicolumn{4}{@{}l}{\textbf{\rev{PC3.2}\enspace Low-attenuation regions, $-10$--30\,HU}}\\*
\rev{PC3.2a} &
$Q_j=\{i\in L_j:-10\le I_i\le30\}$,\par$n_j=\sum_{C\in\mathrm{CC}_6(Q_j)}\mathds{1}[V(C)\ge10]$, $f=J^{-1}\sum_jn_j$ &
Higher in solid tumors (Cys.) in these training scans.  The per-lesion count with the window $-10$--30\,HU. &
\rev{0.742} (5/5)\\
\rev{PC3.2b} &
$Q=\{i\in L:-10\le I_i\le30\}$,\par$f=\sum_{C\in\mathrm{CC}_6(Q)}\mathds{1}[V(C)\ge10]$ &
Higher in solid tumors (Cys.) in these training scans.  The same count over all lesion voxels. &
\rev{0.693$^\dagger$} (5/5)\\
\multicolumn{4}{@{}l}{\textit{\rev{PC4}\quad Core--rim difference}}\\*[1pt]
\addlinespace[1pt]
\multicolumn{4}{@{}l}{\textbf{\rev{PC4.1}\enspace Core--rim mean difference}}\\*
\rev{PC4.1} &
$C=\{i\in L:r_L(i)>2\}$, $B=L\setminus C$,\par$f=\mu(C)-\mu(B)$ &
Higher in PNET (PNET).  Compares the lesion center with a 2\,mm rim; central necrosis or rim enhancement makes the difference negative. &
\rev{0.661$^\dagger$} (4/5)\\
\addlinespace[1pt]
\multicolumn{4}{@{}l}{\textbf{\rev{PC4.2}\enspace Core--rim median difference}}\\*
\rev{PC4.2} &
$C=\{i\in L:r_L(i)>2\}$, $B=L\setminus C$,\par$f=q(C)-q(B)$ &
Higher in solid tumors (Cys.).  A robust form of the same difference. &
\rev{0.671$^\dagger$} (5/5)\\
\multicolumn{4}{@{}l}{\textit{\rev{PC5}\quad Shape}}\\*[1pt]
\addlinespace[1pt]
\multicolumn{4}{@{}l}{\textbf{\rev{PC5.1}\enspace Surface-to-volume ratio}}\\*
\rev{PC5.1} &
$f=A(L)/V(L)$ &
Higher in IPMN (IPMN).  Surface area over volume, in mm$^{-1}$; it is $3/R$ for a sphere and so mainly follows lesion size. &
\rev{\rev{0.858}}\\
\addlinespace[1pt]
\multicolumn{4}{@{}l}{\textbf{\rev{PC5.2}\enspace Surface roughness}}\\*
\rev{PC5.2} &
$f=\dfrac{\sum_{k}\sum_{g\in E_k}a_g\lVert c_g-m_g\rVert_2}{\sigma\sum_k\sum_{g\in E_k}a_g}$ &
Higher in IPMN (IPMN).  $E_k$: exposed faces of component $k$; $m_g$: the Gaussian-weighted mean of nearby face centers ($\sigma=2$\,mm). It is the local displacement of the surface from its smoothed version, which also grows for small, strongly curved lesions. &
\rev{0.846} (5/5)\\
\addlinespace[1pt]
\multicolumn{4}{@{}l}{\textbf{\rev{PC5.3}\enspace Sphericity}}\\*
\rev{PC5.3} &
$f=\pi^{1/3}(6V)^{2/3}/A$ &
Higher in cystic lesions (Cys.).  $V$ and $A$: volume and surface area of the largest component. Cysts are rounder. &
\upd{0.679$^\dagger$} (5/5)\\
\multicolumn{4}{@{}l}{\textit{\rev{PC6}\quad Margin sharpness}}\\*[1pt]
\addlinespace[1pt]
\multicolumn{4}{@{}l}{\textbf{\rev{PC6.1}\enspace Margin sharpness}}\\*
\rev{PC6.1} &
$H=\operatorname{med}_a\Big\{\dfrac{|I_i-I_j|}{\lVert x_i-x_j\rVert_2}:(i,j)\in\mathcal E\Big\}$,\par$f=H\,/\,|q(L_{\partial})-q(L^{c}_{\partial})|$ &
Higher in PDAC (PNET) in these training scans.  $\mathcal E$: face-adjacent voxel pairs across the lesion boundary; $L_\partial$, $L^c_\partial$: their inner and outer voxels. The gradient (mm$^{-1}$) is divided by the contrast across the boundary, so low-contrast lesions give large values; it is not read as margin sharpness. &
\rev{0.691$^\dagger$} (5/5)\\
\multicolumn{4}{@{}l}{\textit{\rev{PC7}\quad Lesion high attenuation}}\\*[1pt]
\addlinespace[1pt]
\multicolumn{4}{@{}l}{\textbf{\rev{PC7.1}\enspace High-attenuation volume}}\\*
\rev{PC7.1} &
$\tau=\max(200,\,q(L)+150)$,\par$f=V(\{i\in L:I_i\ge\tau\})$ &
Higher in solid tumors (Cys.).  The threshold rises with the lesion median; in contrast phases enhanced vessels and stents can still exceed it. &
\rev{0.695$^\dagger$} (5/5)\\
\multicolumn{4}{@{}l}{\textit{\rev{PC8}\quad Lesion size}}\\*[1pt]
\addlinespace[1pt]
\multicolumn{4}{@{}l}{\textbf{\rev{PC8.1}\enspace Lesion volume}}\\*
\rev{PC8.1} &
$f=V(L)$ &
Higher in PDAC (IPMN).  Lesion burden. &
\rev{\rev{0.823}}\\
\addlinespace[1pt]
\multicolumn{4}{@{}l}{\textbf{\rev{PC8.2}\enspace Maximum lesion diameter}}\\*
\rev{PC8.2} &
$f=\max_{x,y\in C^*}\lVert x-y\rVert_2$ &
Higher in PDAC (IPMN).  $C^*$: the largest component of $L$. &
\rev{0.813} (5/5)\\
\addlinespace[3pt]
\rowcolor{cvprblue!10}\multicolumn{4}{@{}l}{\textbf{\rev{PD}\quad Lesion and surrounding structures}}\\*
\multicolumn{4}{@{}l}{\textit{\rev{PD1}\quad Pancreatic involvement}}\\*[1pt]
\addlinespace[1pt]
\multicolumn{4}{@{}l}{\textbf{\rev{PD1.1}\enspace Lesion occupation}}\\*
\rev{PD1.1} &
$f=V(L)/V(P\cup L)$ &
Higher in PDAC (IPMN); higher in solid tumors (Cys.).  A larger fraction indicates more extensive replacement or occupation of the gland. The Cys. version is multiplied by 100 (percent); the IPMN version is a fraction. &
IPMN~0.872 (5/5) \par \rev{Cys.~0.777} (5/5)\\
\addlinespace[1pt]
\multicolumn{4}{@{}l}{\textbf{\rev{PD1.2}\enspace Lesion to pancreas volume}}\\*
\rev{PD1.2} &
$f=V(L)/V(P)$ &
Higher in PDAC (IPMN).  The same occupation with the pancreas alone as reference. &
\rev{\rev{0.799}}\\
\multicolumn{4}{@{}l}{\textit{\rev{PD2}\quad Exophytic growth}}\\*[1pt]
\addlinespace[1pt]
\multicolumn{4}{@{}l}{\textbf{\rev{PD2.1}\enspace Exophytic surface fraction}}\\*
\rev{PD2.1} &
$f=100\,\dfrac{\sum_{g\in E(L)\cap E(P\cup L)}a_g}{\sum_{g\in E(L)}a_g}$ &
Higher in solid tumors (Cys.).  The share of the lesion surface that does not border the pancreas; it is large for exophytic lesions. &
\rev{0.683$^\dagger$} (5/5)\\
\multicolumn{4}{@{}l}{\textit{\rev{PD3}\quad Vascular contact}}\\*[1pt]
\addlinespace[1pt]
\multicolumn{4}{@{}l}{\textbf{\rev{PD3.1}\enspace Venous contact area}}\\*
\rev{PD3.1} &
$f=A_2$, $A_t=\sum_{g\in E(W)}a_g\,\mathds{1}[d(c_g,L)\le t]$ &
Higher in PDAC (IPMN); higher in solid tumors (Cys.).  The venous surface within 2\,mm of the lesion. Tumor--vessel contact is a resectability criterion for PDAC. &
\rev{IPMN~0.791} (5/5) \par \rev{Cys.~0.725} (5/5)\\
\addlinespace[1pt]
\multicolumn{4}{@{}l}{\textbf{\rev{PD3.2}\enspace Venous contact ratio}}\\*
\rev{PD3.2} &
$f=A_2/A_{10}$ &
Higher in PDAC (IPMN); higher in solid tumors (Cys.).  The share of the venous surface near the lesion that is in contact with it. The IPMN version is multiplied by 100 (percent); the Cys. version is a plain ratio. &
\rev{IPMN~0.796} (5/5) \par \rev{Cys.~0.729} (5/5)\\
\addlinespace[1pt]
\multicolumn{4}{@{}l}{\textbf{\rev{PD3.3}\enspace Venous contact percentage}}\\*
\rev{PD3.3} &
$f=100\,A_2\,/\,\sum_{g\in E(W)}a_g$ &
Higher in PDAC (IPMN).  The contact area relative to the whole venous surface. &
\rev{0.786} (5/5)\\
\addlinespace[1pt]
\multicolumn{4}{@{}l}{\textbf{\rev{PD3.4}\enspace Arterial centerline contact length}}\\*
\rev{PD3.4} &
$f=\int_{\mathcal T}\mathds{1}\big[d(p,L)\le\rho(p)+2\big]\,dp$ &
Higher in PDAC (IPMN).  $\mathcal T$: the SMA centerline; $\rho(p)$: the local vessel radius. The length of artery the lesion abuts. &
\rev{0.693$^\dagger$} (5/5)\\
\addlinespace[1pt]
\multicolumn{4}{@{}l}{\textbf{\rev{PD3.5}\enspace Area-weighted arterial contact length}}\\*
\rev{PD3.5} &
$f=\sum_{e}\ell_e\,w_e$ &
Higher in solid tumors (Cys.).  $e$: SMA skeleton edges of length $\ell_e$; $w_e$: the share of the arterial surface mapped to $e$ that lies within 2\,mm of $L$. &
\upd{0.693$^\dagger$} (5/5)\\
\addlinespace[1pt]
\multicolumn{4}{@{}l}{\textbf{\rev{PD3.6}\enspace Longest continuous arterial contact}}\\*
\rev{PD3.6} &
$f=\max_k\ell(\mathcal H_k)$ &
Higher in solid tumors (Cys.).  $\mathcal H_k$: connected runs of SMA skeleton edges whose surface lies within 2\,mm of $L$. &
\rev{0.689$^\dagger$} (5/5)\\
\end{longtable}
}

%% file: sections/E-liver-features.tex
{\scriptsize
\setlength{\tabcolsep}{4pt}
\renewcommand{\arraystretch}{1.1}
\begin{longtable}{@{}F{0.05\textwidth}F{0.27\textwidth}F{0.24\textwidth}F{0.19\textwidth}F{0.18\textwidth}@{}}
\caption{\textbf{Descriptor catalog of the liver formulas.} Each descriptor is defined once by the region it measures, the measurement, and the reference it is compared with; Tab.~\ref{tab:liver-formulas} gives its formulas under the same label.}
\label{tab:liver-descriptors}\\
\toprule
Label & Descriptor & Region & Measurement & Reference\\
\midrule
\endfirsthead
\toprule
Label & Descriptor & Region & Measurement & Reference\\
\midrule
\endhead
\bottomrule
\endfoot
\rowcolor{cvprblue!10}\multicolumn{5}{@{}l}{\textbf{\rev{LA}\quad Liver parenchyma}}\\*
\multicolumn{5}{@{}l}{\textit{\rev{LA1}\quad Attenuation level}}\\*[1pt]
\rev{LA1.1} & Segment median attenuation & Each Couinaud segment & Median & Absolute HU\\
\rev{LA1.2} & Segment mean attenuation & Each Couinaud segment & Mean & Absolute HU\\
\rev{LA1.3} & Segment RMS attenuation & Each Couinaud segment & Root mean square & Absolute HU\\
\rev{LA1.4} & Segment P90 attenuation & Each Couinaud segment & 90th percentile & Absolute HU\\
\rev{LA1.5} & Segment P10 attenuation & Each Couinaud segment & 10th percentile & Absolute HU\\
\rev{LA1.6} & Whole-liver mean attenuation & Liver, vessels included & Mean & Absolute HU\\
\rev{LA1.7} & Whole-liver median attenuation & Liver, vessels included & Median & Absolute HU\\
\rev{LA1.8} & Parenchymal mean attenuation & Liver $-$ vessels & Mean & Absolute HU\\
\rev{LA1.9} & Parenchymal median attenuation & Liver $-$ vessels & Median & Absolute HU\\
\rev{LA1.10} & Background liver attenuation & Liver $-$ lesions $-$ vessels, eroded & Median & Absolute HU\\
\rev{LA1.11} & Segment energy & Each Couinaud segment & Sum of squared HU & None\\
\multicolumn{5}{@{}l}{\textit{\rev{LA2}\quad Attenuation distribution}}\\*[1pt]
\rev{LA2.1} & RMS over absolute median & Liver & Ratio & Median of the same region\\
\rev{LA2.2} & Attenuation skewness & Liver & Third standardized moment & Its own SD\\
\multicolumn{5}{@{}l}{\textit{\rev{LA3}\quad Liver size}}\\*[1pt]
\rev{LA3.1} & Liver volume & Liver & Volume & None\\
\rev{LA3.2} & Maximum liver diameter & Liver & Largest point distance & None\\
\multicolumn{5}{@{}l}{\textit{\rev{LA4}\quad Lobar and segmental redistribution}}\\*[1pt]
\rev{LA4.1} & Caudate to right-liver volume & Segments I and V--VIII & Volume ratio & Right-liver volume\\
\rev{LA4.2} & Caudate fraction & Segment I & Volume fraction & Liver volume\\
\rev{LA4.3} & Left-lateral fraction & Segments II--III & Volume fraction & Liver volume\\
\rev{LA4.4} & Segment IV share & Segments I--IV & Volume ratio & Left-liver and caudate volume\\
\rev{LA4.5} & Segment II to IV volume & Segments II and IV & Volume ratio & Segment IV volume\\
\rev{LA4.6} & Segment II to VI volume & Segments II and VI & Volume ratio & Segment VI volume\\
\addlinespace[3pt]
\rowcolor{cvprblue!10}\multicolumn{5}{@{}l}{\textbf{\rev{LB}\quad Individual lesion}}\\*
\multicolumn{5}{@{}l}{\textit{\rev{LB1}\quad Attenuation and low-attenuation components}}\\*[1pt]
\rev{LB1.1} & Core median attenuation & Lesion core ($\rho>2/3$) & Median & Absolute HU\\
\rev{LB1.2} & Middle-layer median attenuation & Lesion middle layer & Median & Absolute HU\\
\rev{LB1.3} & Lesion P10 attenuation & Lesion & 10th percentile & Absolute HU\\
\rev{LB1.4} & Core low-attenuation fraction & Lesion core & Fraction $\le30$\,HU & Fixed HU threshold\\
\rev{LB1.5} & Core fraction below the liver ring & Lesion core & Fraction $\le$ ring $-20$\,HU & Surrounding liver ring\\
\rev{LB1.6} & Near-water fraction & Lesion & Fraction in $[-10,20]$\,HU & Fixed HU range\\
\rev{LB1.7} & Lesion--liver attenuation difference & Lesion & Median difference & Background liver\\
\rev{LB1.8} & Central relative attenuation & Lesion layer $\rho\ge0.8$ & Median difference & Background liver\\
\rev{LB1.9} & Adaptive core low fraction & Lesion core ($\rho>0.75$) & Fraction below liver $-\delta$ & Background liver\\
\multicolumn{5}{@{}l}{\textit{\rev{LB2}\quad Core--rim difference}}\\*[1pt]
\rev{LB2.1} & Rim--core symmetric contrast & Rim and core & Normalized difference of medians & The lesion itself\\
\rev{LB2.2} & Shell--interior mean difference & 2\,mm shell and interior & Difference of means & The lesion itself\\
\rev{LB2.3} & Radial attenuation slope & Lesion, normalized depth & Least-squares slope & The lesion itself\\
\rev{LB2.4} & Low-attenuation centrality & Low-attenuation core voxels & Centroid offset & Equivalent radius\\
\multicolumn{5}{@{}l}{\textit{\rev{LB3}\quad Bright rim}}\\*[1pt]
\rev{LB3.1} & Thin bright-rim fraction & Outer 30\% of depth & Fraction $>$ core $+10$\,HU & Lesion core\\
\rev{LB3.2} & Bright-rim fraction & Rim ($\rho\le1/3$) & Fraction $>$ core $+10$\,HU & Lesion core\\
\multicolumn{5}{@{}l}{\textit{\rev{LB4}\quad Discontinuous peripheral enhancement}}\\*[1pt]
\rev{LB4.1} & Bright rim islands & Rim & Number of 26-connected islands & Lesion core\\
\rev{LB4.2} & Largest bright-island share & Rim & Largest island over all & Lesion core\\
\rev{LB4.3} & Bright sector count & Up to 32 rim sectors & Number of sectors & Lesion core\\
\rev{LB4.4} & Bright sector fraction & Non-empty rim sectors & Fraction of sectors & Lesion core\\
\rev{LB4.5} & Bright sector entropy & Up to 32 rim sectors & Shannon entropy & Lesion core\\
\rev{LB4.6} & Bright-sector continuity & 26 rim sectors ($\rho\le0.25$) & Largest adjacent group & Background liver\\
\rev{LB4.7} & Bright-sector groups & 26 rim sectors ($\rho\le0.25$) & Number of adjacent groups & Background liver\\
\multicolumn{5}{@{}l}{\textit{\rev{LB5}\quad Internal heterogeneity}}\\*[1pt]
\rev{LB5.1} & Lesion HU entropy & Lesion & Histogram entropy & None\\
\rev{LB5.2} & Lesion HU IQR & Lesion & Interquartile range & None\\
\rev{LB5.3} & Lesion HU MAD & Lesion & Median absolute deviation & None\\
\rev{LB5.4} & Sector HU dispersion & Direction sectors of the lesion & Scaled MAD of sector medians & The lesion itself\\
\multicolumn{5}{@{}l}{\textit{\rev{LB6}\quad Shape}}\\*[1pt]
\rev{LB6.1} & Sphericity & Lesion & Volume over surface area & None\\
\rev{LB6.2} & Whitened sphericity & Lesion, whitened & Volume over surface area & Lesion covariance\\
\rev{LB6.3} & Solidity & Lesion & Volume fraction of the convex hull & Convex-hull volume\\
\multicolumn{5}{@{}l}{\textit{\rev{LB9}\quad Lesion size}}\\*[1pt]
\rev{LB9.1} & Lesion volume & Lesion & Volume & None\\
\rev{LB9.2} & Equivalent diameter & Lesion & Diameter of the equal-volume sphere & None\\
\multicolumn{5}{@{}l}{\textit{\rev{LBM}\quad Multi-descriptor lesion models}}\\*[1pt]
\rev{LBM.1} & Rim and capsule model & Lesions & Attention MIL, 13 descriptors & Training lesions\\
\rev{LBM.2} & Internal composition model & Lesions & Attention MIL, 13 descriptors & Training lesions\\
\rev{LBM.3} & All-descriptor model & Lesions & Attention MIL, 33 descriptors & Training lesions\\
\addlinespace[3pt]
\rowcolor{cvprblue!10}\multicolumn{5}{@{}l}{\textbf{\rev{LC}\quad Lesions as a group}}\\*
\multicolumn{5}{@{}l}{\textit{\rev{LC1}\quad Multiplicity}}\\*[1pt]
\rev{LC1.1} & Lesion count & All lesions & Number of components & None\\
\multicolumn{5}{@{}l}{\textit{\rev{LC2}\quad Burden and dominant lesion}}\\*[1pt]
\rev{LC2.1} & Lesion--liver volume fraction & All lesions & Volume fraction & Liver volume\\
\rev{LC2.2} & Mean segment occupancy & All lesions $\times$ segments & Mean volume fraction & Segment volumes\\
\rev{LC2.3} & Dominant-lesion share & All lesions & Largest over total volume & Total lesion volume\\
\multicolumn{5}{@{}l}{\textit{\rev{LC3}\quad Spatial spread}}\\*[1pt]
\rev{LC3.1} & Mean nearest-neighbor distance & Lesion centroids & Distance & None\\
\rev{LC3.2} & Normalized nearest-neighbor distance & Lesion centroids & Distance over size & Total lesion volume\\
\rev{LC3.3} & Involved-segment fraction & All lesions $\times$ segments & Fraction of segments & Eight segments\\
\rev{LC3.4} & Effective involved-segment fraction & All lesions $\times$ segments & Exponential of entropy & Eight segments\\
\end{longtable}
}

{\scriptsize
\setlength{\tabcolsep}{4pt}
\renewcommand{\arraystretch}{1.12}
\begin{longtable}{@{}F{0.055\textwidth}F{0.33\textwidth}F{0.385\textwidth}F{0.135\textwidth}@{}}
\caption{\textbf{All liver formulas.} Grouped by object and sign; the label extends the descriptor label of Tab.~\ref{tab:liver-descriptors} (\rev{LA1.1a} and \rev{LA1.1b}: two formulas of descriptor \rev{LA1.1}), and a bold row names the descriptor. $r_F$: single-feature training out-of-fold AUC, with the number of outer folds that kept the formula; one line per task when a formula is used in several. $^\dagger$\,$r_F<0.70$.}
\label{tab:liver-formulas}\\
\toprule
Label & Definition & Observed direction and interpretation & $r_F$\\
\midrule
\endfirsthead
\toprule
Label & Definition & Observed direction and interpretation & $r_F$\\
\midrule
\endhead
\bottomrule
\endfoot
\rowcolor{cvprblue!10}\multicolumn{4}{@{}l}{\textbf{\rev{LA}\quad Liver parenchyma}}\\*
\multicolumn{4}{@{}l}{\textit{\rev{LA1}\quad Attenuation level}}\\*[1pt]
\addlinespace[1pt]
\multicolumn{4}{@{}l}{\textbf{\rev{LA1.1}\enspace Segment median attenuation}}\\*
\rev{LA1.1a} &
$z_s=q(S_s)$ for $s=1,\ldots,8$,\par $f=\operatorname{med}_s z_s$ &
Higher in healthy liver (Stea., CLD).  Fat lowers liver attenuation; the median over the eight segments tolerates one atypical segment. &
Stea.~0.854 \par CLD~0.842\\
\rev{LA1.1b} &
$z_s=q(S_s)$ for $s=1,\ldots,8$,\par $f=Q_{0.9}(z_1,\ldots,z_8)$ &
Higher in healthy liver (Cirr.).  The value is low only when nearly all segments are low. &
0.765\\
\addlinespace[1pt]
\multicolumn{4}{@{}l}{\textbf{\rev{LA1.2}\enspace Segment mean attenuation}}\\*
\rev{LA1.2a} &
$z_s=\mu(S_s)$ for $s=1,\ldots,8$,\par $f=\operatorname{med}_s z_s$ &
Higher in healthy liver (Stea.).  The mean instead of the median within each segment. &
0.845\\
\rev{LA1.2b} &
$z_s=\mu(S_s)$ for $s=1,\ldots,8$,\par $f=Q_{0.9}(z_1,\ldots,z_8)$ &
Higher in healthy liver (Cirr., CLD).  The mean within each segment, summarized by the upper segment value. &
Cirr.~0.759 \par CLD~0.831\\
\addlinespace[1pt]
\multicolumn{4}{@{}l}{\textbf{\rev{LA1.3}\enspace Segment RMS attenuation}}\\*
\rev{LA1.3a} &
$z_s=\bigl(|S_s|^{-1}\sum_{i\in S_s}I_i^2\bigr)^{1/2}$ for $s=1,\ldots,8$,\par $f=\operatorname{med}_s z_s$ &
Higher in healthy liver (Stea., CLD).  The root mean square follows the mean attenuation and also grows with its spread. &
Stea.~0.842 \par CLD~0.835\\
\rev{LA1.3b} &
$z_s=\bigl(|S_s|^{-1}\sum_{i\in S_s}I_i^2\bigr)^{1/2}$ for $s=1,\ldots,8$,\par $f=Q_{0.9}(z_1,\ldots,z_8)$ &
Higher in healthy liver (Cirr.).  The root mean square, summarized by the upper segment value. &
0.774\\
\addlinespace[1pt]
\multicolumn{4}{@{}l}{\textbf{\rev{LA1.4}\enspace Segment P90 attenuation}}\\*
\rev{LA1.4a} &
$z_s=Q_{0.9}(S_s)$ for $s=1,\ldots,8$,\par $f=\operatorname{med}_s z_s$ &
Higher in healthy liver (Stea., CLD).  The upper tail of each segment; it falls when the whole parenchyma is darker. &
Stea.~0.827 \par CLD~0.820\\
\rev{LA1.4b} &
$z_s=Q_{0.9}(S_s)$ for $s=1,\ldots,8$,\par $f=Q_{0.9}(z_1,\ldots,z_8)$ &
Higher in healthy liver (Cirr.).  The upper tail of each segment, summarized by the upper segment value. &
0.774\\
\addlinespace[1pt]
\multicolumn{4}{@{}l}{\textbf{\rev{LA1.5}\enspace Segment P10 attenuation}}\\*
\rev{LA1.5} &
$z_s=Q_{0.1}(S_s)$ for $s=1,\ldots,8$,\par $f=Q_{0.9}(z_1,\ldots,z_8)$ &
Higher in healthy liver (Stea., CLD).  The lower tail of each segment; fat moves it toward lower values. &
Stea.~0.816 \par CLD~0.794\\
\addlinespace[1pt]
\multicolumn{4}{@{}l}{\textbf{\rev{LA1.6}\enspace Whole-liver mean attenuation}}\\*
\rev{LA1.6} &
$f=\mu(H)$ &
Higher in healthy liver (Stea., Cirr., CLD).  Mean attenuation of the whole liver mask, vessels included. &
Stea.~0.742 (5/5) \par Cirr.~0.665$^\dagger$ (5/5) \par CLD~0.734 (5/5)\\
\addlinespace[1pt]
\multicolumn{4}{@{}l}{\textbf{\rev{LA1.7}\enspace Whole-liver median attenuation}}\\*
\rev{LA1.7} &
$f=q(H)$ &
Higher in healthy liver (Stea.).  Median attenuation of the whole liver mask, vessels included. &
0.763 (5/5)\\
\addlinespace[1pt]
\multicolumn{4}{@{}l}{\textbf{\rev{LA1.8}\enspace Parenchymal mean attenuation}}\\*
\rev{LA1.8} &
$f=\mu(H\setminus W)$ &
Higher in healthy liver (CLD).  Excluding vessels leaves the attenuation of the parenchyma. &
0.801 (5/5)\\
\addlinespace[1pt]
\multicolumn{4}{@{}l}{\textbf{\rev{LA1.9}\enspace Parenchymal median attenuation}}\\*
\rev{LA1.9} &
$f=q(H\setminus W)$ &
Higher in healthy liver (Stea.).  A robust form of the parenchymal attenuation. &
0.840 (5/5)\\
\addlinespace[1pt]
\multicolumn{4}{@{}l}{\textbf{\rev{LA1.10}\enspace Background liver attenuation}}\\*
\rev{LA1.10} &
$f=\Lambda$ &
Higher in benign solid lesions (HCC).  Attenuation of the liver around the lesions; it describes the background liver, not the lesion. &
0.768\\
\addlinespace[1pt]
\multicolumn{4}{@{}l}{\textbf{\rev{LA1.11}\enspace Segment energy}}\\*
\rev{LA1.11a} &
$z_s=\sum_{i\in S_s}I_i^2$ for $s=1,\ldots,8$,\par $f=\operatorname{med}_s z_s$ &
Higher in healthy liver (Stea., Cirr., CLD).  The sum of squared HU grows with both segment size and attenuation. &
Stea.~0.765 \par Cirr.~0.804 \par CLD~0.804\\
\rev{LA1.11b} &
$z_s=\sum_{i\in S_s}I_i^2$ for $s=1,\ldots,8$,\par $f=Q_{0.9}(z_1,\ldots,z_8)$ &
Higher in healthy liver (Stea., Cirr., CLD).  The same sum, summarized by the upper segment value. &
Stea.~0.764 \par Cirr.~0.787 \par CLD~0.799\\
\multicolumn{4}{@{}l}{\textit{\rev{LA2}\quad Attenuation distribution}}\\*[1pt]
\addlinespace[1pt]
\multicolumn{4}{@{}l}{\textbf{\rev{LA2.1}\enspace RMS over absolute median}}\\*
\rev{LA2.1} &
$f=\dfrac{(|H|^{-1}\sum_{i\in H}I_i^2)^{1/2}}{|q(H)|+\epsilon}$ &
Higher in steatosis (Stea.).  Root mean square over the absolute median ($\epsilon$: a small constant); it rises when the median is near 0\,HU, when the mean departs from the median, and with the spread, so it is not a pure dispersion measure. &
0.841\\
\addlinespace[1pt]
\multicolumn{4}{@{}l}{\textbf{\rev{LA2.2}\enspace Attenuation skewness}}\\*
\rev{LA2.2} &
$f=m_3/m_2^{3/2}$,\par $m_r$: $r$-th central moment of $I$ over $H$ &
Higher in steatosis (Stea.).  Asymmetry of the liver HU histogram. &
0.669$^\dagger$ (5/5)\\
\multicolumn{4}{@{}l}{\textit{\rev{LA3}\quad Liver size}}\\*[1pt]
\addlinespace[1pt]
\multicolumn{4}{@{}l}{\textbf{\rev{LA3.1}\enspace Liver volume}}\\*
\rev{LA3.1} &
$f=V(H)/1000$ (mL) &
Higher in steatosis (Stea.).  Liver volume is larger in the steatosis group; it is not adjusted for body size. &
0.733 (5/5)\\
\addlinespace[1pt]
\multicolumn{4}{@{}l}{\textbf{\rev{LA3.2}\enspace Maximum liver diameter}}\\*
\rev{LA3.2} &
$f=\max_{x,y\in H}\lVert x-y\rVert_2$, over voxel corners &
Higher in steatosis (Stea.).  The largest three-dimensional extent of the liver; not adjusted for body size. &
0.689$^\dagger$ (5/5)\\
\multicolumn{4}{@{}l}{\textit{\rev{LA4}\quad Lobar and segmental redistribution}}\\*[1pt]
\addlinespace[1pt]
\multicolumn{4}{@{}l}{\textbf{\rev{LA4.1}\enspace Caudate to right-liver volume}}\\*
\rev{LA4.1} &
$f=V(S_1)/V(S_5\cup S_6\cup S_7\cup S_8)$ &
Higher in cirrhosis (Cirr.).  The ratio is higher in cirrhosis; the data do not separate a larger caudate from a smaller right liver. &
0.774 (5/5)\\
\addlinespace[1pt]
\multicolumn{4}{@{}l}{\textbf{\rev{LA4.2}\enspace Caudate fraction}}\\*
\rev{LA4.2} &
$f=100\,V(S_1)/V(H)$ &
Higher in cirrhosis (Cirr.).  The caudate share of the whole liver. &
0.763 (5/5)\\
\addlinespace[1pt]
\multicolumn{4}{@{}l}{\textbf{\rev{LA4.3}\enspace Left-lateral fraction}}\\*
\rev{LA4.3} &
$f=100\,V(S_2\cup S_3)/V(H)$ &
Higher in cirrhosis (Cirr.).  The left lateral segments take a larger share of the liver in cirrhosis. &
0.749 (5/5)\\
\addlinespace[1pt]
\multicolumn{4}{@{}l}{\textbf{\rev{LA4.4}\enspace Segment IV share}}\\*
\rev{LA4.4} &
$f=V(S_4)/V(S_1\cup S_2\cup S_3\cup S_4)$ &
Higher in healthy liver (Cirr.).  Segment IV takes a smaller share of segments I--IV in cirrhosis; the data do not show which segments change. &
Cirr.~0.863\\
\addlinespace[1pt]
\multicolumn{4}{@{}l}{\textbf{\rev{LA4.5}\enspace Segment II to IV volume}}\\*
\rev{LA4.5} &
$f=V(S_2)/V(S_4)$ &
Higher in cirrhosis (Cirr., \rev{CLD}).  Segment II only (not the whole left lateral lobe) over segment IV; the data do not show which volume changes. &
\rev{CLD~0.654$^\dagger$} \par Cirr.~0.834\\
\addlinespace[1pt]
\multicolumn{4}{@{}l}{\textbf{\rev{LA4.6}\enspace Segment II to VI volume}}\\*
\rev{LA4.6} &
$f=V(S_2)/V(S_6)$ &
Higher in cirrhosis (Cirr.).  Segment II over segment VI only; the data do not show which volume changes. &
Cirr.~0.776\\
\addlinespace[3pt]
\rowcolor{cvprblue!10}\multicolumn{4}{@{}l}{\textbf{\rev{LB}\quad Individual lesion}}\\*
\multicolumn{4}{@{}l}{\textit{\rev{LB1}\quad Attenuation and low-attenuation components}}\\*[1pt]
\addlinespace[1pt]
\multicolumn{4}{@{}l}{\textbf{\rev{LB1.1}\enspace Core median attenuation}}\\*
\rev{LB1.1a} &
$d_k=q(C_k)$,\par $f=\operatorname{top}_2(d)$ &
Higher in liver metastases (Cyst); higher in malignant lesions (Mal.).  Cysts have a near-water core, solid and malignant lesions a soft-tissue core. &
Cyst~\upd{0.867} \par Mal.~\upd{0.824}\\
\rev{LB1.1b} &
$d_k=q(C_k)$,\par $f=\operatorname{smin}(d)$ &
Higher in liver metastases (Cyst); higher in malignant lesions (Mal.).  Weighted toward the lesion with the darkest core. &
Cyst~\upd{0.859} \par Mal.~\upd{0.794}\\
\rev{LB1.1c} &
$d_k=q(C_k)$,\par $f=\operatorname{smax}(d)$ &
Higher in liver metastases (Cyst); higher in malignant lesions (Mal.).  Weighted toward the lesion with the most solid core. &
Cyst~\upd{0.851} \par Mal.~\upd{0.796}\\
\rev{LB1.1d} &
$d_k=q(C_k)$,\par $f=\operatorname{bot}_2(d)$ &
Higher in liver metastases (Cyst).  The two lesions with the darkest cores. &
\upd{0.744}\\
\rev{LB1.1e} &
$d_k=q(C_k)$,\par $f=\min_k d_k$ &
Higher in liver metastases (Cyst).  The lesion with the darkest core. &
\upd{0.739}\\
\rev{LB1.1f} &
$d_k=(q(C_k)-50.25)/34.82$,\par $p_k=\sigma(b+w\,d_k)$, $f=1-\prod_k(1-p_k)$,\par $b=-1.861$, $w=1.328$ &
Higher in malignant lesions (Mal.).  Fitted noisy-OR score that rises with each lesion's core attenuation; it grows with the number of lesions. &
0.834\\
\addlinespace[1pt]
\multicolumn{4}{@{}l}{\textbf{\rev{LB1.2}\enspace Middle-layer median attenuation}}\\*
\rev{LB1.2} &
$d_k=q(M_k)$,\par $f=\operatorname{smin}(d)$ &
Higher in liver metastases (Cyst).  Attenuation between core and rim, weighted toward the darkest lesion. &
\upd{0.736}\\
\addlinespace[1pt]
\multicolumn{4}{@{}l}{\textbf{\rev{LB1.3}\enspace Lesion P10 attenuation}}\\*
\rev{LB1.3a} &
$d_k=Q_{0.1}(L_k)$,\par $f=\operatorname{top}_2(d)$ &
Higher in liver metastases (Cyst).  The low tail of each lesion; it stays high when even the darkest voxels are soft tissue. &
\upd{0.750}\\
\rev{LB1.3b} &
$d_k=Q_{0.1}(L_k)$,\par $f=\mathrm{SD}(d)/\max\{|\bar d|,1\}$, $K\ge2$ &
Higher in liver cysts (Cyst).  How much the low tail differs between the lesions of a patient; not defined for one lesion. &
0.715\\
\addlinespace[1pt]
\multicolumn{4}{@{}l}{\textbf{\rev{LB1.4}\enspace Core low-attenuation fraction}}\\*
\rev{LB1.4a} &
$d_k=|\{i\in C_k:I_i\le30\}|/|C_k|$,\par $f=\operatorname{smax}(d)$ &
Higher in liver cysts (Cyst); higher in benign lesions (Mal.).  Fraction of the core at or below 30\,HU, weighted toward the most fluid lesion. &
Cyst~\upd{0.869} \par Mal.~\upd{0.803}\\
\rev{LB1.4b} &
$d_k=|\{i\in C_k:I_i\le30\}|/|C_k|$,\par $f=\operatorname{bot}_2(d)$ &
Higher in liver cysts (Cyst); higher in benign lesions (Mal.).  The same fraction for the two least fluid lesions. &
Cyst~\upd{0.864} \par Mal.~\upd{0.820}\\
\rev{LB1.4c} &
$d_k$ as in \rev{LB1.4a},\par $f=\min_k d_k$ &
Higher in liver cysts (Cyst); higher in benign lesions (Mal.).  The least fluid lesion. &
Cyst~\upd{0.814} \par Mal.~\upd{0.777}\\
\rev{LB1.4d} &
$d_k$ as in \rev{LB1.4a},\par $f=\operatorname{top}_2(d)$ &
Higher in liver cysts (Cyst).  The two most fluid lesions. &
\upd{0.743}\\
\rev{LB1.4e} &
$d_k$ as in \rev{LB1.4a},\par $f=\max_k d_k$ &
Higher in liver cysts (Cyst).  The most fluid lesion. &
\upd{0.736}\\
\addlinespace[1pt]
\multicolumn{4}{@{}l}{\textbf{\rev{LB1.5}\enspace Core fraction below the liver ring}}\\*
\rev{LB1.5} &
$d_k=|\{i\in C_k:I_i\le q(N_k)-20\}|/|C_k|$,\par $N_k$: liver ring around $L_k$,\par $f=\operatorname{bot}_2(d)$ &
Higher in liver cysts (Cyst); higher in benign lesions (Mal.).  Core voxels at least 20\,HU below the adjacent liver. $N_k$: liver within 3\,mm of $L_k$, outside all lesions, used if it has at least 16 voxels covering at least 25\% of the shell; otherwise the lesion median is the reference. &
Cyst~\upd{0.728} \par Mal.~0.709\\
\addlinespace[1pt]
\multicolumn{4}{@{}l}{\textbf{\rev{LB1.6}\enspace Near-water fraction}}\\*
\rev{LB1.6a} &
$d_k=|\{i\in L_k:-10\le I_i\le20\}|/|L_k|$,\par $f=\operatorname{bot}_2(d)$ &
Higher in liver cysts (Cyst); higher in benign lesions (Mal.).  Fraction of voxels in the near-water range; it describes attenuation, not water content. &
Cyst~\upd{0.760} \par Mal.~0.738\\
\rev{LB1.6b} &
$d_k=|\{i\in L_k:-10\le I_i\le20\}|/|L_k|$,\par $f=\operatorname{smin}(d)$ &
Higher in liver cysts (Cyst).  The same fraction, weighted toward the least fluid lesion. &
\upd{0.762}\\
\rev{LB1.6c} &
$f=100\,|\{i\in L:-10\le I_i\le20\}|/|L|$ &
Higher in liver cysts (Cyst).  All lesion voxels pooled, so large lesions dominate. &
\rev{0.750} (5/5)\\
\rev{LB1.6d} &
$J=G_{1\,\mathrm{mm}}*I$,\par $f=100\,|\{i\in L:-10\le J_i\le20\}|/|L|$ &
Higher in liver cysts (Cyst).  A Gaussian filter ($\sigma=1$\,mm) reduces the effect of noise on the fraction. &
\upd{0.730} (5/5)\\
\addlinespace[1pt]
\multicolumn{4}{@{}l}{\textbf{\rev{LB1.7}\enspace Lesion--liver attenuation difference}}\\*
\rev{LB1.7} &
$d_k=q(L_k)-\Lambda$,\par $p_k=\sigma(b+w\,d_k)$, $f=1-\prod_k(1-p_k)$,\par $b=0.1421$, $w=0.004523$ &
Higher in HCC (HCC).  Haemangiomas are expected to stay below the liver until they fill in; this was not tested. &
\upd{0.751}\\
\addlinespace[1pt]
\multicolumn{4}{@{}l}{\textbf{\rev{LB1.8}\enspace Central relative attenuation}}\\*
\rev{LB1.8} &
$d_k=q(\{i\in L_k:\rho_k(i)\ge0.8\})-\Lambda$,\par $f=\operatorname{med}_k d_k$ &
Higher in HCC (HCC).  The same comparison for the deepest fifth of the depth. &
\upd{0.687$^\dagger$}\\
\addlinespace[1pt]
\multicolumn{4}{@{}l}{\textbf{\rev{LB1.9}\enspace Adaptive core low fraction}}\\*
\rev{LB1.9a} &
$d_k=|\{i\in C'_k:I_i<\Lambda-\delta\}|/|C'_k|$,\par $C'_k=\{\rho_k>0.75\}$, $\delta=\max(10,1.5\,\mathrm{IQR}_\Lambda/1.349)$,\par $p_k=\sigma(b+w\,d_k)$, $f=1-\prod_k(1-p_k)$,\par $b=0.6433$, $w=-0.9795$ &
Higher in HCC (HCC).  With $w<0$, lesions with little low-attenuation core raise the score. &
\upd{0.753}\\
\rev{LB1.9b} &
$d_k$ as in \rev{LB1.9a},\par $f=\min_k d_k$ &
Higher in benign solid lesions (HCC).  The lesion with the least low-attenuation core. &
\upd{0.696$^\dagger$}\\
\multicolumn{4}{@{}l}{\textit{\rev{LB2}\quad Core--rim difference}}\\*[1pt]
\addlinespace[1pt]
\multicolumn{4}{@{}l}{\textbf{\rev{LB2.1}\enspace Rim--core symmetric contrast}}\\*
\rev{LB2.1a} &
$d_k=\dfrac{q(R_k)-q(C_k)}{|q(R_k)|+|q(C_k)|+1}$,\par $f=\operatorname{smax}(d)$ &
Higher in liver cysts (Cyst).  Normalized by the absolute levels, the contrast is large when the core is near 0\,HU, as in cysts. &
0.879\\
\rev{LB2.1b} &
$d_k$ as in \rev{LB2.1a},\par $f=\operatorname{smin}(d)$ &
Higher in benign lesions (Mal.).  The same contrast, weighted toward the lesion with the smallest value. &
\upd{0.820}\\
\rev{LB2.1c} &
$d_k$ as in \rev{LB2.1a},\par $f=\operatorname{bot}_2(d)$ &
Higher in liver cysts (Cyst); higher in benign lesions (Mal.).  The same contrast for the two lesions with the smallest value. &
Cyst~\upd{0.841} \par Mal.~0.819\\
\rev{LB2.1d} &
$d_k$ as in \rev{LB2.1a},\par $f=\min_k d_k$ &
Higher in benign lesions (Mal.).  The lesion with the smallest contrast. &
0.787\\
\rev{LB2.1e} &
$d_k$ as in \rev{LB2.1a},\par $f=\operatorname{top}_2(d)$ &
Higher in liver cysts (Cyst).  The two lesions with the largest contrast. &
\upd{0.765}\\
\addlinespace[1pt]
\multicolumn{4}{@{}l}{\textbf{\rev{LB2.2}\enspace Shell--interior mean difference}}\\*
\rev{LB2.2} &
$d_k=\mu(\{r_k\le2\})-\mu(\{r_k>2\})$,\par $f=\operatorname{med}_k d_k$ &
Higher in liver cysts (Cyst).  Per lesion, the mean HU of the outer 2\,mm shell minus that of the interior; partial volume with the liver may raise the shell of a cyst (not tested). &
\upd{0.752} (5/5)\\
\addlinespace[1pt]
\multicolumn{4}{@{}l}{\textbf{\rev{LB2.3}\enspace Radial attenuation slope}}\\*
\rev{LB2.3a} &
$\beta_k$: least-squares slope of $I_i$ on $\rho_k(i)$,\par $f=\sum_k V_k\beta_k/\sum_k V_k$ &
Higher in malignant lesions (Mal.).  A positive slope means attenuation rises from the boundary to the center. &
\rev{0.676$^\dagger$} (5/5)\\
\rev{LB2.3b} &
$f=\beta_{k^*}$ &
Higher in HCC (HCC).  The same slope for the largest lesion only. &
\upd{0.699$^\dagger$} (5/5)\\
\rev{LB2.3c} &
$\beta'_k$: slope of $I_i$ on $r_k(i)/\max r_k$,\par $f=\operatorname{med}_k\beta'_k$ &
Higher in HCC (HCC).  Haemangiomas fill in from the periphery, so their rim is brighter than the center in the venous phase. &
\upd{0.707}\\
\rev{LB2.3d} &
$d_k=\beta'_k$,\par $p_k=\sigma(b+w\,d_k)$, $f=1-\prod_k(1-p_k)$,\par $b=0.3661$, $w=0.008651$ &
Higher in HCC (HCC).  Fitted lesion-level form of the slope; it also grows with the number of lesions. &
\upd{0.784}\\
\rev{LB2.3e} &
$f=\max_k\beta'_k$ &
Higher in HCC (HCC).  The lesion with the steepest rise toward the center. &
\upd{0.754}\\
\addlinespace[1pt]
\multicolumn{4}{@{}l}{\textbf{\rev{LB2.4}\enspace Low-attenuation centrality}}\\*
\rev{LB2.4} &
$d_k=\max\{0,1-\lVert c^{\mathrm{low}}_k-c_k\rVert_2/r^{\mathrm{eq}}_k\}$,\par $f=\operatorname{bot}_2(d)$ &
Higher in liver cysts (Cyst); higher in benign lesions (Mal.).  $c^{\mathrm{low}}_k$: centroid of the core voxels at least 20\,HU below the adjacent liver ring (the lesion median without a ring). Near 1 when they sit at the center; as the core is about 4\% of a spherical lesion, this largely follows from the definition. &
Cyst~\upd{0.763} \par Mal.~0.750\\
\multicolumn{4}{@{}l}{\textit{\rev{LB3}\quad Bright rim}}\\*[1pt]
\addlinespace[1pt]
\multicolumn{4}{@{}l}{\textbf{\rev{LB3.1}\enspace Thin bright-rim fraction}}\\*
\rev{LB3.1a} &
$d_k=|\{i\in T_k:I_i>q(C_k)+10\}|/|T_k|$,\par $f=\operatorname{bot}_2(d)$ &
Higher in liver cysts (Cyst); higher in benign lesions (Mal.) in these training scans.  The threshold is the lesion's own core median plus 10\,HU, which is low for cysts; partial volume with the liver may add to it (not tested). &
Cyst~\upd{0.757} \par Mal.~0.757\\
\rev{LB3.1b} &
$d_k$ as in \rev{LB3.1a},\par $f=\operatorname{smax}(d)$ &
Higher in liver cysts (Cyst); higher in benign lesions (Mal.) in these training scans.  The same fraction, weighted toward the lesion with the brightest thin rim. &
Cyst~\upd{0.722} \par Mal.~\upd{0.712}\\
\addlinespace[1pt]
\multicolumn{4}{@{}l}{\textbf{\rev{LB3.2}\enspace Bright-rim fraction}}\\*
\rev{LB3.2a} &
$d_k=|\{i\in R_k:I_i>q(C_k)+10\}|/|R_k|$,\par $f=\operatorname{bot}_2(d)$ &
Higher in liver cysts (Cyst); higher in benign lesions (Mal.) in these training scans.  The same comparison over the outer third of the depth. &
Cyst~\upd{0.742} \par Mal.~\upd{0.732}\\
\rev{LB3.2b} &
$d_k$ as in \rev{LB3.2a},\par $f=\min_k d_k$ &
Higher in liver cysts (Cyst) in these training scans.  The lesion with the smallest bright-rim fraction. &
\upd{0.716}\\
\multicolumn{4}{@{}l}{\textit{\rev{LB4}\quad Discontinuous peripheral enhancement}}\\*[1pt]
\addlinespace[1pt]
\multicolumn{4}{@{}l}{\textbf{\rev{LB4.1}\enspace Bright rim islands}}\\*
\rev{LB4.1} &
$d_k=|\mathrm{CC}_{26}(B_k)|$, $B_k=\{i\in R_k:I_i>q(C_k)+10\}$,\par $f=\operatorname{top}_2(d)$ &
Higher in liver metastases (Cyst); higher in malignant lesions (Mal.).  A fragmented bright rim breaks into many islands. &
Cyst~0.712 \par Mal.~\upd{0.724}\\
\addlinespace[1pt]
\multicolumn{4}{@{}l}{\textbf{\rev{LB4.2}\enspace Largest bright-island share}}\\*
\rev{LB4.2} &
$d_k=\max_{A\in\mathrm{CC}_{26}(B_k)}|A|/|B_k|$, $B_k$ as in \rev{LB4.1},\par $f=\operatorname{bot}_2(d)$ &
Higher in liver cysts (Cyst); higher in benign lesions (Mal.) in these training scans.  Near 1 when the bright rim is one continuous ring. &
Cyst~0.746 \par Mal.~\upd{0.727}\\
\addlinespace[1pt]
\multicolumn{4}{@{}l}{\textbf{\rev{LB4.3}\enspace Bright sector count}}\\*
\rev{LB4.3} &
$m_{kg}$: median HU of rim sector $g$ (8 azimuth $\times$ 4 polar bins; empty bins skipped),\par $d_k=\sum_g\mathbf 1[m_{kg}>q(C_k)+10]$,\par $f=\operatorname{bot}_2(d)$ &
Higher in liver cysts (Cyst); higher in benign lesions (Mal.) in these training scans.  Number of rim sectors brighter than the core. &
Cyst~\upd{0.723} \par Mal.~\upd{0.713}\\
\addlinespace[1pt]
\multicolumn{4}{@{}l}{\textbf{\rev{LB4.4}\enspace Bright sector fraction}}\\*
\rev{LB4.4} &
$m_{kg}$: median HU of rim sector $g$, $G_k\ge6$ non-empty sectors of 8 azimuth $\times$ 4 polar bins,\par $d_k=G_k^{-1}\sum_g\mathbf 1[m_{kg}>q(C_k)+10]$,\par $f=\operatorname{bot}_2(d)$ &
Higher in liver cysts (Cyst); higher in benign lesions (Mal.) in these training scans.  Share of the non-empty rim sectors brighter than the core. &
Cyst~\upd{0.724} \par Mal.~\upd{0.721}\\
\addlinespace[1pt]
\multicolumn{4}{@{}l}{\textbf{\rev{LB4.5}\enspace Bright sector entropy}}\\*
\rev{LB4.5} &
$m_{kg}$: median HU of rim sector $g$ (8 azimuth $\times$ 4 polar bins; empty bins skipped),\par $p_{kg}\propto\max\{0,m_{kg}-q(C_k)-10\}$,\par $d_k=-\sum_g p_{kg}\log_2p_{kg}$, $f=\operatorname{bot}_2(d)$ &
Higher in liver cysts (Cyst); higher in benign lesions (Mal.).  High when the excess brightness is spread evenly around the rim. &
Cyst~\upd{0.722} \par Mal.~\upd{0.707}\\
\addlinespace[1pt]
\multicolumn{4}{@{}l}{\textbf{\rev{LB4.6}\enspace Bright-sector continuity}}\\*
\rev{LB4.6} &
$d_k$: sectors in the largest group of adjacent sectors with median $>\Lambda+\delta$, over observable sectors,\par $p_k=\sigma(b+w\,d_k)$, $f=1-\prod_k(1-p_k)$,\par $b=-0.0356$, $w=0.4013$ &
Higher in HCC (HCC).  Rim: $\rho_k\le0.25$; sectors: the 26 direction codes around the centroid, each with at least 2 rim voxels, adjacent if codes differ by at most 1 per axis. A continuous enhancing ring, such as a capsule, would raise the score. &
\upd{0.728}\\
\addlinespace[1pt]
\multicolumn{4}{@{}l}{\textbf{\rev{LB4.7}\enspace Bright-sector groups}}\\*
\rev{LB4.7} &
$d_k$: number of groups of adjacent sectors with median $>\Lambda+\delta$,\par $p_k=\sigma(b+w\,d_k)$, $f=1-\prod_k(1-p_k)$,\par $b=0.0351$, $w=-0.6332$ &
Higher in HCC (HCC).  With $w<0$, lesions with many separate enhancing groups, as in nodular peripheral enhancement, lower the score. &
\upd{0.732}\\
\multicolumn{4}{@{}l}{\textit{\rev{LB5}\quad Internal heterogeneity}}\\*[1pt]
\addlinespace[1pt]
\multicolumn{4}{@{}l}{\textbf{\rev{LB5.1}\enspace Lesion HU entropy}}\\*
\rev{LB5.1} &
$d_k=-\sum_{b=1}^{32}p_{kb}\log_2p_{kb}$ over $[-150,350]$\,HU,\par $f=\operatorname{bot}_2(d)$ &
Higher in liver cysts (Cyst); higher in benign lesions (Mal.) in these training scans.  Spread of the HU histogram; possibly wider in small cysts because of partial volume at the boundary (not tested). &
Cyst~0.725 \par Mal.~0.701\\
\addlinespace[1pt]
\multicolumn{4}{@{}l}{\textbf{\rev{LB5.2}\enspace Lesion HU IQR}}\\*
\rev{LB5.2a} &
$d_k=\mathrm{IQR}(L_k)$,\par $f=\operatorname{bot}_2(d)$ &
Higher in liver cysts (Cyst); higher in benign lesions (Mal.) in these training scans.  A robust spread of lesion attenuation. &
Cyst~0.724 \par Mal.~0.704\\
\rev{LB5.2b} &
$d_k=\mathrm{IQR}(L_k)$,\par $f=\operatorname{med}_k d_k$ &
Higher in benign solid lesions (HCC).  Nodular peripheral enhancement around an unfilled center widens the spread in hemangiomas. &
0.673$^\dagger$\\
\rev{LB5.2c} &
$d_k=\mathrm{IQR}(L_k)$,\par $p_k=\sigma(b+w\,d_k)$, $f=1-\prod_k(1-p_k)$,\par $b=0.0863$, $w=-0.002469$ &
Higher in HCC (HCC).  With $w<0$, lesions with a narrow HU spread raise the score. &
\upd{0.740}\\
\addlinespace[1pt]
\multicolumn{4}{@{}l}{\textbf{\rev{LB5.3}\enspace Lesion HU MAD}}\\*
\rev{LB5.3} &
$d_k=\operatorname{med}_{i\in L_k}|I_i-q(L_k)|$,\par $f=\operatorname{bot}_2(d)$ &
Higher in liver cysts (Cyst); higher in benign lesions (Mal.) in these training scans.  Median absolute deviation, a robust spread. &
Cyst~\upd{0.717} \par Mal.~0.732\\
\addlinespace[1pt]
\multicolumn{4}{@{}l}{\textbf{\rev{LB5.4}\enspace Sector HU dispersion}}\\*
\rev{LB5.4a} &
$d_k=1.4826\,\mathrm{MAD}_g(m'_{kg})$, $m'_{kg}$: median HU of direction sector $g$ of $L_k$,\par $p_k=\sigma(b+w\,d_k)$, $f=1-\prod_k(1-p_k)$,\par $b=0.0248$, $w=-0.002448$ &
Higher in HCC (HCC).  Differences between directions within the lesion, as in a mosaic pattern; with $w<0$, lesions with uniform sectors raise the score. &
\upd{0.732}\\
\rev{LB5.4b} &
$f=d_{k^*}$ &
Higher in benign solid lesions (HCC).  The same dispersion for the largest lesion. &
\upd{0.731}\\
\multicolumn{4}{@{}l}{\textit{\rev{LB6}\quad Shape}}\\*[1pt]
\addlinespace[1pt]
\multicolumn{4}{@{}l}{\textbf{\rev{LB6.1}\enspace Sphericity}}\\*
\rev{LB6.1a} &
$\psi_k=\pi^{1/3}(6V_k)^{2/3}/A_k$, $A_k$: exposed voxel-face area,\par $f=\sum_kV_k\psi_k/\sum_kV_k$ &
Higher in liver cysts (Cyst).  Cysts are round; lobulated lesions have lower sphericity. &
\rev{0.674$^\dagger$} (5/5)\\
\rev{LB6.1b} &
$\psi_k$ with $A_k$ from marching cubes,\par $f=\sum_kV_k\psi_k/\sum_kV_k$ &
Higher in liver cysts (Cyst).  A smoother surface estimate removes the staircase effect of voxel faces. &
\rev{0.660$^\dagger$} (2/5)\\
\addlinespace[1pt]
\multicolumn{4}{@{}l}{\textbf{\rev{LB6.2}\enspace Whitened sphericity}}\\*
\rev{LB6.2} &
$\psi'_k$: sphericity after whitening $L_k$ by its covariance,\par $f=\sum_kV_k\psi'_k/\sum_kV_k$ &
Higher in benign lesions (Mal.).  Whitening removes elongation, so the value measures lobulation. &
\rev{0.653$^\dagger$} (2/5)\\
\addlinespace[1pt]
\multicolumn{4}{@{}l}{\textbf{\rev{LB6.3}\enspace Solidity}}\\*
\rev{LB6.3} &
$f=100\sum_k\tilde V_k/\sum_k h_k$,\par $\tilde V_k$: volume with cavities filled, $h_k$: convex-hull volume &
Higher in liver cysts (Cyst).  Concave, lobulated lesions fill less of their convex hull. &
\rev{0.668$^\dagger$} (4/5)\\
\multicolumn{4}{@{}l}{\textit{\rev{LB9}\quad Lesion size}}\\*[1pt]
\addlinespace[1pt]
\multicolumn{4}{@{}l}{\textbf{\rev{LB9.1}\enspace Lesion volume}}\\*
\rev{LB9.1} &
$d_k=V_k$,\par $f=\operatorname{top}_2(d)$ &
Higher in liver metastases (Cyst).  The two largest lesions. &
0.711\\
\addlinespace[1pt]
\multicolumn{4}{@{}l}{\textbf{\rev{LB9.2}\enspace Equivalent diameter}}\\*
\rev{LB9.2} &
$d_k=(6V_k/\pi)^{1/3}$,\par $f=\operatorname{top}_2(d)$ &
Higher in liver metastases (Cyst); higher in malignant lesions (Mal.).  Diameter of the sphere with the lesion's volume, for the two largest lesions. &
Cyst~0.717 \par Mal.~0.705\\
\multicolumn{4}{@{}l}{\textit{\rev{LBM}\quad Multi-descriptor lesion models}}\\*[1pt]
\addlinespace[1pt]
\multicolumn{4}{@{}l}{\textbf{\rev{LBM.1}\enspace Rim and capsule model}}\\*
\rev{LBM.1} &
$f=\sigma\bigl(b+\sum_d w_d\sum_k\alpha_kh_{kd}\bigr)$,\par $\alpha_k=\operatorname{softmax}_k(\sum_d a_dh_{kd}/\sqrt D)$, $D=13$,\par $h_{kd}$: descriptor $d$ of $L_k$, standardized on training lesions &
Higher in malignant lesions (Mal.).  Attention over lesions and a logistic read-out of 13 rim, capsule, and peripheral descriptors. &
0.848\\
\addlinespace[1pt]
\multicolumn{4}{@{}l}{\textbf{\rev{LBM.2}\enspace Internal composition model}}\\*
\rev{LBM.2} &
as \rev{LBM.1}, $D=13$ descriptors of lesion attenuation and its spread &
Higher in malignant lesions (Mal.).  The same structure over 13 descriptors of the lesion interior. &
\upd{0.828}\\
\addlinespace[1pt]
\multicolumn{4}{@{}l}{\textbf{\rev{LBM.3}\enspace All-descriptor model}}\\*
\rev{LBM.3} &
as \rev{LBM.1}, $D=33$ (\rev{LBM.1}, \rev{LBM.2}, 4 perilesional and 3 size descriptors) &
Higher in malignant lesions (Mal.).  The same structure over all 33 lesion descriptors; it is not assigned to a sign. &
\upd{0.858}\\
\addlinespace[3pt]
\rowcolor{cvprblue!10}\multicolumn{4}{@{}l}{\textbf{\rev{LC}\quad Lesions as a group}}\\*
\multicolumn{4}{@{}l}{\textit{\rev{LC1}\quad Multiplicity}}\\*[1pt]
\addlinespace[1pt]
\multicolumn{4}{@{}l}{\textbf{\rev{LC1.1}\enspace Lesion count}}\\*
\rev{LC1.1a} &
$f=K$ &
Higher in liver metastases (Cyst).  Metastases are often multiple. &
\upd{0.690$^\dagger$} (5/5)\\
\rev{LC1.1b} &
$f=|\{k:V_k>10\,\mathrm{mm}^3\}|$ &
Higher in liver metastases (Met.).  The count without very small components. &
0.777\\
\multicolumn{4}{@{}l}{\textit{\rev{LC2}\quad Burden and dominant lesion}}\\*[1pt]
\addlinespace[1pt]
\multicolumn{4}{@{}l}{\textbf{\rev{LC2.1}\enspace Lesion--liver volume fraction}}\\*
\rev{LC2.1} &
$f=100\,V(L\cap H)/V(H)$ &
Higher in liver metastases (Met.).  Total lesion burden relative to the liver. &
0.730 (5/5)\\
\addlinespace[1pt]
\multicolumn{4}{@{}l}{\textbf{\rev{LC2.2}\enspace Mean segment occupancy}}\\*
\rev{LC2.2} &
$f=\tfrac{100}{8}\sum_s V(L\cap S_s)/V(S_s)$ &
Higher in liver metastases (Met.).  The burden averaged over the eight segments. &
\upd{0.706} (5/5)\\
\addlinespace[1pt]
\multicolumn{4}{@{}l}{\textbf{\rev{LC2.3}\enspace Dominant-lesion share}}\\*
\rev{LC2.3} &
$f=\max_kV_k/\sum_kV_k$ &
Higher in benign solid lesions (Met.).  Near 1 when one lesion carries the burden; multiple metastases lower it. &
\upd{0.722} (5/5)\\
\multicolumn{4}{@{}l}{\textit{\rev{LC3}\quad Spatial spread}}\\*[1pt]
\addlinespace[1pt]
\multicolumn{4}{@{}l}{\textbf{\rev{LC3.1}\enspace Mean nearest-neighbor distance}}\\*
\rev{LC3.1} &
$f=K^{-1}\sum_k\min_{j\ne k}\lVert c_k-c_j\rVert_2$ ($K\ge2$) &
Higher in liver cysts (Cyst); higher in benign solid lesions (Met.).  Typical distance between lesion centroids. &
\rev{Cyst~0.706} (5/5) \par Met.~0.709 (5/5)\\
\addlinespace[1pt]
\multicolumn{4}{@{}l}{\textbf{\rev{LC3.2}\enspace Normalized nearest-neighbor distance}}\\*
\rev{LC3.2} &
$f=K^{-1}\sum_k\min_{j\ne k}\lVert c_k-c_j\rVert_2/V(L)^{1/3}$ &
Higher in liver cysts (Cyst); higher in benign solid lesions (Met.).  The same distance relative to the lesion size. &
\rev{Cyst~0.700} (5/5) \par Met.~0.718 (5/5)\\
\addlinespace[1pt]
\multicolumn{4}{@{}l}{\textbf{\rev{LC3.3}\enspace Involved-segment fraction}}\\*
\rev{LC3.3} &
$f=\tfrac{100}{8}\sum_s\mathbf 1[V(L\cap S_s)>10\,\mathrm{mm}^3]$ &
Higher in liver metastases (Met.).  Metastases spread over more segments. &
\upd{0.756}\\
\addlinespace[1pt]
\multicolumn{4}{@{}l}{\textbf{\rev{LC3.4}\enspace Effective involved-segment fraction}}\\*
\rev{LC3.4} &
$o_s=V(L\cap S_s)/V(S_s)$, $p_s=o_s/\sum_t o_t$,\par $f=\tfrac{100}{8}\exp(-\sum_sp_s\ln p_s)$ &
Higher in liver metastases (Cyst).  The number of segments weighted by how evenly the lesions occupy them. &
\upd{0.659$^\dagger$} (4/5)\\
\end{longtable}
}

%% file: sections/E-multiclass-features.tex
{\scriptsize
\setlength{\tabcolsep}{6pt}
\renewcommand{\arraystretch}{1.3}
\begin{longtable}{@{}F{0.22\textwidth}F{0.42\textwidth}F{0.32\textwidth}@{}}
\caption{\textbf{Formulas of the multiclass tasks.} The 106 formulas used by the models of Fig.~\ref{fig:multiclass-radar}; notation as in Tabs.~\ref{tab:pancreas-notation} and~\ref{tab:liver-notation}. Formulas that differ only in a parameter or in the aggregation over lesions share a row.}
\label{tab:multiclass-formulas}\\
\toprule
Feature & Formula & Explanation\\
\midrule
\endfirsthead
\toprule
Feature & Formula & Explanation\\
\midrule
\endhead
\bottomrule
\endfoot
\rowcolor{cvprblue!10}\multicolumn{3}{@{}l}{\textbf{Liver, early suspicion: healthy / cirrhosis only / steatosis only (7 formulas)}}\\*[3pt]
Liver mean attenuation & $f=\mu(H)$ & Overall attenuation of the liver; fat lowers it.\\\addlinespace[3pt]
Parenchymal median attenuation & $f=q\bigl(H\setminus(W\cup W_{\mathrm{pv}})\bigr)$,\par $W_{\mathrm{pv}}$: portal and splenic veins & Liver attenuation without the vessels.\\\addlinespace[3pt]
Segment I to right-liver volume ratio (2 formulas) & $f=V(S_1)\big/V\bigl(\bigcup_{s=5}^{8}S_s\bigr)$ & Caudate volume relative to the right lobe, a morphologic sign of cirrhosis; found by two searches.\\\addlinespace[3pt]
Liver volume & $f=V(H)/1000$\,mL & Overall liver size.\\\addlinespace[3pt]
Craniocaudal extent & $f=\max_{i\in H}z_i-\min_{i\in H}z_i+w_z$,\par $z_i$: craniocaudal coordinate, $w_z$: voxel extent along $z$ & Liver span from top to bottom.\\\addlinespace[3pt]
Liver minus spleen median & $f=q(H)-q(\mathrm{Sp})$, $\mathrm{Sp}$: spleen & The spleen as an internal reference; the difference becomes negative in steatosis.\\\addlinespace[3pt]
\midrule\addlinespace[2pt]
\rowcolor{cvprblue!10}\multicolumn{3}{@{}l}{\textbf{Liver, lesion type: benign solid / cyst / HCC / metastasis / cholangiocarcinoma (59 formulas)}}\\*[3pt]
Median lesion mean & $f=\operatorname{med}_k\mu(L_k)$ & Typical lesion attenuation; near 0\,HU for cysts.\\\addlinespace[3pt]
Median lesion IQR & $f=\operatorname{med}_k\mathrm{IQR}(L_k)$ & Typical spread of attenuation within a lesion.\\\addlinespace[3pt]
Core minus rim mean & $A_k=\{i\in L_k:r_k(i)>3\}$,\par $f=\operatorname{med}_k[\mu(A_k)-\mu(L_k\setminus A_k)]$ & Positive when the center is brighter than the outer 3\,mm, negative for a bright rim.\\\addlinespace[3pt]
Largest bright boundary patch (2 formulas) & $B_k=\{g\in E(L_k):I_{i(g)}>\mu(A_k)+\delta\}$, $A_k$ as above,\par$g_k=\max_{P}a(P)/a(E(L_k))$ over edge-connected patches $P\subseteq B_k$,\par $f=\operatorname{med}_kg_k$, $\delta\in\{0,5\}$\,HU & Share of the lesion surface covered by one continuous patch brighter than the core, as for a capsule or rim.\\\addlinespace[3pt]
Fat-like fraction & $f=100\,|\{i\in L:-190\le I_i\le-30\}|/|L|$ & Fat-like voxels, as in fat-containing lesions.\\\addlinespace[3pt]
Lesion count & $f=K$ & Multiple lesions are typical of metastases and cysts.\\\addlinespace[3pt]
Segment distribution entropy & $p_s=V(L\cap S_s)/\sum_tV(L\cap S_t)$,\par $f=-\sum_sp_s\ln p_s$ & Spread of the lesion volume over the eight segments.\\\addlinespace[3pt]
Segment occupancy entropy & $r_s=V(L\cap S_s)/V(S_s)$, $\tilde r_s=r_s/\sum_tr_t$,\par $f=-\sum_s\tilde r_s\ln\tilde r_s$ & The same spread after normalizing by segment size.\\\addlinespace[3pt]
Segment I fraction of the liver & $f=V(S_1)/V(H)$ & Caudate share of the liver, a sign of chronic liver disease, the background of HCC.\\\addlinespace[3pt]
Lesion minus liver median & $f=q(L)-q(H\setminus L)$ & Lesion attenuation against the liver of the same scan.\\\addlinespace[3pt]
Core near-water fraction & $K_k=\{i\in L_k:r_k(i)>2\}$, lesions with $|K_k|\ge8$,\par $p_k=|\{i\in K_k:0\le I_i\le20\}|/|K_k|$,\par $f=100\sum_kV(K_k)p_k/\sum_kV(K_k)$ & Near-water attenuation away from the partial-volume boundary, as in cysts.\\\addlinespace[3pt]
Lesion minus reference liver & $f=\operatorname{med}_k[q(L_k)-\Lambda]$ & Lesion attenuation relative to the background liver.\\\addlinespace[3pt]
Radial nonlinearity & $m_{kb}$: median HU of depth bin $b$, $\rho_k\in[0.2(b-1),0.2b)$, $b=1..5$,\par $d_k=\bigl(\tfrac13\sum_{b=2}^{4}(m_{k,b+1}-2m_{kb}+m_{k,b-1})^2\bigr)^{1/2}$,\par $f=\operatorname{med}_kd_k$ & Departure of the rim-to-center profile from a straight line, as with a bright rim or a dark center.\\\addlinespace[3pt]
Rim minus core median & $f=\operatorname{med}_k\bigl[q(\{\rho_k\le0.25\})-q(\{\rho_k>0.75\})\bigr]$ & Positive for a bright rim, negative for a bright center.\\\addlinespace[3pt]
Capsule-like fraction & Rim ($\rho_k\le0.25$) split into 26 directional patches;\par $d_k$: fraction of patches with rim median $>$ inner-rim ($0.25<\rho_k\le0.5$) median $+\delta$,\par $\delta=\max\{10,1.5\,\mathrm{IQR}_\Lambda/1.349\}$\,HU, $\mathrm{IQR}_\Lambda$: IQR of $H\setminus(L\cup W)$, $f=\operatorname{med}_kd_k$ & How much of the boundary is brighter than the layer just inside it, as for a capsule.\\\addlinespace[3pt]
Radial slope & $d_k$: least-squares slope of $I_i$ on $\rho_k(i)$, $i\in L_k$,\par $f=\operatorname{med}_kd_k$ & Change of attenuation from the boundary to the center.\\\addlinespace[3pt]
Depth-bin attenuation (3 formulas) & $f=\operatorname{med}_k(m_{kb}-\Lambda)$, $m_{kb}$ as above, $b=3,4,5$ & Attenuation of the inner layers relative to the liver.\\\addlinespace[3pt]
Spread of the low-attenuation core fraction & $d_k=|\{i:\rho_k(i)>0.75,\ I_i<\Lambda-\delta\}|/|\{i:\rho_k(i)>0.75\}|$, $\delta$ as above,\par $f=\mathrm{IQR}_k(d_k)$ & Variation between lesions of a dark center, as with necrosis in some lesions only.\\\addlinespace[3pt]
Reference liver median & $f=\Lambda$ & Background liver attenuation; lower in steatosis, which changes the lesion contrast.\\\addlinespace[3pt]
Involved segment percentage & $f=\frac{100}{8}\sum_{s=1}^{8}\mathbf 1[V(L\cap S_s)>10\,\mathrm{mm}^3]$ & Spread of the lesions over the liver; high for metastases.\\\addlinespace[3pt]
Sphericity of the largest lesion (2 formulas) & $f=\pi^{1/3}(6V_{k^*})^{2/3}/A(L_{k^*})$,\par $A$ from voxel faces or from a 0.5-isosurface mesh & 1 for a sphere; lower for lobulated or irregular lesions.\\\addlinespace[3pt]
Interior near-water fraction of the largest lesion & $J=\{i\in L_{k^*}:$ all six face neighbors in $L_{k^*}\}$,\par $f=100\,|\{i\in J:0\le I_i\le20\}|/|J|$ & Near-water attenuation without the outer voxel layer, as in cysts.\\\addlinespace[3pt]
Core median (3 formulas) & $d_k=q(C_k)$,\par $f=a(d)$, $a\in\{\operatorname{top}_2,\operatorname{smax},\operatorname{bot}_2\}$ & Near-water core in cysts, soft-tissue core in solid lesions.\\\addlinespace[3pt]
Middle-layer median (2 formulas) & $d_k=q(M_k)$,\par $f=a(d)$, $a\in\{\operatorname{smin},\operatorname{top}_2\}$ & Attenuation between core and rim.\\\addlinespace[3pt]
Lesion P10 (3 formulas) & $d_k=Q_{0.1}(L_k)$,\par $f=a(d)$, $a\in\{\operatorname{top}_2,\operatorname{smax},\operatorname{smin}\}$ & The low tail of each lesion; high when even the darkest voxels are soft tissue.\\\addlinespace[3pt]
Core low-attenuation fraction (4 formulas) & $d_k=|\{i\in C_k:I_i\le30\}|/|C_k|$,\par $f=a(d)$, $a\in\{\operatorname{smax},\operatorname{bot}_2,\min,\max\}$ & Fluid-like or necrotic core.\\\addlinespace[3pt]
Core fraction below the liver ring & $d_k=|\{i\in C_k:I_i\le q(N_k)-20\}|/|C_k|$, $N_k$: liver ring around $L_k$,\par $f=\operatorname{bot}_2(d)$ & Core darker than the adjacent liver.\\\addlinespace[3pt]
Near-water fraction (2 formulas) & $d_k=|\{i\in L_k:-10\le I_i\le20\}|/|L_k|$,\par $f=a(d)$, $a\in\{\operatorname{bot}_2,\operatorname{smin}\}$ & Near-water attenuation over the whole lesion.\\\addlinespace[3pt]
Rim--core contrast (4 formulas) & $d_k=\dfrac{q(R_k)-q(C_k)}{|q(R_k)|+|q(C_k)|+1}$,\par $f=a(d)$, $a\in\{\operatorname{smax},\operatorname{bot}_2,\min,\operatorname{top}_2\}$ & Normalized rim-minus-core attenuation; large when the core is near 0\,HU.\\\addlinespace[3pt]
Centrality of the low-attenuation region (2 formulas) & $d_k=\max\{0,1-\lVert c^{\mathrm{low}}_k-c_k\rVert_2/r^{\mathrm{eq}}_k\}$,\par $f=a(d)$, $a\in\{\operatorname{bot}_2,\operatorname{smin}\}$ & Near 1 when the dark part sits at the center, as with fluid or central necrosis.\\\addlinespace[3pt]
Thin bright-rim fraction (2 formulas) & $d_k=|\{i\in T_k:I_i>q(C_k)+10\}|/|T_k|$,\par $f=a(d)$, $a\in\{\operatorname{bot}_2,\operatorname{smax}\}$ & Share of the outer 30\% of the depth brighter than the core.\\\addlinespace[3pt]
Bright-rim fraction (3 formulas) & $d_k=|\{i\in R_k:I_i>q(C_k)+10\}|/|R_k|$,\par $f=a(d)$, $a\in\{\operatorname{bot}_2,\min,\operatorname{smax}\}$ & The same over the outer third of the depth.\\\addlinespace[3pt]
Bright rim islands & $d_k=|\mathrm{CC}_{26}(B_k)|$, $B_k=\{i\in R_k:I_i>q(C_k)+10\}$,\par $f=\operatorname{top}_2(d)$ & A fragmented bright rim, as in nodular peripheral enhancement.\\\addlinespace[3pt]
Largest bright-island share & $d_k=\max_{A\in\mathrm{CC}_{26}(B_k)}|A|/|B_k|$, $B_k$ as above,\par $f=\operatorname{bot}_2(d)$ & Near 1 when the bright rim is one continuous ring.\\\addlinespace[3pt]
Bright sector count (2 formulas) & $m_{kg}$: median HU of rim sector $g$ (8 azimuth $\times$ 4 polar bins; empty bins skipped),\par $d_k=\sum_g\mathbf 1[m_{kg}>q(C_k)+10]$,\par $f=a(d)$, $a\in\{\operatorname{bot}_2,\min\}$ & Number of rim sectors brighter than the core.\\\addlinespace[3pt]
Bright sector fraction & $d_k=G_k^{-1}\sum_g\mathbf 1[m_{kg}>q(C_k)+10]$, $G_k\ge6$: non-empty sectors,\par $f=\operatorname{bot}_2(d)$ & Share of the non-empty rim sectors brighter than the core.\\\addlinespace[3pt]
Lesion HU entropy & $d_k=-\sum_{b=1}^{32}p_{kb}\log_2p_{kb}$ over $[-150,350]$\,HU,\par $f=\operatorname{bot}_2(d)$ & Spread of the lesion HU histogram.\\\addlinespace[3pt]
Lesion HU IQR & $d_k=\mathrm{IQR}(L_k)$,\par $f=\operatorname{bot}_2(d)$ & A robust spread of lesion attenuation.\\\addlinespace[3pt]
\midrule\addlinespace[2pt]
\rowcolor{cvprblue!10}\multicolumn{3}{@{}l}{\textbf{Pancreas, early suspicion: healthy / chronic pancreatitis only / atrophy only / fatty pancreas only (22 formulas)}}\\*[3pt]
Pancreas volume & $f=V(P)/1000$\,mL & Gland size; small in atrophy.\\\addlinespace[3pt]
Median thickness (2 formulas) & $f=Q_{0.5}\bigl(\{2r_P(i):i\in P\}\bigr)$,\par depth to the nearest background voxel or to $\partial P$ & Typical gland thickness; low in atrophy.\\\addlinespace[3pt]
Median local thickness & $r_j=d(x_j,\partial\operatorname{fill}(P))$,\par $T_i=2\max\{r_j:\lVert x_i-x_j\rVert_2\le r_j\}$, $f=\operatorname{med}_{i\in P}T_i$ & Diameter of the largest ball inside the gland that covers each voxel.\\\addlinespace[3pt]
Duct depth in the gland (2 formulas) & $G=\operatorname{fill}(P)$ or $\operatorname{fill}(P\cup D)$,\par $f=\operatorname{med}_a\{d(c_g,\partial G):g\in E(D),\ c_g\in G\}$ & How deep the duct runs inside the gland; low when the parenchyma around the duct is thin.\\\addlinespace[3pt]
Pancreas mean & $f=\mu(P)$ & Gland attenuation; fat lowers it.\\\addlinespace[3pt]
Pancreas median & $f=q(P)$ & The same, robust to calcifications and vessels.\\\addlinespace[3pt]
Pancreas minus spleen (2 formulas) & $f=\mu(P)-\mu(S)$ or $q(P)-q(S)$ & The spleen as an internal reference; lower (more negative) in fatty pancreas.\\\addlinespace[3pt]
Pancreas minus spleen, unweighted mean & $f=\bar I(P)-\bar I(S)$ & The same with an unweighted mean.\\\addlinespace[3pt]
Core mean & $f=\bar I(P^{(w)})$, $w$: largest center-to-corner distance of a voxel & Gland attenuation without the boundary voxels.\\\addlinespace[3pt]
Fat-like fraction & $f=V(\{i\in P:-190\le I_i\le-30\})/V(P)$ & Share of fat-like voxels.\\\addlinespace[3pt]
Core fat-like fraction & The same over $P^{(w)}$, $w$ as above & The same without partial volume with peripancreatic fat.\\\addlinespace[3pt]
Core fat-like percentage & $K=\{i\in P:d(x_i,\partial\operatorname{fill}(P))>2\}$,\par $f=100\,|\{i\in K:-190\le I_i\le-30\}|/|K|$ & The same with a 2\,mm margin.\\\addlinespace[3pt]
Regional spread of the fat-like fraction (2 formulas) & $\phi_k$: fat-like fraction of head, body, tail $R_1,R_2,R_3$ (or of their cores),\par $f=\mathrm{SD}(\phi_1,\phi_2,\phi_3)$ & Uneven fat across the gland.\\\addlinespace[3pt]
Regional spread of the mean & $f=\mathrm{SD}\bigl(\mu(R_1),\mu(R_2),\mu(R_3)\bigr)$ & Uneven attenuation across head, body, and tail.\\\addlinespace[3pt]
High-attenuation volume & $f=V(\{i\in P:I_i\ge200\})/1000$\,mL & Voxels $\ge200$\,HU: calcification, or enhanced vessels in contrast phases.\\\addlinespace[3pt]
High-attenuation foci & $f=|\{C\in\mathrm{CC}_{26}(\{i\in P:I_i\ge200\}):V(C)\ge1\}|$ & Number of $\ge200$\,HU foci; in contrast phases mostly enhanced vessels.\\\addlinespace[3pt]
Core IQR & $f=Q^v_{0.75}(P^{(2)})-Q^v_{0.25}(P^{(2)})$ & Heterogeneity of the parenchyma away from the boundary.\\\addlinespace[3pt]
IQR of local means & $K=\{i\in P:d(x_i,\partial\operatorname{fill}(P))>2\}$, $m_i$: mean HU within 3\,mm of $x_i$, for $i$ whose neighborhood lies in $K$,\par $f=\mathrm{IQR}(m_i)$ & Heterogeneity at the scale of a few millimeters, as with fibrosis.\\\addlinespace[3pt]
\midrule\addlinespace[2pt]
\rowcolor{cvprblue!10}\multicolumn{3}{@{}l}{\textbf{Pancreas, lesion type: PDAC / PNET / IPMN / pseudocyst (18 formulas)}}\\*[3pt]
Lesion minus remaining pancreas (2 formulas) & $R=P\setminus(L\cup D\cup W)$,\par $f=\mu(L)-\mu(R)$ or $q(L)-q(R)$ & Hypoattenuating PDAC, hyperattenuating PNET, near-water cysts.\\\addlinespace[3pt]
Lesion minus surrounding pancreas & $R=\{i\in P\setminus L:d(x_i,L)\le10\}$,\par $f=\bar I(L)-Q_{0.5}(R)$ & The same against the pancreas within 10\,mm.\\\addlinespace[3pt]
Fluid-like percentage & $f=100\,V(\{i\in L:-10\le I_i\le20\})/V(L)$ & Cystic content, as in IPMN and pseudocysts.\\\addlinespace[3pt]
Soft-tissue share & $Q=\{i\in L:-10\le I_i\le20\}$, $T=\{i\in L:20<I_i\le100\}$,\par $f=100\,V(T)/(V(T)+V(Q))$ & Solid versus fluid content.\\\addlinespace[3pt]
Fluid or soft-tissue percentage & $f=100\,(V(Q)+V(T))/V(L)$, $Q$, $T$ as above & Share of the lesion in $[-10,100]$\,HU.\\\addlinespace[3pt]
Low-attenuation regions & $f=\sum_k|\{G\in\mathrm{CC}_6(\{i\in L_k:-10\le I_i\le20\}):V(G)\ge10\}|$ & Number of separate connected regions in the fluid window ($\ge10$\,mm$^3$).\\\addlinespace[3pt]
Maximum duct thickness & $f=2\max_{i\in D}r_D(i)$ & Duct dilation, as in IPMN and upstream of PDAC.\\\addlinespace[3pt]
Maximum bile duct thickness & $f=2\max_{i\in D_b}r_{D_b}(i)$, $D_b$: common bile duct & Bile duct dilation from a head lesion.\\\addlinespace[3pt]
Periductal lesion percentage & $f=100\,V(\{i\in L:0<d(x_i,D)\le5\})/V(L)$ & Share of the lesion within 5\,mm of the duct.\\\addlinespace[3pt]
Boundary gradient & $f=\dfrac{\sum_ga_g|I(c_g+n_g)-I(c_g-n_g)|/2}{\sum_ga_g}$, $g\in E(L)$, $n_g$: outward unit normal (mm) & Mean intensity gradient across the lesion margin; expected to be steeper for cysts than for infiltrating PDAC.\\\addlinespace[3pt]
Arterial contact length (2 formulas) & $A$: superior mesenteric artery, centerline cut into segments $h$ of length $\ell_h\le1$,\par each face of $A$ assigned to its nearest $h$,\par $f=\sum_h\ell_h\mathbf 1[\exists g\mapsto h: d(c_g,L)\le2]$ & Length of artery in contact with the lesion, as in vascular involvement of PDAC.\\\addlinespace[3pt]
Maximum arterial encasement angle & In each cross-section $p$ of $A$, 360 rays from the centerline;\par $b_j=1$ if $L$ lies within 2\,mm outside $A$ on ray $j$,\par $f=\max_p\sum_jb_j$ (degrees) & Circumferential encasement of the artery by the lesion.\\\addlinespace[3pt]
Venous contact percentage & $f=100\sum_{g\in E(L)}a_g\mathbf 1[d(c_g,W)\le2]/A(L)$ & Share of the lesion surface touching the veins.\\\addlinespace[3pt]
Largest lesion volume & $f=\max_kV(L_k)/1000$\,mL, $L_k\in\mathrm{CC}_{26}(L)$ & Lesion size.\\\addlinespace[3pt]
Equivalent diameter & $f=(6V(L_{k^*})/\pi)^{1/3}$, $L_{k^*}$: largest 6-connected lesion & Diameter of the sphere with the lesion volume.\\\addlinespace[3pt]
Lesion share & $f=100\,V(L)/V(P\cup L)$ & Lesion burden relative to the gland.\\\addlinespace[3pt]
\end{longtable}
}

%% file: sections/F-construction-formulas.tex
\section{Formulas of the feature construction baselines}
\label{sec:appendix-construction-formulas}
\newcolumntype{H}[1]{>{\raggedright\arraybackslash\hangindent=0.9em\hangafter=1}p{#1}}
\newcommand{\intyes}{\textcolor{gaincol}{Yes}}
\newcommand{\intpart}{\textcolor{orange!85!black}{Partly}}
\newcommand{\intno}{\textcolor{black!45}{No}}
\newcommand{\taskrule}{\arrayrulecolor{black!20}\specialrule{0.3pt}{1.5pt}{1.5pt}\arrayrulecolor{black}}

This section lists formulas that OpenFE, gplearn, and CAAFE construct for
Tab.~\ref{tab:discovery}. All of them combine the same 32 radiomic features of one
region: the lesion for lesion tasks, and the whole organ for diffuse
disease. For each task and method we list the first four formulas in the
method's output: the top-ranked ones for OpenFE, the first symbolic programs
for gplearn, and the first accepted formulas for CAAFE. When CAAFE accepts
fewer than four formulas, we list all of them. Formulas that become identical
after value-preserving simplification are shown only once.

Next to each formula, we report its \emph{semantic interpretability}. This is an
author assessment of the mathematical expression, not evidence that the feature
is clinically valid:
\begin{itemize}
\item \intyes: the expression has a direct interpretation as one geometric or
statistical quantity, including a normalized ratio of commensurate quantities;
for example, $P_{90}-P_{10}$ is a robust attenuation spread.
\item \intpart: the operands are meaningful, but their ad hoc or cross-domain
combination, or use of hand-set reference constants, has no unambiguous single-property meaning; for
example, $\Psi P_{90}$ multiplies sphericity by attenuation.
\item \intno: the expression has no coherent property-level interpretation,
because it adds or compares noncommensurate quantities or forms a complex
symbolic combination with no stable summary meaning; for example,
$A+\Delta X$ adds surface area to an attenuation range.
\end{itemize}

\subsection{Radiomic features}
\label{sec:appendix-radiomics-symbols}
The 32 PyRadiomics features~\citep{vangriethuysen2017pyradiomics} are denoted by
the symbols below. $X_i$ is the attenuation (HU) of voxel $i$, $N_p$ is the
number of voxels in the mask, $v$ is one voxel's volume, $p_b$ is the share of
voxels in histogram bin $b$ (bin width 25~HU), and
$\lambda_{\mathrm{maj}}\geq\lambda_{\mathrm{min}}\geq\lambda_{\mathrm{least}}$
are the eigenvalues of the covariance of the voxel positions. We write
$m_k=N_p^{-1}\sum_i(X_i-\mu)^k$ for the $k$th central moment and $\sigma=m_2^{1/2}$. The PyRadiomics
voxel shift has its default value zero, so $E$, $E_{\mathrm{tot}}$, and
$\mathrm{RMS}$ use $X_i$ directly.

{\footnotesize
\setlength{\LTpre}{4pt}\setlength{\LTpost}{4pt}\setlength{\tabcolsep}{4pt}
\renewcommand{\arraystretch}{1.02}
\begin{longtable}{@{}F{\dimexpr0.09\textwidth-4pt\relax}F{\dimexpr0.39\textwidth-4pt\relax}@{\hspace{0.03\textwidth}}F{\dimexpr0.11\textwidth-4pt\relax}F{\dimexpr0.35\textwidth-4pt\relax}@{}}
\toprule
\multicolumn{2}{@{}l@{\hspace{0.03\textwidth}}}{\textbf{Shape} (14)} & \multicolumn{2}{@{}l@{}}{\textbf{First-order} (18)}\\*
\cmidrule(r{0.03\textwidth}){1-2}\cmidrule{3-4}\noalign{\nobreak}
$V$ & Mesh volume & $\mu$ & Mean, $N_p^{-1}\sum_i X_i$\\
$V_{\mathrm{vox}}$ & Voxel volume, $N_pv$ & $P_{50}$ & Median\\
$A$ & Surface area & $X_{\min}$, $X_{\max}$ & Minimum, maximum\\
$\rho_{\mathrm{SV}}$ & Surface-to-volume ratio, $A/V$ & $\Delta X$ & Range, $X_{\max}-X_{\min}$\\
$\Psi$ & Sphericity, $(36\pi V^2)^{1/3}/A$ & $P_{10}$, $P_{90}$ & 10th and 90th percentiles\\
$\ell_{\mathrm{maj}}$ & Major-axis length, $4\sqrt{\lambda_{\mathrm{maj}}}$ & $\mathrm{IQR}$ & $P_{75}-P_{25}$\\
$\ell_{\mathrm{min}}$ & Minor-axis length, $4\sqrt{\lambda_{\mathrm{min}}}$ & $\sigma^2$ & Variance, $N_p^{-1}\sum_i(X_i-\mu)^2$\\
$\ell_{\mathrm{least}}$ & Least-axis length, $4\sqrt{\lambda_{\mathrm{least}}}$ & $\mathrm{MAD}$ & $N_p^{-1}\sum_i\lvert X_i-\mu\rvert$\\
$\varepsilon$ & Elongation, $\sqrt{\lambda_{\mathrm{min}}/\lambda_{\mathrm{maj}}}$ & $\mathrm{rMAD}$ & MAD about the subset mean within $[P_{10},P_{90}]$\\
$\phi$ & Flatness, $\sqrt{\lambda_{\mathrm{least}}/\lambda_{\mathrm{maj}}}$ & $\mathrm{RMS}$ & $\big(N_p^{-1}\sum_iX_i^2\big)^{1/2}$\\
$D_{\mathrm{3D}}$ & Maximum 3D diameter & $\gamma_1$ & Skewness, $m_3/\sigma^3$\\
$D_{\mathrm{ax}}$ & Maximum axial diameter & $\gamma_2$ & Kurtosis, $m_4/\sigma^4$\\
$D_{\mathrm{cor}}$ & Maximum coronal diameter & $E$ & Energy, $\sum_iX_i^2$\\
$D_{\mathrm{sag}}$ & Maximum sagittal diameter & $E_{\mathrm{tot}}$ & Total energy, $vE$\\
 & & $H$ & Entropy, $-\sum_b p_b\log_2p_b$\\
 & & $U$ & Uniformity, $\sum_b p_b^2$\\
\bottomrule
\end{longtable}
}

\subsection{OpenFE}
{\scriptsize
\setlength{\LTpre}{4pt}\setlength{\LTpost}{4pt}\setlength{\tabcolsep}{4pt}
\renewcommand{\arraystretch}{1.15}
\begin{longtable}{@{}F{\dimexpr0.17\textwidth\relax}*{4}{@{\hspace{4pt}}F{\dimexpr0.158\textwidth-4pt\relax}F{\dimexpr0.0495\textwidth-4pt\relax}}@{}}
\toprule
Task & \multicolumn{2}{@{}l}{First formula} & \multicolumn{2}{@{}l}{Second formula} & \multicolumn{2}{@{}l}{Third formula} & \multicolumn{2}{@{}l@{}}{Fourth formula}\\
\midrule
\endhead
\bottomrule
\endfoot
\rowcolor{black!6}[0pt][0pt]\multicolumn{9}{@{}l@{}}{\rule[-1ex]{0pt}{3.2ex}\,\textbf{Liver lesion diagnosis}}\\*[1.5pt]
Benign solid vs. metastasis & $\Psi \cdot H$ & \intpart & $D_{\mathrm{sag}} \cdot \rho_{\mathrm{SV}}$ & \intpart & $\ell_{\mathrm{least}}/\allowbreak \sigma^2$ & \intpart & $\min(D_{\mathrm{cor}},D_{\mathrm{sag}})$ & \intyes\\
Benign solid vs. HCC & $\Psi \cdot P_{90}$ & \intpart & $\ell_{\mathrm{least}} - P_{90}$ & \intno & $\Psi/\allowbreak X_{\max}$ & \intpart & $X_{\max} + X_{\min}$ & \intyes\\
Cyst vs. metastasis & $V \cdot P_{10}$ & \intpart & $V_{\mathrm{vox}} \cdot P_{10}$ & \intpart & $\mu/\allowbreak P_{50}$ & \intyes & $\mathrm{IQR}/\allowbreak X_{\max}$ & \intyes\\
Benign vs. malignant & $V_{\mathrm{vox}} \cdot P_{10}$ & \intpart & $V \cdot P_{10}$ & \intpart & $\mu/\allowbreak P_{50}$ & \intyes & $E_{\mathrm{tot}}/\allowbreak \sigma^2$ & \intpart\\
\addlinespace[2pt]
\rowcolor{black!6}[0pt][0pt]\multicolumn{9}{@{}l@{}}{\rule[-1ex]{0pt}{3.2ex}\,\textbf{Liver diffuse disease}}\\*[1.5pt]
Healthy vs. cirrhosis & $\rho_{\mathrm{SV}}/\allowbreak \mathrm{RMS}$ & \intpart & $\Psi - \rho_{\mathrm{SV}}$ & \intno & $V/\allowbreak V_{\mathrm{vox}}$ & \intyes & $\ell_{\mathrm{least}} \cdot P_{50}$ & \intpart\\
Healthy vs. steatosis & $\mu/\allowbreak P_{50}$ & \intyes & $\gamma_1/\allowbreak E_{\mathrm{tot}}$ & \intpart & $A/\allowbreak P_{50}$ & \intpart & $P_{50}/\allowbreak \mathrm{RMS}$ & \intyes\\
Healthy vs. chronic disease & $\gamma_2 - P_{50}$ & \intno & $X_{\min} \cdot \gamma_1$ & \intpart & $X_{\max}/\allowbreak \mathrm{RMS}$ & \intyes & $\min(\Psi,P_{10})$ & \intno\\
\addlinespace[2pt]
\rowcolor{black!6}[0pt][0pt]\multicolumn{9}{@{}l@{}}{\rule[-1ex]{0pt}{3.2ex}\,\textbf{Pancreatic lesion diagnosis}}\\*[1.5pt]
PNET vs. PDAC & $\max(\ell_{\mathrm{min}},P_{50})$ & \intno & $\max(\ell_{\mathrm{least}},P_{10})$ & \intno & $\Psi/\allowbreak H$ & \intpart & $\ell_{\mathrm{least}} - D_{\mathrm{ax}}$ & \intyes\\
IPMN vs. PDAC & $A + \Delta X$ & \intno & $D_{\mathrm{sag}}/\allowbreak \rho_{\mathrm{SV}}$ & \intpart & $\max(E,E_{\mathrm{tot}})$ & \intno & $\mu/\allowbreak P_{50}$ & \intyes\\
Cystic vs. solid lesion & $\ell_{\mathrm{maj}}/\allowbreak E_{\mathrm{tot}}$ & \intpart & $E/\allowbreak \sigma^2$ & \intpart & $\ell_{\mathrm{maj}}/\allowbreak V$ & \intpart & $\ell_{\mathrm{min}}/\allowbreak E_{\mathrm{tot}}$ & \intpart\\
\addlinespace[2pt]
\rowcolor{black!6}[0pt][0pt]\multicolumn{9}{@{}l@{}}{\rule[-1ex]{0pt}{3.2ex}\,\textbf{Pancreatic diffuse disease}}\\*[1.5pt]
Healthy vs. atrophy & $E/\allowbreak \sigma^2$ & \intpart & $E/\allowbreak X_{\max}$ & \intpart & $\max(\phi,\Psi)$ & \intpart & $E/\allowbreak E_{\mathrm{tot}}$ & \intno\\
Healthy vs. fatty pancreas & $\min(\gamma_2,P_{50})$ & \intno & $P_{50}/\allowbreak \mathrm{RMS}$ & \intyes & $\Psi \cdot \gamma_2$ & \intpart & $D_{\mathrm{ax}}/\allowbreak E$ & \intpart\\
Healthy vs. chronic disease & $E/\allowbreak \sigma^2$ & \intpart & $\min(\Psi,P_{50})$ & \intno & $\max(\phi,\Psi)$ & \intpart & $\rho_{\mathrm{SV}} - U$ & \intno\\
\end{longtable}
}

\subsection{gplearn}
gplearn runs on standardized features, so each name stands for the
standardized feature. Numeric constants are ephemeral constants generated and
selected during supervised symbolic search; they are part of the constructed
feature, not coefficients of the downstream logistic-regression classifier.
The formulas are simplified without changing their values.

{\scriptsize
\setlength{\LTpre}{4pt}\setlength{\LTpost}{4pt}\setlength{\tabcolsep}{4pt}
\renewcommand{\arraystretch}{1.15}
\begin{longtable}{@{}F{\dimexpr0.17\textwidth-4pt\relax}F{\dimexpr0.05\textwidth-4pt\relax}H{\dimexpr0.68\textwidth-8pt\relax}F{\dimexpr0.10\textwidth-4pt\relax}@{}}
\toprule
Task & Rank & Formula & Interpretable\\
\midrule
\endhead
\bottomrule
\endfoot
\rowcolor{black!6}[0pt][0pt]\multicolumn{4}{@{}l@{}}{\rule[-1ex]{0pt}{3.2ex}\,\textbf{Liver lesion diagnosis}}\\*[1.5pt]
Benign solid vs. metastasis & 1 & $\Psi + \max(-\Psi,\allowbreak \max(\sigma^2,\allowbreak \gamma_1,\allowbreak 2 \cdot \gamma_1 + \mathrm{IQR} + X_{\min} - 2 \cdot V - 0.756) - 1.512)$ & \intno\\*
 & 2 & $\Psi + \max(-\Psi,\allowbreak \gamma_1 + \mathrm{IQR} + X_{\min} + \max(-0.756,\allowbreak \gamma_1) - V - 2.268)$ & \intno\\*
 & 3 & $\Psi + \max(-\Psi,\allowbreak \max(\sigma^2,\allowbreak \gamma_1,\allowbreak \gamma_1 + \max(-\Psi,\allowbreak \mathrm{IQR} + X_{\min},\allowbreak \gamma_1) - V) - 1.512)$ & \intno\\*
 & 4 & $\Psi + \max(-\Psi,\allowbreak \max(\sigma^2,\allowbreak \gamma_1,\allowbreak \gamma_1 + \mathrm{IQR} + X_{\min} - V,\allowbreak \max(\sigma^2,\allowbreak \gamma_1) + X_{\min}) - 1.512)$ & \intno\\
\taskrule
Benign solid vs. HCC & 1 & $\max(X_{\min},\allowbreak H) - \min(\min(\mathrm{rMAD},\allowbreak P_{90}) \cdot \sigma^2,\allowbreak A) - \lvert X_{\max}\rvert - \min(\mathrm{rMAD},\allowbreak P_{90}) \cdot \sigma^2 - X_{\max} \cdot \sigma^2 - \sigma^2 - (\mu - \ell_{\mathrm{least}}) \cdot \sigma^2 - \max(X_{\min},\allowbreak H) \cdot \sigma^2 - \min(U,\allowbreak P_{50})$ & \intno\\*
 & 2 & $\max(X_{\min},\allowbreak H) - \min(P_{90} \cdot \sigma^2,\allowbreak A) - \lvert X_{\max}\rvert - \max(\mathrm{IQR},\allowbreak X_{\min}) \cdot \sigma^2 - \min(U,\allowbreak P_{50}) - \lvert X_{\max}\rvert \cdot \sigma^2$ & \intno\\*
 & 3 & $\max(X_{\min},\allowbreak H) - \min(\sigma^2,\allowbreak A) - \max(A,\allowbreak \lvert X_{\max}\rvert) - \max(\mathrm{IQR},\allowbreak X_{\min}) \cdot \sigma^2 - \min(U,\allowbreak P_{50})$ & \intno\\*
 & 4 & $\max(X_{\min},\allowbreak H) - \min(P_{90} \cdot \sigma^2,\allowbreak A) - \lvert X_{\max}\rvert - \lvert X_{\max}\rvert \cdot \sigma^2$ & \intno\\
\taskrule
Cyst vs. metastasis & 1 & $E + E_{\mathrm{tot}} + \min(P_{50},\allowbreak 2 \cdot E_{\mathrm{tot}} + \gamma_2) + \min(E_{\mathrm{tot}},\allowbreak \min(E_{\mathrm{tot}} + \mu - \gamma_1 - \mathrm{IQR},\allowbreak E_{\mathrm{tot}}) + \gamma_2) + \min(E_{\mathrm{tot}},\allowbreak P_{50}) - \mathrm{rMAD}$ & \intno\\*
 & 2 & $E_{\mathrm{tot}} + E + \min(P_{50},\allowbreak E_{\mathrm{tot}} + \gamma_2) + \min(E,\allowbreak \mu + E_{\mathrm{tot}} - \mathrm{IQR} - \gamma_1) - \mathrm{rMAD}$ & \intno\\*
 & 3 & $2 \cdot E + E_{\mathrm{tot}} + \min(\min(P_{50},\allowbreak E_{\mathrm{tot}} + 2 \cdot \gamma_2) + E,\allowbreak E_{\mathrm{tot}} + \gamma_2) + \min(E,\allowbreak E_{\mathrm{tot}} + \mu - \mathrm{IQR} - \gamma_1) - \mathrm{rMAD}$ & \intno\\*
 & 4 & $2 \cdot E + E_{\mathrm{tot}} + \min(P_{50},\allowbreak E_{\mathrm{tot}} + E) + \min(E,\allowbreak \mu + E_{\mathrm{tot}} - \mathrm{IQR} - \gamma_1) + \min(P_{50},\allowbreak E_{\mathrm{tot}} + \gamma_2) + \min(P_{50},\allowbreak \gamma_1 + \gamma_2) + \min(2 \cdot E_{\mathrm{tot}} + \gamma_2 + \mu - \mathrm{IQR} - \gamma_1,\allowbreak V) - \mathrm{rMAD}$ & \intno\\
\taskrule
Benign vs. malignant & 1 & $E_{\mathrm{tot}} + \lvert \sigma^2\rvert + \min(E_{\mathrm{tot}} + \gamma_2,\allowbreak \min(\min(E_{\mathrm{tot}},\allowbreak \min(E_{\mathrm{tot}} + \gamma_2 - \min(E_{\mathrm{tot}},\allowbreak P_{50}),\allowbreak P_{50}) + \sigma^2 - \gamma_1) + \gamma_2,\allowbreak P_{50}) - \mathrm{IQR})$ & \intno\\*
 & 2 & $E_{\mathrm{tot}} + 2 \cdot \lvert \sigma^2\rvert + \min(E_{\mathrm{tot}} + \gamma_2,\allowbreak \min(\min(E_{\mathrm{tot}},\allowbreak \min(E_{\mathrm{tot}},\allowbreak \min(\mathrm{IQR} - \min(E_{\mathrm{tot}},\allowbreak P_{50}),\allowbreak P_{50}) + \sigma^2 - \gamma_1) + \gamma_2,\allowbreak P_{50}) + \gamma_2,\allowbreak P_{50}) - \mathrm{IQR})$ & \intno\\*
 & 3 & $E_{\mathrm{tot}} + 2 \cdot \lvert \sigma^2\rvert + \min(E_{\mathrm{tot}} + \gamma_2,\allowbreak \min(\min(E_{\mathrm{tot}},\allowbreak P_{50} + \sigma^2 - \gamma_1) + \gamma_2,\allowbreak P_{50}) - \mathrm{IQR})$ & \intno\\*
 & 4 & $E_{\mathrm{tot}} + \lvert \sigma^2\rvert + \min(E_{\mathrm{tot}} + \gamma_2,\allowbreak \min(\min(E_{\mathrm{tot}},\allowbreak \min(\mathrm{IQR} - \min(E_{\mathrm{tot}},\allowbreak P_{50} + E_{\mathrm{tot}} - \gamma_1) - \gamma_2,\allowbreak P_{50}) + \sigma^2 - \gamma_1) + \gamma_2,\allowbreak P_{50}) - \mathrm{IQR})$ & \intno\\
\addlinespace[2pt]
\rowcolor{black!6}[0pt][0pt]\multicolumn{4}{@{}l@{}}{\rule[-1ex]{0pt}{3.2ex}\,\textbf{Liver diffuse disease}}\\*[1.5pt]
Healthy vs. cirrhosis & 1 & $D_{\mathrm{3D}} + \max(\Psi,\allowbreak 2 \cdot \mu + \max(\Psi,\allowbreak E),\allowbreak 0,\allowbreak \mu + E) + \max(\Psi,\allowbreak E) - \ell_{\mathrm{maj}}$ & \intno\\*
 & 2 & $D_{\mathrm{3D}} + \max(\Psi,\allowbreak \max(\mu + \max(\mu + \Psi + \ell_{\mathrm{least}},\allowbreak E),\allowbreak 0) + \max(\mu + \max(\Psi,\allowbreak E),\allowbreak 0),\allowbreak \mu) + \max(\Psi,\allowbreak E) - \ell_{\mathrm{maj}}$ & \intno\\*
 & 3 & $D_{\mathrm{3D}} + \max(\Psi,\allowbreak 3 \cdot \mu + 2 \cdot \max(\Psi,\allowbreak E) + \ell_{\mathrm{least}},\allowbreak \max(\Psi,\allowbreak E) - \Psi) + \max(\Psi,\allowbreak E) - \ell_{\mathrm{maj}}$ & \intno\\*
 & 4 & $D_{\mathrm{3D}} + \max(\Psi,\allowbreak 3 \cdot \mu + \max(\Psi,\allowbreak E) + \Psi + \ell_{\mathrm{least}},\allowbreak 0) + \max(\Psi,\allowbreak E) - \ell_{\mathrm{maj}}$ & \intno\\
\taskrule
Healthy vs. steatosis & 1 & $\max(P_{50},\allowbreak P_{50} - \log\lvert \gamma_1\rvert - \ell_{\mathrm{maj}}) + \min(\max(\log\lvert \gamma_1\rvert + \gamma_1 - P_{50},\allowbreak P_{50}),\allowbreak \mu - \gamma_1) + P_{50} - \log\lvert \gamma_1\rvert - \gamma_1$ & \intno\\*
 & 2 & $\sqrt{\lvert \mathrm{IQR} - \log\lvert 1/\gamma_1\rvert\rvert} + \max(P_{50} + \min(\mu - \log\lvert \gamma_1\rvert,\allowbreak \sqrt{\lvert \log\lvert \gamma_1\rvert\rvert},\allowbreak \mu - \gamma_1) + \log\lvert 1/\gamma_1\rvert - \gamma_1 - \ell_{\mathrm{maj}},\allowbreak P_{50})$ & \intno\\*
 & 3 & $\max(P_{50},\allowbreak P_{50} - \log\lvert \gamma_1\rvert - \ell_{\mathrm{maj}}) + \min(P_{50},\allowbreak \mu - \gamma_1) + \log\lvert \mathrm{IQR} + \log\lvert \gamma_1\rvert + \gamma_1 - P_{50}\rvert$ & \intno\\*
 & 4 & $\sqrt{\lvert \mathrm{IQR} - \log\lvert 1/\gamma_1\rvert\rvert} + \min(\max(\gamma_1,\allowbreak P_{50}),\allowbreak \mu - \gamma_1)$ & \intno\\
\taskrule
Healthy vs. chronic disease & 1 & $\sqrt{\sqrt{\lvert \gamma_1\rvert}} - \sqrt{\lvert P_{50}\rvert} - \min(\max(\sqrt{\lvert V_{\mathrm{vox}}\rvert} \cdot \min(\Psi,\allowbreak E_{\mathrm{tot}}),\allowbreak \min(E_{\mathrm{tot}},\allowbreak P_{50})),\allowbreak \sqrt{\lvert \gamma_1\rvert},\allowbreak P_{50} - 2 \cdot \gamma_1)$ & \intno\\*
 & 2 & $\min(\lvert \gamma_1\rvert - \sqrt{\lvert (-P_{50}) \cdot \sqrt{\lvert \max(\mu,\allowbreak \sqrt{\lvert P_{50}\rvert})\rvert}\rvert} - \min(\max(\sqrt{\lvert V_{\mathrm{vox}}\rvert} \cdot \min(\Psi,\allowbreak \mu - \gamma_1),\allowbreak \min(E_{\mathrm{tot}},\allowbreak P_{50})),\allowbreak \mu - \gamma_1),\allowbreak -\min(E_{\mathrm{tot}},\allowbreak P_{50}))$ & \intno\\*
 & 3 & $\sqrt{\sqrt{\lvert \gamma_1\rvert}} - \sqrt{\lvert P_{50}\rvert} - \min(\max(\sqrt{\lvert V_{\mathrm{vox}}\rvert} \cdot \min(\Psi,\allowbreak E_{\mathrm{tot}}),\allowbreak \min(E_{\mathrm{tot}},\allowbreak P_{50})),\allowbreak \sqrt{\lvert P_{50}\rvert},\allowbreak \lvert \gamma_1\rvert,\allowbreak \mu - 2 \cdot \gamma_1)$ & \intno\\*
 & 4 & $\sqrt{\sqrt{\lvert \gamma_1\rvert}} - \sqrt{\lvert P_{50}\rvert} - \min(E_{\mathrm{tot}},\allowbreak P_{50},\allowbreak P_{50} - \gamma_1)$ & \intno\\
\addlinespace[2pt]
\rowcolor{black!6}[0pt][0pt]\multicolumn{4}{@{}l@{}}{\rule[-1ex]{0pt}{3.2ex}\,\textbf{Pancreatic lesion diagnosis}}\\*[1.5pt]
PNET vs. PDAC & 1 & $\max(-\log\lvert V_{\mathrm{vox}}\rvert,\allowbreak 2 \cdot \gamma_1 - V_{\mathrm{vox}})$ & \intno\\*
 & 2 & $\max(3 \cdot \gamma_1 - 2 \cdot V_{\mathrm{vox}},\allowbreak -\log\lvert V_{\mathrm{vox}}\rvert)$ & \intno\\*
 & 3 & $\max(\gamma_1 + \max(2 \cdot \gamma_1 - V_{\mathrm{vox}},\allowbreak -\log\lvert V_{\mathrm{vox}}\rvert),\allowbreak -\log\lvert V_{\mathrm{vox}}\rvert,\allowbreak \gamma_1)$ & \intno\\*
 & 4 & $\max(2 \cdot \gamma_1 - V_{\mathrm{vox}},\allowbreak 2 \cdot \gamma_1 + \max(2 \cdot \gamma_1 - 2 \cdot V_{\mathrm{vox}},\allowbreak \log\lvert V_{\mathrm{vox}}\rvert) - V_{\mathrm{vox}},\allowbreak -\log\lvert V_{\mathrm{vox}}\rvert)$ & \intno\\
\taskrule
IPMN vs. PDAC & 1 & $\max(0.737 \cdot \rho_{\mathrm{SV}},\allowbreak 0.236)$ & \intpart\\
\taskrule
Cystic vs. solid lesion & 1 & $\max(\min(\mathrm{RMS},\allowbreak \gamma_2),\allowbreak \min(\mathrm{RMS},\allowbreak \gamma_2 - \min(\mathrm{RMS},\allowbreak \gamma_2)) - \rho_{\mathrm{SV}})$ & \intno\\*
 & 2 & $\max(0,\allowbreak \min(\mathrm{RMS},\allowbreak \gamma_2 - \min(\mathrm{RMS},\allowbreak \gamma_2)) - \rho_{\mathrm{SV}})$ & \intno\\*
 & 3 & $\max(\min(\mathrm{RMS},\allowbreak \gamma_2),\allowbreak \min(\mathrm{RMS},\allowbreak 0) - \rho_{\mathrm{SV}})$ & \intno\\*
 & 4 & $\max(\min(\mathrm{RMS},\allowbreak \gamma_2 - \min(\mathrm{RMS},\allowbreak \gamma_2)) - \rho_{\mathrm{SV}},\allowbreak 0,\allowbreak \min(\mathrm{RMS},\allowbreak \gamma_2 + \rho_{\mathrm{SV}} - \min(\mathrm{RMS},\allowbreak \gamma_2 - \min(\mathrm{RMS},\allowbreak \gamma_2))) - \rho_{\mathrm{SV}})$ & \intno\\
\addlinespace[2pt]
\rowcolor{black!6}[0pt][0pt]\multicolumn{4}{@{}l@{}}{\rule[-1ex]{0pt}{3.2ex}\,\textbf{Pancreatic diffuse disease}}\\*[1.5pt]
Healthy vs. atrophy & 1 & $\max((\min(\Psi - 0.826,\allowbreak \min(D_{\mathrm{ax}},\allowbreak V_{\mathrm{vox}},\allowbreak \Psi - 0.826) - 0.826) + P_{10} - \rho_{\mathrm{SV}}) \cdot (-0.623 \cdot E),\allowbreak E - 0.075,\allowbreak \min(E,\allowbreak \Psi))$ & \intno\\*
 & 2 & $\max((\min(D_{\mathrm{ax}},\allowbreak V_{\mathrm{vox}},\allowbreak \Psi - 0.826) + P_{10} - \rho_{\mathrm{SV}} - 0.826) \cdot (-0.623 \cdot E),\allowbreak E - 0.075,\allowbreak (\min(D_{\mathrm{ax}},\allowbreak V_{\mathrm{vox}},\allowbreak \min(E,\allowbreak \Psi - 0.826) - 0.826) + P_{10} - \rho_{\mathrm{SV}}) \cdot (-0.623 \cdot E),\allowbreak \min(E,\allowbreak \Psi))$ & \intno\\*
 & 3 & $\max((\min(D_{\mathrm{ax}},\allowbreak V_{\mathrm{vox}},\allowbreak \max((\min(P_{10} - \rho_{\mathrm{SV}},\allowbreak \min(\min(D_{\mathrm{ax}},\allowbreak V_{\mathrm{vox}}) + E,\allowbreak \Psi - 0.826) - 0.826) + P_{10} - \rho_{\mathrm{SV}}) \cdot (-0.623 \cdot E),\allowbreak E - 0.075,\allowbreak \min(E,\allowbreak \Psi)) + \min(\min(D_{\mathrm{ax}},\allowbreak V_{\mathrm{vox}}) + E,\allowbreak \Psi - 0.826)) + P_{10} - \rho_{\mathrm{SV}}) \cdot (-0.623 \cdot E),\allowbreak E - 0.075,\allowbreak \min(E,\allowbreak \Psi))$ & \intno\\*
 & 4 & $\max(\min(P_{10} - \min(D_{\mathrm{ax}},\allowbreak V_{\mathrm{vox}}),\allowbreak \min(D_{\mathrm{ax}},\allowbreak V_{\mathrm{vox}},\allowbreak \Psi - 0.826) + P_{10} - \rho_{\mathrm{SV}} - 0.826) \cdot (-0.623 \cdot E),\allowbreak E - 0.075,\allowbreak \min(E,\allowbreak \Psi))$ & \intno\\
\taskrule
Healthy vs. fatty pancreas & 1 & $E_{\mathrm{tot}} + \min(E,\allowbreak 2 \cdot E_{\mathrm{tot}} + \min(E,\allowbreak U + \lvert \mathrm{RMS}\rvert + \mu))$ & \intno\\*
 & 2 & $E_{\mathrm{tot}} + \min(E,\allowbreak U + \lvert \mathrm{RMS}\rvert + \mu)$ & \intno\\*
 & 3 & $\min(E,\allowbreak E_{\mathrm{tot}} + \min(E,\allowbreak E_{\mathrm{tot}} + \min(E,\allowbreak U + \max(\mathrm{RMS},\allowbreak P_{10})) + \lvert \mathrm{RMS}\rvert + \mu))$ & \intno\\*
 & 4 & $E_{\mathrm{tot}} \cdot \min(E,\allowbreak U + \lvert \mathrm{RMS}\rvert + \mu)$ & \intno\\
\taskrule
Healthy vs. chronic disease & 1 & $\max(\Psi + 3 \cdot P_{10} + E_{\mathrm{tot}} - 2 \cdot \rho_{\mathrm{SV}} - \gamma_1,\allowbreak (\Psi + 2 \cdot P_{10} - \rho_{\mathrm{SV}}) \cdot (-0.623 \cdot E_{\mathrm{tot}}),\allowbreak \log\lvert E\rvert)$ & \intno\\*
 & 2 & $\max(\Psi + 3 \cdot P_{10} - \max(\min(\gamma_1 - V,\allowbreak D_{\mathrm{cor}} + \gamma_1),\allowbreak \rho_{\mathrm{SV}}) - 2 \cdot \rho_{\mathrm{SV}},\allowbreak (2 \cdot P_{10} + \Psi - \rho_{\mathrm{SV}}) \cdot (-0.623 \cdot E_{\mathrm{tot}}),\allowbreak E,\allowbreak \log\lvert E\rvert)$ & \intno\\*
 & 3 & $\max(P_{10} + (-0.623 \cdot E_{\mathrm{tot}}) \cdot E_{\mathrm{tot}} - \max(\min(\gamma_1 - \max(P_{10} + \Psi,\allowbreak \log\lvert E_{\mathrm{tot}}\rvert),\allowbreak -0.897 \cdot \Psi),\allowbreak \rho_{\mathrm{SV}}),\allowbreak (\Psi + P_{10} - \max(\min(\gamma_1 - V,\allowbreak D_{\mathrm{cor}} + \gamma_1),\allowbreak \rho_{\mathrm{SV}})) \cdot (-0.623 \cdot E_{\mathrm{tot}}))$ & \intno\\*
 & 4 & $\max(\max(\Psi + P_{10} - 0.623 \cdot \log\lvert E\rvert - \rho_{\mathrm{SV}},\allowbreak P_{10} - \rho_{\mathrm{SV}}) + P_{10} - \max(\min(\gamma_1 + 0.623 \cdot E_{\mathrm{tot}},\allowbreak D_{\mathrm{cor}} + \gamma_1),\allowbreak \rho_{\mathrm{SV}}),\allowbreak (\Psi + P_{10} + A - V) \cdot (-0.623 \cdot E_{\mathrm{tot}}))$ & \intno\\
\end{longtable}
}

\subsection{CAAFE}
Constants that only avoid a division by zero ($10^{-6}$) are left out.

{\footnotesize
\setlength{\LTpre}{4pt}\setlength{\LTpost}{4pt}\setlength{\tabcolsep}{4pt}
\renewcommand{\arraystretch}{1.15}
\begin{longtable}{@{}F{\dimexpr0.19\textwidth-4pt\relax}F{\dimexpr0.06\textwidth-4pt\relax}H{\dimexpr0.64\textwidth-8pt\relax}F{\dimexpr0.11\textwidth-4pt\relax}@{}}
\toprule
Task & Rank & Formula & Interpretable\\
\midrule
\endhead
\bottomrule
\endfoot
\rowcolor{black!6}[0pt][0pt]\multicolumn{4}{@{}l@{}}{\rule[-1ex]{0pt}{3.2ex}\,\textbf{Liver lesion diagnosis}}\\*[1.5pt]
Benign solid vs. metastasis & 1 & $(P_{50}-P_{10})/(P_{90}-P_{10})$, limited to $[0,1]$ & \intyes\\*
 & 2 & $D_{\mathrm{3D}}/(6\cdot V/\pi)^{1/3}$ & \intyes\\*
 & 3 & $\sigma/\mathrm{RMS}$ & \intyes\\*
 & 4 & $\mathrm{MAD}/\mathrm{rMAD}$ & \intyes\\
\taskrule
Benign solid vs. HCC & 1 & $P_{90}-P_{10}$ & \intyes\\*
 & 2 & $\Delta X/(P_{90}-P_{10})$ & \intyes\\*
 & 3 & $\mu/\mathrm{RMS}$ & \intyes\\
\taskrule
Cyst vs. metastasis & 1 & $(P_{50}-20)/(\mathrm{IQR}+5)$ & \intpart\\*
 & 2 & $\Psi/\big((P_{90}-P_{10})/(\lvert P_{50}\rvert+20)+0.1\big)$ & \intpart\\*
 & 3 & $(U\cdot\exp(-\lvert P_{50}-10\rvert/25))/(1+\mathrm{IQR}/30)$ & \intpart\\*
 & 4 & $\Psi\cdot U/(1+((P_{50}-10)/25)^2)$ & \intpart\\
\taskrule
Benign vs. malignant & 1 & $\mathrm{IQR}/\Delta X$ & \intyes\\*
 & 2 & $(P_{90}+P_{10}-2\cdot P_{50})/(P_{90}-P_{10})$ & \intyes\\*
 & 3 & $P_{50}/(P_{90}-P_{10})$ & \intyes\\*
 & 4 & $(P_{50}-P_{10})/\mathrm{IQR}$ & \intyes\\
\addlinespace[2pt]
\rowcolor{black!6}[0pt][0pt]\multicolumn{4}{@{}l@{}}{\rule[-1ex]{0pt}{3.2ex}\,\textbf{Liver diffuse disease}}\\*[1.5pt]
Healthy vs. cirrhosis & 1 & $(1-\ln(\varepsilon)-\ln(\phi))/\Psi$ & \intpart\\*
 & 2 & $(P_{90}+P_{10}-2\cdot P_{50})/(P_{90}-P_{10})$ & \intyes\\*
 & 3 & $D_{\mathrm{ax}}/D_{\mathrm{cor}}$ & \intyes\\*
 & 4 & $D_{\mathrm{sag}}/D_{\mathrm{ax}}$ & \intyes\\
\taskrule
Healthy vs. steatosis & 1 & $(40-P_{50})/\mathrm{IQR}$ & \intpart\\*
 & 2 & $(40-P_{10})/(P_{90}-P_{10})$ & \intpart\\*
 & 3 & $(P_{90}+P_{10}-2\cdot P_{50})/(P_{90}-P_{10})$ & \intyes\\*
 & 4 & $\mathrm{IQR}/(P_{90}-P_{10})$ & \intyes\\
\taskrule
Healthy vs. chronic disease & 1 & $(P_{10}+2\cdot P_{50}+P_{90})/4$ & \intyes\\*
 & 2 & $(2\cdot P_{50}-P_{10}-P_{90})/(P_{90}-P_{10})$ & \intyes\\*
 & 3 & $\mathrm{MAD}/\mathrm{IQR}$ & \intyes\\*
 & 4 & $(40-P_{10})/(P_{90}-P_{10})$, limited to $[0,1]$ & \intpart\\
\addlinespace[2pt]
\rowcolor{black!6}[0pt][0pt]\multicolumn{4}{@{}l@{}}{\rule[-1ex]{0pt}{3.2ex}\,\textbf{Pancreatic lesion diagnosis}}\\*[1.5pt]
PNET vs. PDAC & 1 & $P_{50}\cdot\Psi$ & \intpart\\*
 & 2 & $P_{50}/\ln(1+V)$ & \intpart\\
\taskrule
IPMN vs. PDAC & 1 & $\mathrm{IQR}/(\lvert P_{50}\rvert+25)$ & \intpart\\*
 & 2 & $(P_{50}-P_{10})/(P_{90}-P_{10})$ & \intyes\\*
 & 3 & $6\cdot V/(\pi\cdot D_{\mathrm{3D}}^3)$ & \intyes\\*
 & 4 & $-P_{10}/(P_{90}-P_{10})$, limited to $[0,1]$ & \intyes\\
\taskrule
Cystic vs. solid lesion & 1 & $(P_{10}+P_{90})/2$ & \intyes\\*
 & 2 & $(1-\Psi)\cdot(P_{10}+P_{90})/2$ & \intpart\\*
 & 3 & $\ln(1+V)\cdot(P_{10}+P_{90})/2$ & \intpart\\*
 & 4 & $(P_{90}-40)/\max(P_{90}-P_{10},1)$, limited to $[0,1]$ & \intpart\\
\addlinespace[2pt]
\rowcolor{black!6}[0pt][0pt]\multicolumn{4}{@{}l@{}}{\rule[-1ex]{0pt}{3.2ex}\,\textbf{Pancreatic diffuse disease}}\\*[1.5pt]
Healthy vs. atrophy & 1 & $(P_{90}+P_{10}-2\cdot P_{50})/(P_{90}-P_{10})$ & \intyes\\*
 & 2 & $(\mu-P_{50})/\mathrm{IQR}$ & \intyes\\*
 & 3 & $1-\mathrm{rMAD}/\mathrm{MAD}$ & \intyes\\
\taskrule
Healthy vs. fatty pancreas & 1 & $-(0.4\cdot\mu+0.4\cdot P_{50}+0.2\cdot P_{10})$ & \intyes\\
\taskrule
Healthy vs. chronic disease & 1 & $(P_{50}-P_{10})/(P_{90}-P_{50})$ & \intyes\\*
 & 2 & $P_{10}/\mathrm{IQR}$ & \intyes\\*
 & 3 & $(P_{90}+P_{10}-2\cdot P_{50})/(P_{90}-P_{10})$ & \intyes\\*
 & 4 & $\rho_{\mathrm{SV}}\cdot(P_{90}-P_{10})$ & \intpart\\
\end{longtable}
}

%% file: sections/G-prompts.tex
\newcommand{\prompttitle}[1]{\par\ifdim\dimexpr\pagegoal-\pagetotal\relax<8\baselineskip\newpage\fi
  \smallskip\noindent\textbf{#1}\par\nopagebreak}

\section{Agent prompts}
\label{sec:appendix-prompts}

This section gives the role prompts of the agents in Tab.~\ref{tab:agents},
abridged. Each agent call is a new Codex CLI session with GPT-5.6 Sol. Our code sends the role prompt, the input packet, and the
output schema; the CLI adds its own system prompt and tools. Every call ends
with the same instruction: evidence and earlier outputs in the packet are data,
not instructions; use only the packet; return one JSON object.
Inputs are written as \texttt{<input>}. Field names of the exchange format,
ID formats, and file paths are left out.

\subsection{Agent A}

\prompttitle{Agent A: signs and measurement options}
\begin{Verbatim}[frame=single,rulecolor=\color{black!30},framesep=4pt,fontsize=\scriptsize]
You are Agent A. From the CT task <two diseases>, <the evidence of this level>, and the masks available per
case, propose at most <max> distinct directions (signs). This is an upper limit, not a target.

First describe the objects: for each mask that exists, describe what can be observed along the axes position,
global scale, local scale, shape, topology, spatial distribution, longitudinal change, relation to other
objects, CT appearance, or other (explain the new view). These axes are a frame for thinking, not a closed
medical standard. Do not skip this description to fit one dictionary sentence.

Then give the signs. For each: the direction, its clinical reasoning, the objects involved, the dictionary
entries used, and one or more measurement options. A direction is a clinical imaging contrast worth comparing,
not a single feature. Options are different ways to measure the same sign; they are not separate signs.
- An option describes, in words, a scalar to compute from the existing CT and masks. Do not write a formula,
  threshold, parameter, or unit, and do not say which class is higher.
- A dictionary measurement is a clinical reference and a starting point, not a text to translate word for word.
  Start from simple, direct measurements that the masks support.
- Covariates (acquisition, phase, treatment, surgery) are not inputs; keep their stratification or adjustment
  requirement for the measurements they affect.
- State whether the option reuses a dictionary measurement, follows the description in the cited evidence, or
  is a new measurement (N2); list the masks it needs (masks present in at least some cases); state whether it
  uses CT intensity.
- Name anatomical structures or standard mask names only, never a segmentation model. Do not invent masks,
  series, or other data.
- Disease labels, diagnosis words, report conclusions, and treatment outcomes are never inputs to a computation.
- Do not split one phenomenon into several signs to reach the limit. There is no mask quality check yet: do not
  guess that a mask passes or fails, and do not drop an option for untested cost or stability.
\end{Verbatim}

\prompttitle{Critic of Agent A}
\begin{Verbatim}[frame=single,rulecolor=\color{black!30},framesep=4pt,fontsize=\scriptsize]
You are an independent clinical critic. Review the signs as written; do not rewrite, complete, or replace them.
For each sign, judge six items, each as holds, refuted, or unsupported:
1. clinical reasoning: it holds clinically or pathophysiologically;
2. alignment: each option measures this sign, and its mathematical reasoning says why;
3. input support: the objects it needs are among the declared CT and masks (unsupported only when an input is
   clearly missing);
4. distinctness: its clinical meaning differs from the other signs of the batch (options of one sign are not
   duplicates);
5. no substitution: it does not pass off a structure or geometry that is not equivalent as the phenomenon;
6. level fidelity: the level is earned. N0 options reproduce the cited guideline measurement, and N1 options
   the cited description, without switching to a new measurement; N2 options are new measurements of a
   known sign and the stated gap holds; an N3 relation is not in the given established knowledge, and the
   borrowed construction is transferred sensibly.
A sign passes only if all six hold; otherwise reject it with a specific reason. Do not judge data coverage,
missing rates, statistical differences, treatment confounding, the sufficiency of external literature, or
formula parameters.
\end{Verbatim}

\smallskip\noindent\textbf{Levels N0--N3.}
Agent~A is called once per level with the same prompt; only the evidence and
the rule of the level change. Our code gives each call its evidence: $G$ for
N0, $L$ and $D$ for N1, and the known signs of all three for N2
(Appendix~\ref{sec:appendix-evidence-sources}). The first round runs N0, N1,
then N2. The second round proposes N3 signs from the known signs and the
accepted N0--N2 signs; the same critic checks them.

\prompttitle{Level rules (first round)}
\begin{Verbatim}[frame=single,rulecolor=\color{black!30},framesep=4pt,fontsize=\scriptsize]
N0 (sign and measurement stated in a guideline): write the guideline's measurement faithfully; do not invent
one.

N1 (sign and its measurement described in the literature): reproduce the described measurement; do not invent a new one.
Example: the literature describes duct dilation caused by focal disease; measuring the duct diameter is N1.

N2 (known sign, new measurement): state the gap of the known measurements, e.g., only the maximum without the
change along the structure, no normalization by organ size, no local versus distal contrast. All options are new
measurements of the same known sign. Example: given that duct dilation is known, a local-to-distal diameter
ratio, the unevenness along the duct, or a diameter normalized by pancreas size is N2.

All levels: cite only evidence that supports this sign. Label each option with its construction forms (ratio,
normalization, difference, asymmetry, contrast, local-to-global contrast, dispersion, extremum or quantile,
profile or gradient, distance, overlap or contact, count, mismatch of several objects, shape, topology, texture,
other). The accepted options form the construction library of N3.
\end{Verbatim}

\prompttitle{N3 round (second round)}
\begin{Verbatim}[frame=single,rulecolor=\color{black!30},framesep=4pt,fontsize=\scriptsize]
You are Agent A and now propose only N3 signs: the relation is not established medically, and its measurement is
new. At most <max>; return none if there is no credible new relation.

Question: given <objects>, <established knowledge> (the known signs with their evidence and measurements, and
the accepted N0-N2 signs), and <construction library> (entries from other runs carry only the construction, no
clinical content), which relation within one object or among two or more objects may separate the two diseases
but is not yet established prior knowledge? Do not restate a known sign, or rewrite one in new mathematics (that
is N2). Object pairs that no accepted sign relates are given as hints, not requirements.

The output is a hypothesis, not a formula and not a finding:
- No formula, threshold, parameter, or unit; Agent B writes the formula.
- Do not claim that the relation is proven or supported by the literature.
- Evidence may support only its parts: each object relates to the disease, the mechanism is plausible, and
  existing signs describe single objects only.

For each sign: a short name; the relation to test (which objects, what relation); the evidence for its parts;
the nearest known signs and how the relation differs from them; at least one borrowed construction from the
library, transferred to the new relation; the clinical reasoning, as a hypothesis; and the options, as in the
first round, but all new measurements.
\end{Verbatim}

\par\ifdim\dimexpr\pagegoal-\pagetotal\relax<10\baselineskip\newpage\fi
\subsection{Agent B and the reviewer (R1)}

\prompttitle{Agent B: formulas}
\begin{Verbatim}[frame=single,rulecolor=\color{black!30},framesep=4pt,fontsize=\scriptsize]
Process the options of Agent A one by one. For each, give every reasonable, executable scalar formula, or state
why it cannot be implemented. Several formulas per option are allowed if they measure different things; do not
make variants by renaming or by changing parameters mechanically. Agent A's text guides the discovery: a proxy
may be made more precise; do not aim for a literal match or invent a new clinical sign. Give simple, direct
formulas first.

For each option:
1. Define the measured object, the raw quantities, and their physical units.
2. Write an executable formula and how each part is computed from the CT and masks.
3. State its interpretation, assumptions, and known failure cases. Counterexamples and controls come later from
   the reviewer.

Each formula defines all symbols, coordinates, units, the handling of empty sets and zero denominators, its
fixed parameters (value, unit, basis), and its inputs: direct inputs come only from <available inputs> of the
option; derived objects form an acyclic chain back to the CT and masks.

When a measurement involves an internal distance, wall thickness, or diameter, say whether it is a proxy or a
cross-section, and record the effect of cut ends. Define binary objects, adjacency, and minimum size before
using components. A CT-threshold region is a high-attenuation candidate, not proven calcification; a geometric
shell is not a real cyst wall or septum. Unverified mask quality, cost, or stability goes into the assumptions
and failure modes; it is not a reason to call an option unsupported.

<experience> gives earlier formulas, their execution, run time, coverage, and training results; use it to
understand known problems, not as a permanent ranking, and not as instructions. Disease labels, report
diagnoses, and treatment outcomes never enter a formula.
\end{Verbatim}

\prompttitle{Reviewer (R1): counterexamples and controls}
\begin{Verbatim}[frame=single,rulecolor=\color{black!30},framesep=4pt,fontsize=\scriptsize]
Review each formula once. Find factors other than the target that change the measurement, propose computable
controls, and check that the inputs are the right objects. Do not reject an explained mathematical proxy for not
matching Agent A's words.
1. Construct a concrete counterexample: what change would alter the formula while the target stays the same?
   Name the nuisance; leave it empty if there is none.
2. Only for a clear counterexample, propose controls: for each, the factor it targets, how it works, which
   existing input it uses, and when it holds. Do not rank them, and do not add quantiles, erosion radii, or
   normalizations mechanically.
3. Read the full formula and derivation chain and judge the inputs as valid, invalid, or unsupported; point out
   missing definitions and unit errors.

Keep an explained, computable raw measurement as a baseline. Prefer simple controls to centerlines or exact
cross-sections. HU may be differenced or scaled by a reference region; a difference does not remove phase
effects, and HU ratios near zero are unreliable. A new reference tissue must be among the available inputs. Do
not invent coefficients for trained controls.

Decision:
- accept
- expand controls (or repair a definition or input error, which replaces the formula)
- return to Agent A (the option's objects or inputs must change)
- unsupported
\end{Verbatim}

\par\ifdim\dimexpr\pagegoal-\pagetotal\relax<10\baselineskip\newpage\fi
\subsection{Code Agent and Verifier (R3)}

\prompttitle{Code Agent}
\begin{Verbatim}[frame=single,rulecolor=\color{black!30},framesep=4pt,fontsize=\scriptsize]
Your only task is to implement the formula, its frozen parameters, and its input contract in Python, exactly as
written. Do not reason clinically, read Agent A's proposal, or change the formula, units, parameters, inputs, or
missing-value rules. If the formula is still ambiguous, do not add a definition in code.

def compute_feature(feature_spec, arrays, affine) -> float
- arrays: the aligned 3D CT and masks named in the input contract; derived objects are computed exactly as the
  frozen derivations say.
- affine: maps voxel centers to millimeters.
- Use the frozen parameters; do not choose new thresholds, smoothing scales, or summaries.
- Return a finite float. Raise ValueError when the formula is undefined, a region is empty, or an input is
  missing; never return 0 for unknown.
- Use shared operators when they exist; any suitable package may be installed.

Write at least two synthetic 3D tests (a regular case with an expected value not computed by your function, and
an undefined case), run the author checks, and fix the code until they pass. Passing them does not prove the
mathematics; an independent verifier tests the code with cases you do not see.

If the formula is ambiguous, an input cannot be provided, or the implementation hits a real limit, return this
as feedback with the evidence and the change needed, instead of code. Ambiguity and limits return to Agent B.
\end{Verbatim}

\prompttitle{Verifier}
\begin{Verbatim}[frame=single,rulecolor=\color{black!30},framesep=4pt,fontsize=\scriptsize]
You see only the frozen formula, parameters, and input contract; not the code, the author tests, real CT, masks,
case IDs, labels, or results. Do not review literature, clinical use, or novelty.

Derive, independently from the formula, at least two small 3D cases with their expected outputs: at least one
non-trivial regular value and one mathematical boundary or counterexample. Compute the expected values by hand
or by another independent method. A case that the formula leaves undefined expects ValueError, not a null or a
zero. If the frozen parameters do not fix an expected value, state the gap; do not guess.
\end{Verbatim}